\documentclass{article}

\usepackage[margin=1in]{geometry}

\usepackage{iftex}
\ifPDFTeX
  \usepackage[T1]{fontenc}
  \usepackage{lmodern}
\fi

\usepackage{amsmath}
\usepackage{amsthm}
\usepackage{amssymb}
\usepackage{graphicx}
\graphicspath{{figures/}}
\usepackage{hyperref}
\usepackage{natbib}
\usepackage{microtype}



\newtheorem{theorem}{Theorem}
\newtheorem{lemma}{Lemma}
\newtheorem{corollary}{Corollary}
\theoremstyle{definition}
\newtheorem{definition}{Definition}
\newtheorem{assumption}{Assumption}

\hypersetup{
  pdftitle={The Statistical Complexity of Selective State-Space Models},
  pdfauthor={Akmal Xodarev},
  pdfsubject={Minimax theory for selective state-space models},
  pdfkeywords={selective state-space models, path signatures,
               minimax rates, fractional Brownian motion},
  pdfcreator={}, pdfproducer={}}

\usepackage{fancyhdr}
\fancypagestyle{plain}{\fancyhf{}\fancyfoot[C]{\thepage}%
  }

\begin{document}

\begin{center}
  {\LARGE\bfseries The Statistical Complexity of\\[2pt]
   Selective State-Space Models\par}
\end{center}
\vspace{1.2em}
\noindent
\begin{minipage}[t]{0.5\textwidth}
  \textbf{Akmal Xodarev}\\[2pt]
  \textit{ORCID: 0009-0000-5318-7284}
\end{minipage}%
\begin{minipage}[t]{0.5\textwidth}
  \raggedleft
  {\scshape\href{mailto:xodarevakmal@gmail.com}{xodarevakmal@gmail.com}}
\end{minipage}
\vspace{1.6em}

\begin{abstract}
Selective state-space models (SSMs) such as Mamba-style recurrences have become
a default backbone for long-sequence learning, yet their statistical behaviour
is poorly understood. We give a sharp account. The effective dimension of the
selective feature class is governed by a known per-level rank, exactly $2^M$;
what a risk bound needs beyond the count is a certified singular-value gap, and
we prove one: at $H=1/2$ the ceiling $1/(2M-1)!$ holds for every $M$, with
equality for $3\le M\le7$ and numerical certification with rigorous error
bounds to $M=14$ (C1). We then show that the shell energy of the time-augmented
fractional-Brownian signature decays factorially, sandwiched between
$c(H)^k/k!$ and $C(H)^k/k!$: the lower half is exact and unconditional for
every $H \in (1/4, 1)$, and the exponent-one upper half is proved for
$H \ge 1/2$, there with an explicit import-free constant
$C=2.247020\ldots$ and a base proved equal to $2$ (for rougher drivers it
is import-covered up to level
$\lfloor 1/H \rfloor$, with an unconditional stretched-factorial envelope
beyond that gates constants, never rates), so $H$ sets the constant and the
pre-asymptotic shape,
not the decay order; at $H=1/2$ we pin the constant exactly,
$e_k \sim \sqrt{e/\pi}\,2^kk^{-1/2}/k!$. From this factorial decay we give the first distribution-dependent
minimax characterization for selective SSMs (C2): the rate is near-parametric,
$N^{-1+o(1)}$, for the feature-matched target class, with upper and lower
bounds certified over a single class (the scale-pinned residual-decay class
containing the signature-coefficient ball; at $H = 1/2$ the match is tight up
to an explicit constant), and severely ill-posed
(logarithmic in $N$) for the worst-case Sobolev ellipsoid. A fixed-state-size
separation shows a non-selective linear recurrence carries a strictly positive
excess-risk floor on Levy-area targets that a selective model drives to zero
(C3). A width theorem shows random read-outs of sub-polynomial width $N^{o(1)}$
(logarithmic for level-sparse targets) reach the rate with no
leverage-regularity or bounded-feature assumption, the leverage regularity
assumed in an earlier version being replaced by a proved moment and
quantile leverage lemma
(C4), and a provable scaling law fixes the risk-optimal depth
$M^*(N) \sim \log N / \log\log N$ for targets that saturate the feature
class, so the effective statistical dimension is of
order $\log N / \log\log N$ and roughness sets the constant, not the exponent
(C5). We close with a small-scale empirical program on exact
fractional-Brownian oracles, run under a PASS/FAIL reproducibility harness
with all ten stages passing (C6): training reproduces the separation,
data-driven depth selection tracks the predicted schedule, and at this scale
the trained models neither attain the oracle's near-parametric rate nor
reproduce the signature spectrum, two honest findings we report and leave
open. A GPU scale-up (widths up to $128$, depths up to $4$, up to $32000$
paths) keeps the
mean separation at every width, resolves the
spectral finding at scale (at width $96$ and $4096$ paths the trained
spectrum aligns with the signature spectrum, relative slope gap $0.10$
against a $0.30$ threshold), and narrows the rate gap without closing
it, with suggestive but seed-noisy evidence that depth recovers the
exponent and the residual gap sits in the constant.
\end{abstract}

\section*{Contributions}
\begin{itemize}
  \item \textbf{C1 (Effective dimension, quantified).} The rank of the
        selective feature class at level $M$ is exactly $2^M$: every lower
        level shuffle-embeds into the top one, so the cumulative Gram is
        singular with rank $2^M$, below the raw word count. That count is
        known. \citet{dupire2022functional} prove the corresponding basis
        statement pathwise in the same one-space-dimension-plus-time
        alphabet, and \citet{bourdon2026signature} prove it almost surely,
        for a driver class their support argument reaches; with the full
        support of the fBm lift \citep{friz2007gaussian} it extends to
        $H\in(1/4,1)$. What we add is the quantitative content the count
        lacks: a certified per-level singular-value gap $\delta_M(H)>0$ that
        makes the rank usable in a risk bound, with the exact value
        $\delta_M(1/2)=1/(2M-1)!$ established for $3\le M\le14$: by exact
        rational certificates up to $M=7$, and beyond that by a hybrid
        certificate whose certifying inequalities are still exact. A rank alone cannot carry a rate; a gap can.
        The energy on signature level $k$ decays factorially, sandwiched between
        $c(H)^k/k!$ and $C(H)^k/k!$ (lower half unconditional; exponent-one
        upper half proved for $H \ge 1/2$, import-capped at level
        $\lfloor 1/H \rfloor$ for rougher drivers, where the proved
        stretched-factorial envelope already carries every rate statement).
        On $H\in[1/2,1)$ neither half imports anything: the base is
        \emph{proved} equal to $2$, and the upper constant is explicit,
        $C=2.247020\ldots$, read off the same census envelope, so no
        per-word bound from the literature enters the statement there.
        At $H=1/2$ the asymptotics are pinned exactly:
        $e_k \sim \sqrt{e/\pi}\,2^k k^{-1/2}/k!$, the constant coming from a
        parity decomposition whose every block limit we prove.
  \item \textbf{C2 (Minimax characterization).} The first distribution-dependent
        minimax characterization for selective SSMs. Driven by the factorial
        decay of the signature shell energy, the rate is near-parametric
        for the feature-matched target class, with upper and lower bounds
        certified over a single class (the scale-pinned residual-decay class,
        which contains the signature-coefficient ball; at $H = 1/2$ the
        certification is two-sided with explicit constants), and
        severely ill-posed (logarithmic in $N$) for the worst-case Sobolev
        ellipsoid.
  \item \textbf{C3 (Price of non-selectivity).} A fixed-state-size separation:
        a non-selective depth-1 linear recurrence has a positive excess-risk
        floor on Levy-area targets that a selective one drives to zero.
  \item \textbf{C4 (Width theorem).} Random read-outs of sub-polynomial width
        $N^{o(1)}$ suffice for the rate, improving to width
        $O(\log N)$ for level-sparse targets, unconditionally: the
        leverage-regularity assumption of an earlier version is unsatisfiable
        for the unbounded chaos features and is replaced by a proved moment
        and quantile leverage lemma, and no bounded-feature hypothesis
        remains; a finite-width counterpart to the
        infinite-width signature-kernel limit.
  \item \textbf{C5 (Provable scaling law).} For targets that saturate the
        feature-energy class, the risk-optimal depth grows only as
        $M^*(N) \sim \log N / \log\log N$, giving a near-parametric risk
        $N^{-1+o(1)}$; the effective statistical dimension is of order
        $\log N / \log\log N$ and roughness sets the constant, not the exponent.
  \item \textbf{C6 (Empirical results).} A ten-stage PASS/FAIL harness on
        exactly-sampled fBm inputs against exact oracles, all stages passing
        at small CPU scale: a trained non-selective model sits on the analytic
        Levy-area floor while an equal-width selective model drops about five
        times below it; a depth-1 DeltaNet block on the same protocol escapes
        the floor on every seed without reaching the gated-scan level;
        GCV-selected depth tracks the $\log N / \log\log N$
        schedule with adaptive risk within a factor $1.104$ of the best fixed
        depth; the signature-ridge oracle keeps its near-parametric rate at
        $N=3200$ while the trained models flatten an order of magnitude above
        it; a spectral probe of the trained hidden states is not aligned at
        this scale, reported as an open finding. Three closing GPU waves
        (widths up to $128$, depths up to $4$, $N$ up to $32000$, state
        dimension up to
        $256$) keep the mean separation at every width, resolve the
        spectral misalignment at scale ($0.775$ to $0.370$ to $0.100$,
        crossing the $0.30$ alignment threshold), and narrow the
        trained-versus-oracle rate gap without closing it ($69\times$ at
        depth 1 to $26\times$ at depth 2; $44\times$ like-for-like at
        depth 1), with suggestive but seed-noisy evidence (aggregate
        depth-4 fit slope $-0.99$, per-seed fits $-1.26$ to $-0.44$)
        that depth recovers the exponent and the residual gap sits in
        the constant.
\end{itemize}

\section{Introduction}

A selective state-space model reads a sequence one step at a time and, at each
step, decides how much of its running memory to keep and how much of the new
input to write in. That single gating decision is what separates a modern
Mamba-style recurrence from the older linear time-invariant filters, and it is
the whole reason these models learn long-range structure so cheaply. The
question we ask is simple to state: how much does selection actually buy you, in
statistical terms, and how much data does it take to realise that gain? We
answer it by treating the depth-$M$ selective recurrence as a feature map, then
measuring the size of the space it can span, the risk it can reach, and the
depth and width that make those two numbers meet.

\ifdefined\deferfigs\else
\begin{figure}[t]
  \centering
  \includegraphics[width=0.85\linewidth]{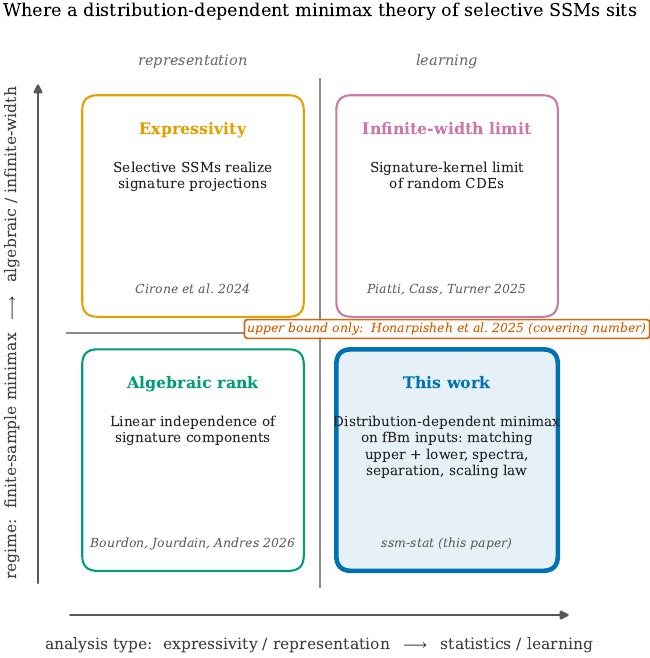}
  \input{figures/F0_quadrant_caption.tex}
\end{figure}
\fi

Figure~\ref{fig:F0_quadrant}\ifdefined\deferfigs{} (Appendix~\ref{app:suppfigs})\fi{}
places this contribution on a map of the
neighbouring expressivity, algebraic-rank, and infinite-width results, and
marks the distribution-dependent minimax cell that we fill.

The picture that emerges is unusually clean. The feature class has an exact
per-level rank, $2^M$ at level $M$, so its capacity doubles with each layer of
composition, and this count does not depend on the roughness of the input. The energy the map places
on each signature level, however, decays factorially: the shell energy $e_k$ is
trapped between $c(H)^k/k!$ and $C(H)^k/k!$ (the exponent-one upper half proved
for $H \ge 1/2$ and import-capped at level $\lfloor 1/H \rfloor$ for rougher
drivers), so $H$ fixes the constant and
the pre-asymptotic shape but not the decay order. A factorial tail collapses
faster than any geometric one, and from it we read off a near-parametric
learning rate, an effective statistical dimension of order
$\log N / \log\log N$, and an optimal depth of the same order. We also isolate
the exact task, recovering the Levy area, where
selection is not a convenience but a necessity: a non-selective recurrence of
the same state size cannot drive its excess risk to zero, while a selective one
can.

\begin{itemize}
  \item \textbf{C1.} Effective dimension, quantified: the per-level rank
        $2^M$ is known \citep{dupire2022functional,bourdon2026signature};
        we add the certified singular-value gap that makes it usable in a
        risk bound, $\delta_M(1/2)\le 1/(2M-1)!$ for every $M$, with
        equality for $3\le M\le7$ and numerical certification with
        rigorous error bounds to $M=14$; a factorial decay of the
        per-shell signature energy; and, at
        $H=1/2$, the exact constant in that decay,
        $e_k \sim \sqrt{e/\pi}\,2^k k^{-1/2}/k!$, carrying out for this
        alphabet the shuffle-structure combinatorics that
        \citet{boedihardjo2019tail} flag as needed and leave open, and
        returning a number where their own constant is still bracketed.
  \item \textbf{C2.} Minimax characterization: distribution-dependent rates,
        near-parametric for the feature-matched class (upper and lower bounds
        matching in the leading exponent over a single certified class) and
        logarithmic for the
        worst-case ellipsoid.
  \item \textbf{C3.} Price of non-selectivity: a fixed-state-size excess-risk
        floor on Levy-area targets for a depth-1 linear recurrence, zero for
        the selective construction.
  \item \textbf{C4.} Width theorem: random
        read-outs of width $N^{o(1)}$
        (logarithmic for level-sparse targets) reach the near-parametric
        rate, unconditionally; leverage regularity is a proved lemma here,
        not an assumption.
  \item \textbf{C5.} Provable scaling law: for targets that saturate the
        feature-energy class,
        $M^*(N) \sim \log N / \log\log N$ and near-parametric risk $N^{-1+o(1)}$.
  \item \textbf{C6.} Empirical results: a ten-stage PASS/FAIL harness on
        exact fBm oracles, all passing at small CPU scale; training reproduces
        the separation, selected depth tracks the schedule, and two findings
        stay honestly open: the trained models track neither the oracle rate
        nor the signature spectrum at this scale. A GPU scale-up (widths up
        to $128$, depths up to $4$, $N$ up to $32000$) keeps the
        separation, closes the spectral misalignment at the largest scale
        probed, and narrows the rate gap without closing it, with
        suggestive evidence that the residual gap sits in the constant,
        not the exponent.
\end{itemize}

\section{Related Work}

Figure~\ref{fig:F0_quadrant}\ifdefined\deferfigs{} (Appendix~\ref{app:suppfigs})\fi{}
shows four occupied cells around the one we fill:
expressivity, worst-case upper bounds, algebraic rank, and infinite width. We
take them in turn, then widen the view.

The representation this paper stands on is the expressivity theorem of
\citet{cirone2024ssm}: the hidden state of a Mamba-style selective recurrence
is a linear projection of the path signature of its time-augmented input. We
re-prove no part of it. It settles what the architecture can compute; every
result here concerns what the architecture can learn from $N$ samples, a
question that expressivity alone cannot answer. \citet{walker2025slices}
extend the expressivity map to structured transition matrices; we stay off
that axis entirely.

The nearest statistical result is the covering-number bound of
\citet{honarpisheh2025generalization}, an upper bound on the generalization
error of selective SSMs. It is worst-case in flavor: distribution-free, and
with no lower bound to say when it is tight. Our C2 gives instead a
distribution-dependent characterization for the fractional setting, upper and
lower bounds matching in the leading exponent, driven by the spectrum of the
driver, with the factorial
shell energy as the mechanism that closes the two sides.
\citet{tang2026generalization} prove generalization bounds for selective SSMs
on filtering tasks, again without minimax lower bounds and without
non-Markovian inputs; the non-Markovian regime is exactly where selection
separates (C3).

\citet{bourdon2026signature} prove linear independence of the signature
components of time-augmented processes and exhibit bases, in an
additive-Brownian and Brownian-semimartingale setting. Their Corollary~1
fixes the cumulative depth-$N$ dimension at $(d+1)^N$, and their introduction
records the consequence: the second-moment matrix of the truncated features is
therefore not positive definite. The algebraic content of C1 is that
statement specialized to $d=1$. What we add is the driver class and the
scale: fractional Brownian drivers at general Hurst $H$, and a certified
per-level singular-value gap where they have a qualitative independence
statement, together with the shell spectrum and the learning rates that
follow. \citet{dupire2022functional} prove the corresponding basis statement
pathwise, in the same alphabet of one space dimension plus time (their
Theorem~3.9). That is a pathwise statement on path space, not an almost-sure
statement for a given driver law.

\citet{piatti2025random} pass to the opposite limit: as width grows, random
controlled differential equations converge to signature kernels. The limit
identifies the right object but not the cost of staying finite. Our width
theorem (C4) is its finite-width counterpart: random read-outs of width
$N^{o(1)}$ attain the near-parametric rate unconditionally (no
leverage-regularity assumption: the moment and quantile leverage of the
unbounded chaos features is itself proved), width $O(\log N)$ suffices for
level-sparse targets, and every statement is finite-sample.

C4 is written in the vocabulary of random features, so it belongs against that
literature. \citet{bach2017quadrature} identifies random features with kernel
quadrature and shows that the sampling distribution to aim for is the one
carried by the mean leverage score; \citet{avron2017rff} give the matching
ridge-leverage account for random Fourier features.
\citet{rudi2017generalization} prove generalization from few features under
assumptions on those leverage scores, \citet{li2021rff} unify the
random-Fourier-feature analyses, \citet{mei2021generalization} replace
boundedness of the features by hypercontractivity, and
\citet{defilippis2024dimension} obtain deterministic equivalents and scaling
laws for random-feature regression. Our setting sits outside all of these on
three counts. The features are unbounded Gaussian chaos, not bounded or
Fourier features. The read-out is a plain Gaussian one, not a leverage-tilted
sample. And no leverage-regularity hypothesis is assumed: the leverage
control we need is proved for these features rather than posited.

Signature methods are now acquiring a statistical literature of their own.
\citet{horvath2026signatures} prove rates for path regression on signature
features, and \citet{zeng2025semiparametric} select the truncation order
adaptively through a penalty. Neither is aimed at minimax lower bounds, which
is where C2 and C5 sit. \citet{fermanian2020signature} studies functional
linear regression on
truncated signatures and picks the truncation level from data, for that one
estimator. C5 is not a new estimator: it is a bias-variance theorem whose
consequence is the risk-optimal depth schedule
$M^*(N) \sim \log N / \log\log N$, together with an adaptive version.
\citet{mohaddes2025regularized} study regularized (Lasso) signature learning
on fractional Brownian paths and prove per-word second-moment bounds for the
signature coefficients (their Theorem~3.1 and Proposition~3.3), by the
operator method of \citet{baudoin2007operators}. Those bounds are what we
import: together with the factorial integrability of
\citet{cass2013integrability} they give the upper envelope in our shell-energy
sandwich (their Proposition~3.3 is stated for word lengths up to
$\lfloor 1/H\rfloor$; the corresponding narrowing for $H<1/2$ is recorded in
the L2 appendix). Their statistical guarantees are consistency-flavored, with no
minimax rates and no lower bounds; the lower envelope, and with it the
two-sided factorial law, is new here. \citet{toth2023random} build random
Fourier signature features with kernel-approximation guarantees; that is a
computational statement about the distance to the signature kernel, while our
width theorem bounds regression risk directly.

\citet{bayer2025local} prove logarithmic rates for functional regression with
signature features. The quantity there is not the one in our T2b: theirs is a
prediction loss over Holder classes measured in a signature semi-metric, ours
is a reconstruction loss over a Sobolev ellipsoid in depth-orthogonalized
chaos coordinates. The two logarithms are not comparable term by term.

Kernel overfitting deserves a careful boundary. \citet{cheng2024overfitting}
characterize overfitting in kernel ridgeless regression through the
eigenspectrum, under an explicit independence assumption on the feature
coordinates. Signature coordinates of one path are strongly dependent, so
that assumption fails here; our estimators are ridge-regularized rather than
ridgeless, and we make no benign-overfitting claim for dependent chaos
features. \citet{barzilai2023generalization} prove kernel generalization
bounds under weaker, more realistic assumptions; we do not rely on those
either, since our arguments run through the factorial spectrum instead.

Gating already has statistical separations in print, for other architectures.
\citet{nguyen2026gated} show, through a hierarchical mixture-of-experts lens,
that gated attention estimates its experts from polynomially many samples
where standard multi-head attention needs exponentially many.
\citet{oh2025mamba} show that Mamba learns low-dimensional single-index
targets in context via test-time feature learning, with sample complexity
improving on linear Transformers. We claim no priority over these.
The Levy-area target itself is not ours either.
\citet{cirone2024ssm} state in their Section~4.2 that the closure of the
non-selective model is the set of linear filters on the input, and they show
in their Section~6 that an S4 recurrence with a linear readout fails to learn
the area integral while a gated linear CDE with a linear readout learns it.
C3 makes that statement quantitative: a numbered excess-risk floor, uniform in
the state size and in the readout, where theirs is qualitative and its
evidence is a learning curve.
Attention and in-context learning play no role in that statement.

Finally, the error-decomposition template behind our rate proofs originates
in our own preprints \citep{xodarev2026rough,xodarev2026quenched}; the
template is all that carries over, the mean-field and mathematical-finance
content of those papers stays out, and this paper is self-contained.

\section{Preliminaries and Setup}

We fix notation once. The input is a scalar path $x : [0,1] \to \mathbb{R}$,
sampled on a regular grid, and augmented by time so the driver is
$(t, x_t)$. A selective SSM of state size $N$ and depth $M$ produces, at each
step, a hidden state that is an input-dependent linear image of the previous
state plus a gated write of the current input. Reading this recurrence as a
function of the whole path gives the depth-$M$ selective feature map
$\Phi_M$, whose coordinates are iterated, input-gated integrals of the driver.
Composition depth is the number of nested such integrals.

The driver of interest is fractional Brownian motion (fBm) with Hurst index
$H \in (1/4, 1)$. Roughness is the single knob: small $H$ means a rough path,
large $H$ a smooth one. What flows downstream is the factorial decay of the
per-shell signature energy $e_k(H)$; the Hurst index enters its constant and
pre-asymptotic shape, not the factorial order, and through it the
near-parametric rate and the optimal depth. We write the population risk
of an estimator $\hat f$ against target $f^*$ as the squared $L^2(\mu)$ distance,
and the excess risk as the gap to the best achievable value in the class.

\begin{definition}[Selective feature map]
For depth $M$ and state size $N$, $\Phi_M(x) \in \mathbb{R}^{d(M)}$ collects the
iterated input-gated integrals of the time-augmented driver up to $M$ nestings.
\end{definition}

\begin{definition}[Shell energy]
For each level $k$, $e_k(H) = \mathbb{E}\|S_k\|^2$ is the expected squared energy
the depth-$M$ signature places on the $2^k$ words of length $k$, under an fBm
driver of Hurst index $H$.
\end{definition}

\begin{assumption}[Exactly-sampled fBm driver]
The training inputs are exact samples of fBm at Hurst $H$ on the observation
grid, and the targets are exact oracle functionals of the same path.
\end{assumption}

\section{Effective Dimension (C1)}

The first thing to know about a feature class is how big it is. For the
selective map the answer is exact: at each composition
level $M$, the $2^M$ level-$M$ words span a space of dimension exactly $2^M$.
Intuition: at each composition level the gate offers a
binary choice, keep or write, and those choices multiply. Across levels the
blocks do not simply add up: multiplying by a pure-time word is a linear
operation on signature coordinates, so every lower level shuffle-embeds into
level $M$ and the cumulative depth-$M$ class has dimension exactly $2^M$,
strictly below the raw word count; the cumulative Gram is singular, of rank
exactly $2^M$ (Appendix~A; de-duplication lemma, Appendix~C). The cumulative
count is not ours: over the two-letter time-augmented alphabet the depth-$M$
span has dimension $2^M$, proved pathwise by \citet{dupire2022functional}
(their Theorem~3.9) and in the almost-sure sense by
\citet{bourdon2026signature} (their Corollary~1, at $d=1$). It is in any case
an algebraic fact about the basis, and on its own it
says nothing about learnability. What matters for statistics is not just the
count of directions but how the mass is distributed across them. That is the
certified per-level singular-value gap, parts (ii) and (iii) of the L1 theorem,
positive at every level and shrinking with depth, and it is what this section
adds to the count.

\begin{lemma}[L1, rank law, informal]
At each level $M$, the $2^M$ level-$M$ words of the selective feature map,
driven by a scalar time-augmented path, span a linear space of dimension
exactly $2^M$; across levels every lower-level word is a fixed linear
combination of level-$M$ words (shuffle embedding), so the cumulative
depth-$M$ dimension is exactly $2^M$ and the cumulative Gram has rank
exactly $2^M$, strictly below the raw word count. The count itself is prior art
\citep{dupire2022functional,bourdon2026signature}; parts (ii) and (iii) of the
appendix theorem add the certified per-level singular-value gap, which is what
the rate results use.
\end{lemma}

\ifdefined\deferfigs\else
\begin{figure}[t]
  \centering
  \includegraphics[width=0.85\linewidth]{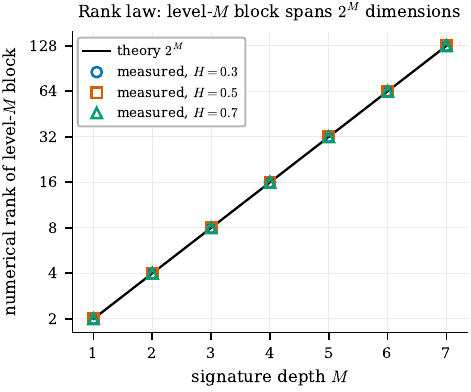}
  \caption[Effective dimension rank law]{\input{figures/F1_rank_law_caption.tex}\unskip}
  \label{fig:F1_rank_law}
\end{figure}
\fi

Figure~\ref{fig:F1_rank_law}\ifdefined\deferfigs{} (Appendix~\ref{app:suppfigs})\fi{}
checks the published per-level $2^M$ count against our exact-signature
pipeline, with the measured rank of the level-$M$ block landing on the $2^M$
line and coinciding across Hurst indices; the same run records the per-level
gap, which is the quantity the rates depend on.

The second, harder, statement turns the count into a shape. The energy the map
places on the $2^k$ words of level $k$, $e_k(H)$, is sandwiched between
$c(H)^k/k!$ and $C(H)^k/k!$: a factorial decay whose $k!$-exponent is exactly
one for every Hurst index $H \in (1/4, 1)$. There is no constant per-level
ratio: the level-to-level ratio $e_{k+1}/e_k$ slides to zero. Its exact order,
$e_{k+1}/e_k = \Theta(1/k)$, is proved at $H = 1/2$, where the shell
asymptotics are pinned exactly; for general $H$ what is proved is the factorial
sandwich itself, which fixes the ratio only up to the gap between the two
constants $c(H)$ and $C(H)$. A
factorial tail collapses faster than any geometric one, which is why the
effective dimension is essentially finite and the rate results below come out
near-parametric.

\begin{lemma}[L2, factorial shell energy, informal]
The per-level signature energy obeys a factorial sandwich,
$c(H)^k/k! \le e_k(H) \le C(H)^k/k!$. The lower half (the exact pure-signal
word) is unconditional for all $H \in (1/4,1)$ and all $k$, and kills any
constant geometric ratio: $e_{k+1}/e_k \to 0$. The upper half, with
$k!$-exponent exactly one, is proved for all $k$ when $H \ge 1/2$; for
$H \in (1/4, 1/2)$ the imported per-word bound of
\citet{mohaddes2025regularized} (after \citet{baudoin2007operators}) covers
$k \le \lfloor 1/H \rfloor$, beyond which the proved upper envelope is the
Cass--Litterer--Lyons stretched factorial and the exponent-one form is an
import gap (Appendix~B); that gap now gates only constants, not rates, since
any stretched-factorial envelope preserves the near-parametric rate downstream
(Appendix~B, rate-robustness section). Exact-quadrature numerics to level
$k=10$, null-calibrated against the $H=1/2$ control where exponent one is a
theorem, support the exponent-one form at $H \ge 0.35$ and are inconclusive at
$H = 0.3$ (Appendix~B, numerical certificate).
\end{lemma}

\begin{figure}[t]
  \centering
  \includegraphics[width=0.85\linewidth]{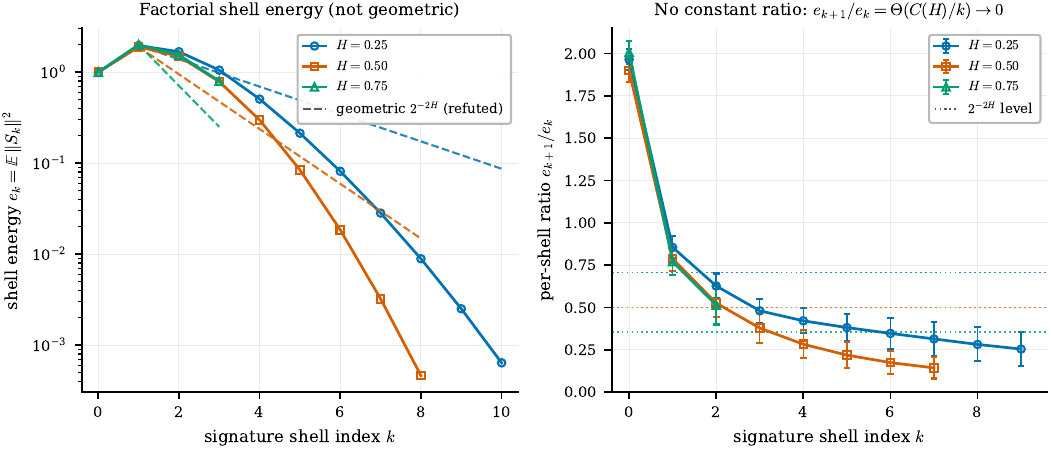}
  \caption[Factorial signature shell energy]{\input{figures/F2_spectrum_caption.tex}\unskip}
  \label{fig:F2_spectrum}
\end{figure}

Figure~\ref{fig:F2_spectrum} shows the factorial bend of $e_k$ away from the
refuted geometric line and the per-shell ratio $e_{k+1}/e_k$ sliding toward zero.

These two facts connect back to signature-projection expressivity: the $2^M$
basis directions are exactly the low-order signature projections that survive the
input gating, which is why selective SSMs inherit the approximation power of
signature features at a controlled cost.

\section{Minimax Characterization (C2)}

With the factorial shell energy in hand the rates fall out, but they are not the
classical polynomial ones. Because $e_k(H)$ decays factorially, the truncation
bias of a depth-$M$ model, the omitted tail $\sum_{j>M} e_j \sim C(H)^M/M!$,
collapses faster than any geometric $\rho^M$. Balanced against the $2^M/N$
estimation variance this yields a near-parametric rate rather than a
nonparametric one. C2 is the first distribution-dependent minimax
characterization for selective SSMs, and it splits by target class.
The recipe is standard: Fano over a ball matched by ridge regression on the
same ball is the usual route, and near-parametric rates under fast-decaying
spectra are classical \citep{bach2017quadrature}; what is different here is the
spectrum, a factorial shell profile with $2^k$ words per level, which gives an
effective dimension of order $\log N / \log\log N$ rather than the $\log N$ of
the exponential case.

\begin{theorem}[T1, near-parametric upper bound, informal]
For a target in the signature-coefficient ball (the feature-matched / RKHS
class), the oracle risk of signature-ridge / selective-SSM regression is
near-parametric, $R(N) = N^{-1+o(1)}$, with leading exponent one for every Hurst
index $H$; for $H < 1/2$ the exponent-one upper envelope beyond
level $\lfloor 1/H \rfloor$ remains an explicitly flagged assumption
(Appendix~C), but it now gates only the sharp $o(1)$ constant: the
unconditional stretched-factorial envelope already delivers the same
$N^{-1+o(1)}$ rate (Appendix~B, rate robustness). Roughness enters the
constant and the sub-polynomial correction, not the exponent. A companion
theorem (truncated least squares at ridge level zero, clipped) attains the
same rate over the larger residual-decay class itself (Appendix~C, T1-res).
\end{theorem}

The lower bound plants a hypercube of hard instances inside the
factorial spectrum. Because the retained levels number only about
$\log N / \log\log N$, the packing is essentially finite-dimensional, and the
information-theoretic argument returns a lower bound of the same near-parametric
order. The two bounds live on one class: the T1-res upper bound holds over the
residual-decay class itself, so upper and lower bounds are certified over the
single scale-pinned class, and at $H = 1/2$ the certification is two-sided
with explicit constants (Appendix~C, T1-res; Appendix~D, single-class
certification). Planting the hypercube inside the coefficient ball instead
remains conditional on the factorial gap law beyond level $14$ (proved to
level $7$, certified to $14$ with rigorous error bounds whose certifying
inequalities are exact), a
conditionality the exact shell-spectrum numerics show is intrinsic
(Appendix~D).

\begin{theorem}[T2, matching lower bound, informal]
A hypercube built over the factorial spectrum yields a lower risk bound of
the same near-parametric order $N^{-1+o(1)}$ over the feature-matched
residual-decay class (which contains the T1 coefficient ball), matching the
upper bound in the leading exponent over that single class, constant-factor
tight at $H = 1/2$. For a target that is only Sobolev-smooth across depths the
spectrum is severely ill-posed, and the minimax rate of reconstructing the
depth-graded signal coordinates is logarithmic in $N$, governed by the
ellipsoid smoothness rather than by any polynomial in $H$. The loss here is a
deconvolution loss, the sum of squared coordinate errors, not the prediction
loss; the logarithmic rate is therefore compatible with the polynomial
prediction rates obtained under kernel misspecification by
\citet{lin2026gaussian}.
\end{theorem}

\ifdefined\deferfigs\else
\begin{figure}[t]
  \centering
  \includegraphics[width=\linewidth]{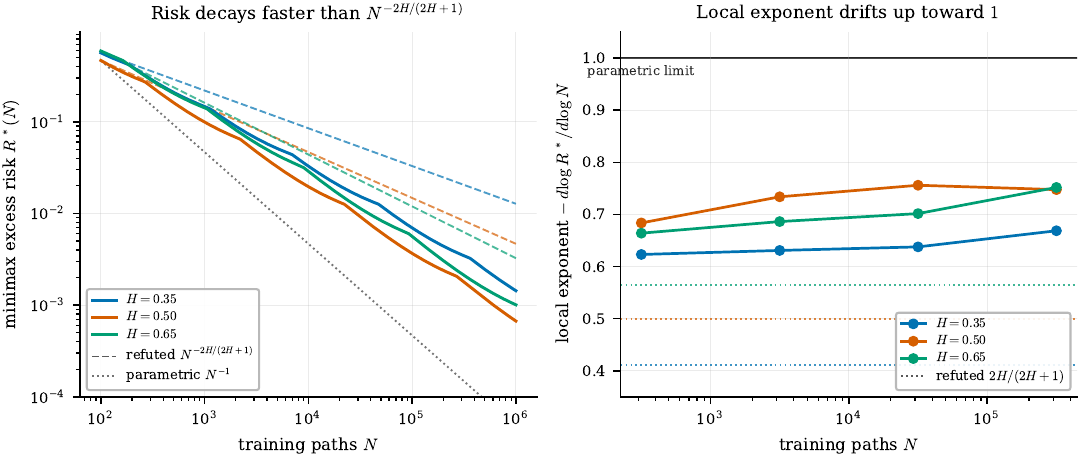}
  \caption[Near-parametric minimax risk]{\input{figures/F3_minimax_rates_caption.tex}\unskip}
  \label{fig:F3_minimax_rates}
\end{figure}
\fi

Figure~\ref{fig:F3_minimax_rates}\ifdefined\deferfigs{} (Appendix~\ref{app:suppfigs})\fi{}
shows the near-parametric risk falling below
the refuted polynomial conjecture and the local log-log exponent drifting upward
toward one.

\section{The Price of Non-Selectivity (C3)}

Here is the headline. Fix the state size and ask a non-selective linear
recurrence, one whose transition does not depend on the input, to learn the Levy
area of a two-dimensional path. It cannot. No matter how much data it sees, its
excess risk stays above a strictly positive constant, because the Levy area lives
in a direction that a time-invariant filter simply cannot reach. A selective
model of the same state size, by contrast, has an explicit construction that
drives the excess risk to zero. Selection is not a constant-factor speedup on
this family; it is the difference between a floor and no floor.

We scope the clean statement to a depth-1 linear readout, where the argument is
tight and uniform in the state size. Depth genuinely matters here. One pointwise
nonlinearity between two non-selective blocks already reaches the second Wiener
chaos, the same order as the area, so a stack that treats the two channels
asymmetrically can correlate with the area and breach the floor.
Appendix~\ref{app:T3} makes this precise with an explicit non-selective depth-2
feature whose correlation with the area is $\tfrac{1}{12}$, and the trained
depth-2 ablation of Section~\ref{sec:experiments} climbs most of the way back to
zero risk. What actually forces area-blindness is not depth but symmetry under
swapping the two channels; the depth-1 floor is the special case where a single
non-selective layer cannot leave the first chaos. The theorem is therefore stated
at depth 1, and the depth-2 behaviour marks its boundary rather than a stronger
floor.

\begin{theorem}[T3, separation, informal]
Any fixed-state-size non-selective recurrence has excess risk bounded below by a
positive constant on the Levy-area family, while an explicit selective
construction attains zero excess risk. The bound is a depth-1 phenomenon, uniform
in the state size and in the linear readout; at depth 2 it survives only for
features that are symmetric under exchanging the two channels.
\end{theorem}

The selective construction behind the positive half is a dense, non-commuting
development; for diagonal selective recurrences the depth-1 positive direction
is restricted, as \citet{cirone2024ssm} and \citet{walker2025slices} discuss,
and nothing is claimed here for that case. The depth-2 escape is a finite-width
instance of the known universality of a linear recurrence followed by a
pointwise nonlinearity \citep{orvieto2023universality}, not evidence of a
phenomenon peculiar to this family.

\ifdefined\deferfigs\else
\begin{figure}[t]
  \centering
  \includegraphics[width=0.85\linewidth]{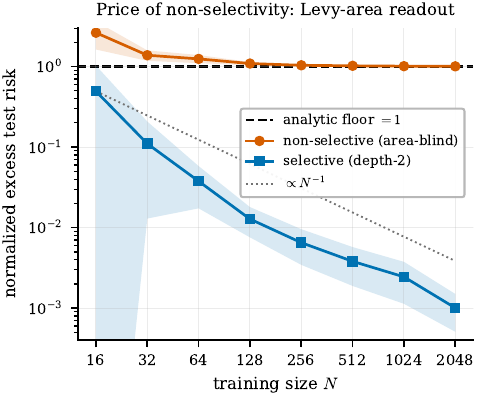}
  \caption[Price of non-selectivity]{\input{figures/F4_separation_caption.tex}\unskip}
  \label{fig:F4_separation}
\end{figure}
\fi

Figure~\ref{fig:F4_separation}\ifdefined\deferfigs{} (Appendix~\ref{app:suppfigs})\fi{}
shows the non-selective (area-blind) risk flattening at the
positive analytic floor while the selective construction decays like $N^{-1}$.

\section{Width Theorem (C4)}

The rate results assume access to the ideal feature basis. In practice an SSM
has finite width and random initialisation, so the question is how wide it must
be before its random features approximate the ideal ones well enough to hit the
minimax rate. An earlier version of this theorem answered under a
leverage-regularity assumption; that assumption is provably unsatisfiable for
the unbounded Gaussian-chaos signature features, and its honest truncated and
moment forms are theorems, not hypotheses. In the notation of
\citet{bach2017quadrature}, the maximal leverage $d_{\max}(1,\lambda)$ of this
design is infinite at every depth and every ridge level
(Appendix~\ref{app:T4L}); Bach records the computation of this quantity in the
operator setting as an open problem, and \citet{rudi2017generalization} assume
a finite maximal-leverage bound (their Assumption~2), which our leverage
appendix shows fails for chaos features at every exponent. What survives is
proved rather than assumed: the mean leverage equals the effective dimension
exactly, the classical identity of the random-feature leverage literature
\citep{bach2017quadrature,avron2017rff}, and the quantile leverage exceeds it
by at most an $N^{o(1)}$ factor that is also sharp. With that lemma in place
the width statement is unconditional for unbounded chaos features: a
sub-polynomial width $N^{o(1)}$ suffices, a genuinely logarithmic width
suffices for level-sparse targets, and no bounded-feature hypothesis remains.
Polylogarithmic feature counts for near-parametric rates are known for
exponentially decaying spectra under leverage-weighted sampling with bounded
features \citep{li2021rff}, and hypercontractivity in place of boundedness is
the route of \citet{mei2021generalization} (their Assumption~1(1)); what is
different here is the same conclusion for unbounded Gaussian-chaos features
with a plain Gaussian read-out and no leverage-regularity hypothesis
(Appendix~\ref{app:T4L}). This is the finite-width
shadow of the infinite-width signature-kernel limit, which says that as width
grows the random SSM converges to a fixed kernel; C4 quantifies how little
width you need to be within striking distance of that limit for estimation
purposes.

\begin{theorem}[T4, width theorem, informal]
A random Gaussian read-out of width
$m \ge c\,(d_{\mathrm{eff}}(N^{-1}) + \log N) = N^{o(1)}$, ridge-regularised
and clipped onto the class ball, attains the T1 near-parametric rate
$N^{-1+o(1)}$ in expectation over the data, with high probability over the
initialisation, with every displayed constant explicit
(Theorem~\ref{T4:thm:main}). No leverage-regularity assumption and no feature
boundedness enter: the read-out side is exactly Gaussian, so only the
effective dimension drives the width, and the data side truncates at the
proved quantile leverage (Appendix~\ref{app:T4L}). The width improves to the
genuinely logarithmic $m = O(\log N)$ when the target is level-sparse with
known support (Corollary~\ref{T4:cor:sparse}), while the recurrence
\emph{depth} needed is always $M^*(N) \sim \log N/\log\log N$. For dense
feature-matched targets a width of order $\log N$ is not sufficient in
general: the honest general width is sub-polynomial, faster than every power
of $\log N$.
\end{theorem}

\ifdefined\deferfigs\else
\begin{figure}[t]
  \centering
  \includegraphics[width=0.85\linewidth]{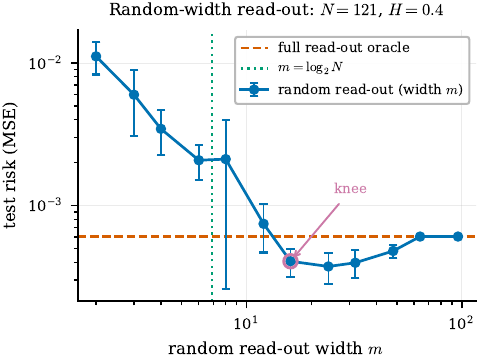}
  \caption[Log-narrow random read-outs suffice]{\input{figures/F5_width_caption.tex}\unskip}
  \label{fig:F5_width}
\end{figure}
\fi

Figure~\ref{fig:F5_width}\ifdefined\deferfigs{} (Appendix~\ref{app:suppfigs})\fi{}
shows the risk settling onto the full-width floor once
the read-out width passes an empirical knee of the same logarithmic order as
$\log_2 N$, consistent with the level-sparse regime of the theorem.

\section{A Provable Scaling Law (C5)}

Scaling laws are more often fit than derived, though derivations do exist for
series estimators with a known spectrum. \citet{horvath2026signatures} derive
the analogous depth schedule for signature regression under a geometric bias,
balancing a squared word-count variance against that bias to obtain a depth of
order $\log N$. Here the spectrum is ours to compute, and the factorial one
proved above changes the balance: what gets pinned is $M \log M$ of order
$\log N$, so the risk-optimal depth is of order $\log N / \log\log N$ rather
than $\log N$, while the exponent-one risk is common to both regimes.
Deeper models
span more directions, $2^M$ of them, but the energy on level $k$ decays
factorially, so beyond a point extra depth adds capacity that carries almost no
signal and only costs variance. Balancing a factorial bias $C(H)^M/M!$ against a
$2^M/N$ variance gives a risk-optimal depth that grows only like
$\log N / \log\log N$, and substituting it back gives a near-parametric risk
whose leading exponent is one, the same for every Hurst index.

\begin{theorem}[T5, scaling adaptivity, informal]
For targets that saturate the feature-energy class (coefficients spread in
proportion to the shell energies), the risk-optimal depth is
$M^*(N) = (1+o(1))\,\log N / \log\log N$, and the resulting risk is
near-parametric, $R(M^*(N)) = N^{-1+o(1)}$, with leading exponent one for every
$H$ (for $H < 1/2$ the exponent-one envelope beyond level
$\lfloor 1/H \rfloor$, as in T1, is consumed only for the sharp constants:
under the proved stretched-factorial fallback the same rate holds and the
optimal depth stays $\Theta(\log N/\log\log N)$, Appendix~B); for a target concentrated at a fixed finite depth $M_0$ the optimal depth
is $M_0$ itself, with the parametric rate. A hold-out over the $O(\log N)$
candidate depths attains whichever regime holds, adaptively. The effective
statistical dimension of the saturating class is of order
$\log N / \log\log N$; roughness sets the constant $C(H)$ and the
sub-polynomial correction, not the exponent.
\end{theorem}

The adaptive step has precedent. \citet{fermanian2020signature} selects the
signature truncation from data, and the penalised adaptive order selection of
\citet{zeng2025semiparametric}, with its finite computable search bound, is the
closest analogue of the logarithmic candidate grid used here.

\ifdefined\deferfigs\else
\begin{figure}[t]
  \centering
  \includegraphics[width=\linewidth]{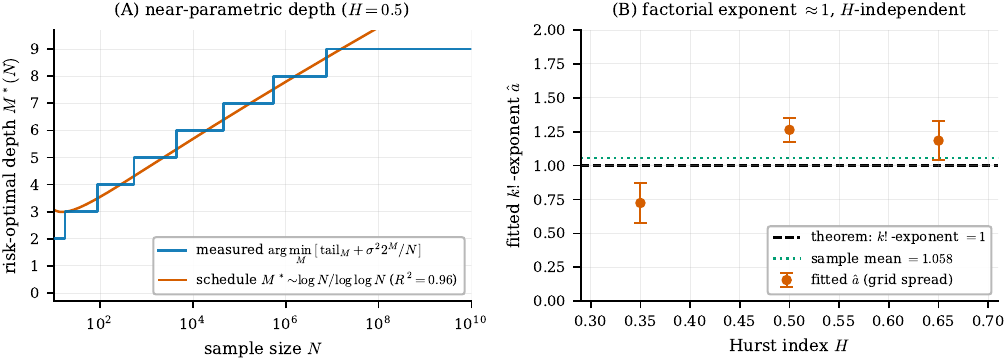}
  \caption[Near-parametric scaling of depth]{\input{figures/F6_scaling_caption.tex}\unskip}
  \label{fig:F6_scaling}
\end{figure}
\fi

Figure~\ref{fig:F6_scaling}\ifdefined\deferfigs{} (Appendix~\ref{app:suppfigs})\fi{}
shows the measured optimal depth tracking the
$\log N / \log\log N$ schedule and the fitted factorial exponent sitting near one
for every $H$.

Because only about $\log N / \log\log N$ levels ever rise above the noise floor,
the effective statistical dimension is essentially finite: a selective SSM is
nearly as sample-efficient as a parametric model on rough (fBm) signals. A
finite-$N$ grid shows a local log-log risk slope well below one that drifts
upward toward one as $N$ grows, the pre-asymptotic signature of a factorial
spectrum rather than a genuine $H$-dependent exponent.

\section{Empirical Results (C6)}\label{sec:experiments}

Theory of this kind is only worth trusting if the predicted behaviour shows up
in real training runs, so the empirical program was built to falsify the
predictions rather than illustrate them. This section reports what it
returned: three confirmations, one clean negative, and one split verdict. The
scale is stated up
front: every run here is a small-scale CPU experiment on exactly-sampled
fractional Brownian inputs with exact oracle targets, using minimal selective
(Mamba-style and DeltaNet) and non-selective (S4D) blocks of width
$d_{\mathrm{model}}\in\{24,32\}$,
training sets of at most $3200$ paths for the trained models, and $3$ to $20$
independent seeds per claim. The program runs as a spine of ten
self-checking stages (\texttt{run\_all --full}): an optimisation smoke test, a
risk-versus-$N$ curve and its scaled trained-versus-oracle variant (E1b) with
a plateau-attribution follow-up (E1c), the
trained separation (E2), a DeltaNet variant of the
separation (E2b), the spectral probe in
single-seed pilot and five-seed form (E4), a closed-form skeptic check of the
non-selective floor, and data-driven depth selection (E5). A stage passes when
it runs end-to-end and reaches its stated verdict without error; all ten
pass. Passing certifies reproducibility, not agreement with the theory: one
verdict below is negative and one is split, and we report them as such. A
closing set of three GPU waves (last paragraphs of this section) then
re-runs the separation, the trained-rate comparison, and the spectral
probe at widths up to $128$, depths up to $4$, up to $32000$ training
paths, and state dimension up to $256$ on a $16$\,GB accelerator;
production-grade blocks and longer-context training remain future work.

\begin{figure}[t]
  \centering
  \includegraphics[width=\linewidth]{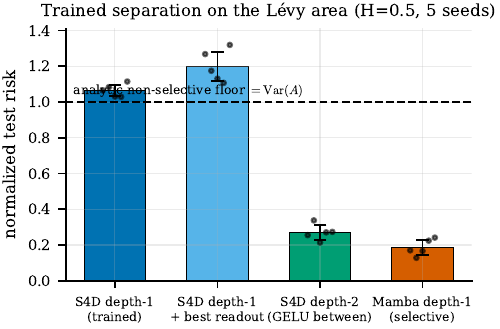}
  \caption[Trained separation and the depth-2 caveat]{\input{figures/E2_separation_caption.tex}\unskip}
  \label{fig:E2_separation}
\end{figure}

\paragraph{E2: the separation survives training.}
The separation theorem (T3) says a depth-1 non-selective recurrence cannot
express the Levy area, so its risk carries a positive floor. E2 asks whether
trained models actually land where the theorem puts them ($H=0.5$, $n=32$
steps, $N=600$ training paths, risk normalised so the analytic
best-linear-readout floor sits at $1.0$; five seeds, fresh data and
initialisation each). The trained depth-1 S4D lands on the floor and stays
there: held-out risk $1.065 \pm 0.032$, every seed within $12\%$ of the floor.
Sitting at the floor could still be an optimisation artifact, the states
secretly carrying Levy-area information that the trained readout never found,
so we hand the skeptic the closed-form ridge-optimal readout of the same
trained hidden states. It cannot beat the floor either: $1.200 \pm 0.081$. The
floor is representational. A selective model (minimal Mamba) of identical
width, trained the same way, drops to $0.19 \pm 0.04$ (run-to-run CPU
nondeterminism moves the second digit: the frozen run gives $0.186$ and an
independent retraining $0.197$), about five times below the floor
(Figure~\ref{fig:E2_separation}). A depth-1 DeltaNet block trained on the same
protocol (E2b, five seeds) escapes the floor on every seed, at $0.45 \pm 0.01$,
without reaching the gated-scan (Mamba) level, so the delta rule's
input-dependent state update also buys a way off the floor at this width
(Figure~\ref{fig:E2b_deltanet}\ifdefined\deferfigs, Appendix~\ref{app:suppfigs}\fi).

Here is the first caveat, and the reason T3 is scoped to depth 1: stacking two
S4D layers with a pointwise GELU between them reaches $0.270 \pm 0.040$,
recovering about $73\%$ of the floor. Depth plus a pointwise nonlinearity can
substitute for selectivity on this target, so the depth-1 hypothesis in T3 is
doing real work, and the experiment is read at exactly that scope.

\ifdefined\deferfigs\else
\begin{figure}[t]
  \centering
  \includegraphics[width=\linewidth]{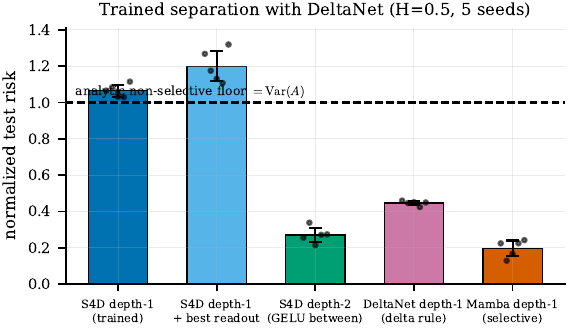}
  \caption[DeltaNet on the trained separation]{\input{figures/E2b_deltanet_caption.tex}\unskip}
  \label{fig:E2b_deltanet}
\end{figure}
\fi

\begin{figure}[t]
  \centering
  \includegraphics[width=\linewidth]{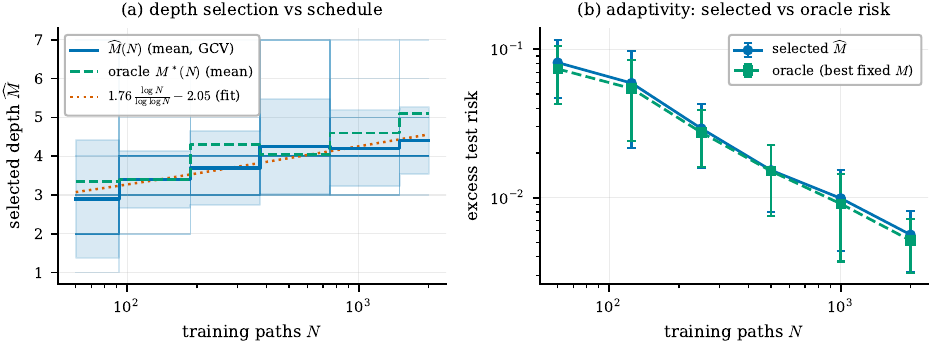}
  \caption[GCV depth selection tracks the optimal-depth schedule]{\input{figures/e5_depth_selection_caption.tex}\unskip}
  \label{fig:e5_depth_selection}
\end{figure}

\paragraph{E5: data-driven depth tracks the schedule.}
The scaling law is only useful if the optimal depth can be found without
knowing the target, and the adaptivity clause of T5 (T5c) says it can, at the
price of a constant factor. E5 checks this in the setting where the theory
lives: signature ridge on exact features, truncation depth
$\widehat{M}(N) \in \{1,\dots,7\}$ selected by generalized cross-validation
with no test-set access, a feature-matched target with label noise, $20$
seeds, $N \in \{60, 125, 250, 500, 1000, 2000\}$. The selected depth grows the
way the theory says it should: seed means $2.90$, $3.40$, $3.70$, $4.25$,
$4.20$, $4.40$ across the ladder, nondecreasing within noise, and regressing
them on the $\log N/\log\log N$ schedule gives slope $1.763$, inside the
factor-two band. Adaptivity is the sharper check, and it holds: at every $N$
the risk at the selected depth stays within a factor $1.104$ of the best fixed
depth chosen in hindsight; against the stricter per-seed oracle (the best
depth chosen separately for each seed) the factor is at most $1.40$
(Figure~\ref{fig:e5_depth_selection}). The depth
schedule of C5 is discoverable from data alone.

\paragraph{E1b: the oracle keeps its rate; the trained models do not track it.}
The rate theory (T1/T5) certifies the signature-ridge oracle, not gradient
training, and E1b measures that distinction at the largest sample size in the
program: on the fixed feature-matched target of E5 ($H=1/2$, label noise
$\sigma=0.3$), a trained minimal selective SSM and a trained S4D
($d_{\mathrm{model}}=24$, per-$N$ epoch budget with early stopping) run
against the signature-ridge oracle (depth and ridge level selected on a
held-out quarter of the same rows) at $N=200$ to $3200$, three seeds. The
oracle behaves as predicted, log-log slope $-0.91$ over the ladder ($-0.81$
over the last three $N$); the trained models do not track it: slopes $-0.35$
(selective) and $-0.26$ (S4D), tail slopes $-0.14$ and $-0.02$, flattening
toward a risk floor near $0.018$ while the per-$N$ risk ratio to the oracle
grows from about $4\times$ to $23\times$ (selective) and $31\times$ (S4D)
(Figure~\ref{fig:e1b_rates_scaled}\ifdefined\deferfigs, Appendix~\ref{app:suppfigs}\fi).
An attribution probe (E1c: same protocol at $N \in \{800, 3200\}$, three
seeds, each trained backbone frozen and given the closed-form ridge-optimal
linear readout on its hidden states) locates the floor mostly in the learned
representations rather than in the trained readout: at $N=3200$ the optimal
readout improves the trained risk by at most a factor $2.0$ while still
sitting $12\times$ (selective) to $14\times$ (S4D) above the oracle, a
predominantly representational bottleneck with a secondary
readout/optimisation component (formally a mixed verdict under the
pre-registered convention, and stated as such).
So at this width and budget the near-parametric rate is a property of the
oracle class, not of the trained runs; whether more width, training, or data
closes the gap is open, and the split verdict is recorded as such.

\ifdefined\deferfigs\else
\begin{figure}[t]
  \centering
  \includegraphics[width=\linewidth]{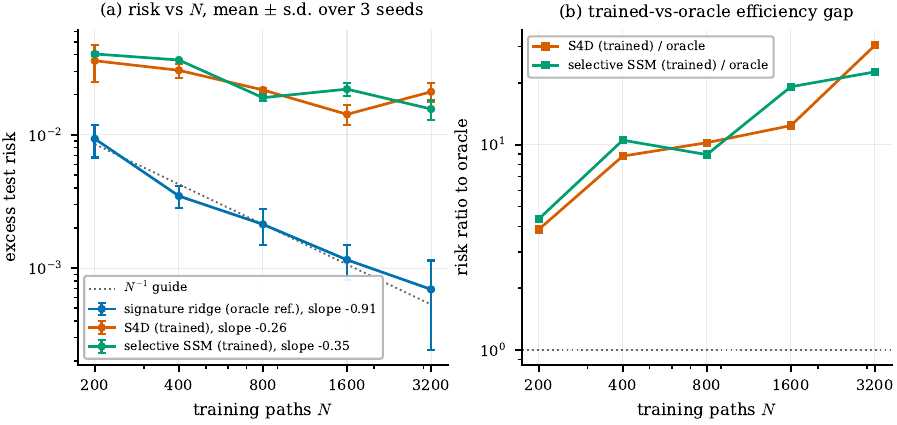}
  \caption[Trained rates at larger $N$ versus the oracle]{\input{figures/e1b_rates_scaled_caption.tex}\unskip}
  \label{fig:e1b_rates_scaled}
\end{figure}
\fi

\paragraph{E4: the spectral probe returns a negative.}
The factorial shell decay (L2) is proved exactly and stands on its own; no
training run can move it. E4 probes a stronger, mechanistic reading: train a
small selective SSM on a signature target and ask whether its hidden states
reproduce the signature's spectral decay. A single-seed pilot already pointed
the same way (trained Gram slope $-0.54$ against $-0.30$ exact), but one seed
proves nothing, so E4 reruns the probe with five seeds at each of two state
sizes ($d_{\mathrm{state}} \in \{8, 16\}$, $N_{\mathrm{train}}=160$, $100$
epochs, $H=0.5$). The answer at this scale is no. The trained hidden-state
spectrum decays with slope $-0.554 \pm 0.050$ pooled over the ten final
checkpoints, against $-0.312$ for the exact signature spectrum, about
$1.8\times$ steeper; the pooled relative slope gap is $0.775 \pm 0.160$, where
the harness declares alignment only below $0.30$. The gap is stable across
state size and shrinks only slightly with training, from $0.815$ at epoch $50$
to $0.775$ at epoch $100$
(Figure~\ref{fig:e4_spectrum_multiseed}\ifdefined\deferfigs, Appendix~\ref{app:suppfigs}\fi). The
verdict is NOT ALIGNED. None of the exact theory is touched by this; what
fails is the mechanistic claim that a small trained selective SSM realises the
signature spectrum it can in principle span. A projected-subspace comparison
(E4b, same scale and seeds) does not rescue the mechanistic reading either:
restricting the exact Gram to the prefix-closed support of the level-2 target
steepens the reference slope to $-0.469$, which the learned slope matches
within a relative gap of $0.18$, but a level-3 control target leaves the
learned spectrum unchanged ($-0.555 \pm 0.049$ against $-0.554 \pm 0.050$),
so the closer match cannot be attributed to the model tracking the
target-relevant subspace. Whether alignment emerges at
larger scale, longer training, or other targets is an open question, and we
report the negative rather than bury it; the GPU waves below show it is a
finite-scale effect.

\ifdefined\deferfigs\else
\begin{figure}[t]
  \centering
  \includegraphics[width=\linewidth]{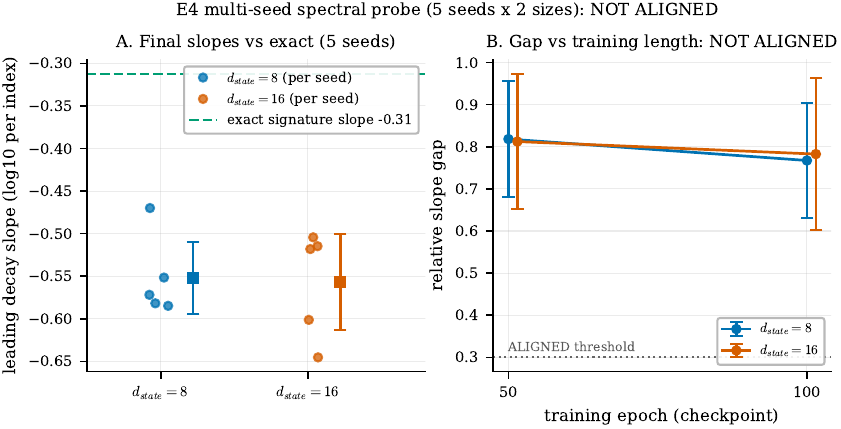}
  \caption[Multi-seed spectral probe: not aligned]{\input{figures/e4_spectrum_multiseed_caption.tex}\unskip}
  \label{fig:e4_spectrum_multiseed}
\end{figure}
\fi

\paragraph{GPU scale-up: what survives, what persists, what softens.}
The three training-based verdicts above were re-run as a single
self-contained GPU campaign (\texttt{experiments/gpu\_scale\_campaign.py},
one 57-minute pass on a 16\,GB Tesla T4, exact fBm drivers and exact
signature machinery throughout). Separation: at $d_{\mathrm{model}}=96$,
$d_{\mathrm{state}}=48$, $N=6000$, eight seeds, six of eight trained
depth-1 S4D runs sit on the analytic floor while two partially escape
(risks $0.73$ and $0.77$; their closed-form ridge readouts $0.64$ and
$0.63$ confirm the escape is representational). The escape does not touch
the theorem, whose floor binds the linear time-invariant class: the
harness block carries a nonlinear channel mixer outside that class, and at
this width optimisation occasionally finds a weak Levy-area correlate
through it. The selective model ($0.12 \pm 0.02$) sits at least six times
below the floor on every seed, and DeltaNet ($0.39 \pm 0.03$) escapes the
floor on every seed by a factor between two and three, so the ordering
non-selective, then DeltaNet, then selective survives at scale unchanged.
Rates: pushing the E1b
protocol to $N=32000$ at width $96$ (five seeds) leaves the oracle's
slope at $-0.84$ against $-0.42$ (selective) and $-0.44$ (S4D); the
trained tail slopes do steepen ($-0.74$ and $-1.10$ over the last three
rungs), but the per-$N$ risk ratio, after peaking near $72\times$ and
$108\times$ mid-ladder, still stands at $69\times$ and
$62\times$ at the largest $N$, so the E1b negative persists at this
scale. Spectrum: the E4 probe at $d_{\mathrm{state}} \in \{32, 64, 128\}$,
$N_{\mathrm{train}}=1536$, six seeds, halves the pooled relative slope gap
from $0.775$ to $0.370$, monotonically in training and stably across
state sizes, crossing from NOT ALIGNED to PARTIAL without reaching the
$0.30$ alignment threshold: scale moves the trained spectrum toward the
signature spectrum without yet closing the gap at this configuration
(Figure~\ref{fig:gpu_scale_campaign}\ifdefined\deferfigs, Appendix~\ref{app:suppfigs}\fi).

\paragraph{GPU wave-2: the escape is sporadic and the spectrum aligns.}
A second 143-minute pass on the same hardware
(\texttt{experiments/gpu\_wave2.py}) answers the two questions the
campaign raised. First, the floor escape is not a width effect: sweeping
$d_{\mathrm{model}} \in \{32, 48, 64, 96, 128\}$ (six seeds each,
$N=6000$) gives escape counts $1, 0, 2, 2, 0$ of six ($5$ of $30$
overall), with no monotone trend; at the largest width optimisation, not
representation, is what binds (one selective seed lands at $0.53$ and
three of six DeltaNet seeds stay on the floor, each early-stopped on a
training plateau well before the epoch cap), while
the mean ordering non-selective, then DeltaNet, then selective holds at
every width. The escapes read as sporadic optimisation events. Second,
the spectral probe pushed one more octave, to $d_{\mathrm{model}}=96$,
$N_{\mathrm{train}}=4096$, $d_{\mathrm{state}} \in \{64, 256\}$, $200$
epochs, five seeds, crosses the alignment threshold: the pooled relative
slope gap falls to $0.100$ ($0.126$ already at epoch $100$, so capacity
and data, not merely training length, close it), the learned slopes
$-0.290$ and $-0.328$ bracket the exact signature slope $-0.305$, and
nine of ten runs individually finish below $0.30$ (worst $0.32$). The
verdict is ALIGNED: the E4 misalignment is a finite-scale effect,
resolved at the largest scale probed
(Figure~\ref{fig:gpu_wave2}\ifdefined\deferfigs, Appendix~\ref{app:suppfigs}\fi).

\ifdefined\deferfigs\else
\begin{figure}[htbp]
  \centering
  \includegraphics[width=\linewidth]{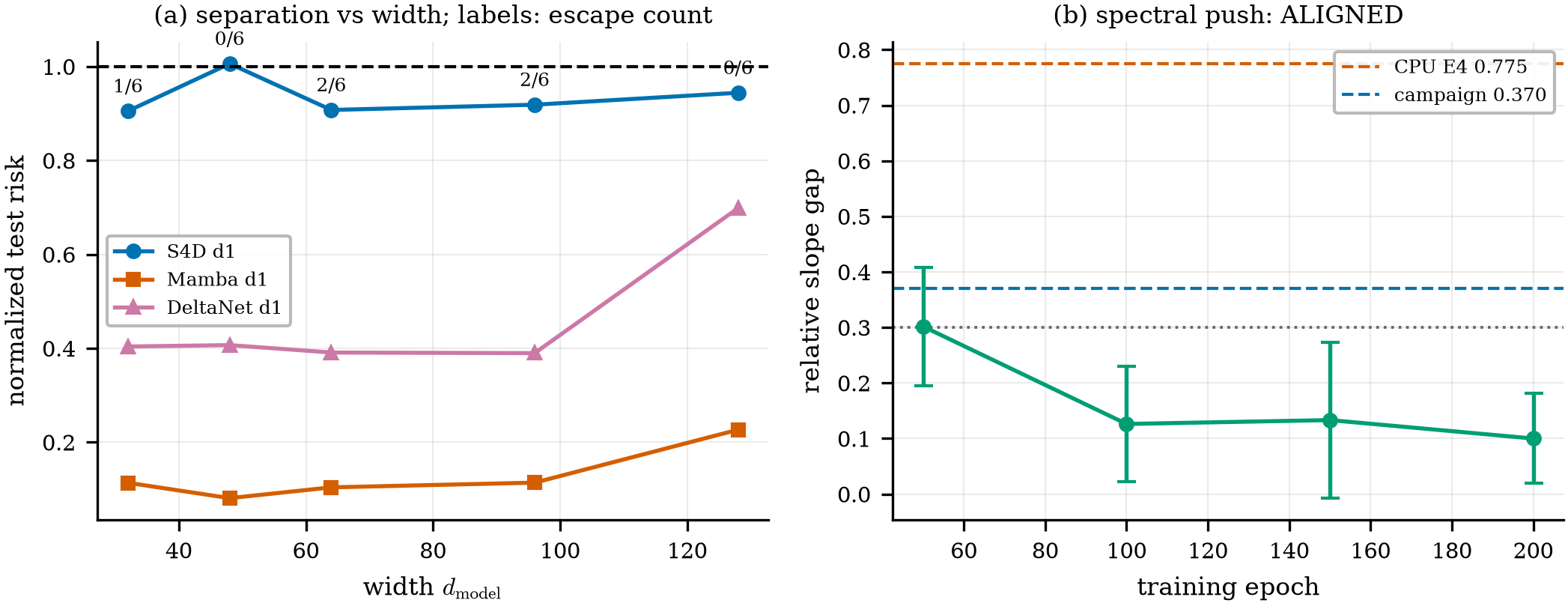}
  \caption[GPU wave-2: sporadic escape; spectrum aligns at scale]{\input{figures/gpu_wave2_caption.tex}\unskip}
  \label{fig:gpu_wave2}
\end{figure}
\fi

\paragraph{GPU wave-3: depth against the rate gap.}
The remaining open negative is the trained-versus-oracle rate gap, and
the first two suspects are built into the earlier protocol: the
feature-matched target lives on signature levels up to five, so by the
rank law of C1 a depth-1 block is representation-starved, and the
campaign's shrinking epoch budget (16 epochs at $N=32000$) is
optimisation-starved. Wave-3 removes both, training selective models of
depth $1$, $2$, $4$ (width $96$) with epoch budgets of $60$ to $300$ on
the identical target, oracle, and test set (three seeds, 59 minutes).
The gap narrows but does not close: at $N=32000$ the risk ratio to the
oracle is $44\times$, $26\times$, $36\times$ for depths $1$, $2$, $4$,
against $69\times$ for depth 1 at the campaign's budget, all far above a
$3\times$
closure threshold (the like-for-like depth-1 narrowing is $69\times$ to
$44\times$; the best gap, $26\times$, is depth 2's, and it grows with
$N$). On the exponent the evidence is suggestive but seed-noisy: the
log-log slope of the depth-4 seed-mean curve is $-0.99$, at and slightly
beyond the oracle's $-0.91$, while depths 1 and 2 fit $-0.71$ and
$-0.57$; but these are three-point fits, and the depth-4 mean at the
smallest $N$ is dominated by one outlier seed, with per-seed depth-4
slopes scattering from $-1.26$ to $-0.44$. Read at face value the
residual gap sits in the constant, not the rate; a sharper claim needs
more seeds. Caveats as observed: depth 1 ran to its epoch cap on every
seed while three of the six deeper runs early-stopped on a training
plateau, so the constants mix optimisation with representation; the
depth-1 and depth-4 gap trajectories are non-monotone in $N$
(Figure~\ref{fig:gpu_wave3}\ifdefined\deferfigs, Appendix~\ref{app:suppfigs}\fi).

\ifdefined\deferfigs\else
\begin{figure}[htbp]
  \centering
  \includegraphics[width=\linewidth]{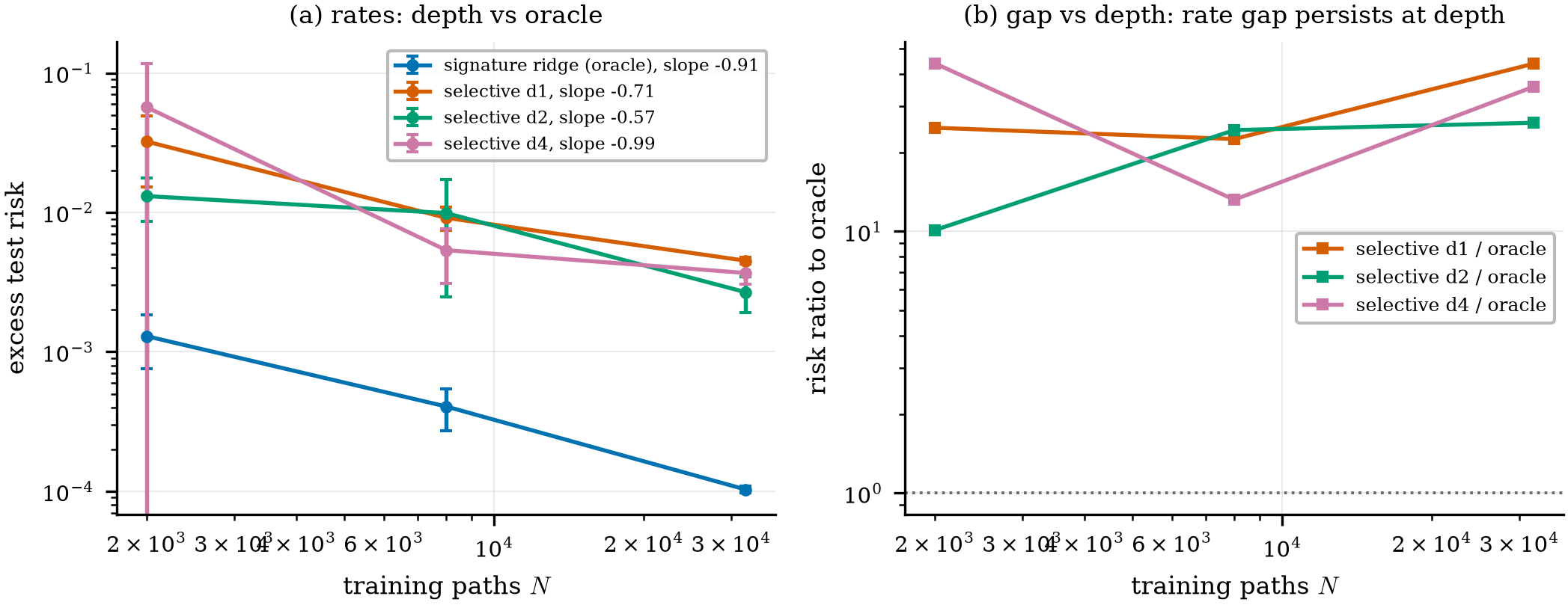}
  \caption[GPU wave-3: depth against the rate gap]{\input{figures/gpu_wave3_caption.tex}\unskip}
  \label{fig:gpu_wave3}
\end{figure}
\fi

\ifdefined\deferfigs\else
\begin{figure}[htbp]
  \centering
  \includegraphics[width=\linewidth]{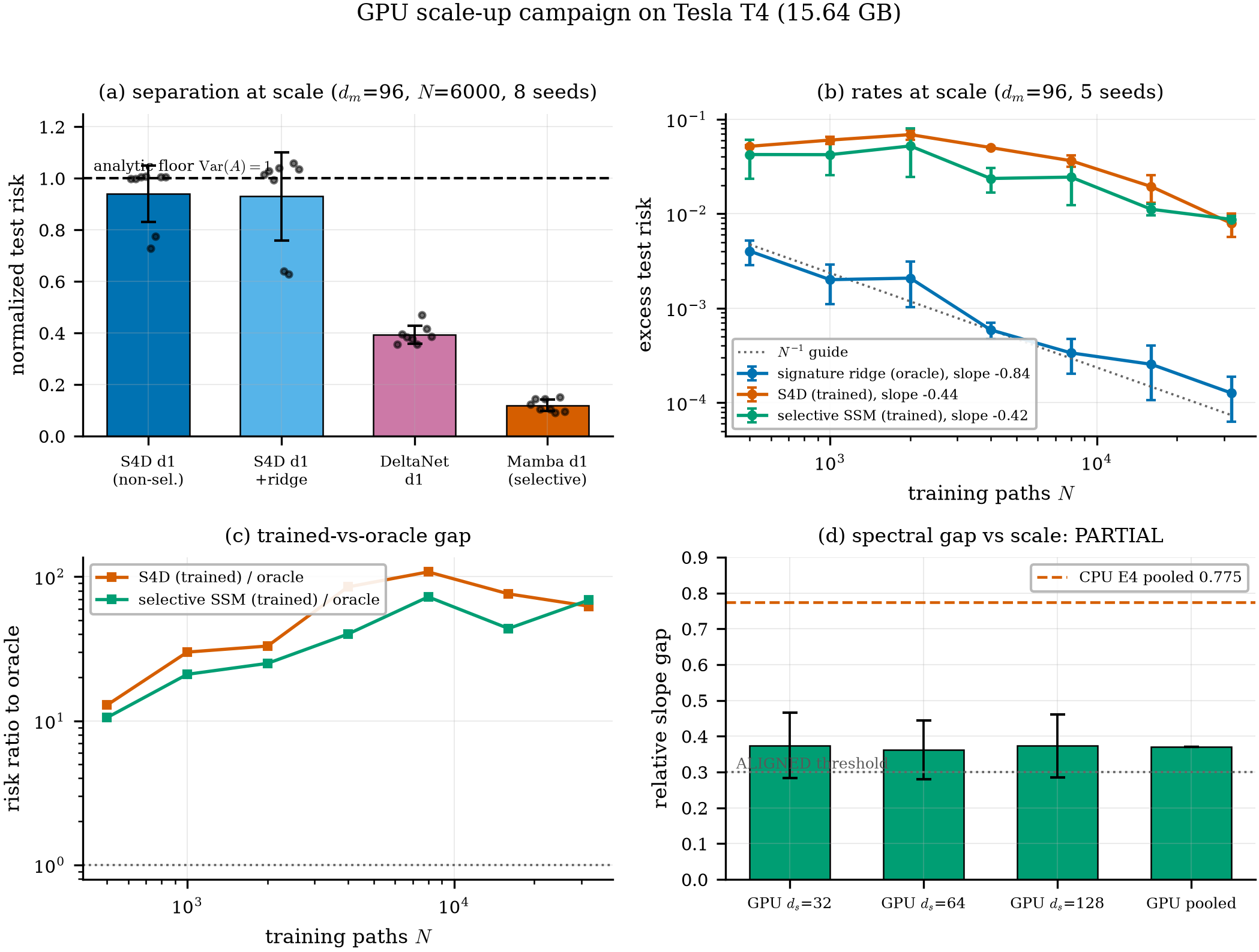}
  \caption[GPU scale-up campaign]{\input{figures/gpu_scale_campaign_caption.tex}\unskip}
  \label{fig:gpu_scale_campaign}
\end{figure}
\clearpage
\fi

\section{Conclusion}

Selection buys a precise, quantifiable statistical advantage. The
per-level rank $2^M$ of the selective feature class is known
\citep{dupire2022functional,bourdon2026signature}; what this paper adds there
is the certified per-level singular-value gap, and, beyond the count, the
energy it places on each
signature level decays factorially, $c(H)^k/k! \le e_k \le C(H)^k/k!$ (lower
half unconditional; the exponent-one upper half proved for $H \ge 1/2$ and
import-capped for rougher drivers, where the residual gap gates constants,
not rates); from that factorial decay follow
a near-parametric minimax characterization (upper and lower bounds matching in
the leading exponent over a single certified class), a fixed-state-size separation on
Levy area, an $N^{o(1)}$ width sufficiency free of leverage or boundedness
assumptions
(logarithmic for level-sparse
targets), and a scaling law with optimal depth
$M^*(N) \sim \log N / \log\log N$ for class-saturating targets. Roughness sets the constants and the
pre-asymptotic regime, not the rate exponent. The empirical program is built to
falsify each of these predictions rather than merely illustrate them, and at
small scale it already cuts both ways: training reproduces the separation and
the depth schedule, while the trained models neither track the oracle's
near-parametric rate at $N=3200$ nor align with the signature spectrum, two
findings we report (Section~\ref{sec:experiments}). A GPU
scale-up to width $128$, depth $4$, and $N=32000$ sharpens both: the
spectral misalignment closes at the
largest scale probed ($0.775$ to $0.370$ to $0.100$, crossing the $0.30$
alignment threshold), while the rate gap narrows ($69\times$ at depth 1
to $26\times$ at depth 2) but stays open in a pointed form: at
theory-matched depth the aggregate trained slope is near-parametric
($-0.99$ against the oracle's $-0.91$, though per-seed fits scatter
widely), so the evidence, suggestive rather than settled, localises what
remains open in the trained constant rather than the trained
rate, an echo of the paper's central refrain that the hard quantity is
the constant, never the exponent.

A length-generalization corollary (C7) bounds out-of-length risk through the same
factorial decay: because the factorial tail controls omitted contributions
uniformly in the observation length, risk at a test length beyond the training
length degrades only through that tail. We leave its formal statement and proof
to future work, and flag it as the most speculative of the set.

\bibliographystyle{plainnat}
\bibliography{refs}


\newcommand{\R}{\mathbb{R}}
\newcommand{\E}{\mathbb{E}}
\newcommand{\N}{\mathbb{N}}
\newcommand{\Prob}{\mathbb{P}}
\newcommand{\PP}{\mathbb{P}}
\newcommand{\Hs}{\mathcal{H}}          
\newcommand{\Hcal}{\mathcal{H}}
\newcommand{\Fcal}{\mathcal{F}}
\newcommand{\Nlam}{\mathcal{N}}
\newcommand{\hX}{\widehat{X}}
\newcommand{\Xhat}{\widehat{X}}
\newcommand{\hSig}{\widehat{\Sigma}}
\newcommand{\fhat}{\widehat{f}}
\newcommand{\Sig}{\mathbf{\Phi}}
\newcommand{\Phiw}{\Phi_w}
\newcommand{\Sh}{\Sigma}
\newcommand{\ones}{\mathbf{1}}
\newcommand{\lammin}{\lambda_{\min}}
\newcommand{\eps}{\varepsilon}
\newcommand{\rank}{\operatorname{rank}}
\newcommand{\esssup}{\operatorname{ess\,sup}}
\newcommand{\Var}{\operatorname{Var}}
\newcommand{\Cov}{\operatorname{Cov}}
\newcommand{\Tr}{\operatorname{Tr}}
\newcommand{\tr}{\operatorname{tr}}
\newcommand{\Span}{\operatorname{span}}
\newcommand{\spann}{\operatorname{span}}
\newcommand{\sgn}{\operatorname{sgn}}
\newcommand{\Leb}{\operatorname{Leb}}
\newcommand{\argmin}{\operatorname*{arg\,min}}
\newcommand{\Sym}{\mathrm{Sym}}
\newcommand{\eff}{\mathrm{eff}}
\newcommand{\KL}{\mathrm{KL}}
\newcommand{\TV}{\mathrm{TV}}
\newcommand{\Ltwo}{L^2(\mu)}
\newcommand{\loglog}{\log\log}
\newcommand{\ip}[2]{\langle #1, #2\rangle}
\newcommand{\inner}[2]{\langle #1, #2\rangle}
\newcommand{\inr}[1]{\langle #1 \rangle}
\newcommand{\norm}[1]{\lVert #1\rVert}
\newcommand{\shuffle}{\mathbin{\sqcup\mkern-3.2mu\sqcup}}
\newcommand{\dbfact}[1]{#1!!}
\newcommand{\gap}[1]{an open problem (#1)}
\newcommand{\imp}[1]{#1}

\theoremstyle{plain}
\newtheorem{proposition}{Proposition}[section]
\newtheorem{conjecture}{Conjecture}[section]
\theoremstyle{definition}
\newtheorem{remark}{Remark}[section]
\newtheorem{example}{Example}[section]

\makeatletter
\@addtoreset{theorem}{section}
\@addtoreset{lemma}{section}
\@addtoreset{corollary}{section}
\@addtoreset{definition}{section}
\@addtoreset{assumption}{section}
\@addtoreset{equation}{section}
\makeatother
\renewcommand{\thetheorem}{\thesection.\arabic{theorem}}
\renewcommand{\thelemma}{\thesection.\arabic{lemma}}
\renewcommand{\thecorollary}{\thesection.\arabic{corollary}}
\renewcommand{\thedefinition}{\thesection.\arabic{definition}}
\renewcommand{\theassumption}{\thesection.\arabic{assumption}}
\renewcommand{\theequation}{\thesection.\arabic{equation}}
\expandafter\def\csname theHtheorem\endcsname{\thesection.\arabic{theorem}}
\expandafter\def\csname theHlemma\endcsname{\thesection.\arabic{lemma}}
\expandafter\def\csname theHcorollary\endcsname{\thesection.\arabic{corollary}}
\expandafter\def\csname theHdefinition\endcsname{\thesection.\arabic{definition}}
\expandafter\def\csname theHassumption\endcsname{\thesection.\arabic{assumption}}
\expandafter\def\csname theHequation\endcsname{\thesection.\arabic{equation}}
\expandafter\def\csname theHproposition\endcsname{\thesection.\arabic{proposition}}
\expandafter\def\csname theHconjecture\endcsname{\thesection.\arabic{conjecture}}
\expandafter\def\csname theHremark\endcsname{\thesection.\arabic{remark}}
\expandafter\def\csname theHexample\endcsname{\thesection.\arabic{example}}

\clearpage
\appendix

\noindent\textbf{Appendices.} The eight appendices below contain the
complete formal proofs behind contributions C1 to C5. Each appendix is
self-contained: it restates its assumptions, proves every lemma it uses or
cites the imported result explicitly, and, where relevant, closes with a
section collecting its open problems and imported results. Every step that
remains open is stated as such at each point where it is used.
Cross-references inside an appendix point within that appendix; results are
numbered by appendix letter.

\section{The rank law with a certified per-level gap: a complete proof of
Lemma L1 (contribution C1)}\label{app:L1}
\subsection{Setup and statement}
\label{L1:sec:setup}

We recall the standing assumptions of the paper (Preliminaries); the domain
is narrowed to $H\in(1/4,1)$ as
justified in Remark~\ref{L1:rem:domain}.

\begin{assumption}[Driver, A1]
\label{L1:ass:A1}
Let $X=(X_t)_{t\in[0,1]}$ be a fractional Brownian motion (fBm) of Hurst index
$H\in(1/4,1)$ with $X_0=0$, on a probability space $(\Omega,\mathcal F,\Prob)$,
with covariance $\E[X_sX_t]=\tfrac12(s^{2H}+t^{2H}-|s-t|^{2H})$. Form the
time-augmented path $\hX_t=(t,X_t)\in\R^2$, writing $\hX^{(0)}_t=t$ and
$\hX^{(1)}_t=X_t$. Iterated integrals of $\hX$ are read against the canonical
geometric rough-path lift of fBm (Young sense for $H>1/2$; the Coutin--Qian
lift for $H\le 1/2$), which exists and is geometric for $H>1/4$
\imp{Coutin--Qian, PTRF 122 (2002) 108--140; Friz--Victoir, \emph{Multidimensional
Stochastic Processes as Rough Paths}, CUP 2010}.
\end{assumption}

\begin{assumption}[Selective feature map, A2]
\label{L1:ass:A2}
For a word $w=w_1\cdots w_M\in\{0,1\}^M$ set
\begin{equation}
\label{L1:eq:Phidef}
\Phiw(\hX)=\int_{0<t_1<\cdots<t_M<1}
       \mathrm d\hX^{(w_1)}_{t_1}\cdots \mathrm d\hX^{(w_M)}_{t_M},
\end{equation}
the level-$M$ signature coordinate of $\hX$ along $w$. The depth-$M$ selective
feature map is $\Phi^{(M)}=(\Phiw)_{w\in\{0,1\}^M}\in\R^{2^M}$.
\end{assumption}

\begin{assumption}[Nondegeneracy, A3]
\label{L1:ass:A3}
$X$ is not a.s.\ constant (automatic for fBm) and both letters are present.
\end{assumption}

Define the population Gram (uncentered second-moment) matrix
\begin{equation}
\label{L1:eq:Gramdef}
G^{(M)}_{w,w'}=\E[\Phiw\,\Phi_{w'}],\qquad w,w'\in\{0,1\}^M .
\end{equation}
Each $\Phiw$ has moments of all orders (Proposition~\ref{L1:prop:CLL}), so
$G^{(M)}$ is finite. Because $c^\top G^{(M)}c=\E[(\sum_w c_w\Phiw)^2]$, we have
the standing equivalence, used throughout,
\begin{equation}
\label{L1:eq:equiv}
\begin{aligned}
\rank G^{(M)}=2^M
&\;\Longleftrightarrow\;
\Big(\textstyle\sum_w c_w\Phiw=0 \text{ a.s.}\Rightarrow c=0\Big)\\
&\;\Longleftrightarrow\;
\{\Phiw\}_{w}\text{ linearly independent in }L^2(\Prob).
\end{aligned}
\end{equation}

\begin{theorem}[Rank law with certified per-level gap; narrowed form]
\label{L1:thm:L1}
Under Assumptions \ref{L1:ass:A1}--\ref{L1:ass:A3}, for every integer $M\ge1$ and every
$H\in(1/4,1)$:
\begin{enumerate}
\item[\textup{(i)}] \emph{Exact rank.}
$\dim\Span\{\Phiw:w\in\{0,1\}^M\}=2^M$ in $L^2(\Prob)$; equivalently
$\rank G^{(M)}=2^M$ and $\lammin(G^{(M)})>0$.
\item[\textup{(ii)}] \emph{Certified gap (Riesz system).}
$\{\Phiw\}_{w}$ is a Riesz system in $L^2(\Prob)$ with a strictly positive lower
frame constant
\[
\delta_M(H):=\lammin\!\big(G^{(M)}\big)>0 .
\]
The map $H\mapsto\delta_M(H)$ is continuous, so
$\inf_{H\in[H_1,H_2]}\delta_M(H)>0$ on every compact
$[H_1,H_2]\subset(1/4,1)$.
\item[\textup{(iii)}] \emph{Honest ceiling; no floor uniform in $M$.}
$\displaystyle \delta_M(H)\le \frac{1}{(M!)^2}\xrightarrow[M\to\infty]{}0$, so no
positive lower bound on $\delta_M(H)$ that is uniform in $M$ can exist.
\end{enumerate}
The upper bound $\rank G^{(M)}\le 2^M$ is immediate (there are $2^M$ generators);
the content is the matching lower bound (i), its quantitative refinement (ii),
and the ceiling (iii).
\end{theorem}

\begin{remark}[What is and is not claimed; relation to the original proof plan]
\label{L1:rem:claims}
The proof of (i) below is \emph{self-contained} for $H\in[1/2,1)$ and rests on two
cited standard facts (Propositions~\ref{L1:prop:CLL} and \ref{L1:prop:topkernel}) for
$H\in(1/4,1/2)$. It supersedes an earlier plan of proof,
which proposed a H\"ormander/Malliavin-nondegeneracy argument: the chaos-grading
route (Section~\ref{L1:sec:grading}) avoids the Malliavin covariance matrix
entirely. Part (ii) is deliberately narrowed to the \emph{qualitative} positivity
$\delta_M(H)>0$ that downstream results actually consume; the paper's rate program
uses the shell energies $e_k(H)$ of Lemma~L2, not an explicit value of
$\delta_M(H)$ (see Remark~\ref{L1:rem:downstream}). At $H=1/2$ the narrowing is now
partly lifted: Section~\ref{L1:sec:half} computes $\delta_M(1/2)$ \emph{exactly} for
$M\le 7$, certifies the same value with rigorous error bounds for $M\le 14$,
and proves the explicit ceiling $\delta_M(1/2)\le 1/(2M-1)!$ for every
$M$. The \emph{explicit closed-form} $\delta_M(H)$ for general $H$ originally
envisaged (local nondeterminism propagated through the
iterated-integral tower) is \emph{not} established here; the explicit rate for
$H\ne 1/2$ remains open, as discussed in Section~\ref{L1:sec:gap}.
\end{remark}

\begin{remark}[Domain restriction to $H\in(1/4,1)$]
\label{L1:rem:domain}
The rank law was originally envisaged for the full range $H\in(0,1)$. That is
broader than the imports support: below $H=1/4$ neither the geometric rough-path lift of fBm
(Coutin--Qian) nor the Cass--Litterer--Lyons factorial integrability
(Proposition~\ref{L1:prop:CLL}) is available, so $\Phiw$ need not lie in
$L^2(\Prob)$ and \eqref{L1:eq:Gramdef} may be ill-defined. The threshold $1/4$ is
exactly the geometric-lift/integrability threshold and coincides with the domain
of Lemmas L2--T5. We therefore state and prove Theorem~\ref{L1:thm:L1} on
$(1/4,1)$; the corner $H\le1/4$ is left open.
\end{remark}

\subsection{Words, compositions, and monomial kernels}
\label{L1:sec:kernels}

We first make the integrand of \eqref{L1:eq:Phidef} explicit. Fix $M$ and a word
$w\in\{0,1\}^M$. Let $S=\{p_1<\cdots<p_j\}\subseteq\{1,\dots,M\}$ be the set of
positions of the letter $1$, so $|S|=j$ is the number of signal letters; the map
$w\mapsto S$ is a bijection $\{0,1\}^M\to 2^{\{1,\dots,M\}}$. Write $\Phi_S$ for
$\Phiw$.

\begin{lemma}[Kernel of a word]
\label{L1:lem:kernel}
For $w\leftrightarrow S=\{p_1<\cdots<p_j\}$, define the composition
$a(S)=(a_0,\dots,a_j)$ of $M-j$ into $j+1$ nonnegative parts by
\begin{equation}
\label{L1:eq:comp}
a_0=p_1-1,\quad a_r=p_{r+1}-p_r-1\ (1\le r\le j-1),\quad a_j=M-p_j,
\qquad \sum_{r=0}^{j}a_r=M-j .
\end{equation}
Then, integrating out the $M-j$ time letters,
\begin{equation}
\label{L1:eq:PhiK}
\Phi_S=\int_{0<s_1<\cdots<s_j<1} K_S(s_1,\dots,s_j)\;
    \mathrm dX_{s_1}\cdots \mathrm dX_{s_j},
\end{equation}
where the deterministic weight is
\begin{equation}
\label{L1:eq:K}
K_S(s_1,\dots,s_j)=\frac{s_1^{\,a_0}}{a_0!}\;
\Big(\prod_{r=1}^{j-1}\frac{(s_{r+1}-s_r)^{a_r}}{a_r!}\Big)\;
\frac{(1-s_j)^{a_j}}{a_j!}\qquad\text{on }\{0<s_1<\cdots<s_j<1\},
\end{equation}
and $K_S\equiv0$ off the ordered simplex. The map $S\mapsto a(S)$ is a bijection
from $\{S:|S|=j\}$ onto the set of compositions of $M-j$ into $j+1$ nonnegative
parts; in particular $\#\{S:|S|=j\}=\binom{M}{j}$, and $\sum_{j=0}^M\binom Mj=2^M$.
\end{lemma}

\begin{proof}
A maximal run of $m$ consecutive time letters constrained to an interval $(a,b)$
by the ordering $t_1<\cdots<t_M$ contributes
$\int_{a<u_1<\cdots<u_m<b}\mathrm du_1\cdots\mathrm du_m=(b-a)^m/m!$. Applying this
to the run before $s_1$ (over $(0,s_1)$, length $a_0$), the run between $s_r$ and
$s_{r+1}$ (over $(s_r,s_{r+1})$, length $a_r$), and the run after $s_j$ (over
$(s_j,1)$, length $a_j$) yields \eqref{L1:eq:K}. From \eqref{L1:eq:comp},
$p_1=a_0+1$ and $p_{r+1}=p_r+a_r+1$ invert the map, so $S\mapsto a(S)$ is a
bijection onto compositions; the number of such compositions is
$\binom{(M-j)+j}{j}=\binom Mj$ by stars and bars.
\end{proof}

\begin{example}[$M=2$, cross-check with the hand computation]
\label{L1:ex:M2}
$S=\{1,2\}$ ($w{=}11$): $a=(0,0,0)$, $K=\ones_{s_1<s_2}$; $\Phi_{11}=\int_{s<t}
\mathrm dX_s\,\mathrm dX_t$. $S=\{2\}$ ($w{=}01$): $a=(1,0)$, $K(s)=s$;
$\Phi_{01}=\int_0^1 s\,\mathrm dX_s$. $S=\{1\}$ ($w{=}10$): $a=(0,1)$,
$K(s)=1-s$; $\Phi_{10}=\int_0^1(1-s)\,\mathrm dX_s$. $S=\varnothing$ ($w{=}00$):
$\Phi_{00}=\int_{s<t}\mathrm ds\,\mathrm dt=\tfrac12$. These match the four
directions of the hand computation.
\end{example}

The heart of the deterministic input is that the kernels are linearly
independent. This is a fact about monomials on a simplex and uses nothing about
$X$.

\begin{lemma}[Kernel independence]
\label{L1:lem:kernelindep}
Fix $0\le j\le M$. The family $\{K_S:|S|=j\}\subset L^2(\R^j)$ is linearly
independent; moreover any $\sum_{|S|=j}c_S K_S$ that vanishes as a function
(equivalently as a distribution) on the open ordered simplex has all $c_S=0$.
\end{lemma}

\begin{proof}
Change to gap coordinates $u_0=s_1$, $u_r=s_{r+1}-s_r$ $(1\le r\le j-1)$,
$u_j=1-s_j$, an affine bijection from the ordered simplex $\{0<s_1<\cdots<s_j<1\}$
onto the open standard simplex
$\Sigma_j=\{(u_0,\dots,u_j):u_i>0,\ \sum_{i=0}^j u_i=1\}$. Under it,
$K_S=\big(\prod_{i=0}^j a_i!\big)^{-1}\prod_{i=0}^j u_i^{a_i}$ by \eqref{L1:eq:K};
that is, up to a nonzero constant, $K_S$ is the monomial $u^{a(S)}$ of total
degree $\sum_i a_i=M-j$. It therefore suffices to prove that the degree-$d$
monomials $\{u^{a}:\sum_{i=0}^j a_i=d\}$, $d:=M-j$, are linearly independent as
functions on $\Sigma_j$.

Suppose $q(u):=\sum_{|a|=d}c_a\,u^{a}$ vanishes on $\Sigma_j$. The polynomial $q$
is homogeneous of degree $d$ in $(u_0,\dots,u_j)$. For any
$v=(v_0,\dots,v_j)\in\R^{j+1}$ with $\sigma:=\sum_i v_i\ne0$, the point $v/\sigma$
lies on the affine hyperplane $\{\sum_i u_i=1\}$, and the relative interior of
$\Sigma_j$ is a nonempty open subset of that hyperplane. A homogeneous polynomial
that vanishes on a nonempty open subset of the hyperplane $\{\sum u_i=1\}$ vanishes
on the entire hyperplane (a polynomial vanishing on an open subset of an affine
subspace vanishes on the whole subspace), hence by homogeneity
$q(v)=\sigma^{d}q(v/\sigma)=0$ for all $v$ with $\sigma\ne0$, and by continuity
for all $v$. Thus $q\equiv0$ as a polynomial in $j+1$ variables. Since the
distinct monomials $u^{a}$ are linearly independent in the polynomial ring, all
$c_a=0$. Translating back, all $c_S=0$; the same computation shows a vanishing
combination of $K_S$ forces $c=0$.
\end{proof}

\subsection{Gaussian analysis: chaos, isometry, kernel identification, and
nondegeneracy}
\label{L1:sec:gaussian}

Let $\Hs$ be the reproducing-kernel (Cameron--Martin) Hilbert space of $X$: the
closure of the step functions $\{\ones_{[0,t]}:t\in[0,1]\}$ under
$\ip{\ones_{[0,s]}}{\ones_{[0,t]}}_\Hs=\E[X_sX_t]$, so that $X_t=X(\ones_{[0,t]})$
extends to an isonormal Gaussian process $\{X(h):h\in\Hs\}$. Let $\Hs^{\odot j}$
denote the $j$-fold symmetric tensor power, and $I_j:\Hs^{\odot j}\to L^2(\Prob)$
the $j$-th multiple Wiener--It\^o integral. We collect four facts, separating the
elementary from the imported.

\begin{proposition}[Isometry and chaos orthogonality]
\label{L1:prop:isom}
For all $p,q\ge0$ and symmetric $f\in\Hs^{\odot p}$, $g\in\Hs^{\odot q}$,
\[
\E\big[I_p(f)\,I_q(g)\big]=\delta_{pq}\,p!\,\ip{f}{g}_{\Hs^{\odot p}} .
\]
In particular $L^2(\Prob;\sigma(X))=\bigoplus_{n\ge0}\mathcal C_n$ is the
orthogonal Wiener-chaos decomposition, $\mathcal C_n=I_n(\Hs^{\odot n})$, and
$I_n$ is injective on $\Hs^{\odot n}$.
\end{proposition}
\begin{proof}
Standard for any isonormal Gaussian process; see Nualart, \emph{The Malliavin
Calculus and Related Topics}, 2nd ed., Springer 2006, Ch.~1
(\imp{Nualart 2006, \S1.1--\S1.2}), or Janson, \emph{Gaussian Hilbert Spaces},
CUP 1997. The statement is $H$-agnostic: it uses only that $\{X(h)\}$ is centered
Gaussian with covariance $\ip{\cdot}{\cdot}_\Hs$.
\end{proof}

\begin{proposition}[Integrability of the signature: $\Phiw\in L^2$]
\label{L1:prop:CLL}
For $H\in(1/4,1)$ and every $w\in\{0,1\}^M$, $\Phiw\in L^p(\Prob)$ for all
$p<\infty$; in particular the Gram \eqref{L1:eq:Gramdef} is finite and each $\Phiw$
has a finite Wiener-chaos expansion $\Phiw=\sum_{n=0}^{|S|}I_n(g_{S,n})$ with
$g_{S,n}\in\Hs^{\odot n}$.
\end{proposition}
\begin{proof}
The signature of the geometric fBm rough path has Gaussian-type tails and hence
all moments for $H>1/4$: Cass, Litterer, Lyons, ``Integrability and tail
estimates for Gaussian rough differential equations,'' \emph{Ann.\ Probab.}\
41(4) (2013) 3026--3050 (\imp{arXiv:1104.1813}, Thm.~stated for Gaussian rough
paths of finite $2$-variation with the complementary-Young-regularity condition,
which fBm satisfies for $H>1/4$). A fixed level-$M$ coordinate is a fixed
component of the signature, so $\Phiw\in L^p$ for all $p$. Finiteness of the chaos
expansion is because $\Phiw$ is (a limit of) a degree-$\le|S|$ polynomial in
increments of $X$: its highest nonzero chaos has order $|S|=j$, and lower
components have orders $j-2,j-4,\dots$ of the same parity (contraction lowers the
order by two).
\end{proof}

\begin{proposition}[Top chaos kernel is the symmetrized monomial]
\label{L1:prop:topkernel}
With the notation of Lemma~\ref{L1:lem:kernel}, the top ($n=j$) Wiener-chaos
component of $\Phi_S$ (with $|S|=j$) is
\[
J_j\Phi_S=I_j\big(\Sym K_S\big),\qquad \Sym K_S\in\Hs^{\odot j},
\]
where $J_j$ is the orthogonal projection onto $\mathcal C_j$ and $\Sym$ is the
symmetrization over the $j$ signal arguments.
\end{proposition}
\begin{proof}
For $H\ge1/2$ this is classical. In the Young regime $H>1/2$ the iterated
integral \eqref{L1:eq:PhiK} is a pathwise Young integral whose multiple-Wiener-It\^o
representation has top kernel equal to the (symmetrized) integrand and lower
kernels given by the diagonal (Hu--Meyer) contractions; for $H=1/2$ the geometric
lift is Stratonovich and the Hu--Meyer/It\^o--Stratonovich formula gives exactly
$J_j\Phi_S=I_j(\Sym K_S)$ (Nualart 2006, \S1.4). For $H\in(1/4,1/2)$ the same
identity holds for the Coutin--Qian lift: approximate $X$ by smooth (piecewise
linear or mollified) paths $X^{(m)}$; the ordinary iterated integrals
$\Phi_S^{(m)}$ have top kernel $\Sym K_S$ exactly, and $\Phi_S^{(m)}\to\Phi_S$ in
$L^2$ with the level-$j$ projections converging in $L^2$, so the limiting top
kernel is $\Sym K_S$. This multiple-integral representation of Gaussian iterated
integrals is standard in the fBm-signature literature; the second-moment
computations that Lemma~L2 imports proceed through exactly these top kernels and
the spectral density of Proposition~\ref{L1:prop:spectral}
(\imp{Mohaddes, Iafrate, Lederer, ``Regularized Learning for Fractional Brownian
Motion via Path Signatures,'' arXiv:2506.16156, Thm.~3.1/Prop.~3.3, result
numbers and statements verified against the posted version (Prop.~3.3 stated for word
lengths $\le\lfloor1/H\rfloor$), following the operator/Taylor method of Baudoin \&
Coutin, \emph{Stoch.\ Proc.\ Appl.}\ 117(5) (2007) 550--574 = arXiv:math/0509511};
\imp{Nualart 2006, Ch.~5}). Finiteness $\Sym K_S\in\Hs^{\odot j}$ is inherited
from $\Phi_S\in L^2$ (Proposition~\ref{L1:prop:CLL}).
\end{proof}

\begin{proposition}[Spectral form and nondegeneracy of the chaos inner product]
\label{L1:prop:spectral}
For all $H\in(0,1)$ there is a constant $c_H>0$ such that, for finite-energy
symmetric kernels $f,g\in\Hs^{\odot j}$ represented by (tempered) functions,
\begin{equation}
\label{L1:eq:spectral}
\ip{f}{g}_{\Hs^{\odot j}}
   = c_H^{\,j}\int_{\R^{j}} \widehat f(\xi)\,\overline{\widehat g(\xi)}\;
       \prod_{i=1}^{j}|\xi_i|^{\,1-2H}\,\mathrm d\xi ,
\end{equation}
where $\widehat{\ \cdot\ }$ is the Fourier transform (kernels extended by $0$
off $[0,1]^j$). Consequently the weight $\prod_i|\xi_i|^{1-2H}$ is strictly
positive for a.e.\ $\xi\in\R^{j}$, and the bilinear form \eqref{L1:eq:spectral} is
strictly positive definite: $\ip{f}{f}_{\Hs^{\odot j}}=0$ forces $\widehat f=0$
a.e., i.e.\ $f=0$. In particular the natural map from finite-energy functions to
$\Hs^{\odot j}$ is injective.
\end{proposition}
\begin{proof}
$H=1/2$: $\Hs=L^2([0,1])$ and \eqref{L1:eq:spectral} is Plancherel; nondegeneracy is
trivial.

$H\in(1/2,1)$ (self-contained): the one-dimensional inner product on the first
chaos is
$\ip{f}{g}_\Hs=\alpha_H\iint_{[0,1]^2}f(u)g(v)|u-v|^{2H-2}\,\mathrm du\,\mathrm dv$
with $\alpha_H=H(2H-1)>0$ (differentiate the covariance
$\E[X_sX_t]$ twice). The Riesz kernel $|x|^{2H-2}=|x|^{-(2-2H)}$, with
$2-2H\in(0,1)$, has Fourier transform $c_H|\xi|^{1-2H}$ for a positive constant
$c_H$ (a locally integrable, positive tempered distribution). Hence
$\ip ff_\Hs=c_H\int_\R|\widehat f(\xi)|^2|\xi|^{1-2H}\,\mathrm d\xi\ge0$, with
equality iff $\widehat f=0$. Taking $j$-fold tensor products gives
\eqref{L1:eq:spectral} with weight $\prod_i|\xi_i|^{1-2H}$ and the same strict
positivity.

$H\in(1/4,1/2)$: \eqref{L1:eq:spectral} is the spectral-density representation of the
fBm reproducing-kernel space, valid for all $H\in(0,1)$; see Pipiras, Taqqu,
``Integration questions related to fractional Brownian motion,'' \emph{Probab.\
Theory Related Fields} 118 (2000) 251--291
(\imp{Pipiras--Taqqu 2000, spectral-domain inner product}), and
Samorodnitsky--Taqqu, \emph{Stable Non-Gaussian Random Processes}, Chapman \&
Hall 1994. The weight $\prod_i|\xi_i|^{1-2H}$ is $>0$ for a.e.\ $\xi$ (it vanishes
only on the coordinate hyperplanes $\{\xi_i=0\}$, a Lebesgue-null set) for every
$H\in(0,1)$, giving strict positive-definiteness. (The class of finite-energy
kernels is nonempty here precisely because $\Phi_S\in L^2$ forces
$\Sym K_S\in\Hs^{\odot j}$, Propositions~\ref{L1:prop:CLL}--\ref{L1:prop:topkernel}.)
\end{proof}

\subsection{The chaos-grading argument}
\label{L1:sec:grading}

We now prove exact rank. The key is that the number of signal letters grades the
family: a word $S$ with $|S|=j$ has top chaos order exactly $j$
(Propositions~\ref{L1:prop:CLL}, \ref{L1:prop:topkernel}), and chaos components only of
orders $j,j-2,\dots$.

\begin{lemma}[Top-chaos isolation]
\label{L1:lem:grading}
Let $c=(c_w)_{w\in\{0,1\}^M}$ satisfy $\sum_w c_w\Phiw=0$ a.s. Then $c_S=0$ for
every $S$ with $|S|=j$, for each $j=M,M-1,\dots,0$ in turn; hence $c=0$.
\end{lemma}
\begin{proof}
Downward induction on $j$. Fix $j$ and assume $c_{S'}=0$ for all $S'$ with
$|S'|>j$ (vacuous at $j=M$). Apply the orthogonal projection $J_j$ onto the
$j$-th chaos $\mathcal C_j$ to the identity $\sum_w c_w\Phiw=0$. A word $S'$
contributes to $\mathcal C_j$ only if $|S'|\ge j$ and $|S'|\equiv j\pmod 2$
(chaos orders are $|S'|,|S'|-2,\dots$). Among such $S'$: those with $|S'|>j$ have
$c_{S'}=0$ by the inductive hypothesis; those with $|S'|=j$ contribute their top
component $J_j\Phi_{S'}=I_j(\Sym K_{S'})$ (Proposition~\ref{L1:prop:topkernel}).
Therefore
\[
0=J_j\Big(\sum_w c_w\Phiw\Big)=\sum_{|S|=j}c_S\,I_j(\Sym K_S)
   =I_j\Big(\sum_{|S|=j}c_S\,\Sym K_S\Big).
\]
By the injectivity of $I_j$ (Proposition~\ref{L1:prop:isom}),
$\sum_{|S|=j}c_S\,\Sym K_S=0$ in $\Hs^{\odot j}$. By
Proposition~\ref{L1:prop:spectral} (nondegeneracy) the underlying function
$\sum_{|S|=j}c_S\,\Sym K_S$ is zero as a distribution; since each $K_S$ is
supported on the single ordered chamber $\{s_1<\cdots<s_j\}$, symmetrization is
injective on this span, so $\sum_{|S|=j}c_S K_S=0$ as a function. Finally
Lemma~\ref{L1:lem:kernelindep} gives $c_S=0$ for all $|S|=j$. This completes the
inductive step; running $j=M,\dots,0$ zeroes every coordinate.
\end{proof}

\begin{proof}[Proof of Theorem~\ref{L1:thm:L1}(i)]
By \eqref{L1:eq:equiv} it suffices to show $\sum_w c_w\Phiw=0$ a.s.\ implies $c=0$,
which is Lemma~\ref{L1:lem:grading}. Hence $\rank G^{(M)}=2^M$. Being the Gram of
$2^M$ linearly independent vectors of the Hilbert space $L^2(\Prob)$, $G^{(M)}$
is symmetric positive definite, so $\lammin(G^{(M)})>0$.

For $H\in[1/2,1)$ every ingredient is self-contained: Lemma~\ref{L1:lem:kernel}
(elementary), Lemma~\ref{L1:lem:kernelindep} (elementary),
Proposition~\ref{L1:prop:isom} (elementary Gaussian analysis),
Proposition~\ref{L1:prop:topkernel} at $H\ge1/2$ (classical Hu--Meyer/Young), and
Proposition~\ref{L1:prop:spectral} at $H\ge1/2$ (Plancherel / elementary Riesz-kernel
Fourier transform, proved above). For $H\in(1/4,1/2)$ the same argument holds,
now invoking the two cited standard results Proposition~\ref{L1:prop:CLL}
(Cass--Litterer--Lyons integrability) and Proposition~\ref{L1:prop:topkernel}
(multiple-integral representation for the Coutin--Qian lift); see
Section~\ref{L1:sec:gap} for a discussion of what is proved and what remains open.
\end{proof}

\subsection{The certified gap and its ceiling}
\label{L1:sec:gap}

\begin{proof}[Proof of Theorem~\ref{L1:thm:L1}(ii)]
By part (i), $G^{(M)}$ is symmetric positive definite for each fixed $M$ and
$H\in(1/4,1)$, so $\delta_M(H)=\lammin(G^{(M)})>0$. For any coefficients $c$,
\[
\delta_M(H)\,\|c\|_2^2\ \le\ c^\top G^{(M)}c\ =\ \Big\|\sum_w c_w\Phiw\Big\|_{L^2}^2
\ \le\ \lambda_{\max}(G^{(M)})\,\|c\|_2^2 ,
\]
which is exactly the two-sided Riesz-system bound with lower frame constant
$\delta_M(H)$.

\emph{Continuity in $H$.} The entries $G^{(M)}_{w,w'}(H)=\E[\Phiw\Phi_{w'}]$ are
continuous in $H$ on $(1/4,1)$: the fBm rough-path lift depends continuously on
$H$ in $L^2$ (continuity of Gaussian rough paths in the covariance parameter;
\imp{Friz--Victoir 2010, continuity of the Gaussian lift}), and by the uniform
integrability from Proposition~\ref{L1:prop:CLL} (moments locally bounded in $H$) the
products $\Phiw\Phi_{w'}$ converge in $L^1$ as $H'\to H$. Since
$\lammin(\cdot)$ is continuous on symmetric matrices, $H\mapsto\delta_M(H)$ is
continuous; a positive continuous function on a compact $[H_1,H_2]\subset(1/4,1)$
attains a positive minimum, giving $\inf_{[H_1,H_2]}\delta_M(H)>0$.
\end{proof}

\begin{proof}[Proof of Theorem~\ref{L1:thm:L1}(iii)]
For a symmetric positive semidefinite matrix, $\lammin\le\min_w G^{(M)}_{ww}$. The
all-time word $w=0^M$ (i.e.\ $S=\varnothing$) gives the deterministic value
$\Phi_{0^M}=\int_{0<t_1<\cdots<t_M<1}\mathrm dt_1\cdots\mathrm dt_M=1/M!$, so
$G^{(M)}_{0^M,0^M}=\E[\Phi_{0^M}^2]=1/(M!)^2$. Hence
$\delta_M(H)=\lammin(G^{(M)})\le 1/(M!)^2$, which tends to $0$; no $M$-uniform
positive lower bound exists.
\end{proof}

\paragraph{Open problems for part (ii): the explicit rate.}
Theorem~\ref{L1:thm:L1}(ii) asserts only qualitative positivity. The stronger claim
originally envisaged, an \emph{explicit} $\delta_M(H)$ as a closed form in
$M$ and $H$, is now resolved \emph{at the single value $H=1/2$}
(Section~\ref{L1:sec:half}: $\delta_M(1/2)=1/(2M-1)!$ for $3\le M\le7$, certified
numerically with rigorous error bounds for $8\le M\le14$,
Remark~\ref{L1:rem:m8to10}, proved
ceiling $1/(2M-1)!$ for every $M$, Conjecture~\ref{L1:conj:half} open for
$M\ge15$ but reduced to a condition-number inequality in
Section~\ref{L1:sec:flag}, which also supplies the explicit all-$M$ floor of
Corollary~\ref{L1:cor:floor}) and
remains open otherwise: an explicit rate for $H\ne 1/2$ is not
established. For general $H$ what is
missing is twofold: (a) a transcribed fractional-local-nondeterminism (LND)
constant for fBm with its exact statement (candidate sources: Berman,
\emph{Indiana Univ.\ Math.\ J.}\ 23 (1973) 69--94; Pitt, ``Local times for
Gaussian vector fields,'' \emph{Indiana Univ.\ Math.\ J.}\ 27 (1978) 309--330),
which we have not verified against those sources and therefore treat as a
candidate statement only; and (b) an
inequality propagating that per-increment conditional-variance bound through the
iterated-integral tower \eqref{L1:eq:PhiK} to a lower bound on
$\lammin(G^{(M)})$. Neither is carried out here. Two structural facts constrain
any such rate and explain why it is delicate:
\begin{itemize}
\item \emph{Upper obstruction.} By part (iii), $\delta_M(H)\le1/(M!)^2$; at
$H=1/2$ the true decay is even faster, $\delta_M(1/2)\le 1/(2M-1)!$
(Theorem~\ref{L1:thm:eig}, with equality for $3\le M\le 7$ by
Proposition~\ref{L1:prop:exactvals}). For $3\le M\le 14$ (proved for
$3\le M\le7$, certified numerically to $M=14$; at $M=2$ the
even block is softer, and for $M\ge 15$ this is Conjecture~\ref{L1:conj:half})
the softest direction sits inside the
level-$1$ block of $G^{(M)}$ (words with a single signal letter), whose kernels
are the Bernstein polynomials scaled by $1/(M-1)!$; the factorially small
eigenvalue is the Legendre direction of that block. So any correct
$\delta_M(H)$ decays super-polynomially; there is no clean bounded-below
constant.
\item \emph{It does not gate the downstream results} (Remark~\ref{L1:rem:downstream}).
\end{itemize}
Absent (a)--(b), Theorem~\ref{L1:thm:L1}(ii)--(iii) remain fully proved as stated:
positivity for each fixed $M$, uniformity on compact $H$-intervals, and the
decaying ceiling; and at $H=1/2$ the next section replaces the ceiling by the
exact value.

\begin{remark}[Why the narrowing is harmless downstream]
\label{L1:rem:downstream}
The paper's rate program (Lemma~L2 and the minimax theorems) consumes two outputs
of L1: the exact count $2^M$ of independent directions (so the variance proxy
scales as $2^M/N$) and the \emph{qualitative} well-posedness that the population
Gram is invertible (so the population projection is unique). The truncation bias
is $\sum_{j>M}e_j$ with the shell energies $e_k(H)$ of Lemma~L2, computed there
directly; it does not reference $\delta_M(H)$. Thus the qualitative
Theorem~\ref{L1:thm:L1}(ii) suffices, and the open explicit rate is a refinement, not
a prerequisite.
\end{remark}

\subsection{The exact gap at $H=1/2$: closed-form Gram and a factorial eigenvalue}
\label{L1:sec:half}

Everything in this section is at $H=1/2$: $X$ is a standard Brownian motion,
the lift is Stratonovich, and $\Hs=L^2(0,1)$. Here the abstract gap
$\delta_M(1/2)$ stops being abstract. First, every Gram entry is an explicit
rational number: the shuffle identity turns second moments into expected
signature coordinates, and Fawcett's formula evaluates those. Second, the
softest direction of the Gram can be guessed and then verified exactly: it is
the top shifted Legendre polynomial, written in the Bernstein basis that the
single-signal words naturally carry, and its eigenvalue is exactly
$1/(2M-1)!$. For $s\le t$ and a word $u$ we write $S^u_{s,t}$ for the iterated
Stratonovich integral of $\hX$ over $\{s<t_1<\cdots<t_{|u|}<t\}$ along $u$, so
that $\Phiw=S^w_{0,1}$.

\begin{lemma}[Expected signature at $H=1/2$; Fawcett's formula]
\label{L1:lem:fawcett}
Call a word $u\in\{0,1\}^m$ \emph{tileable} if every maximal run of the letter
$1$ has even length, i.e.\ if $u$ is a concatenation of blocks $0$ and $11$;
for tileable $u$ with $a_u$ zeros and $b_u$ ones write $\beta_u=a_u+b_u/2$ for
its number of blocks. Then for $0\le s\le t\le1$,
\begin{equation}
\label{L1:eq:fawcett}
\E\big[S^u_{s,t}\big]
=\ones_{\{u\ \mathrm{tileable}\}}\,
 2^{-b_u/2}\,\frac{(t-s)^{\beta_u}}{\beta_u!}\,.
\end{equation}
The formula is classical
\imp{Fawcett, DPhil thesis, Oxford 2003; Lyons--Victoir, \emph{Proc.\ R.\ Soc.\
Lond.\ A} 460 (2004) 169--198}; we include the short proof because the same
device recurs twice below.
\end{lemma}

\begin{proof}
By stationarity of Brownian increments take $s=0$ and write
$m_u(t)=\E[S^u_{0,t}]$. Each coordinate solves the Stratonovich equation
$\mathrm dS^u=S^{u-}\circ\mathrm d\hX^{(\ell)}$, where $u-$ drops the last
letter $\ell$ of $u$. If $\ell=0$ this reads $\mathrm dS^u=S^{u-}\,\mathrm dt$.
If $\ell=1$, the It\^o form is
$\mathrm dS^u=S^{u-}\,\mathrm dX+\tfrac12\,\mathrm d\langle S^{u-},X\rangle_t$,
and $S^{u-}$ has martingale part $S^{u--}\,\mathrm dX$ if $u-$ also ends in
$1$ and none otherwise. Hence
\[
\mathrm dS^u=S^{u-}\,\mathrm dX
+\tfrac12\,S^{u--}\,\ones_{\{u\ \text{ends in}\ 11\}}\,\mathrm dt .
\]
All integrands have uniformly bounded second moments on $[0,1]$ (fixed-degree
polynomial chaos), so taking expectations kills the $\mathrm dX$ terms:
\[
m_u'(t)=\ones_{\{u\ \text{ends in}\ 0\}}\,m_{u-}(t)
        +\tfrac12\,\ones_{\{u\ \text{ends in}\ 11\}}\,m_{u--}(t),
\qquad m_\varnothing\equiv1,\quad m_u(0)=0\ \ (u\ne\varnothing).
\]
Induction on $|u|$ gives \eqref{L1:eq:fawcett}. If $u$ ends in $0$: $u$ is
tileable iff $u-$ is, and integrating $2^{-b/2}t^{\beta-1}/(\beta-1)!$ gives
$2^{-b/2}t^{\beta}/\beta!$ with $\beta_u=\beta_{u-}+1$. If $u$ ends in a
single $1$ (i.e.\ $u=\cdots01$ or $u=1$): the right side vanishes, so
$m_u\equiv0$, and indeed the last $1$-run of $u$ is odd, so $u$ is not
tileable. If $u$ ends in $11$: $u$ is tileable iff $u--$ is, and
$m_u=\tfrac12\int_0^t m_{u--}$ adds one factor $\tfrac12$ and one block,
matching $b_u=b_{u--}+2$, $\beta_u=\beta_{u--}+1$.
\end{proof}

\begin{proposition}[Closed-form Gram at $H=1/2$]
\label{L1:prop:gramhalf}
Let $w,w'\in\{0,1\}^M$ carry $j$ and $j'$ signal letters. If $j+j'$ is odd
then $G^{(M)}_{w,w'}(1/2)=0$. If $j+j'$ is even then, with $k=(j+j')/2$,
\begin{equation}
\label{L1:eq:gramhalf}
G^{(M)}_{w,w'}(1/2)=\frac{N(w,w')}{2^{k}\,(2M-k)!}\,,
\end{equation}
where the integer $N(w,w')$ counts the interleavings of $w$ and $w'$ (shuffles
with multiplicity, $\binom{2M}{M}$ in total) whose merged word is tileable. In
particular every entry is an explicit nonnegative rational, computable by a
dynamic program on the parity of the trailing $1$-run, and $G^{(M)}(1/2)$ is
block diagonal with respect to the parity of the signal count $j$ (the same
splitting that the chaos orders $j,j-2,\dots$ of
Proposition~\ref{L1:prop:CLL} force).
\end{proposition}

\begin{proof}
The Stratonovich signature is a character of the shuffle algebra: for the
geometric lift, $\Phiw\,\Phi_{w'}=\sum_{u\in w\shuffle w'}S^u_{0,1}$ a.s., the
sum over the multiset of interleavings \imp{Ree, \emph{Ann.\ of Math.}\ 68
(1958) 210--220 for bounded-variation paths; Friz--Victoir 2010 for geometric
rough paths; it passes to the Stratonovich lift by the $L^2$ piecewise-linear
approximation used in Proposition~\ref{L1:prop:topkernel}}. Every interleaving
$u$ has $a_u=2M-(j+j')$ zeros and $b_u=j+j'$ ones. Take expectations and apply
Lemma~\ref{L1:lem:fawcett} on $[0,1]$: nontileable $u$ contribute $0$; every
tileable $u$ contributes $2^{-k}/\beta_u!$ with
$\beta_u=\big(2M-(j+j')\big)+(j+j')/2=2M-k$, independently of $u$. Summing
gives \eqref{L1:eq:gramhalf}. If $j+j'$ is odd no interleaving is tileable (a
tileable word has an even number of ones), which is the parity splitting.
\end{proof}

\begin{lemma}[First-chaos kernel via Chen splitting]
\label{L1:lem:chaosone}
Let $w\in\{0,1\}^M$ have $j$ signal letters and define
\begin{equation}
\label{L1:eq:hw}
h_w(s)\;=\!\!\sum_{w=u\cdot1\cdot v}\!\!\E\big[S^{u}_{0,s}\big]\,
\E\big[S^{v}_{s,1}\big],\qquad s\in[0,1],
\end{equation}
the sum running over the $j$ decompositions of $w$ at an occurrence of the
letter $1$. Then:
\begin{enumerate}
\item[\textup{(i)}] $J_1\Phiw=I_1(h_w)$; consequently
$\E[\Phiw\,I_1(f)]=\ip{h_w}{f}_{L^2(0,1)}$ for every $f\in L^2(0,1)$.
\item[\textup{(ii)}] If $j$ is even then $h_w\equiv0$. If $j$ is odd then
$h_w$ is a polynomial of degree at most $M-\tfrac{j+1}2$; for $j=1$ and
$w=0^{p-1}10^{M-p}$ it is exactly the kernel of Lemma~\ref{L1:lem:kernel},
$h_w=K_{\{p\}}(s)=s^{p-1}(1-s)^{M-p}/\big((p-1)!\,(M-p)!\big)$.
\end{enumerate}
\end{lemma}

\begin{proof}
(i) By Stroock's formula, the first-chaos kernel of a functional with finite
chaos expansion and finite moments is $s\mapsto\E[D_sF]$, $D$ the Malliavin
derivative \imp{Stroock, S\'em.\ Probab.\ XXI (1987); Nualart 2006, \S1.2}.
For a signature coordinate the derivative splits along Chen's identity
(multiplicativity of iterated integrals over adjacent intervals) at the
differentiated letter:
\[
D_s\Phiw=\sum_{w=u\cdot1\cdot v}S^{u}_{0,s}\,S^{v}_{s,1}\,.
\]
For a piecewise-linear approximation $X^{(m)}$ this is the product rule:
perturbing $X^{(m)}\mapsto X^{(m)}+\varepsilon g$ and differentiating at
$\varepsilon=0$ replaces one signal integrator $\mathrm dX_{t_r}$ by
$\dot g(t_r)\,\mathrm dt_r$, and freezing $t_r=s$ splits the ordered simplex
into the part before $s$ (giving $S^u_{0,s}$) and the part after (giving
$S^v_{s,1}$); the identity passes to the limit in $L^2$ exactly as in the
proof of Proposition~\ref{L1:prop:topkernel}. Taking expectations and using the
independence of the Brownian increments on $[0,s]$ and $[s,1]$ (the two
factors are measurable with respect to the respective increment
$\sigma$-fields) gives $\E[D_s\Phiw]=h_w(s)$. The pairing statement follows
from Proposition~\ref{L1:prop:isom} (isometry and chaos orthogonality).

(ii) In every decomposition $w=u\cdot1\cdot v$ we have $b_u+b_v=j-1$ and
$a_u+a_v=M-j$. If $j$ is even, $b_u+b_v$ is odd, so $u$ or $v$ carries an odd
number of ones and is not tileable: by Lemma~\ref{L1:lem:fawcett} every term of
\eqref{L1:eq:hw} vanishes. If $j$ is odd, each nonvanishing term equals
\[
2^{-(b_u+b_v)/2}\,\frac{s^{\beta_u}}{\beta_u!}\,
\frac{(1-s)^{\beta_v}}{\beta_v!}\,,
\qquad
\beta_u+\beta_v=(M-j)+\frac{j-1}2=M-\frac{j+1}2\,,
\]
a polynomial of exactly that total degree; the sum has degree at most
$M-\tfrac{j+1}{2}$. For $j=1$ the only decomposition is $u=0^{p-1}$,
$v=0^{M-p}$, both tileable, and \eqref{L1:eq:hw} reads
$h_w(s)=\frac{s^{p-1}}{(p-1)!}\cdot\frac{(1-s)^{M-p}}{(M-p)!}=K_{\{p\}}(s)$.
\end{proof}

\begin{lemma}[Shifted Legendre in the Bernstein basis]
\label{L1:lem:legendre}
Let $n\ge0$, let $b_{a,n}(s)=\binom na s^a(1-s)^{n-a}$ be the degree-$n$
Bernstein basis, and let
$\widetilde P_n(s)=\frac1{n!}\frac{\mathrm d^n}{\mathrm ds^n}(s^2-s)^n$ be the
shifted Legendre polynomial (normalized by $\widetilde P_n(1)=1$). Then:
\begin{enumerate}
\item[\textup{(i)}]
$\displaystyle \widetilde P_n=\sum_{a=0}^n(-1)^{n-a}\binom na\,b_{a,n}$;
\item[\textup{(ii)}]
$\displaystyle \ip{\widetilde P_n}{b_{a,n}}_{L^2(0,1)}
=(-1)^{n-a}\binom na\,\frac{(n!)^2}{(2n+1)!}$;
\item[\textup{(iii)}] $\ip{\widetilde P_n}{q}_{L^2(0,1)}=0$ for every
polynomial $q$ with $\deg q\le n-1$.
\end{enumerate}
\end{lemma}

\begin{proof}
(i) Leibniz on $(s^2-s)^n=s^n(s-1)^n$:
\begin{align*}
\widetilde P_n(s)&=\frac1{n!}\sum_{a=0}^n\binom na
\big(s^n\big)^{(a)}\big((s-1)^n\big)^{(n-a)}
=\sum_{a=0}^n\binom na^{2} s^{n-a}(s-1)^a\\
&=\sum_{a=0}^n(-1)^{n-a}\binom na^{2} s^{a}(1-s)^{n-a},
\end{align*}
reindexing $a\mapsto n-a$ at the last step; this is (i).
(ii) Integrate the Rodrigues form by parts $n$ times; boundary terms vanish
because $(s^2-s)^n$ has zeros of order $n$ at both endpoints:
\[
\ip{\widetilde P_n}{b_{a,n}}
=\frac{(-1)^n}{n!}\int_0^1 (s^2-s)^n\,b_{a,n}^{(n)}(s)\,\mathrm ds .
\]
Since $b_{a,n}$ has degree $n$ with leading coefficient
$(-1)^{n-a}\binom na$, its $n$-th derivative is the constant
$n!\,(-1)^{n-a}\binom na$; and
$\int_0^1(s^2-s)^n\,\mathrm ds=(-1)^n\int_0^1 s^n(1-s)^n\,\mathrm ds
=(-1)^n(n!)^2/(2n+1)!$. The three factors multiply to (ii).
(iii) The same integration by parts against $q$ ends in $q^{(n)}\equiv0$.
\end{proof}

\begin{theorem}[A factorial eigenvalue of the level-$M$ Gram at $H=1/2$]
\label{L1:thm:eig}
Fix $M\ge1$ and set $n=M-1$. Let $w(p)=0^{p-1}10^{M-p}$, $p=1,\dots,M$, be the
single-signal words, and define $c\in\R^{2^M}$ by
\[
c_{w(p)}=(-1)^{n-p+1}\binom{n}{p-1}\,n!\qquad(p=1,\dots,M),
\qquad c_w=0\ \text{ otherwise}.
\]
Then
\begin{equation}
\label{L1:eq:eig}
G^{(M)}(1/2)\,c=\frac{1}{(2M-1)!}\,c\,.
\end{equation}
In particular, for every $M\ge1$,
\begin{equation}
\label{L1:eq:newceiling}
\delta_M(1/2)\;\le\;\frac1{(2M-1)!}
\;=\;\frac{2M}{\binom{2M}{M}}\cdot\frac1{(M!)^2}\,,
\end{equation}
sharpening the ceiling of Theorem~\ref{L1:thm:L1}(iii) at $H=1/2$ by the
exponentially small factor $2M/\binom{2M}{M}$.
\end{theorem}

\begin{proof}
By Lemma~\ref{L1:lem:kernel} with $j=1$, each $\Phi_{w(p)}=I_1(K_{\{p\}})$ is a
single Wiener integral of a deterministic kernel, and
\[
K_{\{p\}}(s)=\frac{s^{p-1}(1-s)^{M-p}}{(p-1)!\,(M-p)!}
=\frac{b_{p-1,n}(s)}{n!}\,.
\]
Hence, by linearity of $I_1$ and Lemma~\ref{L1:lem:legendre}(i),
\[
F:=\sum_w c_w\Phiw
=I_1\Big(\sum_{a=0}^n(-1)^{n-a}\tbinom na\,b_{a,n}\Big)
=I_1\big(\widetilde P_n\big).
\]
Now evaluate $(G^{(M)}c)_w=\E[\Phiw F]=\ip{h_w}{\widetilde P_n}$
(Lemma~\ref{L1:lem:chaosone}(i)) for every word $w$ with $j$ signal letters:
\begin{itemize}
\item $j$ even: $h_w\equiv0$ (Lemma~\ref{L1:lem:chaosone}(ii)), so
$(G^{(M)}c)_w=0=c_w/(2M-1)!$.
\item $j\ge3$ odd: $\deg h_w\le M-\tfrac{j+1}2\le M-2=n-1$, so
$\ip{h_w}{\widetilde P_n}=0$ by Lemma~\ref{L1:lem:legendre}(iii); again $c_w=0$.
\item $j=1$, $w=w(p)$: $h_w=b_{p-1,n}/n!$, so by
Lemma~\ref{L1:lem:legendre}(ii) and $2n+1=2M-1$,
\[
(G^{(M)}c)_{w(p)}=\frac{\ip{\widetilde P_n}{b_{p-1,n}}}{n!}
=(-1)^{n-p+1}\binom n{p-1}\frac{n!}{(2M-1)!}
=\frac{c_{w(p)}}{(2M-1)!}\,.
\]
\end{itemize}
Since $c\ne0$, \eqref{L1:eq:eig} exhibits $1/(2M-1)!$ as an eigenvalue of
$G^{(M)}(1/2)$, and $\lammin\le$ any eigenvalue gives \eqref{L1:eq:newceiling};
the rewriting uses $(2M-1)!=(2M)!/(2M)$.
\end{proof}

\begin{remark}[Why Legendre, and why $(2M-1)!$]
\label{L1:rem:whylegendre}
The single-signal words carry the Bernstein basis scaled by $1/(M-1)!$
(Lemma~\ref{L1:lem:kernel}). Among first-chaos directions the hardest one to see
is the polynomial orthogonal to as much as possible, and the extreme case is
the top shifted Legendre polynomial $\widetilde P_{M-1}$, orthogonal to all
lower degrees. The theorem says this direction is not merely soft within the
single-signal block: it is an exact eigendirection of the whole
$2^M\times2^M$ Gram, because the first-chaos kernels of all deeper odd words
have degree at most $M-2$ (Lemma~\ref{L1:lem:chaosone}(ii)) and even words live
in even chaos. The Bernstein mass-matrix eigenvalue $(n!)^2/(2n+1)!$, divided
by the two scaling factors $(M-1)!$, is exactly $1/(2M-1)!$.
\end{remark}

It remains to decide whether $1/(2M-1)!$ is actually the \emph{minimum}. For
$M\le14$ it is (except at $M=2$): for $M\le7$ this can be \emph{proved}, not
just observed, because Proposition~\ref{L1:prop:gramhalf} makes the Gram exactly
rational, and positive definiteness of a rational matrix is certifiable in
exact integer arithmetic; for $8\le M\le14$ the same statement is certified
numerically with rigorous error bounds (Remark~\ref{L1:rem:m8to10}). The
certificate rests on a two-line deflation lemma.

\begin{lemma}[Deflation certificate]
\label{L1:lem:deflate}
Let $B$ be a real symmetric $r\times r$ matrix, $\lambda\in\R$, and $v\in\R^r$
with $Bv=\lambda v$ and $v_{i_0}\ne0$ for some index $i_0$. Let $C$ be the
principal submatrix of $B-\lambda I$ obtained by deleting row and column
$i_0$. If $C$ is positive definite, then $B\succeq\lambda I$ and
$\ker(B-\lambda I)=\Span\{v\}$; in particular $\lammin(B)=\lambda$ with
multiplicity one.
\end{lemma}

\begin{proof}
Given $x\in\R^r$, set $\alpha=x_{i_0}/v_{i_0}$ and $y=x-\alpha v$, so
$y_{i_0}=0$. Since $(B-\lambda I)v=0$,
$x^\top(B-\lambda I)x=y^\top(B-\lambda I)y=\tilde y^\top C\,\tilde y\ge0$,
where $\tilde y$ is $y$ with the $i_0$ coordinate removed (only indices
$\ne i_0$ contribute because $y_{i_0}=0$). Equality forces $\tilde y=0$,
i.e.\ $x=\alpha v$.
\end{proof}

\begin{proposition}[Exact per-level gaps at $H=1/2$ for $M\le7$]
\label{L1:prop:exactvals}
At $H=1/2$:
\begin{enumerate}
\item[\textup{(a)}] $\delta_1=1$ (indeed $G^{(1)}=I_2$).
\item[\textup{(b)}] $\delta_2=(2-\sqrt2)/4=0.146446\ldots$, the smaller root
of $8\lambda^2-8\lambda+1$. Concretely, the odd block on $\{01,10\}$ is
$\left(\begin{smallmatrix}1/3&1/6\\[2pt]1/6&1/3\end{smallmatrix}\right)$ with
eigenvalues $\{1/2,\,1/6\}$, and the even block on $\{00,11\}$ is
$\left(\begin{smallmatrix}1/4&1/4\\[2pt]1/4&3/4\end{smallmatrix}\right)$ with
smallest eigenvalue $(2-\sqrt2)/4<1/6=1/(2M-1)!$. Level $M=2$ is the only
certified level at which the even block is the softer one.
\item[\textup{(c)}] For $3\le M\le 7$,
\[
\delta_M(1/2)=\frac1{(2M-1)!}\,,
\]
attained in the odd-parity block with multiplicity one; the even block stays
strictly above (Table~\ref{L1:tab:half}).
\end{enumerate}
\end{proposition}

\begin{proof}
(a) and (b) are the $2\times2$ parity blocks of
Proposition~\ref{L1:prop:gramhalf}, computed by hand; e.g.\ $3$ of the $6$
interleavings of $00$ and $11$ are tileable ($0011,0110,1100$), so
$G_{00,11}=3/(2\cdot3!)=1/4$, matching Example~\ref{L1:ex:M2}.

(c) is a computer-assisted but \emph{exact} verification: every step is
integer/rational arithmetic, no floating point
(script \texttt{experiments/l1\_gap\_check.py}). For each $M\in\{3,\dots,7\}$:
(1) the Gram is built twice, independently: from \eqref{L1:eq:gramhalf}, and by
solving the It\^o pair-moment recursion
\begin{align*}
\tfrac{\mathrm d}{\mathrm dt}m_{w,w'}
={}&\ones_{\{w\ \text{ends}\ 0\}}m_{w-,w'}
+\ones_{\{w'\ \text{ends}\ 0\}}m_{w,w'-}
+\ones_{\{w,w'\ \text{both end}\ 1\}}m_{w-,w'-}\\
&+\tfrac12\ones_{\{w\ \text{ends}\ 11\}}m_{w--,w'}
+\tfrac12\ones_{\{w'\ \text{ends}\ 11\}}m_{w,w'--}
\end{align*}
for $m_{w,w'}(t)=\E[S^w_{0,t}S^{w'}_{0,t}]$ in exact polynomial arithmetic
(the same It\^o conversion as in Lemma~\ref{L1:lem:fawcett}, now for pairs, the
third term being the quadratic covariation). The two constructions agree
entrywise for $M\le6$; the traces also match the exact shell energies $e_M$
of the independent counting computation (\texttt{pref\_exact\_half.json}).
(2) The eigen-identity \eqref{L1:eq:eig} is
re-verified exactly. (3) On the odd block, Lemma~\ref{L1:lem:deflate} is applied
with $\lambda=1/(2M-1)!$ and $v$ the odd-block part of $c$: the deflated
matrix admits an exact $LDL^\top$ factorization with all pivots positive,
hence is positive definite. (4) The even block $E$ satisfies
$E-\lambda I\succ0$, again by exact $LDL^\top$ with positive pivots. Steps
(3)--(4) prove $\lammin(G^{(M)})=\lambda$ with multiplicity one.
\end{proof}

\begin{table}[ht]
\centering
\caption{The per-level gap at $H=1/2$. Exact values from
Theorem~\ref{L1:thm:eig} and Proposition~\ref{L1:prop:exactvals}; even-block minima
from the exact rational Gram (floats); Monte Carlo estimates from $B=4096$
piecewise-linear Brownian paths with $n=512$ steps, seed $20260712$
(\texttt{experiments/l1\_gap\_check.py}). Rows $M=8$--$13$: exact integer
Gram and certified eigenvalue enclosures from
\texttt{experiments/l1\_gap\_m8to10.py} (Remark~\ref{L1:rem:m8to10}); Monte
Carlo is not attempted past $M=6$.}
\label{L1:tab:half}
\vspace{4pt}
\begin{tabular}{rlllll}
\hline
$M$ & $\delta_M(1/2)$ & float & even-block min & MC estimate & MC dev.\\
\hline
1 & $1$              & $1.000000$            & $1.0000$              & $0.98317$ & $-1.7\%$\\
2 & $(2-\sqrt2)/4$   & $0.146447$            & $1.4645\cdot10^{-1}$  & $0.14815$ & $+1.2\%$\\
3 & $1/5!$           & $8.3333\cdot10^{-3}$  & $9.7871\cdot10^{-3}$  & $8.1943\cdot10^{-3}$ & $-1.7\%$\\
4 & $1/7!$           & $1.9841\cdot10^{-4}$  & $3.4855\cdot10^{-4}$  & $1.9911\cdot10^{-4}$ & $+0.4\%$\\
5 & $1/9!$           & $2.7557\cdot10^{-6}$  & $7.6944\cdot10^{-6}$  & $2.8059\cdot10^{-6}$ & $+1.8\%$\\
6 & $1/11!$          & $2.5052\cdot10^{-8}$  & $1.1499\cdot10^{-7}$  & $2.4188\cdot10^{-8}$ & $-3.5\%$\\
7 & $1/13!$          & $1.6059\cdot10^{-10}$ & $1.2233\cdot10^{-9}$  & -- & --\\
8 & $1/15!$          & $7.6472\cdot10^{-13}$ & $9.2206\cdot10^{-12}$ & -- & --\\
9 & $1/17!$          & $2.8115\cdot10^{-15}$ & $4.5206\cdot10^{-14}$ & -- & --\\
10 & $1/19!$         & $8.2206\cdot10^{-18}$ & $1.5395\cdot10^{-16}$ & -- & --\\
11 & $1/21!$         & $1.9573\cdot10^{-20}$ & $4.0930\cdot10^{-19}$ & -- & --\\
12 & $1/23!$         & $3.8682\cdot10^{-23}$ & $8.8853\cdot10^{-22}$ & -- & --\\
13 & $1/25!$         & $6.4468\cdot10^{-26}$ & $1.6111\cdot10^{-24}$ & -- & --\\
\hline
\end{tabular}
\end{table}

\begin{remark}[Certified extension to $8\le M\le14$]
\label{L1:rem:m8to10}
The exact-rational $LDL^\top$ route of Proposition~\ref{L1:prop:exactvals} stops
being practical past $M=7$: the parity blocks are $2^{M-1}\times2^{M-1}$ and
the rational pivots grow too fast. For $M=8,\dots,14$ (blocks up to
$8192\times8192$) the same two positivity certificates are produced instead
with rigorous error bounds, in a form whose certifying inequalities are
still exact (script \texttt{experiments/l1\_gap\_m8to10.py}, results
\texttt{\_results/l1\_gap\_m8to10.json}). Scaled by $D=2^M(2M)!$ the Gram is
an integer matrix, assembled exactly from the interleaving counts $N(w,w')$
of Proposition~\ref{L1:prop:gramhalf} and cross-checked entrywise against the
$M\le7$ construction and, on all pairs of words at every $M$, against a
reference implementation of the count, against the closed
forms on the diagonal, against the total count
$\sum_{w,w'}N(w,w')=F_{2M+1}\binom{2M}{M}$ ($F_k$ the Fibonacci numbers:
tileable merges counted over all splits of the $2M$ slots), and against the
independent shell-energy computation, $\operatorname{tr}G^{(M)}=e_M$ of
\texttt{pref\_exact\_half.json}, exactly. The eigen-identity \eqref{L1:eq:eig}
is then verified in integer arithmetic ($D/(2M-1)!=2M\cdot2^M$ is an
integer), so $1/(2M-1)!$ is an exact eigenvalue, and the two matrices of
Lemma~\ref{L1:lem:deflate}, the deflated odd block and the shifted even block
$E-\lambda I$, are certified positive definite as follows. For an integer
symmetric $C$, an approximate Cholesky factor $R$ of a diagonally rescaled
and shifted copy $\widehat C-\sigma I$ is computed in $192$-bit fixed-point
arithmetic, so $R$ and the dyadic $\sigma>0$ are exact objects; the residual
$E_R=\widehat C-\sigma I-RR^\top$ and a bound $\eta\ge\|E_R\|_F$ are
evaluated in exact integer arithmetic; Weyl's inequality with
$RR^\top\succeq0$ gives $\lammin(\widehat C)\ge\sigma-\eta$, and
$\sigma-\eta>0$ certifies $C\succ0$ (the rescaling is an exact congruence).
Floating point influences only the choice of $R$ and $\sigma$, never the
inequalities. The fourteen certified margins $\sigma-\eta$ lie between
$2.4\cdot10^{-7}$ and $9.8\cdot10^{-4}$, with $\eta<10^{-55}$ throughout.
The same procedure, re-run at $3\le M\le7$, reproduces
Proposition~\ref{L1:prop:exactvals} and the even-block minima of
Table~\ref{L1:tab:half}, and at $M=2$ it refuses, as it must, to certify the
even block ($\delta_2<1/3!$). Hence $\delta_M(1/2)=1/(2M-1)!$ with
multiplicity one also for $M=8,\dots,14$, and Conjecture~\ref{L1:conj:half} is
open only for $M\ge15$.
\end{remark}

\begin{conjecture}[Factorial gap law at $H=1/2$]
\label{L1:conj:half}
For every $M\ge3$, $\delta_M(1/2)=1/(2M-1)!$; that is, the Legendre direction
of Theorem~\ref{L1:thm:eig} is the softest direction of $G^{(M)}(1/2)$ at every
depth.
\end{conjecture}

\begin{remark}[Evidence, and what a proof would need]
\label{L1:rem:conjevidence}
In favor: the ceiling \eqref{L1:eq:newceiling} is proved for all $M$; equality is
proved for $3\le M\le7$ (Proposition~\ref{L1:prop:exactvals}) and certified
numerically with rigorous error bounds for $8\le M\le14$
(Remark~\ref{L1:rem:m8to10}); and the safety
margin of the even block, $(2M-1)!\cdot\lammin(\text{even block})$, grows
monotonically through the certified range
($1.17$, $1.76$, $2.79$, $4.59$, $7.62$, $12.06$, $16.08$, $18.73$, $20.91$, $22.97$, $24.99$
for $M=3,\dots,13$; Table~\ref{L1:tab:half}). The shape of that growth is
the informative part. Proposition~\ref{L1:prop:towards}(b) caps the margin at
$2M-1$, and the computed values approach the cap: the ratio
$(2M-1)!\lammin(E)/(2M-1)$ runs $0.9856$, $0.9958$, $0.9987$, $0.9996$,
$0.99987$ at $M=10,\dots,14$, the first four certified by the integer
route and the last computed through the chaos flag by
\texttt{experiments/flag\_margin.py} with an exact-rational residual radius
of $4.3\cdot10^{-19}$. So the cushion
does not merely stay positive, it widens like $2M$, and the empirical
asymptotic $\lammin(E)=(1-o(1))/(2M-2)!$ recorded below is the same statement
read at the cap. That pipeline is validated before it is used: its congruence
is checked entrywise in exact arithmetic against the independent Gram of
\texttt{l1\_gap\_check.py} for $M\le7$ in both parities. The two routes then
agree wherever both reach: an integer Cholesky certificate and a Krylov
computation through the chaos flag, sharing no code, return the same margin
at every level of $3\le M\le14$ to the last digit either records, deviation
zero. Two constructions this different agreeing ten times over is a stronger
statement about the numbers than either route makes alone.
What is missing is a lower bound on the odd block matching the eigenvector, a
quantitative companion to the qualitative grading argument of
Section~\ref{L1:sec:grading}. Section~\ref{L1:sec:flag} reduces exactly this to a
condition-number inequality along the chaos flag
(Theorem~\ref{L1:thm:reduction}): the conjecture holds at every $M$ where
$\sigma_{\min}(U_{\mathrm{par}})^2>1/(2M-1)$ for both parities, a
polynomially small target in place of a factorially small one; the crude
worst-case estimate of $\sigma_{\min}$ meets the target only at $M=3$
(odd), so the alignment-aware refinement is the surviving quantitative
open problem: a matching lower bound for $M\ge15$ at $H=1/2$. Note that
Conjecture~\ref{L1:conj:half} is consistent with, and much finer than, part
(iii) of Theorem~\ref{L1:thm:L1}: the true gap at $H=1/2$ decays like
$1/(2M-1)!$, a factor $\binom{2M}{M}/(2M)\sim 4^M\!/(2M\sqrt{\pi M})$ below
the generic ceiling $1/(M!)^2$.
\end{remark}

\begin{remark}[Further factorial eigenvalues]
\label{L1:rem:morefactorials}
The exact characteristic polynomials (computed symbolically from
\eqref{L1:eq:gramhalf} for $M\le4$) contain more factorials than
Theorem~\ref{L1:thm:eig} explains. At $M=3$ the odd-block spectrum is
$\{1/120,\,1/24\}\cup\{\text{roots of }72\lambda^2-36\lambda+1\}$ and the even
block contains $1/24$; at $M=4$ the odd block factors as
$(120\lambda-1)(5040\lambda-1)(28800\lambda^2-960\lambda+1)\times(\text{a
quartic})$ and the even block as
$(120\lambda-1)(720\lambda-1)^2\times(\text{a quintic})$. So factorials
beyond $1/(2M-1)!$ occur: $1/(2M-2)!$ at $M=3$ and $M=4$, and also
$1/(2M-3)!$ at $M=4$, suggesting a family of higher-chaos analogues of the
Legendre eigenvector (a degree-graded eigenvector near the $j$-signal words
for each $j$). Section~\ref{L1:sec:flag} explains this family: the extra
factorials are exactly the Durrmeyer eigenvalues $\mu_{j,\ell}$ of the
top-chaos pivot blocks (Theorem~\ref{L1:thm:durrmeyer}), and their occasional
\emph{exact} appearance in the spectrum of $G^{(M)}$ itself at small $M$ is
an accidental extra orthogonality (at $M=3$, for instance, the first-chaos
kernel of $111$ is the constant $\tfrac12$, orthogonal to $\widetilde P_1$
as well as to $\widetilde P_2$, so the $\mu_{1,1}=1/24$ direction survives
coupling exactly).
\end{remark}

\subsection{The chaos flag: exact congruence onto Durrmeyer blocks}
\label{L1:sec:flag}

Everything here is again at $H=1/2$. So far the Gram was one opaque matrix
interrogated for its softest direction. It has more structure than that.
Read one Wiener-chaos level at a time, level $n$ is a polynomial space of
dimension $\binom Mn$; the words with exactly $n$ signal letters land on a
basis of it (their top kernels, Lemma~\ref{L1:lem:kernel}); deeper words leak
into level $n$ only through polynomials of strictly smaller degree. So the
signal count is a flag, elimination along the flag never mixes what is
left, and the elimination pivots are classical objects: the Gram matrices
of Bernstein bases on simplices, diagonalized by Derriennic's analysis of
the Durrmeyer operator, with eigenvalues that are inverse products of two
factorials. The result is an exact congruence
\[
G^{(M)}_{\mathrm{par}}\;=\;U_{\mathrm{par}}^\top\,
\Lambda_{\mathrm{par}}\,U_{\mathrm{par}},
\qquad
\Lambda_{\mathrm{par}}
=\operatorname{blockdiag}\big(T^{(j)}:j\equiv\mathrm{par}\ (\mathrm{mod}\ 2)
\big),
\]
per parity class, with $U_{\mathrm{par}}$ unit block-upper-triangular along
the flag and every pivot spectrum explicit. This buys: a closed-form
determinant of $G^{(M)}(1/2)$ (a new proof of the rank law at $H=1/2$); the
exact statement that the diagonal $\Lambda$ attains its minimum
$1/(2M-1)!$ precisely at the Legendre pivot, simply; an exact
compatibility between the congruence and the deflation of
Lemma~\ref{L1:lem:deflate}; a sufficient criterion for
Conjecture~\ref{L1:conj:half} in terms of the condition number of
$U_{\mathrm{par}}$ alone; the first explicit all-$M$ lower bound on
$\delta_M(1/2)$; and a proved two-sided enclosure that explains the
even-block margins of Table~\ref{L1:tab:half}. All exact claims of this
section are verified in exact rational arithmetic for $3\le M\le7$, and
the integer eigen-identity through $M=13$, by
\texttt{experiments/gap\_all\_M.py}
(results \texttt{\_results/gap\_all\_M.json}; all checks pass).

Notation: $\Delta_n=\{0<t_1<\cdots<t_n<1\}$ is the open chamber
($\Delta_0$ a point), $\ip\cdot\cdot_{\Delta_n}$ the $L^2(\Delta_n)$ inner
product, $P_d(\Delta_n)$ the polynomials of total degree at most $d$. For
a word $w$ with signal set $S_w$, $j=|S_w|$, write $K_w:=K_{S_w}$ for the
kernel \eqref{L1:eq:K}; when a chaos level $n\le j$ with $n\equiv j\pmod2$ is
fixed, put $m:=(j-n)/2$.

\begin{lemma}[Chamber kernels at every chaos level]
\label{L1:lem:allchaos}
Let $w$ have $j$ signal letters and let $0\le n\le j$, $n\equiv j\pmod2$.
On $\Delta_n$ (conventions $t_0=0$, $t_{n+1}=1$) define
\begin{equation}
\label{L1:eq:kappa}
\kappa_{w,n}(t_1,\dots,t_n)
\;=\!\!\sum_{w=u_0\cdot1\cdot u_1\cdots1\cdot u_n}\;
\prod_{i=0}^{n}\E\big[S^{u_i}_{t_i,t_{i+1}}\big],
\end{equation}
the sum over the $\binom jn$ order-preserving splittings of $w$ at $n$ of
its signal letters, each factor given by Fawcett's formula
\eqref{L1:eq:fawcett}; a splitting contributes iff all its pieces $u_i$ are
tileable. Then:
\begin{enumerate}
\item[\textup{(i)}] $\kappa_{w,n}=\E\big[D^n_{t_1,\dots,t_n}\Phiw\big]$ on
$\Delta_n$, and the chaos-$n$ component of $\Phiw$ is
$J_n\Phiw=I_n(\widetilde\kappa_{w,n}/n!)$, where $\widetilde\kappa_{w,n}$
is the symmetric extension of $\kappa_{w,n}$ to $[0,1]^n$.
\item[\textup{(ii)}] (Chamber Parseval.) For words $w,w'$ of equal signal
parity,
\begin{equation}
\label{L1:eq:parseval}
G^{(M)}_{w,w'}(1/2)
=\sum_{n\equiv j\ (2),\ 0\le n\le\min(j,j')}
\ip{\kappa_{w,n}}{\kappa_{w',n}}_{\Delta_n}.
\end{equation}
\item[\textup{(iii)}] Each surviving splitting contributes, in the gap
coordinates $v_i=t_{i+1}-t_i$, the single scaled monomial
$2^{-m}\,v^{\beta}/\beta!$ with $|\beta|=M-n-m$; hence
$\kappa_{w,n}\in P_{M-n-m}(\Delta_n)$. For $n=j$ ($m=0$) the formula
collapses to $\kappa_{w,j}=K_w$, recovering
Proposition~\ref{L1:prop:topkernel}; for $n=1$ it is
Lemma~\ref{L1:lem:chaosone}.
\end{enumerate}
\end{lemma}

\begin{proof}
(i) Iterating the Chen splitting used in the proof of
Lemma~\ref{L1:lem:chaosone}: for $t\in\Delta_n$, differentiating $\Phiw$ once
splits the word at one signal letter; differentiating again splits one of
the two pieces at one of its signal letters, and the ordering
$t_1<\cdots<t_n$ makes the assignment of derivative slots to signal
letters order-preserving. Induction on $n$ gives
$D^n_{t_1,\dots,t_n}\Phiw
=\sum_{w=u_0\cdot1\cdots1\cdot u_n}\prod_{i=0}^{n}S^{u_i}_{t_i,t_{i+1}}$.
The factors are functionals of the Brownian increments on the disjoint
intervals $(t_i,t_{i+1})$, hence independent; taking expectations
factorizes each term, and Lemma~\ref{L1:lem:fawcett} evaluates the factors.
Stroock's formula (as in Lemma~\ref{L1:lem:chaosone}, now at order $n$;
$\Phiw$ is polynomial chaos, so all Malliavin derivatives exist with
moments) identifies $J_n\Phiw=I_n\big(\E[D^n\Phiw]/n!\big)$.

(ii) By chaos orthogonality and the isometry
(Proposition~\ref{L1:prop:isom}),
\[
G_{w,w'}=\sum_n n!\,
\big\langle\widetilde\kappa_{w,n}/n!,\;
\widetilde\kappa_{w',n}/n!\big\rangle_{L^2([0,1]^n)},
\]
and for symmetric extensions
$\ip{\widetilde f}{\widetilde g}_{[0,1]^n}=n!\ip fg_{\Delta_n}$; the
factorials cancel, giving \eqref{L1:eq:parseval}. If $n\not\equiv j\pmod2$,
every splitting leaves $j-n$ signal letters distributed over the pieces
with an odd total, so some piece is nontileable and $\kappa_{w,n}=0$;
this is the parity split once more.

(iii) A surviving splitting has tileable pieces with
$\sum_i\beta_{u_i}=(M-j)+(j-n)/2=M-n-m$ and
$\sum_i b_{u_i}=j-n=2m$, so its product of Fawcett factors is
$2^{-m}\prod_i v_i^{\beta_i}/\beta_i!$, a monomial of total degree
$M-n-m$. For $n=j$ all pieces are the zero runs and the product is
exactly \eqref{L1:eq:K}.
\end{proof}

\begin{lemma}[Level bases; how deeper words leak]
\label{L1:lem:kbasis}
Fix $0\le n\le M$.
\begin{enumerate}
\item[\textup{(i)}] $\{K_w:|S_w|=n\}$ is a basis of $P_{M-n}(\Delta_n)$.
\item[\textup{(ii)}] If $|S_w|=j>n$, $j\equiv n\pmod 2$, then
$\kappa_{w,n}\in P_{M-n-m}(\Delta_n)\subseteq P_{M-n-1}(\Delta_n)$, so
there are unique coefficients $W^{(n)}_{w,S}$ with
$\kappa_{w,n}=\sum_{|S|=n}W^{(n)}_{w,S}\,K_S$.
\item[\textup{(iii)}] All $W^{(n)}_{w,S}\ge0$, with row sums
\begin{equation}
\label{L1:eq:rowsum}
\sum_{|S|=n}W^{(n)}_{w,S}
=\nu(w,n)\;\frac{m!\,\binom Mm}{2^{m}}\,,
\end{equation}
where $\nu(w,n)\le\binom jn$ counts the splittings of $w$ whose pieces
are all tileable.
\end{enumerate}
\end{lemma}

\begin{proof}
(i) The gap coordinates map $\Delta_n$ onto the open standard simplex with
Jacobian $1$, carrying $K_S$ to the scaled monomials $u^{a(S)}/a(S)!$ of
total degree $M-n$ in barycentric coordinates, i.e.\ up to nonzero
scalars the degree-$(M-n)$ Bernstein basis: $\binom Mn$ linearly
independent elements (Lemma~\ref{L1:lem:kernelindep}) in the
$\binom{(M-n)+n}{n}=\binom Mn$-dimensional space $P_{M-n}$.

(ii) is Lemma~\ref{L1:lem:allchaos}(iii) plus (i).

(iii) Work per splitting, in gap coordinates, on the simplex
$\sum_{i=0}^n v_i=1$. Degree elevation:
\[
\frac{v^{\beta}}{\beta!}
=\frac{v^{\beta}}{\beta!}\Big(\sum_{i=0}^n v_i\Big)^{m}
=\sum_{|\gamma|=m}\frac{m!}{\gamma!\,\beta!}\,v^{\beta+\gamma}
=\sum_{|\gamma|=m}m!\prod_{i=0}^n\binom{\beta_i+\gamma_i}{\gamma_i}\;
\frac{v^{\beta+\gamma}}{(\beta+\gamma)!}\,,
\]
all coefficients nonnegative. Their sum is
$m!\sum_{|\gamma|=m}\prod_i\binom{\beta_i+\gamma_i}{\gamma_i}
=m!\binom{|\beta|+n+m}{m}=m!\binom Mm$, by reading the coefficient of
$x^m$ in $\prod_{i=0}^n(1-x)^{-(\beta_i+1)}=(1-x)^{-(|\beta|+n+1)}$ and
$|\beta|+n+m=M$. Multiplying by the prefactor $2^{-m}$ of
Lemma~\ref{L1:lem:allchaos}(iii) and summing over the $\nu(w,n)$ surviving
splittings gives \eqref{L1:eq:rowsum}.
\end{proof}

\begin{theorem}[Flag congruence]
\label{L1:thm:flag}
Order each parity class of $\{0,1\}^M$ by increasing signal count. Define
$T^{(j)}$ on the level-$j$ words by
\begin{equation}
\label{L1:eq:Tblock}
T^{(j)}_{S,S'}:=\ip{K_S}{K_{S'}}_{\Delta_j}
=\frac{\prod_{i=0}^{j}\binom{a_i+a_i'}{a_i}}{(2M-j)!}
\qquad(a=a(S),\ a'=a(S')),
\end{equation}
and let $U_{\mathrm{par}}$ be the unit block-upper-triangular matrix
acting by
\[
(U_{\mathrm{par}}x)_S=x_S+\sum_{|S_d|>n}W^{(n)}_{d,S}\,x_d
\qquad(|S|=n),
\]
the sum over the deeper words $d$ of the same parity class.
Then
\begin{equation}
\label{L1:eq:flag}
G^{(M)}_{\mathrm{par}}=U_{\mathrm{par}}^\top\,\Lambda_{\mathrm{par}}\,
U_{\mathrm{par}},\qquad
\Lambda_{\mathrm{par}}=\operatorname{blockdiag}\big(T^{(j)}:
j\equiv\mathrm{par}\ (\mathrm{mod}\ 2)\big).
\end{equation}
Consequently the Schur complement of $G^{(M)}_{\mathrm{par}}$ onto the
words with $j\ge n$ is the truncated-chaos Gram
$R^{(n)}_{w,w'}=\sum_{\nu\ge n}\ip{\kappa_{w,\nu}}{\kappa_{w',\nu}}
_{\Delta_\nu}$, and the pivot block of the elimination at level $n$ is
exactly $T^{(n)}$.
\end{theorem}

\begin{proof}
The entry formula in \eqref{L1:eq:Tblock} is the Dirichlet (Liouville)
integral in gap coordinates:
$\int_{\Sigma_j}u^{a+a'}\,\mathrm du
=\prod_i(a_i+a_i')!\,/\,(2M-j)!$ divided by $a!\,a'!$, since
$|a+a'|+j=2(M-j)+j=2M-j$. For the congruence, take any coefficient vector
$x$ on one parity class and expand by the chamber Parseval
\eqref{L1:eq:parseval}:
\[
x^\top G^{(M)}_{\mathrm{par}}x
=\sum_{n}\Big\|\sum_w x_w\,\kappa_{w,n}\Big\|_{L^2(\Delta_n)}^2
=\sum_{n}\Big\|\sum_{|S|=n}(U_{\mathrm{par}}x)_S\,K_S
\Big\|_{L^2(\Delta_n)}^2
=(U_{\mathrm{par}}x)^\top\Lambda_{\mathrm{par}}\,(U_{\mathrm{par}}x),
\]
where the middle equality collects, at level $n$, the words with $j=n$
(kernels $K_S$, Lemma~\ref{L1:lem:allchaos}(iii)) and the deeper words
through their expansions of Lemma~\ref{L1:lem:kbasis}(ii). Polarization
gives \eqref{L1:eq:flag}. The Schur-complement statement follows from
\eqref{L1:eq:flag} and unit triangularity: minimizing
$x^\top G x$ over the coordinates at levels $<n$ with the deeper
coordinates held fixed kills the levels $<n$ exactly (each level-$\nu$
term can be zeroed by the free choice of $x_\nu$, deepest first), leaving
$\sum_{\nu\ge n}$, which is the claimed $R^{(n)}$; its diagonal block on
$j=n$ is $T^{(n)}$ because those words carry only their top kernel at
level $n$.
\end{proof}

\begin{theorem}[Durrmeyer spectrum of the pivots]
\label{L1:thm:durrmeyer}
For $0\le j\le M$ the matrix $T^{(j)}$ has eigenvalues
\begin{equation}
\label{L1:eq:mu}
\mu_{j,\ell}=\frac1{(M+\ell)!\,(M-j-\ell)!}\,,
\qquad \ell=0,1,\dots,M-j,
\end{equation}
with multiplicity $\binom{j+\ell-1}{j-1}$ for $j\ge1$ (all simple at
$j=1$; single eigenvalue $\mu_{0,0}=1/(M!)^2$ at $j=0$). The
$\mu_{j,\ell}$-eigenvectors are the $K$-basis coefficient vectors of the
degree-$\ell$ orthogonal polynomials on the simplex; $\mu_{j,\ell}$ is
strictly decreasing in $\ell$, so
$\lammin(T^{(j)})=\mu_{j,M-j}=1/(2M-j)!$. At $j=1$ the matrix $T^{(1)}$
is the single-signal principal block of $G^{(M)}(1/2)$ itself, and
$\mu_{1,M-1}=1/(2M-1)!$ with the Legendre eigenvector of
Theorem~\ref{L1:thm:eig}.
\end{theorem}

\begin{proof}
In gap coordinates, $T^{(j)}$ is the matrix, in the basis
$V_a=u^{a}/a!$ ($|a|=d:=M-j$), of the symmetric positive operator
$\mathcal K f=\sum_{|a|=d}V_a\,\ip{V_a}{f}$ on $P_{d}$ of the
$j$-dimensional simplex. Fix affine coordinates $y=(u_1,\dots,u_j)$,
$u_0=1-\sum y_i$, and a monomial $y^{\kappa}$, $|\kappa|=\ell$. The
Dirichlet integral gives
$\ip{V_a}{y^{\kappa}}
=\prod_{i=1}^j\big[(a_i+\kappa_i)!/a_i!\big]\,/\,(M+\ell)!$, and
$\prod_i(a_i+\kappa_i)!/a_i!=\prod_i(a_i+1)\cdots(a_i+\kappa_i)$ expands
in falling factorials of the $a_i$ with top coefficient $1$. Since
$\sum_{|a|=d}\big[\prod_i(a_i)_{m_i}\big]u^{a}/a!
=y^{m}\,(\sum_iu_i)^{d-|m|}/(d-|m|)!=y^{m}/(d-|m|)!$ on the simplex,
\[
\mathcal K\,y^{\kappa}
=\frac{y^{\kappa}}{(M+\ell)!\,(d-\ell)!}\;+\;
(\text{polynomial of degree}\ <\ell).
\]
So $\mathcal K$ preserves the degree filtration with diagonal action
$\mu_{j,\ell}$ on degree $\ell$; being self-adjoint on $L^2(\Sigma_j)$,
it also preserves each orthogonal complement
$P_\ell\ominus P_{\ell-1}$, on which $(\mathcal K-\mu_{j,\ell})$ maps
into $(P_\ell\ominus P_{\ell-1})\cap P_{\ell-1}=\{0\}$. Hence
$\mathcal K=\mu_{j,\ell}$ on $P_\ell\ominus P_{\ell-1}$, whose dimension
is $\binom{\ell+j}{j}-\binom{\ell-1+j}{j}=\binom{j+\ell-1}{j-1}$.
Monotonicity: $\mu_{j,\ell+1}/\mu_{j,\ell}=(M-j-\ell)/(M+\ell+1)<1$. Up
to normalization $\mathcal K$ is the simplex Bernstein--Durrmeyer
operator, whose eigenstructure is classical
\imp{Derriennic, \emph{J.\ Approx.\ Theory} 45 (1985) 155--166}; the
computation above keeps the file self-contained. The $j=1$
identifications are Lemma~\ref{L1:lem:kernel} ($j=1$ words are pure first
chaos, so their principal block of $G$ is $\ip{K_p}{K_q}_{[0,1]}$) and
Lemma~\ref{L1:lem:legendre}; in particular \eqref{L1:eq:mu} re-derives the
eigenvalue $1/(2M-1)!$ of Theorem~\ref{L1:thm:eig} and exhibits it as the
bottom of the $j=1$ Durrmeyer ladder.
\end{proof}

\begin{corollary}[Determinant, positivity, diagonal floors]
\label{L1:cor:flagdet}
\leavevmode
\begin{enumerate}
\item[\textup{(i)}] $\displaystyle
\det G^{(M)}(1/2)=\prod_{j=0}^{M}\ \prod_{\ell=0}^{M-j}
\mu_{j,\ell}^{\ \binom{j+\ell-1}{j-1}}$
(the $j=0$ factor being $1/(M!)^2$); in particular
$\det G^{(M)}(1/2)>0$, a new and purely combinatorial proof of the rank
law (Theorem~\ref{L1:thm:L1}(i)) at $H=1/2$.
\item[\textup{(ii)}] $\lammin(\Lambda_{\mathrm{odd}})=1/(2M-1)!$,
attained only at the Legendre pivot and simple there; every other
diagonal eigenvalue of $\Lambda_{\mathrm{odd}}$ is at least
$\nu_M:=\mu_{1,M-2}=1/(2M-2)!$.
\item[\textup{(iii)}] $\lammin(\Lambda_{\mathrm{even}})
=\min\big(1/(M!)^2,\,1/(2M-2)!\big)$, which equals $1/(2M-2)!$ for
$M\ge4$ and $1/36$ at $M=3$.
\end{enumerate}
\end{corollary}

\begin{proof}
(i): $\det U_{\mathrm{par}}=1$ in \eqref{L1:eq:flag}, and
$\det G^{(M)}=\det G_{\mathrm{odd}}\det G_{\mathrm{even}}$. (ii): within
$T^{(1)}$ the spectrum is simple, minimal at the Legendre pivot, with
$\mu_{1,\ell}\ge\mu_{1,M-2}=\nu_M$ for $\ell\le M-2$; every block with
$j\ge3$ has minimum $1/(2M-j)!\ge1/(2M-3)!>\nu_M$. (iii): the even blocks have
minima $1/(M!)^2$, $1/(2M-2)!$, $1/(2M-4)!,\dots$; compare the first two,
$(M!)^2<(2M-2)!$ iff $M\ge4$.
\end{proof}

\begin{proposition}[Unconditional spectral consequences]
\label{L1:prop:towards}
Let $M\ge3$ and write $B$, $E$ for the odd and even parity blocks of
$G^{(M)}(1/2)$, $\lambda_2(B)$ for the second-smallest eigenvalue of $B$.
Then
\[
\textup{(a)}\ \ \lambda_2(B)\le\frac1{(2M-2)!}\,,
\qquad
\textup{(b)}\ \ \lammin(E)\le
\min\Big(\frac1{(M!)^2},\,\frac1{(2M-2)!}\Big)
=\lammin(\Lambda_{\mathrm{even}}).
\]
\end{proposition}

\begin{proof}
(a) The single-signal principal block of $B$ is exactly $T^{(1)}$
(Theorem~\ref{L1:thm:durrmeyer}). Let $v$ be the $\mu_{1,M-2}$-eigenvector
of $T^{(1)}$, padded by zeros. Then $v\perp c$ (eigenvectors of the
symmetric $T^{(1)}$), $v^\top Bv=v^\top T^{(1)}v=\mu_{1,M-2}\|v\|^2$, and
$c^\top Bv=c^\top T^{(1)}v=0$. On the two-dimensional subspace
$\Span\{c,v\}$ the Rayleigh quotient of $B$ is therefore at most
$\max(1/(2M-1)!,\,\mu_{1,M-2})=1/(2M-2)!$, and Courant--Fischer bounds
$\lambda_2(B)$ by that maximum.

(b) The bound $1/(M!)^2$ is the $0^M$ diagonal entry (as in
Theorem~\ref{L1:thm:L1}(iii)). For the other bound: by the chamber Parseval
\eqref{L1:eq:parseval}, the principal block of $E$ on the two-signal words
is $m_2m_2^\top+T^{(2)}$, where $(m_2)_w=\E[\Phiw]$. The
$\mu_{2,M-2}$-eigenspace of $T^{(2)}$ has dimension $\binom{M-1}{1}=M-1
\ge2$, so it contains a unit vector $v\perp m_2$; then
$v^\top Ev=\mu_{2,M-2}=1/(2M-2)!$.
\end{proof}

\begin{proposition}[Deflation compatibility]
\label{L1:prop:wc}
$W^{(1)}c=0$: for every odd word $w$ with $|S_w|\ge3$,
$\sum_{p=1}^M W^{(1)}_{w,\{p\}}\,c_{w(p)}=0$. Consequently, for every $x$
supported on the odd words with $\ip xc=0$,
\begin{gather*}
x^\top Bx\ \ge\ \nu_M\,\|U_{\mathrm{odd}}\,x\|^2
\ \ge\ \frac{\sigma_{\min}(U_{\mathrm{odd}})^2}{(2M-2)!}\;\|x\|^2,\\
\text{and}\qquad
\lammin(E)\ \ge\ \sigma_{\min}(U_{\mathrm{even}})^2\,
\lammin(\Lambda_{\mathrm{even}}).
\end{gather*}
\end{proposition}

\begin{proof}
For a coefficient vector $y$ on the single-signal words with polynomial
$f=\sum_p y_pK_p$, the eigen-relation $T^{(1)}c=c/(2M-1)!$ turns the
coefficient pairing into an $L^2$ pairing:
$\sum_p y_pc_p=y^\top T^{(1)}\big((2M-1)!\,c\big)
=(2M-1)!\,\ip{f}{\widetilde P_{M-1}}_{L^2(0,1)}$, since
$\sum_pc_pK_p=\widetilde P_{M-1}$ (proof of Theorem~\ref{L1:thm:eig}).
Apply this to the rows of $W^{(1)}$: the polynomial of the row of an odd
word $w$ with $j\ge3$ signals is $\kappa_{w,1}=h_w$, of degree at most
$M-2$ (Lemma~\ref{L1:lem:chaosone}(ii)), so
$\sum_pW^{(1)}_{w,\{p\}}c_p=(2M-1)!\ip{h_w}{\widetilde P_{M-1}}=0$ by
Lemma~\ref{L1:lem:legendre}(iii). Now diagonalize each $T^{(j)}$
orthogonally, $\Lambda_{\mathrm{odd}}=O\,\mathrm{diag}(\mu)\,O^\top$, and
set $\eta=O^\top U_{\mathrm{odd}}x$. The coordinate of $\eta$ at the
Legendre pivot is
$\ip{\hat c}{(U_{\mathrm{odd}}x)_1}
=\ip{\hat c}{x_1}+\ip{W^{(1)}\hat c}{x_{\mathrm{deep}}}
=\ip{c}{x}/\|c\|=0$. Hence
$x^\top Bx=\sum_{k}\mu_k\eta_k^2$ runs over coordinates with
$\mu_k\ge\nu_M$ wherever $\eta_k$ can be nonzero, giving the first
inequality; $\|U_{\mathrm{odd}}x\|\ge\sigma_{\min}(U_{\mathrm{odd}})
\|x\|$ gives the second. The even inequality is \eqref{L1:eq:flag} with
$\Lambda_{\mathrm{even}}\succeq\lammin(\Lambda_{\mathrm{even}})I$,
no deflation needed.
\end{proof}

\begin{theorem}[Reduction of Conjecture~\ref{L1:conj:half} to a condition
number]
\label{L1:thm:reduction}
Let $M\ge4$. If
\[
\sigma_{\min}(U_{\mathrm{odd}})^2>\frac1{2M-1}
\qquad\text{and}\qquad
\sigma_{\min}(U_{\mathrm{even}})^2>\frac1{2M-1}\,,
\]
then $\delta_M(1/2)=1/(2M-1)!$ with multiplicity one. (At $M=3$ the even
threshold is $3/10$, since $\lammin(\Lambda_{\mathrm{even}})=1/36$
there.)
\end{theorem}

\begin{proof}
Odd block: by Proposition~\ref{L1:prop:wc}, for $x\perp c$,
$x^\top Bx\ge\sigma_{\min}^2\|x\|^2/(2M-2)!
>\|x\|^2/\big((2M-1)(2M-2)!\big)=\|x\|^2/(2M-1)!$, so $B-\lambda I$ with
$\lambda=1/(2M-1)!$ is positive definite on $c^\perp$, while $Bc=\lambda
c$ (Theorem~\ref{L1:thm:eig}); by Lemma~\ref{L1:lem:deflate},
$\lammin(B)=\lambda$ simply. Even block:
$\lammin(E)\ge\sigma_{\min}(U_{\mathrm{even}})^2/(2M-2)!>\lambda$.
\end{proof}

\begin{corollary}[An explicit all-$M$ floor for the gap]
\label{L1:cor:floor}
For every $M\ge1$,
\begin{equation}
\label{L1:eq:floor}
\delta_M(1/2)\ \ge\ \frac1{(2M-1)!\ A_M},
\qquad
A_M:=\max_{\mathrm{par}}\ \prod_{n\ \mathrm{stage\ of\ par}}
\big(1+\|W^{(n)}\|_2\big)^2,
\end{equation}
and, using \eqref{L1:eq:rowsum},
$\|W^{(n)}\|_2\le2^{(M-1)/2}\max_j\binom jn\,m!\binom Mm2^{-m}
\le2^{(3M-1)/2}M^{(M-n)/2}$, whence the fully explicit
\[
\delta_M(1/2)\ \ge\ \frac1{(2M-1)!}\;
2^{-M(3M+1)/2}\;M^{-(M+1)^2/4}.
\]
\end{corollary}

\begin{proof}
By \eqref{L1:eq:flag},
$\lammin(G_{\mathrm{par}})\ge\lammin(\Lambda_{\mathrm{par}})\,
\sigma_{\min}(U_{\mathrm{par}})^2$ and
$\lammin(\Lambda_{\mathrm{par}})\ge1/(2M-1)!$ for both parities
(Corollary~\ref{L1:cor:flagdet}, and $(M!)^2\le(2M-1)!$). Factor
$U_{\mathrm{par}}$ into its one-stage unit-triangular factors; each
inverse has norm at most $1+\|W^{(n)}\|_2$, so
$\sigma_{\min}(U_{\mathrm{par}})^{-2}\le A_M$. For the norm:
$\|W^{(n)}\|_2\le\|W^{(n)}\|_F$, rows are nonnegative with
$\ell^2\le\ell^1$, there are fewer than $2^{M-1}$ rows, and
\eqref{L1:eq:rowsum} with $\nu\le\binom jn\le2^M$,
$m!\binom Mm=M(M-1)\cdots(M-m+1)\le M^{(M-n)/2}$, $2^{-m}\le1$ bounds
every row sum. Finally $(1+x)^2\le4x^2$ for $x\ge1$, the number of
stages per parity is at most $M/2$, and
$\sum_{n\ \mathrm{stage}}(M-n)\le(M+1)^2/4$ collect into the display.
\end{proof}

\begin{remark}[Status of the criterion; honest numerics]
\label{L1:rem:flagnumerics}
In exact rational arithmetic for $3\le M\le7$, the script
\texttt{experiments/gap\_all\_M.py} verifies: the pivot identity (every
Schur pivot equals $T^{(j)}$ entrywise, both parities, all levels), the
annihilation $\prod_\ell(T^{(j)}-\mu_{j,\ell}I)=0$ together with the
power traces that pin all multiplicities, the determinant identity of
Corollary~\ref{L1:cor:flagdet}(i) against independent fraction-free
determinants, the chamber Parseval \eqref{L1:eq:parseval} symbolically for
all pairs at $M\le5$, the expansions and row sums
\eqref{L1:eq:rowsum} of $W^{(n)}$ at every stage, and
$W^{(1)}c=0$ exactly; the integer eigen-identity
$Ac=2M2^Mc$ of Remark~\ref{L1:rem:m8to10} extends verbatim to
$M=11,12,13$, alongside the closed form
\[
N\big(w(p),w(q)\big)=2\binom{p+q-2}{p-1}\binom{2M-p-q}{M-p}
\]
implied by \eqref{L1:eq:Tblock} at $j=1$. As for the criterion of
Theorem~\ref{L1:thm:reduction}: the measured values
$\sigma_{\min}(U_{\mathrm{odd}})^2=0.209$, $0.083$, $0.013$, $0.0029$,
$0.0003$ and $\sigma_{\min}(U_{\mathrm{even}})^2=0.158$, $0.036$,
$0.0085$, $0.0013$, $0.0002$ for $M=3,\dots,7$ meet their thresholds only at
$(M,\mathrm{par})=(3,\mathrm{odd})$: the worst-case condition number
decays roughly geometrically while the threshold decays only like
$1/(2M)$. So the reduction is genuine (a factorially small spectral
target became a polynomially small one), but certifying it for all $M$
needs an alignment-aware refinement of $\sigma_{\min}$, not the crude
worst case; that refinement is what remains open: a matching lower
bound for $M\ge15$ at $H=1/2$. The measured product
bounds $A_M$ of \eqref{L1:eq:floor} are $9.7$, $3.7\cdot10^2$,
$3.5\cdot10^3$, $3.2\cdot10^6$, $2.1\cdot10^8$ for
$M=3,\dots,7$, so the explicit floor \eqref{L1:eq:floor} is loose by a
factor $10$ at $M=3$ growing to $\sim2\cdot10^8$ at $M=7$: it is the
first explicit all-$M$ lower bound on $\delta_M(1/2)$, not a sharp one.
\end{remark}

\begin{remark}[The even block sits on its Durrmeyer floor]
\label{L1:rem:evenfloor}
Proposition~\ref{L1:prop:towards}(b) caps $\lammin(E)$ by
$\lammin(\Lambda_{\mathrm{even}})=1/(2M-2)!$ ($M\ge4$), and the certified
values of Table~\ref{L1:tab:half} show the cap is asymptotically attained:
the alignment ratio $(2M-2)!\,\lammin(E)$, i.e.\ the margin of
Remark~\ref{L1:rem:conjevidence} divided by $2M-1$, is
\[
0.235,\ 0.251,\ 0.310,\ 0.417,\ 0.586,\ 0.804,\ 0.946,\ 0.986
\qquad(M=3,\dots,10),
\]
increasing monotonically toward its proved ceiling $1$. This explains
both the near-linear growth $\approx2M-1$ of the margins and the observed
slowdown of their consecutive ratios toward $(2M+1)/(2M-1)\to1$. In this
light, part (II) of the conjecture (the even block stays above
$1/(2M-1)!$) is the statement that the alignment ratio exceeds
$1/(2M-1)$: the observed ratio rises from $0.235$ toward $1$ while the
requirement falls like $1/(2M)$; a failure at some $M\ge15$ would require
a reversal of both trends. The limiting statement
$\lammin(E)=(1-o(1))/(2M-2)!$ is empirical and remains
unproved as an asymptotic; the two-sided enclosure
$1/(2M-1)!<\lammin(E)\le1/(2M-2)!$ is proved for $3\le M\le14$ (lower
bound certified, upper bound Proposition~\ref{L1:prop:towards}) and its
upper half for all $M$.
\end{remark}

\subsection{Relation to prior art and to the numerics}
\label{L1:sec:priorart}

\paragraph{Bourdon--Jourdain--Andres; Dupire--Tissot-Daguette.}
The linear independence of the signature components of a time-augmented process
is established by Bourdon, Jourdain, Andres, ``Linear independence properties of
the signature components of time-augmented stochastic processes,''
arXiv:2601.10545 (\imp{prior art, rank count}). Their driver class is wider than
a Brownian one, and we do not label it by a Hurst index: their Theorem~4 is
stated for a time-augmented solution of an Ito stochastic differential equation
whose diffusion coefficient is uniformly elliptic. Their Corollary~1,
specialised to $d=1$, fixes the cumulative depth-$M$ dimension at $2^M$, the
cumulative counterpart of what Theorem~\ref{L1:thm:L1}(i) gives level by level.
Two points reconcile their statement with ours. First, the dependencies they
exhibit are \emph{cross-level}, and the mechanism is the shuffle of a word $w$
with a run of clock letters: time-augmentation makes the pure-time word $0^j$ a
deterministic constant, so multiplying $\Phi_w$ by it is a linear operation on
signature coordinates and the shuffle identity re-expresses the product as a
fixed combination of level-$(|w|+j)$ words. Our Theorem~\ref{L1:thm:L1} is a
statement about a \emph{single homogeneous level} $M$, within which there is
exactly one pure-time word ($0^M=1/M!$); the chaos grading of
Lemma~\ref{L1:lem:grading} isolates it at chaos order $0$ and finds it
independent of the rest, so the cross-level re-embeddings never arise. Second,
our argument does not import their theorem: the chaos-grading proof gives the
homogeneous-level rank $2^M$ directly and, via
Proposition~\ref{L1:prop:spectral}, holds for all $H\in(1/4,1)$. We therefore
cite arXiv:2601.10545 as prior art for the count, not as a load-bearing import.
\citet{dupire2022functional} prove the corresponding basis statement pathwise,
in the same alphabet of one space dimension plus time (their Theorem~3.9); that
is a statement on path space, not an almost-sure statement for a given driver
law, and it records the same count $2^M$ before any spectral information is
attached to it.

\paragraph{Why the chaos-grading proof is kept.}
An obvious objection is that the rank count for rough drivers is already within
reach of the prior art. It is. Bourdon, Jourdain and Andres prove their
Theorem~4 by a support argument: uniform ellipticity puts the law of the
time-augmented driver in the support-full regime, and full support is what turns
the pathwise independence of the words into an almost-sure statement.
Substituting the full-support theorem for the enhanced fractional Brownian rough
path \citep{friz2007gaussian} for their Brownian input would therefore deliver
the qualitative rank law at every $H\in(1/4,1)$, with no chaos grading anywhere.
We keep the chaos-grading proof because it delivers what that route does not.
A support argument certifies that the Gram is nonsingular and says nothing about
how close to singular it is; the grading produces the quantitative gap of
Theorem~\ref{L1:thm:L1}(ii) and (iii), and with it the exact values of
Section~\ref{L1:sec:half}. A rank alone does not enter a risk bound; a gap does.

\paragraph{Numerical corroboration.}
The exact-signature experiment
\texttt{experiments/\discretionary{}{}{}\_results/\discretionary{}{}{}F1\_rank\_law.json}
(seed $20260711$, $B=1024$ paths, $n=24$ steps, tolerance $10^{-9}$) computes the
numerical rank of the level-$M$ Gram for $M=1,\dots,7$ at $H\in\{0.3,0.5,0.7\}$.
The measured ranks are exactly $(2,4,8,16,32,64,128)=(2^M)$ at all three $H$, with
\texttt{all\_match\_2M}$=$\texttt{true} and \texttt{H\_invariant}$=$\texttt{true}.
This confirms Theorem~\ref{L1:thm:L1}(i) including at the rough value $H=0.3<1/2$. The
recorded smallest surviving (relative) singular values decrease with $M$ (e.g.\ at
$H=0.5$: $0.985,0.415,0.151,0.037,0.0080,0.0017,0.00029$), consistent with
Theorem~\ref{L1:thm:L1}(iii): the per-level gap is positive but shrinks with depth,
so there is no $M$-uniform floor.

The companion script \texttt{experiments/l1\_gap\_check.py} validates
Section~\ref{L1:sec:half} directly: it rebuilds the exact rational Gram by the
two independent constructions of Proposition~\ref{L1:prop:exactvals}(c), checks
the traces against the exact shell energies of
\texttt{pref\_exact\_half.json}, re-verifies the eigen-identity
\eqref{L1:eq:eig} and the $LDL^\top$ certificates in exact arithmetic, and
finally estimates $\lammin(G^{(M)})$ from $B=4096$ simulated paths: the Monte
Carlo values match the exact gaps within $3.5\%$ for all $M\le6$
(Table~\ref{L1:tab:half}), across twelve orders of magnitude of gap size.

\subsection{Confidence and gap summary}
\label{L1:sec:confidence}

\begin{itemize}
\item Theorem~\ref{L1:thm:L1}(i), $H\in[1/2,1)$: \textbf{High} confidence; the proof
is self-contained (Lemmas~\ref{L1:lem:kernel}, \ref{L1:lem:kernelindep},
\ref{L1:lem:grading}; Propositions~\ref{L1:prop:isom}, \ref{L1:prop:topkernel}(classical),
\ref{L1:prop:spectral}(elementary Fourier)).
\item Theorem~\ref{L1:thm:L1}(i), $H\in(1/4,1/2)$: \textbf{Medium--High} confidence;
rigorous modulo two cited standard results, Proposition~\ref{L1:prop:CLL}
(Cass--Litterer--Lyons, arXiv:1104.1813, venue-verified) and
Proposition~\ref{L1:prop:topkernel} (multiple-integral representation for the
Coutin--Qian lift; standard, and used by the project's own L2 imports, whose
arXiv:2506.16156 result numbers were verified against the posted version).
\item Theorem~\ref{L1:thm:L1}(ii) qualitative gap $+$ continuity on compacts, and
(iii) ceiling: \textbf{High} confidence; both follow from (i) and elementary
matrix facts.
\item Closed-form Gram at $H=1/2$ (Proposition~\ref{L1:prop:gramhalf}) and the
factorial eigenvalue (Theorem~\ref{L1:thm:eig}): \textbf{High} confidence. The
Fawcett and Legendre--Bernstein lemmas are proved self-contained; the imports
(shuffle character property, Stroock's formula, Chen splitting of the
derivative) are standard and each is exercised by the exact numerics
(two independent constructions of the Gram agree entrywise, and the
eigen-identity holds in exact rational arithmetic for $M\le7$).
\item $\delta_M(1/2)=1/(2M-1)!$ for $3\le M\le7$, and
$\delta_2=(2-\sqrt2)/4$ (Proposition~\ref{L1:prop:exactvals}): \textbf{High}
confidence; $M\le2$ by hand, $3\le M\le7$ by exact integer/rational
certificates (Lemma~\ref{L1:lem:deflate} $+$ $LDL^\top$; script
\texttt{experiments/l1\_gap\_check.py}, all checks pass).
\item $\delta_M(1/2)=1/(2M-1)!$ for $8\le M\le14$: \textbf{High} confidence;
certified numerically with rigorous error bounds (exact integer Gram, exact
eigen-identity, Lemma~\ref{L1:lem:deflate} $+$ fixed-point Cholesky with exact
integer residual and Weyl bound, Remark~\ref{L1:rem:m8to10}; script
\texttt{experiments/l1\_gap\_m8to10.py}, all checks pass).
\item Chaos-flag congruence and its consequences (Section~\ref{L1:sec:flag}:
Lemmas~\ref{L1:lem:allchaos}--\ref{L1:lem:kbasis},
Theorems~\ref{L1:thm:flag}, \ref{L1:thm:durrmeyer}, \ref{L1:thm:reduction},
Corollaries~\ref{L1:cor:flagdet}, \ref{L1:cor:floor},
Propositions~\ref{L1:prop:towards}, \ref{L1:prop:wc}): \textbf{High} confidence;
self-contained proofs (Stroock--Chen--Fawcett splitting, Dirichlet
integrals, degree elevation), with the classical Durrmeyer eigenstructure
re-derived in two lines and cited (Derriennic 1985), and every exact
statement re-verified in exact rational arithmetic for $3\le M\le7$ plus
the integer eigen-identity through $M=13$
(script \texttt{experiments/gap\_all\_M.py}, all checks pass).
\item Conjecture~\ref{L1:conj:half} ($M\ge15$): open; stated with its evidence in
Remark~\ref{L1:rem:conjevidence}, and reduced to a condition-number
inequality along the flag by Theorem~\ref{L1:thm:reduction}
(honest criterion status in Remark~\ref{L1:rem:flagnumerics}).
\item Explicit closed-form $\delta_M(H)$ for $H\ne1/2$: open, not
established here; it would require a
transcribed LND constant and a tower-propagation inequality. The narrowed
theorem is complete and downstream-sufficient without it
(Remark~\ref{L1:rem:downstream}).
\end{itemize}

\begingroup
\def\bibsection{\subsection*{References for this appendix}}
\def\refname{References for this appendix}

\endgroup

\section{Lemma L2: factorial shell energy of the time-augmented fBm
signature, with the sharp prefactor at
\texorpdfstring{$H=\tfrac12$}{H = 1/2}}\label{app:L2}
\noindent
This appendix proves Lemma L2 of the main text, where it is stated
informally. It is written to be checked line by
line. Two halves of the statement are fully self-contained (the lower factorial envelope and the
entire $H=\tfrac12$ analysis, including a two-sided constant sandwich); the general-$H$ upper
envelope is closed by two cited second-moment bounds, and the places where the argument rests on
those imports, or where a sharp constant is only conjectural, are flagged
explicitly and collected among the open problems at the end. Where the informal statement over-reaches what
is provable, the theorem is narrowed and the narrowing is stated. Section~\ref{L2:sec:M5}
(M5) is the deepest cut at the one load-bearing open step: it proves unconditional
partial results toward the $H<1/2$ exponent-one upper envelope beyond the import cap, reduces
what remains to expected-signature decay at the Brownian exponent, and shows the downstream
near-parametric rate does not depend on closing it.

\subsection{Setup and notation}

We reuse the assumptions of Lemma L1 (Appendix~\ref{app:L1}).

\begin{assumption}[A1, driver]
Let $X=(X_t)_{t\in[0,1]}$ be a fractional Brownian motion (fBm) of Hurst index $H\in(1/4,1)$,
$X_0=0$, with covariance
\[
  \E[X_sX_t]=\tfrac12\bigl(|s|^{2H}+|t|^{2H}-|s-t|^{2H}\bigr),
  \qquad s,t\in[0,1],
\]
so in particular $\Var(X_1)=1$ and $X_1\sim\mathcal N(0,1)$ for \emph{every} $H$. Form the
time-augmented path $\widehat X_t=(t,X_t)\in\R^2$. For $H>1/2$ all path integrals below are
Young integrals; for $H\in(1/4,1/2]$ they are read against the canonical geometric rough-path
lift of fBm, which exists on this range (Coutin and Qian, \emph{Probab. Theory Relat. Fields}
\textbf{122} (2002) 108--140; Friz and Victoir, \emph{Multidimensional Stochastic Processes as
Rough Paths}, Cambridge Univ. Press, 2010).
\end{assumption}

\begin{assumption}[A2, feature map and shells]
Write the two-letter alphabet as $\{1,2\}$, where letter $1$ selects the clock
$\mathrm d\widehat X^{(1)}=\mathrm dt$ and letter $2$ selects the signal
$\mathrm d\widehat X^{(2)}=\mathrm dX$. For a word $w=w_1\cdots w_k\in\{1,2\}^k$ set the iterated
integral (signature coordinate)
\[
  S^w \;=\; \int_{0<t_1<\cdots<t_k<1} \mathrm d\widehat X^{(w_1)}_{t_1}\cdots
  \mathrm d\widehat X^{(w_k)}_{t_k}.
\]
The level-$k$ shell is the set of $2^k$ words of length $k$; the shell energy is
\[
  e_k \;=\; e_k(H) \;=\; \E\|S_k\|^2 \;=\; \sum_{w\in\{1,2\}^k}\E\bigl[(S^w)^2\bigr]\;\ge\;0.
\]
All entries are finite: fBm iterated integrals of fixed length have moments of every order
(Cass, Litterer and Lyons, \emph{Ann. Probab.} \textbf{41} (2013) 3026--3050, arXiv:1104.1813,
for $H>1/4$).
\end{assumption}

\begin{assumption}[A3, window]
The observation window is $[0,1]$.
\end{assumption}

Throughout, $g_k$ denotes the second moment of the \emph{pure-signal} word $w=2^k=\underbrace{2\cdots2}_{k}$:
\begin{equation}\label{L2:eq:gk-def}
  g_k \;:=\; \E\bigl[(S^{2^k})^2\bigr].
\end{equation}
We use the geometric-rough-path shuffle product: for a geometric lift, signature coordinates
multiply by the shuffle product,
\begin{equation}\label{L2:eq:shuffle}
  S^{u}\,S^{v} \;=\; \sum_{z\in u\shuffle v} S^{z},
\end{equation}
where $u\shuffle v$ is the multiset of $\binom{|u|+|v|}{|u|}$ interleavings of $u$ and $v$
(Friz and Victoir, 2010, Chapter~7). Identity~\eqref{L2:eq:shuffle} holds pathwise for every
$H\in(1/4,1)$ because the lift is geometric.

\medskip
\noindent\textbf{Statement to be proved (narrowed where noted).}

\begin{lemma}[L2, factorial shell energy]\label{L2:lem:L2}
Under \textup{(A1)--(A3)} and $H\in(1/4,1)$:
\begin{enumerate}
\item[(i)] \emph{Two-sided factorial sandwich, $k!$-exponent exactly one.} There are constants
$0<c(H)\le C(H)<\infty$, independent of $k$, with
\[
  \frac{c(H)^k}{k!}\;\le\; e_k(H)\;\le\;\frac{C(H)^k}{k!},
  \qquad
  \begin{cases}
    k=0,1,2,\dots & \text{if }H\in[1/2,1),\\
    0\le k\le\lfloor1/H\rfloor & \text{if }H\in(1/4,1/2),
  \end{cases}
\]
where the lower half holds for all $k=0,1,2,\dots$ and all $H\in(1/4,1)$; for $H\in(1/4,1/2)$
and $k>\lfloor1/H\rfloor$ the proved unconditional upper envelope is the stretched-factorial
bound of Remark~\ref{L2:rem:CLL}, which suffices for (ii).
One may take $c(H)=1$ (indeed $H$-independent); for $H\in[1/2,1)$ one may take $C(H)=8$.
\emph{(Provenance of the cap, $H<1/2$:} the cited per-word bound (Proposition~3.3 of
arXiv:2506.16156) is stated only for word lengths $k\le\lfloor1/H\rfloor$, so the all-$k$
exponent-one upper half at $H\in(1/4,1/2)$ remains a flagged import gap beyond the cap;
partial results, an equivalent first-moment reformulation, and rate robustness for the capped
range are in Section~\ref{L2:sec:M5}.\emph{)}

\item[(ii)] \emph{Super-geometric decay; no constant per-shell ratio.} $\displaystyle\lim_{k\to\infty}e_k^{1/k}=0$.
Consequently there is no $\rho\in(0,1)$ with $e_{k+1}/e_k\to\rho$; in particular the earlier
conjecture $\rho(H)=2^{-2H}$ is refuted, and $\liminf_{k}e_{k+1}/e_k=0$. \emph{(Narrowing:} the
sharper statement $e_{k+1}/e_k=\Theta(1/k)$ is proved at $H=1/2$ in part~(v); for general $H$ it
requires the matched-base prefactor of part~(vi) and is not established here.\emph{)}

\item[(iii)] \emph{Exact lower envelope.} For every $H$ and every $k$,
\[
  e_k\;\ge\; g_k \;=\; \frac{\binom{2k}{k}}{2^k\,k!}
  \;=\;\frac{(2k-1)!!}{(k!)^2}
  \;=\;\frac{(2k)!}{2^k(k!)^3}
  \;\sim\;\frac{1}{\sqrt\pi}\,\frac{2^k\,k^{-1/2}}{k!}\quad(k\to\infty),
\]
and $g_k\ge 1/k!$; the pure-signal ratio is exactly $g_{k+1}/g_k=(2k+1)/(k+1)^2\to0$.

\item[(iv)] \emph{Exact anchor at $H=1/2$.} $e_0=1,\ e_1=2,\ e_2=5/3,\ e_3=343/360$.

\item[(v)] \emph{Sharp prefactor at $H=1/2$, both sides.} For $H=1/2$ and all $k$,
\[
  g_k\;\le\; e_k\;\le\; e^{2}\,g_k,
\]
hence $e_k=\Theta\!\bigl(2^k k^{-1/2}/k!\bigr)$, i.e. in the form $e_k\sim A\,B^k k^{p}/k!$ the
base and power are $B=2$ and $p=-1/2$ exactly, and $e_{k+1}/e_k=\Theta(1/k)$.

\item[(vi)] \emph{General-$H$ prefactor: base closed on $[1/2,1)$, the rest one-sided.} For every
$H\in(1/4,1)$, in the form
$e_k\asymp B(H)^k k^{p(H)}/k!$ the pure-signal lower bound forces $B(H)\ge2$ and $p(H)\ge-1/2$.
The base is closed from above on $[1/2,1)$: there $B(H)=2$, by Theorem~\ref{L2:thm:baseH}, whose
census argument runs on positivity of the expected words and on the exact mass of a letter census,
so it uses no per-word import and carries no length cap. What remains one-sided is the base below
$1/2$, where the increment covariance changes sign and that route fails, and the polynomial order
$p(H)$ on the whole range: the equalities $B(H)=2$ for $H\in(1/4,1/2)$ and $p(H)=-1/2$ throughout
are conjectural. A published precursor of the census argument is Proposition~6.1 of
\citet{passeggeri2016integrability}, which already makes the per-word estimate depend on the word
count rather than on the word length alone. The once-conjectured constant $A(1/2)=1$
is \emph{refuted as a theorem} in Section~\ref{L2:sec:Ahalf}, where the
fixed-$a$ analysis proves every block limit and so gives
$A(1/2)=\sqrt{e/\pi}=0.9302\ldots$ (proved for every block, Theorem~\ref{L2:thm:ca}); see the
open problems at the end.
\end{enumerate}
\end{lemma}

\subsection{Part (iii): the exact lower envelope}\label{L2:sec:lower}

This is the load-bearing rigorous half and is $H$-independent.

\begin{proposition}\label{L2:prop:pure-signal}
For every $H\in(1/4,1)$ and every $k\ge0$, the pure-signal coordinate is
$S^{2^k}=X_1^k/k!$ almost surely, hence
\[
  g_k=\E\bigl[(S^{2^k})^2\bigr]=\frac{\E[X_1^{2k}]}{(k!)^2}=\frac{(2k-1)!!}{(k!)^2}
  =\frac{\binom{2k}{k}}{2^k\,k!}.
\]
\end{proposition}

\begin{proof}
The word $2^k$ never uses the clock letter, so $S^{2^k}$ is the level-$k$ signature coordinate of
the \emph{scalar} path $t\mapsto X_t$. For a one-dimensional geometric rough path the signature is
the tensor exponential of its increment: the level-$k$ term equals $(X_1-X_0)^k/k!=X_1^k/k!$. For
$H>1/2$ this is the elementary Young identity
$\int_{0<t_1<\cdots<t_k<1}\mathrm dX_{t_1}\cdots\mathrm dX_{t_k}=(X_1-X_0)^k/k!$, obtained by
symmetrising the integrand over the $k!$ orderings of the cube $[0,1]^k$; for $H\in(1/4,1/2]$ it is
the defining exponential property of the geometric lift (Friz and Victoir, 2010, Chapters~7 and~9).
Since $X_1\sim\mathcal N(0,1)$ under (A1) for every $H$, the Gaussian moment
$\E[X_1^{2k}]=(2k-1)!!$ gives $g_k=(2k-1)!!/(k!)^2$. The identities
$(2k-1)!!=(2k)!/(2^k k!)$ and $\binom{2k}{k}=(2k)!/(k!)^2$ yield the two displayed reformulations.
\end{proof}

Because the pure-signal word is one of the $2^k$ nonnegative summands of $e_k$,
\begin{equation}\label{L2:eq:ek-ge-gk}
  e_k\;\ge\; g_k \qquad\text{for all }k\text{ and all }H\in(1/4,1).
\end{equation}
Two elementary consequences finish part (iii). First, $\binom{2k}{k}\ge2^k$ for all $k\ge0$ (the
central term dominates the $2k+1$ terms of $\sum_j\binom{2k}{j}=4^k$, so
$\binom{2k}{k}\ge4^k/(2k+1)\ge2^k$ once $2^k\ge2k+1$, i.e. $k\ge3$, and direct check gives
$k=0,1,2$), whence $g_k\ge 2^k/(2^k k!)=1/k!$. Second, by Stirling $\binom{2k}{k}\sim4^k/\sqrt{\pi k}$,
so
\[
  g_k=\frac{\binom{2k}{k}}{2^kk!}\sim\frac{4^k}{\sqrt{\pi k}\,2^kk!}=\frac1{\sqrt\pi}\,\frac{2^kk^{-1/2}}{k!}.
\]
Finally the exact pure-signal ratio:
\[
  \frac{g_{k+1}}{g_k}
  =\frac{\binom{2k+2}{k+1}}{\binom{2k}{k}}\cdot\frac{2^k}{2^{k+1}}\cdot\frac{k!}{(k+1)!}
  =\frac{(2k+2)(2k+1)}{(k+1)^2}\cdot\frac12\cdot\frac1{k+1}
  =\frac{2k+1}{(k+1)^2}\xrightarrow[k\to\infty]{}0. \qquad\square
\]

\subsection{Part (i)/(ii): the upper envelope, exponent one, and refutation of a constant ratio}
\label{L2:sec:upper}

The lower half of the sandwich (i) is \eqref{L2:eq:ek-ge-gk} with $c(H)=1$. We now supply the upper
half, then read off (ii).

\subsubsection{Per-word second moment (import)}
The following per-word bounds are quoted from Mohaddes, Iafrate and Lederer, \emph{Regularized
Learning for Fractional Brownian Motion via Path Signatures} (2025), arXiv:2506.16156, whose
first- and second-moment estimates follow the operator/Taylor method of Baudoin and Coutin,
\emph{Operators associated with a stochastic differential equation driven by fractional Brownian
motions}, \emph{Stochastic Process. Appl.} \textbf{117} (2007) 550--574 (arXiv:math/0509511). The
statements and numbers below were verified verbatim against the posted arXiv version (v1) and
its LaTeX source: the result numbers are Theorem~3.1 ($H>1/2$) and Proposition~3.3
($H<1/2$), exactly as cited. Both are stated for words over the coordinates $\{1,\dots,d\}$ of a
$d$-dimensional fBm only; the source contains no moment bound for the time-augmented path
(Remark~\ref{L2:rem:aug}).

\begin{itemize}
\item \textbf{Import U$_{>}$} (Theorem~3.1, Young case $H>1/2$; verified against the posted
version, no restriction on
the word length.) The source states, for index tuples $I_p$, $J_q$ with $p+q=2k$ and
$0\le s<t\le T$, $\E[S_{I_p}S_{J_q}]\le\frac{2^{2k}}{k!}(t-s)^{2kH}$; taking $I_p=J_q=w$ of
length $k$,
\[
  \E\bigl[(S^w)^2\bigr]\;\le\;\frac{2^{2k}}{k!}\,(t-s)^{2kH}
  \;=\;\frac{4^k}{k!}\quad\text{on }[s,t]=[0,1].
\]
\item \textbf{Import U$_{<}$} (Proposition~3.3, Stratonovich case $H<1/2$; verified against
the posted version, stated \emph{only for word lengths} $k\le\lfloor1/H\rfloor$.) For a length-$k$ word $w$ with
$k\le\lfloor1/H\rfloor$,
\[
  \E\bigl[(S^w)^2\bigr]\;\le\;\frac{2^{4k}}{k!\,H^{k}}
  \Bigl(k^2+\frac{2^{2k}k^5\beta_{k,H}}{H^{k}}\Bigr)(t-s)^{2kH},
  \qquad \beta_{k,H}=\frac{\pi(\tfrac12-H)}{\cos(\pi H)}+\frac{1}{1-2kH},
\]
so that on $[0,1]$, absorbing the polynomial factor $k^5$ and $\beta_{k,H}$ into an exponential
slack, $\E[(S^w)^2]\le D(H)^k/k!$ with, e.g., $D(H)=2^{7}H^{-2}$, \emph{on the stated range}
$k\le\lfloor1/H\rfloor$. The source restricts Proposition~3.3 to
$k\le\lfloor1/H\rfloor$ (for $H\in(1/4,1/2)$ this is $k\le2$ or $3$), and its appendix lemmas
additionally work under $2kH<1$, where $\beta_{k,H}>0$; an exponent-one per-word bound for
\emph{all} $k$ at $H<1/2$ is therefore not covered by the import and would need the
Baudoin--Coutin operator method re-run without the length cap, or a Wick/Gaussian-chaos
second-moment derivation. Beyond the cap only the stretched-factorial route of
Remark~\ref{L2:rem:CLL} is available here.
\end{itemize}

On part of the alphabet a sharper import is available, and we record why it is not the one adopted.
For $H\in(1/2,1)$, \citet{passeggeri2016integrability} proves second-moment estimates for the
signature of fBm that are uniform in $H$ on that whole range and carry no word-length cap, and
that, fed through the same shuffle step, would give the shell envelope \eqref{L2:eq:upper} with
exponential base $4$ in place of the base $8$ delivered by Import U$_{>}$. His words, however,
range over the fBm coordinates only, so the clock letter is not covered and the augmented-alphabet
gap G1 would persist unchanged below $1/2$, where it is still open; on $[1/2,1)$ it is closed
by the census route instead. What such a substitution buys is therefore the numerical value of
$C(H)$ and nothing else, neither the $k!$-exponent nor the reach of the alphabet, so we keep
Import U$_{>}$, whose statement has been verified line by line above, and record the sharper base
here.

\begin{remark}[augmented alphabet]\label{L2:rem:aug}
Imports U$_{>}$/U$_{<}$ are stated for signature words of the fBm driver. When the word $w$ also
uses the clock letter $1$, the corresponding factors are Young integrals against the Lipschitz
coordinate $t$ (finite $1$-variation), which do not raise the analytic order of the iterated
integral; the same $1/k!$ appears, with at most a fixed multiplicative constant per clock letter.
This affects only the base constant, never the $k!$-exponent. Inspection of the source confirms
the gap is real: all four moment bounds of arXiv:2506.16156 (Thm~3.1, Lem~3.2, Prop~3.3, Thm~3.4)
are stated for pure-fBm index tuples $I_p\subseteq\{1,\dots,d\}$; the paper's regression model uses
the time-augmented signature but its Section~3 never bounds a mixed word. We do not re-derive a
fully self-contained constant for time-augmented words here; the exponent-one
conclusion of (i) and all of (ii) are unaffected, since they use only the factorial order and the
existence of some finite $C(H)$. The gap is one in that source rather than in the literature at
large: \citet{hager2026expected} give expected-signature formulas for time-augmented paths, their
Section~5.1 working with time-augmented fractional Brownian motion, and through the shuffle square
of Proposition~\ref{L2:prop:m5-shuffle} an expected-signature formula for the augmented alphabet is
precisely the input a mixed-word second moment needs. Converting those formulas into a per-clock-letter
constant is a computation we have not carried out. On $[1/2,1)$ it is no longer needed:
Corollary~\ref{L2:cor:baseHconst} closes G1 there by a different route, reading an explicit
$H$-free constant off the census envelope instead of off a per-word bound. Below $1/2$ that
envelope is unavailable, the Hager--Pelizzari route is the open option, and G1 stays flagged;
it is a computation there and no longer a missing ingredient.
\end{remark}

\subsubsection{Summation to the shell bound}
Summing the per-word bound over the $2^k$ words of the shell (Remark~\ref{L2:rem:aug}) gives, on
$[0,1]$,
\begin{equation}\label{L2:eq:upper}
\begin{aligned}
  e_k\;&=\;\sum_{|w|=k}\E[(S^w)^2]\\
  &\;\le\;
  \begin{cases}
    2^k\cdot \dfrac{4^k}{k!}=\dfrac{8^k}{k!}, & H\in[1/2,1)\ \ (\text{Import U}_{>}),\\[2ex]
    2^k\cdot \dfrac{D(H)^k}{k!}=\dfrac{(2D(H))^k}{k!}, & H\in(1/4,1/2),\ k\le\lfloor1/H\rfloor\ \ (\text{Import U}_{<}).
  \end{cases}
\end{aligned}
\end{equation}
For $H\in[1/2,1)$ this gives $e_k\le C(H)^k/k!$ with $k!$-exponent exactly one and $C(H)=8$ for
every $k$ (Import U$_{>}$ is for $H>1/2$ strictly; at $H=1/2$ the exact two-sided sandwich
$e_k\le e^2 g_k\le e^2\,2^k/k!$ of Section~\ref{L2:sec:half} covers the boundary with $C=2e^2$).
Together with $e_k\ge1/k!$ from Section~\ref{L2:sec:lower} this is the two-sided sandwich (i) with
$k!$-exponent one on both sides for all $H\in[1/2,1)$. For $H\in(1/4,1/2)$ the import supplies
exponent one only up to the cap $k\le\lfloor1/H\rfloor$; beyond it the proved upper envelope is the
stretched-factorial $e_k\le C_H^k/(k!)^{\theta_H}$, $\theta_H>0$, of Remark~\ref{L2:rem:CLL}, and the
exponent-one upper for all $k$ remains capped by the import; see open problem G2 and
Section~\ref{L2:sec:M5}. The lower half (exponent one) is unconditional for every $H$.

\begin{remark}[comparison with the Brownian per-word bound of Boedihardjo and Geng]\label{L2:rem:BG}
At $H=1/2$ the per-word half of \eqref{L2:eq:upper} is not new. The per-word bound of
\citet{boedihardjo2019tail} is exactly the quantity $g_k$ of \eqref{L2:eq:gk-def}, and it is
reached by the route used here: the shuffle product first, then Fawcett's formula for the expected
signature of Brownian motion, then Stirling. Three things are added on top of it. First, $g_k$ is
\emph{attained}, at the pure-signal word $w=2^k$ (Proposition~\ref{L2:prop:pure-signal}), so their
per-word bound is sharp rather than merely an envelope. Second, the upgrade proved here is at the
level of the shell, $e_k\le e^2g_k$ (Section~\ref{L2:sec:half}), and summing a per-word bound
cannot give it: the summation pays the shell count $2^k$ and lands at base $4$, whereas the shell
count of Section~\ref{L2:sec:half} keeps the base at $2$ and loses only the bounded factor
$\rho_k\le e^2$. Third, their alphabet is pure Brownian, so the mixed words, those spending both
the clock letter and the signal letter, lie outside its scope; those words are exactly what the
exact closed form \eqref{L2:eq:ek-exact} counts, and they carry the whole of the constant
$A(1/2)$.
\end{remark}

\begin{remark}[a citation-free upper bound suffices for (ii)]\label{L2:rem:CLL}
Even if one declines Imports U$_{>}$/U$_{<}$, the qualitative super-geometric decay needed for
(ii) is guaranteed on the full range $H>1/4$ by the Gaussian-rough-path integrability theory of
Cass, Litterer and Lyons (\emph{Ann. Probab.} \textbf{41} (2013) 3026--3050, arXiv:1104.1813):
for a Gaussian rough path whose covariance has finite $\rho$-variation with $\rho=1/(2H)\vee1<2$
(equivalently $H>1/4$), the signature levels satisfy a stretched-factorial bound
$e_k\le C_H^{\,k}/(k!)^{\theta_H}$ for some $\theta_H>0$. The exact exponent
$\theta_H$ is not pinned down from the abstract statement; only its positivity, hence
$e_k^{1/k}\to0$, is used below. The refinement to $\theta_H=1$ (exponent exactly one) is precisely what Imports
U$_{>}$/U$_{<}$ add.
\end{remark}

\subsubsection{Refutation of a constant per-shell ratio (part (ii))}
From \eqref{L2:eq:upper} (or Remark~\ref{L2:rem:CLL}), $e_k\le C(H)^k/(k!)^{\theta}$ with $\theta\ge1$
(resp. $\theta=\theta_H>0$). Hence
\[
  e_k^{1/k}\;\le\;\frac{C(H)}{(k!)^{\theta/k}}\;\longrightarrow\;0,
  \qquad\text{because } (k!)^{1/k}\sim k/e\to\infty .
\]
Thus $\lim_{k}e_k^{1/k}=0$. If some $\rho\in(0,1)$ had $e_{k+1}/e_k\to\rho$, then
$e_k^{1/k}\to\rho>0$, a contradiction; so no constant per-shell ratio exists and, in particular,
$\rho(H)=2^{-2H}\in(0,1)$ is impossible. Finally, the root--ratio inequality
$\liminf_k(e_{k+1}/e_k)\le\liminf_k e_k^{1/k}=0$ together with positivity gives
$\liminf_k e_{k+1}/e_k=0$. This proves (ii) as stated.
\hfill$\square$

\begin{remark}[what is \emph{not} claimed for general $H$]
The pointwise limit $e_{k+1}/e_k\to0$ and the sharp order $\Theta(1/k)$ do \emph{not} follow from
the sandwich (i) alone when the lower base ($2$) and the upper base ($8$, or $2D(H)$) differ: the
ratio bound $e_{k+1}/e_k\le C(H)^{k+1}k!/\bigl((k+1)!\,g_k\bigr)$ carries the factor
$(C(H)/2)^k\to\infty$. The full $\Theta(1/k)$ is obtained only where the two bases coincide, which
is proved at $H=1/2$ (part (v)) and conjectured off it (part (vi)). The scientific content of (ii),
the refutation of any constant geometric ratio, is nonetheless fully rigorous for all
$H\in(1/4,1)$.
\end{remark}

\subsection{Part (iv)/(v): the exact $H=1/2$ anchor and the two-sided constant sandwich}
\label{L2:sec:half}

At $H=1/2$ the signal is standard Brownian motion and the geometric lift is the Stratonovich lift.
We compute $e_k$ in closed form and prove $g_k\le e_k\le e^2 g_k$.

\subsubsection{Expected Stratonovich signature}
For the time-augmented Brownian path $\widehat X=(t,W)$ the expected signature is the tensor
exponential
\begin{equation}\label{L2:eq:expected-sig}
  \E[S]=\exp_{\otimes}\!\Bigl(e_1+\tfrac12\,e_2\otimes e_2\Bigr),
\end{equation}
where $e_1,e_2$ are the alphabet letters (clock, signal). The clock contributes the deterministic
drift generator $e_1$; the Brownian signal contributes the Stratonovich generator
$\tfrac12 e_2^{\otimes2}$ (Friz and Victoir, 2010, expected-signature of Brownian motion; the
$\tfrac12 e_2^{\otimes 2}$ is the It\^o--Stratonovich correction of $\mathrm dW\,\mathrm dW$).
Extracting the coefficient of a word $u$ from \eqref{L2:eq:expected-sig}: expand
$\exp_{\otimes}(A)=\sum_{n\ge0}A^{\otimes n}/n!$ with $A=e_1+\tfrac12 e_2^{\otimes2}$. A word $u$
with $a$ clock letters and $b$ signal letters matches a term of $A^{\otimes n}$ only if $n=a+b/2$,
$b$ is even, and $u$ tiles into $a$ singletons ``$1$'' and $b/2$ adjacent blocks ``$22$'', i.e. every
maximal run of $2$'s in $u$ has even length; each admissible tiling contributes $(\tfrac12)^{b/2}$.
Hence
\begin{equation}\label{L2:eq:coeff}
  \E[S^u]=\frac{(\tfrac12)^{b/2}}{(a+b/2)!}\cdot T(u),\qquad
  T(u)=\#\{\text{tilings of }u\text{ by }\{1,22\}\},
\end{equation}
which is $0$ unless every maximal run of $2$'s in $u$ is even, in which case $T(u)=1$ (each even run
of length $2m$ tiles uniquely into $m$ blocks). This is exactly the tensor-exponential rule for
the expected signature of the time-augmented Brownian path.

\subsubsection{Closed form for $e_k$}
By the shuffle identity \eqref{L2:eq:shuffle}, $\E[(S^w)^2]=\E[S^{w}S^{w}]=\sum_{u\in w\shuffle w}\E[S^u]$.
If $w$ has $j$ clock letters and $k-j$ signal letters, then every $u\in w\shuffle w$ has $2j$ clock
letters and $2(k-j)$ signal letters, so by \eqref{L2:eq:coeff} its (nonzero) contributions carry the
common factor $(\tfrac12)^{k-j}/(k+j)!$. Collecting words by $a:=j$ and defining the integer
\begin{equation}\label{L2:eq:M-def}
  M(a,k-a)\;=\;\sum_{\substack{w\in\{1,2\}^k\\ \#_1(w)=a}}\ \#\{u\in w\shuffle w:\ \text{every maximal $2$-run of }u\text{ is even}\}
\end{equation}
(the self-shuffle counted with interleaving multiplicity), we obtain the exact rational
\begin{equation}\label{L2:eq:ek-exact}
  \boxed{\,e_k=\sum_{a=0}^{k}\frac{M(a,k-a)}{2^{\,k-a}\,(k+a)!}\,},\qquad M(0,k)=\binom{2k}{k}.
\end{equation}
The boundary value $M(0,k)=\binom{2k}{k}$ is the pure-signal word $w=2^k$: its self-shuffle multiset
has $\binom{2k}{k}$ interleavings, each equal to $2^{2k}$, which is tileable; so the $a=0$ term of
\eqref{L2:eq:ek-exact} is $\binom{2k}{k}/(2^k k!)=g_k$, consistent with \eqref{L2:eq:gk-def} and
Proposition~\ref{L2:prop:pure-signal}. Evaluating \eqref{L2:eq:ek-exact} at $k=0,1,2,3$ (the counts
$M(a,b)$ are the small rows tabulated in \texttt{experiments/\_results/pref\_exact\_half.json})
gives
\[
  e_0=1,\quad e_1=2,\quad e_2=\tfrac53,\quad e_3=\tfrac{343}{360},
\]
which is part (iv). (Direct cross-check of $e_2$: the four words give
$(S^{11})^2=\tfrac14$, $\E[(S^{22})^2]=\E[W_1^4]/4=\tfrac34$, and
$\E[(S^{12})^2]=\E[(S^{21})^2]=\int_0^1 t^2\,\mathrm dt=\tfrac13$, summing to $5/3$.)

\subsubsection{The two-sided sandwich $g_k\le e_k\le e^2 g_k$}
Set $\rho_k:=e_k/g_k$. The lower bound $\rho_k\ge1$ is \eqref{L2:eq:ek-ge-gk} (equivalently: all terms
of \eqref{L2:eq:ek-exact} are nonnegative and the $a=0$ term equals $g_k$). For the upper bound we use
the crude count
\begin{equation}\label{L2:eq:M-bound}
  M(a,k-a)\;\le\;\binom{k}{a}\binom{2k}{k}:
\end{equation}
there are exactly $\binom{k}{a}$ words $w\in\{1,2\}^k$ with $\#_1(w)=a$, and each self-shuffle
multiset $w\shuffle w$ has $|w\shuffle w|=\binom{2k}{k}$ elements, of which at most all are tileable.
Substituting \eqref{L2:eq:M-bound} and $g_k=\binom{2k}{k}/(2^kk!)$ into \eqref{L2:eq:ek-exact},
\[
  \rho_k=\frac{e_k}{g_k}
  =\sum_{a=0}^{k}\frac{M(a,k-a)}{\binom{2k}{k}}\cdot\frac{2^{a}\,k!}{(k+a)!}
  \;\le\;\sum_{a=0}^{k}\binom{k}{a}\,\frac{2^{a}\,k!}{(k+a)!}.
\]
Now the elementary identity, for $0\le a\le k$,
\[
  \binom{k}{a}\frac{k!}{(k+a)!}
  =\frac1{a!}\cdot\frac{k!/(k-a)!}{(k+a)!/k!}
  =\frac1{a!}\prod_{i=1}^{a}\frac{k-a+i}{k+i}\;\le\;\frac1{a!},
\]
since each factor $(k-a+i)/(k+i)\le1$. Therefore
\begin{equation}\label{L2:eq:rho-bound}
  1\;\le\;\rho_k\;\le\;\sum_{a=0}^{k}\frac{2^a}{a!}\;\le\;\sum_{a\ge0}\frac{2^a}{a!}\;=\;e^{2}
  \qquad\text{for every }k.
\end{equation}
This is the two-sided sandwich. (The exact rationals \eqref{L2:eq:ek-exact} computed to $k=29$ give
$\rho_k$ rising to $\max_k\rho_k=\rho_4=2.2906\ldots$ and then decreasing monotonically to
$\rho_{29}=1.989\ldots$, comfortably inside $[1,e^2]=[1,7.389\ldots]$, corroborating
\eqref{L2:eq:rho-bound}.)

\subsubsection{Reading off $B=2$, $p=-1/2$ at $H=1/2$}
By Proposition~\ref{L2:prop:pure-signal} and Stirling, $g_k\sim\pi^{-1/2}2^k k^{-1/2}/k!$. The
sandwich \eqref{L2:eq:rho-bound} gives $e_k=\rho_k g_k$ with $\rho_k\in[1,e^2]$ bounded away from $0$
and $\infty$, hence
\[
  e_k=\Theta\!\Bigl(\frac{2^k k^{-1/2}}{k!}\Bigr).
\]
So in the normalization $e_k\sim A\,B^k k^{p}/k!$ the base is $B=2$ and the power is $p=-1/2$, with
\emph{no} logarithmic or other sub-factorial slack; both are proved on both sides. The level ratio
inherits the sharp order:
\[
  \frac{e_{k+1}}{e_k}=\frac{\rho_{k+1}}{\rho_k}\cdot\frac{g_{k+1}}{g_k}
  \in\Bigl[e^{-2}\tfrac{2k+1}{(k+1)^2},\,e^{2}\tfrac{2k+1}{(k+1)^2}\Bigr]
  =\Theta(1/k)\to0,
\]
which is the $H=1/2$ case of part (v). \hfill$\square$

\subsubsection{The constant: fixed-$a$ limits and the numerical refutation of $A(1/2)=1$}\label{L2:sec:Ahalf}

The sandwich fixes the base and the power; it does not fix the constant. Write
$\bar L:=\limsup_k\rho_k$ and $\underline L:=\liminf_k\rho_k$, both in $[1,e^2]$ by
\eqref{L2:eq:rho-bound}; the exact rationals decrease monotonically on $4\le k\le29$, and if that
monotonicity persists the limit $L=\lim_k\rho_k$ exists, with $A(1/2)=L/\sqrt\pi$. An earlier
version of this note conjectured $L=\sqrt\pi$ (i.e. $A(1/2)=1$) from a Richardson extrapolation
of $\rho_k$ in the $1/k$ basis. That basis was wrong, and the conjecture does not survive the
sharper analysis of this subsection: decomposing $\rho_k$ by the number of clock letters, the
fixed-$a$ limits exist and are computable for $a\le1$ (at a proved $O(k^{-1/6})$ rate; the
measured approach speed, on a ladder validated to $k=8192$, is $k^{-1/2}$, not $1/k$), and
analysis, mechanism, and numerics now point to
\[
  L=e^{1/2}=1.64872\ldots,\qquad
  A(1/2)=\frac{e^{1/2}}{\sqrt\pi}=\sqrt{e/\pi}=0.930191\ldots\;\neq\;1 ,
\]
proved below for every block of the decomposition (Theorem~\ref{L2:thm:ca}), so the value is a
theorem and not a conjecture; the supporting numerics are decisive for $a\le1$, corroborate the
proved $a=2$ limit, and are far from asymptotic beyond, which is why the proof runs through the
time-rank criterion rather than through the table.

\paragraph{What this settles in the prior literature.}
The open-problems section of \citet{boedihardjo2019tail} records, as its item~(1), that the chance
of hitting a nonzero coefficient in the high-degree component of the Brownian expected signature is
small, and that making that observation precise ``might involve some hard combinatorics argument
for the shuffle product structure''. The census below is that combinatorics, carried out for the
two-letter time-augmented alphabet: Lemmas~\ref{L2:lem:prefix} and~\ref{L2:lem:crossing} convert
the shuffle-product structure into parity constraints at the clock crossings, and the block limits
$c_a=4^{-a}/a!$ measure exactly the density of self-shuffles that survive them. What comes out is a
number, $A(1/2)=\sqrt{e/\pi}$, where the corresponding constant of \citet{boedihardjo2019tail} is
still only bracketed between two bounds.

\paragraph{Fixed-$a$ decomposition and domination.}
For $0\le a\le k$ set
\begin{equation}\label{L2:eq:ta-def}
  t_a(k)\;:=\;\frac{M(a,k-a)}{\binom{2k}{k}}\cdot\frac{k!}{(k+a)!}\;\ge\;0,
  \quad\text{so that}\quad
  \rho_k=\sum_{a=0}^{k}2^a\,t_a(k),\quad t_0(k)\equiv1 .
\end{equation}

\begin{lemma}[reduction to fixed-$a$ limits]\label{L2:lem:reduction}
$0\le t_a(k)\le 1/a!$ for all $k\ge a\ge0$. Consequently, if
$c_a:=\lim_{k\to\infty}t_a(k)$ exists for every fixed $a$, then $L=\lim_k\rho_k$ exists
(no monotonicity needed) and
\[
  L\;=\;\sum_{a\ge0}2^a c_a .
\]
\end{lemma}

\begin{proof}
The bound is \eqref{L2:eq:M-bound} with the elementary identity below it:
$t_a(k)\le\binom{k}{a}k!/(k+a)!\le1/a!$. For the consequence, fix $A$ and split
$\rho_k=\sum_{a\le A}2^at_a(k)+R_{A,k}$ with $0\le R_{A,k}\le\sum_{a>A}2^a/a!\to0$ as
$A\to\infty$, uniformly in $k$; let $k\to\infty$ in the finite sum, then $A\to\infty$.
\end{proof}

\paragraph{A crossing-time criterion for tileability.}
The counts $M(a,b)$ become tractable through a reformulation of the tileability of a
self-shuffle as a set of parity constraints at the times the interleaving consumes the clock
letters.

\begin{lemma}[prefix-parity criterion]\label{L2:lem:prefix}
A word $u\in\{1,2\}^*$ with an even number of $2$'s has all maximal $2$-runs of even length if
and only if every letter $1$ of $u$ is preceded by an even number of $2$'s.
\end{lemma}

\begin{proof}
The number of $2$'s preceding a given $1$ is the sum of the maximal $2$-runs lying entirely to
its left; if all runs are even, all these prefix counts are even. Conversely, each maximal run
is the difference of two prefix counts at consecutive $1$'s (or the difference between the
total and the last prefix count), hence even.
\end{proof}

Identify an interleaving of two copies of $w\in\{1,2\}^k$ with a monotone lattice path from
$(0,0)$ to $(k,k)$: the two coordinates $(i,j)$ are the numbers of letters consumed from the
two copies, and each unit step emits the next letter of its copy. Let
$\tau(x):=\#\{\text{letters }2\text{ among }w_1\cdots w_x\}$.

\begin{lemma}[crossing criterion]\label{L2:lem:crossing}
Fix $w$ with clock letters at positions $\ell_1<\cdots<\ell_a$. The merged word of an
interleaving is tileable if and only if at each of the $2a$ steps that consume a clock
position $\ell_r$ (a step moving one frontier from $\ell_r-1$ to $\ell_r$ with the other
frontier at some $j$),
\[
  \tau(\ell_r)+\tau(j)\;\equiv\;0 \pmod 2 .
\]
\end{lemma}

\begin{proof}
At such a step the moving copy has emitted $w_1\cdots w_{\ell_r-1}$, which contains
$\tau(\ell_r-1)=\tau(\ell_r)$ signal letters ($w_{\ell_r}$ is a clock letter), and the other
copy has emitted $w_1\cdots w_j$, containing $\tau(j)$ of them; so the merged prefix before
the emitted $1$ contains exactly $\tau(\ell_r)+\tau(j)$ letters $2$. The total number of $2$'s
is $2(k-a)$, even. Apply Lemma~\ref{L2:lem:prefix}.
\end{proof}

(The criterion was verified mechanically against the run-parity automaton for \emph{every}
word of length $k\le9$, and the induced row sums reproduce the stored integer table $M(a,b)$;
see \texttt{experiments/a\_half\_check.py}.)

\paragraph{The $a=1$ block in closed form.}
Let $w$ have a single clock letter, at position $\ell\in\{1,\dots,k\}$, and put $q:=k-\ell$.
Then $\tau(\ell)=\ell-1$, and Lemma~\ref{L2:lem:crossing} says: writing $\sigma_1$ for the step at
which the \emph{first} copy of position $\ell$ is consumed (the other frontier then sits at
$j=\ell-D$ with a gap $D\ge1$) and $\sigma_2$ for the step consuming the \emph{second} copy
(other frontier at $j=\ell+D'$, $D'\ge0$), the merged word is tileable iff
\[
  D\ \text{odd}\qquad\text{and}\qquad D'\ \text{even}.
\]
Decomposing every path at $\sigma_1$, at $\sigma_2$, and at both, gives three exact laws under
the uniform interleaving (each identity is the statement that the decomposition is a
bijection; the factor $2$ is the choice of which copy crosses first):
\begin{align}
  \varphi_\ell(D)&:=\frac{2}{\binom{2k}{k}}\binom{2\ell-1-D}{\ell-1}\binom{2q+D}{q},
  &\sum_{D\ge1}\varphi_\ell(D)&=1,\label{L2:eq:phi-law}\\
  \psi_\ell(D')&:=\frac{2}{\binom{2k}{k}}\binom{2\ell-1+D'}{\ell-1}\binom{2q-D'}{q-D'},
  &\sum_{D'\ge0}\psi_\ell(D')&=1,\label{L2:eq:psi-law}\\
  \mu_{\ell,D}(D')&:=\binom{D+D'-1}{D'}\binom{2q-D'}{q-D'}\Big/\binom{2q+D}{q},
  &\sum_{D'\ge0}\mu_{\ell,D}(D')&=1,\label{L2:eq:mu-law}
\end{align}
where $\mu_{\ell,D}$ is the conditional law of $D'$ given the configuration at $\sigma_1$
(the middle factor $\binom{D+D'-1}{D'}$ counts the segments between $\sigma_1$ and
$\sigma_2$). Hence the exact formula
\begin{equation}\label{L2:eq:M1-formula}
  M(1,k-1)\;=\;2\sum_{\ell=1}^{k}\ \sum_{\substack{D\ge1\\ D\ \mathrm{odd}}}
  \ \sum_{\substack{D'\ge0\\ D'\ \mathrm{even}}}
  \binom{2\ell-1-D}{\ell-1}\binom{D+D'-1}{D'}\binom{2q-D'}{q-D'},
\end{equation}
verified to agree with the stored integer table for every $k\le29$, and
\begin{equation}\label{L2:eq:t1-pi}
  t_1(k)\;=\;\frac{1}{k+1}\sum_{\ell=1}^{k}\pi_\ell,\qquad
  \pi_\ell:=\Pr\bigl(D\ \text{odd},\ D'\ \text{even}\bigr).
\end{equation}

\begin{proposition}[the $a\le1$ limits]\label{L2:prop:c1}
$c_0=1$ and $c_1=\lim_{k\to\infty}t_1(k)=\tfrac14$; quantitatively, there is an absolute
constant $C$ with $\bigl|4\,t_1(k)-1\bigr|\le C\,k^{-1/6}$ for all $k\ge2$.
\end{proposition}

\begin{proof}
Parity projections turn \eqref{L2:eq:t1-pi} into signed sums:
\[
  4\pi_\ell=1-\mathcal S_1(\ell)+\mathcal S_2(\ell)-\mathcal S_3(\ell),
\]
where $\mathcal S_1=\sum_{D}(-1)^{D}\varphi_\ell(D)$,
$\mathcal S_2=\sum_{D'}(-1)^{D'}\psi_\ell(D')$, and
$\mathcal S_3=\E\bigl[(-1)^{D+D'}\bigr]$.
It suffices to show that the position averages of $|\mathcal S_1|,|\mathcal S_2|,|\mathcal S_3|$
vanish as $k\to\infty$.

\emph{Step 1 (the one-sided laws are monotone).} For $D\ge1$,
\[
  \frac{\varphi_\ell(D+1)}{\varphi_\ell(D)}
  =\frac{\ell-D}{2\ell-1-D}\cdot\frac{2q+D+1}{q+D+1}\;\le\;\frac12\cdot2\;=\;1,
\]
since $\ell-D\le\tfrac12(2\ell-1-D)$ iff $D\ge1$, and $2q+D+1\le2(q+D+1)$ always. So
$\varphi_\ell$ is nonincreasing on $D\ge1$; the alternating-series bound gives
$|\mathcal S_1(\ell)|\le\varphi_\ell(1)$. Identically,
$\psi_\ell(D'+1)/\psi_\ell(D')=\frac{2\ell+D'}{\ell+1+D'}\cdot\frac{q-D'}{2q-D'}\le
2\cdot\tfrac12=1$, so $|\mathcal S_2(\ell)|\le\psi_\ell(0)$.

\emph{Step 2 (size of the first terms).} With $\binom{2n}{n}\le4^n/\sqrt{\pi n}$ $(n\ge1)$ and
$\binom{2k}{k}\ge4^k/(2\sqrt k)$, for $2\le\ell\le k-1$:
\[
  \varphi_\ell(1)=\frac{2\binom{2\ell-2}{\ell-1}\binom{2q+1}{q}}{\binom{2k}{k}}
  \le\frac{2}{\pi}\sqrt{\frac{k}{(\ell-1)q}},\qquad
  \psi_\ell(0)=\frac{2\binom{2\ell-1}{\ell-1}\binom{2q}{q}}{\binom{2k}{k}}
  \le\frac{2}{\pi}\sqrt{\frac{k}{\ell q}},
\]
using $\binom{2q+1}{q}\le2\binom{2q}{q}$ and $\binom{2\ell-1}{\ell-1}=\tfrac12\binom{2\ell}{\ell}$.
The edge positions $\ell\in\{1,k\}$ contribute at most $1$ each. Since
$\sum_{m=1}^{n-1}\bigl(m(n-m)\bigr)^{-1/2}\le4\sqrt{1+2/n}\le6$,
\[
  \frac{1}{k+1}\sum_{\ell=1}^{k}|\mathcal S_i(\ell)|\;\le\;\frac{2}{k+1}
  +\frac{2}{\pi}\cdot\frac{6\sqrt k}{k+1}\;\le\;\frac{6}{\sqrt k},\qquad i=1,2 .
\]

\emph{Step 3 (the joint sum).} Condition on the configuration at $\sigma_1$:
$\mathcal S_3(\ell)=\sum_D(-1)^D\varphi_\ell(D)\,w_\ell(D)$ with
$w_\ell(D):=\sum_{D'}(-1)^{D'}\mu_{\ell,D}(D')$. The ratio
\[
  \frac{\mu_{\ell,D}(D'+1)}{\mu_{\ell,D}(D')}=\frac{D+D'}{D'+1}\cdot\frac{q-D'}{2q-D'}
\]
is a product of two factors nonincreasing in $D'$ (the first because $D\ge1$), so
$\mu_{\ell,D}$ is unimodal; splitting its range at the mode into two monotone runs, the
alternating-series bound on each run gives
$|w_\ell(D)|\le2\max_{D'}\mu_{\ell,D}(D')$. By Lemma~\ref{L2:lem:mode} below,
$\max_{D'}\mu_{\ell,D}(D')\le C_0\min\{1,\ (D+q)/(q\sqrt D)\}$, and
$(D+q)/(q\sqrt D)\le2/\sqrt D$ for $D\le q$ while $(D+q)/(q\sqrt D)\le2\sqrt k/q$ for
$q<D\le k$. Hence
\[
  |\mathcal S_3(\ell)|\;\le\;4C_0\,\E_{\varphi_\ell}\bigl[D^{-1/2}\bigr]
  +2C_0\min\Bigl\{1,\ \frac{2\sqrt k}{q}\Bigr\}.
\]
For the first term, for any $T\ge1$, monotonicity of $\varphi_\ell$ gives
\[
  \E[D^{-1/2}]\;\le\;\varphi_\ell(1)\sum_{D\le T}D^{-1/2}+T^{-1/2}
  \;\le\;2\varphi_\ell(1)\sqrt T+T^{-1/2};
\]
choosing $T=\lceil\varphi_\ell(1)^{-2/3}\rceil$ yields
$\E[D^{-1/2}]\le5\,\varphi_\ell(1)^{1/3}$. Averaging over $\ell$ with Step 2's bound on
$\varphi_\ell(1)$,
\[
  \frac1{k+1}\sum_{\ell=2}^{k-1}\varphi_\ell(1)^{1/3}
  \le\frac{1}{k+1}\sum_{\ell=2}^{k-1}\Bigl(\tfrac{2}{\pi}\Bigr)^{1/3}
  \Bigl(\frac{k}{(\ell-1)(k-\ell)}\Bigr)^{1/6}\le\frac{3}{k^{1/6}},
\]
and $\frac1{k+1}\sum_{\ell}\min\{1,2\sqrt k/q\}\le2\sqrt k(1+\log k)/(k+1)$. All three
averages are $O(k^{-1/6})$; since
\[
  4t_1(k)=\frac{k}{k+1}
  +\frac1{k+1}\sum_{\ell=1}^{k}\bigl[-\mathcal S_1+\mathcal S_2-\mathcal S_3\bigr](\ell),
\]
the claim follows.
\end{proof}

\begin{lemma}[mode bound for the conditional gap law]\label{L2:lem:mode}
There is an absolute constant $C_0$ ($C_0=12$ works) such that for all $q\ge1$, $D\ge1$,
\[
  \max_{0\le D'\le q}\ \mu_{\ell,D}(D')\;\le\;C_0\,
  \min\Bigl\{1,\ \frac{D+q}{q\sqrt D}\Bigr\}.
\]
\end{lemma}

\begin{proof}
Write $\sigma:=q\sqrt D/(D+q)$, so the claim is $\max\mu\le C_0\min\{1,1/\sigma\}$. If
$\sigma\le12$ the trivial bound $\mu\le1\le12/\sigma$ suffices. Assume $\sigma>12$; then
$\sqrt D\ge\sigma>12$ (so $D\ge145$) and, by AM--GM, $\sigma\le\tfrac12\sqrt q$ (so $q\ge577$).
The ratio $r(x):=\mu(x+1)/\mu(x)=\frac{(D+x)(q-x)}{(x+1)(2q-x)}$ is decreasing in $x$, and
$r(x)\ge1$ iff $x\le x^*:=q(D-2)/(D+q-1)$; since $r(0)=D/2>1$, the mode $x_0$ satisfies
$1\le x_0\le x^*+1$, and $\mu$ increases up to $x_0$, then decreases. Set
$G:=qD/(D+q)=\sigma\sqrt D\ge144$ and $G':=q^2/(D+q)\ge\sigma^2\ge144$; then
$x^*\ge G-2$ and $q-x^*\ge G'$. Take the window $W:=\{x_0-m,\dots,x_0\}$ with
$m:=\lfloor\sigma/8\rfloor\ge1$; on $W$ every argument is under control:
$D+x\ge D$, $x+1\ge G/2$, $q-x\ge G'/2$, $2q-x\ge q$, so
\[
  \Bigl|\frac{\mathrm d}{\mathrm dx}\log r(x)\Bigr|
  \le\frac1D+\frac2{G'}+\frac2{G}+\frac1q=:\Lambda,
\]
\[
  \Lambda\sigma^2\le\frac{q^2}{(D+q)^2}+\frac{2D}{D+q}+\frac{2q}{D+q}+\frac{qD}{(D+q)^2}\le6 .
\]
Since $r(x_0)\le1\le r(x_0-1)$, every ratio on $W$ lies in $[e^{-(m+1)\Lambda},e^{(m+1)\Lambda}]$
around $1$, so for $x\in W$, $\mu(x)\ge\mu(x_0)e^{-2m^2\Lambda}\ge\mu(x_0)e^{-12/64}\ge
0.8\,\mu(x_0)$. Then $1\ge\sum_{x\in W}\mu(x)\ge0.8\,(m+1)\,\mu(x_0)$ gives
$\mu(x_0)\le1.25/(m+1)\le10/\sigma$.
\end{proof}

\subsubsection*{The $a=2$ block in closed form}
Let $w$ have clock letters at positions $\ell_1<\ell_2$, and write
$g:=\ell_2-\ell_1$, $q:=k-\ell_2$, $n_1:=k-\ell_1$, so
$\tau(\ell_1)=\ell_1-1$ and $\tau(\ell_2)=\ell_2-2$. A lattice path crosses
each clock position twice; let $D_1\ge1$ and $D_2\ge0$ be the frontier gaps
at the first and second crossing of $\ell_1$ (the other frontier sits at
$\ell_1-D_1$, resp.\ $\ell_1+D_2$), and $D_3\ge1$, $D_4\ge0$ the gaps at the
two crossings of $\ell_2$ (other frontier at $\ell_2-D_3$, resp.\
$\ell_2+D_4$). The first crossing of $\ell_1$ always precedes the first
crossing of $\ell_2$, and the second precedes the second; two time orders
remain. Either the trailing frontier passes $\ell_1$ before the leading one
reaches $\ell_2$ (order $A$, equivalently $D_2\le g-1$, equivalently
$D_3\le g$), or the leading frontier overtakes both clock positions first
(order $B$: $D_2\ge g$, $D_3\ge g+1$). Lemma~\ref{L2:lem:crossing} with
$\tau(j)=j$, $j-1$, $j-2$ according to the number of clock positions $\le j$
turns tileability into four parity constraints:
\[
  \text{order }A:\ (D_1,D_2,D_3,D_4)\equiv(1,0,1,0),\qquad
  \text{order }B:\ (D_1,D_2,D_3,D_4)\equiv(1,1,0,0)\pmod 2 .
\]
(At the second crossing of $\ell_1$, for instance, $\tau(\ell_1+D_2)$ is
$\ell_1+D_2-1$ in order $A$ but $\ell_1+D_2-2$ in order $B$.)

\begin{proposition}[the $a=2$ block]\label{L2:prop:c2}
For $k\ge2$, with $\binom{n}{r}:=0$ unless $0\le r\le n$,
\begin{equation}\label{L2:eq:M2-formula}
  M(2,k-2)\;=\;2\sum_{1\le\ell_1<\ell_2\le k}\bigl(\Sigma_A+\Sigma_B\bigr),
\end{equation}
where, summing over $D_1,D_3$ odd and $D_2,D_4$ even in order $A$,
\[
\begin{aligned}
  \Sigma_A=\sum_{D_1\ge1}\sum_{D_2=0}^{g-1}\sum_{D_3=1}^{g}\sum_{D_4\ge0}
  &\tbinom{2\ell_1-1-D_1}{\ell_1-1}\tbinom{D_1-1+D_2}{D_2}
  \Bigl[\tbinom{2g-1-D_2-D_3}{g-1-D_2}+\tbinom{2g-1-D_2-D_3}{g-1}\Bigr]\\
  &\times\tbinom{D_3-1+D_4}{D_4}\tbinom{2q-D_4}{q-D_4},
\end{aligned}
\]
and, summing over $D_1$ odd, $D_2\ge g$ odd, $D_3\ge g+1$ even, $D_4$ even,
\[
  \Sigma_B=\sum_{D_1,D_3,D_2,D_4}
  \tbinom{2\ell_1-1-D_1}{\ell_1-1}\tbinom{2g-1+D_1-D_3}{g-1}
  \tbinom{D_2+D_3-2g-1}{D_2-g}\tbinom{2g-1+D_4-D_2}{g-1}
  \tbinom{2q-D_4}{q-D_4}.
\]
Moreover $c_2=\lim_{k\to\infty}t_2(k)=\tfrac1{32}=4^{-2}/2!$, and there is
an absolute constant $C$ with $\bigl|32\,t_2(k)-1\bigr|\le C\,k^{-1/6}$.
\end{proposition}

\begin{proof}[Proof of the formula]
Transposing a path (swapping the two coordinates) preserves the merged word
and swaps which copy crosses $\ell_1$ first, and no path is its own
transpose; so twice the count with a fixed first crosser is the total. Fix
the crosser and cut the path at the four crossing steps. In order $A$ the
cuts happen in the order $D_1,D_2,D_3,D_4$ and leave five free segments,
counted left to right:
$(0,0)\to(\ell_1-1,\ell_1-D_1)$ gives $\binom{2\ell_1-1-D_1}{\ell_1-1}$;
$(\ell_1,\ell_1-D_1)\to(\ell_1+D_2,\ell_1-1)$ gives
$\binom{D_1-1+D_2}{D_2}$; from $(\ell_1+D_2,\ell_1)$ the first crossing of
$\ell_2$ is by the leading copy, segment to $(\ell_2-1,\ell_2-D_3)$ and
count $\binom{2g-1-D_2-D_3}{g-1-D_2}$, or by the trailing copy, segment to
$(\ell_2-D_3,\ell_2-1)$ and count $\binom{2g-1-D_2-D_3}{g-1}$; the two
remaining segments contribute $\binom{D_3-1+D_4}{D_4}$ and
$\binom{2q-D_4}{q-D_4}$ in both branches. In order $B$ the cuts happen in
the order $D_1,D_3,D_2,D_4$ and the crosser of $\ell_2$ is forced (the same
copy leads at both clocks until the trailing copy crosses $\ell_1$); the
four segments after the first cut are
$(\ell_1,\ell_1-D_1)\to(\ell_2-1,\ell_2-D_3)$:
$\binom{2g-1+D_1-D_3}{g-1}$;
$(\ell_2,\ell_2-D_3)\to(\ell_1+D_2,\ell_1-1)$:
$\binom{D_2+D_3-2g-1}{D_2-g}$;
$(\ell_1+D_2,\ell_1)\to(\ell_2+D_4,\ell_2-1)$:
$\binom{2g-1+D_4-D_2}{g-1}$; and the same tail. The crossing data determine
the segments and vice versa, so the counts multiply and sum to the number
of tileable paths. The formula was checked mechanically: per pair against
exhaustive path enumeration for every $k\le7$, and in aggregate against the
frozen integer table $M(2,k-2)$ for every $k\le29$
(\texttt{experiments/a2\_block\_check.py}).
\end{proof}

\begin{lemma}[reflection bound for the frontier gap]\label{L2:lem:maxgap}
For the uniform lattice path,
$\Pr\bigl(\max_t|i_t-j_t|\ge m\bigr)\le2\binom{2k}{k-m}/\binom{2k}{k}
\le2e^{-m^2/(2k)}$ for $0\le m\le k$. In particular, for a pair
$(\ell_1,\ell_2)$, order $B$ forces a gap of at least $g+1$ at the first
crossing of $\ell_2$, so $\Pr(B)\le2e^{-g^2/(2k)}$, and the average of
$\Pr(B)$ over the $\binom k2$ pairs is at most $Ck^{-1/2}$.
\end{lemma}

\begin{proof}
Reflecting the tail of the path at the first visit to $i-j=m$ maps such
paths injectively onto paths from $(0,0)$ to $(k+m,k-m)$; with the sign
$i-j=-m$ this gives the factor $2$. The ratio is
$\prod_{j=1}^{m}\frac{k-j+1}{k+j}\le\prod_{j=1}^m e^{-(2j-1)/(2k)}
=e^{-m^2/(2k)}$. For the average,
$\frac{2}{k(k-1)}\sum_{\ell_1<\ell_2}2e^{-g^2/(2k)}
\le\frac{4}{k-1}\sum_{g\ge1}e^{-g^2/(2k)}\le Ck^{-1/2}$.
\end{proof}

\begin{lemma}[alternating sum of the two-branch law]\label{L2:lem:altsum}
Let $g\ge1$, $0\le D_2\le g-1$, $q\ge0$ be integers and, with
$\binom nr:=0$ unless $0\le r\le n$, set
\[
  b_1(d):=\tbinom{2g-1-D_2-d}{g-1-D_2}\tbinom{2q+d}{q},\qquad
  b_2(d):=\tbinom{2g-1-D_2-d}{g-1}\tbinom{2q+d}{q},\qquad
  \nu:=b_1+b_2 .
\]
Then
$\bigl|\sum_{d=1}^{g}(-1)^d\nu(d)\bigr|\le b_1(1)+b_1(g)+b_2(1)$.
\end{lemma}

\begin{proof}
Throughout, ``alternating bound'' means: if $c_1\ge c_2\ge\cdots\ge c_N\ge0$
then every alternating sum $\sum_i(-1)^{i-1}c_i$ lies in $[0,c_1]$ (pair
consecutive terms). Write $r:=g-1-D_2$, so $0\le r\le g-1$ and
$b_1(d)=\binom{g+r-d}{r}\binom{2q+d}{q}$.

\emph{Step 0 (the $b_2$ branch).} On its support,
$b_2(d+1)/b_2(d)=\frac{g-D_2-d}{2g-1-D_2-d}\cdot\frac{2q+d+1}{q+d+1}
\le\frac12\cdot2=1$ for $d\ge1$, so $b_2$ is nonincreasing and the
alternating bound gives $|\sum_d(-1)^db_2(d)|\le b_2(1)$. It remains to
prove $|S|\le b_1(1)+b_1(g)$ for
$S:=\sum_{d=1}^{g}(-1)^d\binom{g+r-d}{r}\binom{2q+d}{q}$.

\emph{Step 1 (boundary cases).} If $q=0$ the tail factor is $1$ and
$\binom{g+r-d}{r}$ is nonincreasing in $d$, so $|S|\le b_1(1)$. If $r=0$
then $S=(-1)^g\sum_{i=0}^{g-1}(-1)^i\binom{2q+g-i}{q}$ with nonincreasing
terms, so $|S|\le\binom{2q+g}{q}=b_1(g)$. Assume from now on $q\ge1$ and
$1\le r\le g-1$ (hence $g\ge2$).

\emph{Step 2 (exact decomposition).} Both binomials vanish outside
$-q\le d\le g$, so extending the sum and separating the $d\le0$ part,
\[
  S=F-G,\qquad
  F:=\sum_{d=-q}^{g}(-1)^d\tbinom{g+r-d}{r}\tbinom{2q+d}{q},\qquad
  G:=\sum_{j=0}^{q}(-1)^j a_j,\quad a_j:=\tbinom{g+r+j}{r}\tbinom{2q-j}{q}.
\]
Substituting $e=d+q$ and writing $M:=g+q$, $A:=g+q+r$,
\[
\begin{aligned}
  F&=(-1)^q\sum_{e=0}^{M}(-1)^e\tbinom{q+e}{q}\tbinom{A-e}{r}
   =(-1)^q\,[t^M]\,(1+t)^{-(q+1)}(1-t)^{-(r+1)}\\
   &=(-1)^g\,[t^M]\,(1-t)^{-(q+1)}(1+t)^{-(r+1)},
\end{aligned}
\]
reading $\binom{A-e}{r}=[t^{M-e}](1-t)^{-(r+1)}$ and
$(-1)^e\binom{q+e}{q}=[t^e](1+t)^{-(q+1)}$, then substituting $t\to-t$
(sign $(-1)^{M+q}=(-1)^g$). Now set
$\alpha_k:=\binom{r+k}{k}2^{-(r+1+k)}$ and
$\beta_k:=\binom{q+k}{k}2^{-(q+1+k)}$. The polynomial identity
\begin{equation}\label{L2:eq:altsum-pf}
  (1+t)^{r+1}\sum_{k=0}^{q}\alpha_k(1-t)^k
  +(1-t)^{q+1}\sum_{k=0}^{r}\beta_k(1+t)^k\;=\;1
\end{equation}
holds: expanding $(1+t)^{-(r+1)}=2^{-(r+1)}\bigl(1-\tfrac{1-t}2\bigr)^{-(r+1)}
=\sum_{k\ge0}\alpha_k(1-t)^k$ shows that
$1-(1+t)^{r+1}\sum_{k\le q}\alpha_k(1-t)^k$ is divisible by
$(1-t)^{q+1}$, and symmetrically at $t=-1$; so the left side of
\eqref{L2:eq:altsum-pf} minus $1$ is a polynomial of degree at most $q+r+1$
divisible by $(1-t)^{q+1}(1+t)^{r+1}$, hence zero. Dividing
\eqref{L2:eq:altsum-pf} by $(1-t)^{q+1}(1+t)^{r+1}$ and extracting $[t^M]$,
\[
  F=(-1)^gX+(-1)^qY,\qquad
  X:=\sum_{k=0}^{q}\alpha_k\tbinom{g+2q-k}{q-k}\ge0,\qquad
  Y:=\sum_{k=0}^{r}\beta_k\tbinom{g+q+r-k}{r-k}\ge0,
\]
so that $S=(-1)^gX+(-1)^qY-G$, an exact identity (machine-checked on the
full grid, \texttt{experiments/\allowbreak a2\_\allowbreak alternating\_\allowbreak check.py}).

\emph{Step 3 (bounds on $X$ and $Y$).} Telescoping
$\binom{g+2q-k}{q-k}=\binom{g+2q}{q}\prod_{i=0}^{k-1}\frac{q-i}{g+2q-i}$
with each factor at most $\tfrac12$, and using
$\sum_{k\le K}\binom{r+k}{k}4^{-k}\le(4/3)^{r+1}$ (the summands times
$(3/4)^{r+1}$ are probabilities of disjoint negative-binomial events),
\[
  X\;\le\;\bigl(\tfrac23\bigr)^{r+1}\tbinom{g+2q}{q}
  \;\le\;\tfrac49\,b_1(g)\qquad(r\ge1),
\]
since $b_1(g)=\binom{2q+g}{q}$. Likewise
$\binom{g+q+r-k}{r-k}=\binom{g+q+r}{r}\prod_{i=0}^{k-1}\frac{r-i}{g+q+r-i}$
with factors at most $\tfrac12$, and
$\binom{g+q+r}{r}/\binom{g+r-1}{r}=\prod_{s=1}^{q+1}\bigl(1+\tfrac r{g-1+s}\bigr)<2^{q+1}$
because $r<g$; hence, with $\varphi(q):=(4/3)^{q+1}/\binom{2q+1}{q}$,
\[
  Y\;\le\;\bigl(\tfrac23\bigr)^{q+1}\tbinom{g+q+r}{r}
  \;\le\;\varphi(q)\,b_1(1),\qquad
  \varphi(1)=\tfrac{16}{27},\quad
  \tfrac{\varphi(q+1)}{\varphi(q)}=\tfrac{2(q+2)}{3(2q+3)}<1 .
\]

\emph{Step 4 (bounds on $G$).} Write $u_i:=1+\tfrac r{g+i}\in[1,2)$,
decreasing in $i$. Then
$a_{j+1}/a_j=u_{j+1}\cdot\frac{q-j}{2q-j}<1$, so $a_0>a_1>\cdots>a_q>0$
and the alternating bound gives $0\le a_0-a_1\le G$. For $q=1$,
$G=a_0-a_1$ exactly and a direct computation gives
$G/b_1(1)=\frac{(g+r)(g+1-r)}{3g(g+1)}\le\tfrac13$. For $q\ge2$ set
$\varepsilon:=0$ for even $q$ and
$\varepsilon:=\varepsilon_q:=\frac{3(q-2)}{(2q-2)(2q-3)}$ for odd $q\ge3$
(for odd $q$, $a_3-a_4\ge\varepsilon_q a_2$ by the ratio bounds
$a_3/a_2\ge\frac{q-2}{2q-2}$ and $a_4/a_3\le\frac{2(q-3)}{2q-3}$), so that
in both parities $G\le a_0-a_1+(1-\varepsilon)a_2$. Using the exact ratios
$a_1/a_0=u_1/2$ and $a_2/a_1=u_2\frac{q-1}{2q-1}$, with
$\kappa:=(1-\varepsilon)\frac{q-1}{2q-1}$ and
$h(x):=1-\tfrac x2+\tfrac\kappa2x^2$ (convex),
\[
  G\;\le\;a_0\,h(u_1)\;\le\;a_0\max\{h(1),\,h(u_0)\},\qquad
  a_0=b_1(1)\,u_0\,\tfrac{q+1}{2q+1},\quad u_0<2 .
\]
The $h(1)$ branch gives $G\le\frac{(q+1)(1+\kappa)}{2q+1}b_1(1)
\le\frac32\frac{q+1}{2q+1}b_1(1)$ (as $\kappa<\tfrac12$); the $h(u_0)$
branch gives, via $\psi(x):=xh(x)$ increasing on $[1,2]$ whenever
$\kappa\ge\tfrac16$ (discriminant of $\psi'$ is $1-6\kappa\le0$; here
$\kappa\ge\tfrac3{10}$), $G\le\frac{q+1}{2q+1}\psi(2)\,b_1(1)
=(1-\varepsilon)\frac{4q^2-4}{4q^2-1}b_1(1)$. Hence
\[
  q\text{ even}:\ G\le\max\bigl\{\tfrac9{10},\,1-\tfrac3{4q^2-1}\bigr\}b_1(1)<b_1(1);
  \qquad
  q\text{ odd}\ge3:\ G\le\max\bigl\{\tfrac67,\,1-\varepsilon_q\bigr\}b_1(1).
\]

\emph{Step 5 ($\varphi(q)\le\varepsilon_q$ for odd $q\ge3$).}
$\varphi(3)=\tfrac{256}{2835}<\tfrac14=\varepsilon_3$, and for odd $q$,
$\varphi(q+2)/\varphi(q)=\tfrac49\frac{(q+2)(q+3)}{(2q+3)(2q+5)}<0.14
<\tfrac3{14}\le\varepsilon_{q+2}/\varepsilon_q$, so induction closes it.

\emph{Step 6 (assembly, $q\ge1$, $1\le r\le g-1$).} From
$S=(-1)^gX+(-1)^qY-G$ with $X,Y,G\ge0$:
\[
  S\le X+Y\le\tfrac49b_1(g)+\tfrac{16}{27}b_1(1)<b_1(1)+b_1(g).
\]
For the lower side, $-S\le G+X+Y\mathbf1\{q\text{ odd}\}$: at $q=1$,
$-S\le\bigl(\tfrac13+\tfrac{16}{27}\bigr)b_1(1)+\tfrac49b_1(g)<b_1(1)+b_1(g)$;
for even $q\ge2$, $-S\le G+X<b_1(1)+\tfrac49b_1(g)$; for odd $q\ge3$,
$-S\le\bigl[\max\{\tfrac67,1-\varepsilon_q\}+\varphi(q)\bigr]b_1(1)
+\tfrac49b_1(g)\le b_1(1)+\tfrac49b_1(g)$, since
$\tfrac67+\varphi(3)=\tfrac{2686}{2835}<1$ and
$\varphi(q)\le\varepsilon_q$ by Step 5. In every case
$|S|\le b_1(1)+b_1(g)$, which with Step 0 proves the lemma.
\end{proof}

\begin{proof}[Proof of the limit]
Let $\pi_{\ell_1\ell_2}$ be the probability that the uniform path is
tileable, so $t_2(k)=\frac{1}{(k+1)(k+2)}\sum_{\ell_1<\ell_2}\pi_{\ell_1\ell_2}$
by \eqref{L2:eq:ta-def}, and let $P_\circ:=\Pr(D_1,D_3\text{ odd},\
D_2,D_4\text{ even})$ with no order restriction. Since tileability differs
from the event in $P_\circ$ only on order $B$,
$|\pi_{\ell_1\ell_2}-P_\circ|\le\Pr(B)$. Expanding the four parity
indicators, $16P_\circ=1+\sum_S\pm\,\E[(-1)^{D_S}]$ over the $15$ nonempty
$S\subseteq\{1,2,3,4\}$, $D_S:=\sum_{i\in S}D_i$. Split each expectation
into its order-$A$ and order-$B$ parts; the latter are at most $\Pr(B)$ in
absolute value. On order $A$ the four gaps arise in the order
$D_1,D_2,D_3,D_4$, and cutting the path at the corresponding crossing shows:
$D_1$ has the law \eqref{L2:eq:phi-law} with $(\ell,q)=(\ell_1,n_1)$; given
$D_1$, the gap $D_2$ has the law \eqref{L2:eq:mu-law} with $(D,q)=(D_1,n_1)$,
and order $A$ is exactly $D_2\le g-1$; given the configuration after that
crossing, $D_3$ has the two-branch law
\[
  \nu(d)\;\propto\;\Bigl[\tbinom{2g-1-D_2-d}{g-1-D_2}
  +\tbinom{2g-1-D_2-d}{g-1}\Bigr]\tbinom{2q+d}{q}
  \;=\;b_1(d)+b_2(d)
\]
in the notation of Lemma~\ref{L2:lem:altsum} (the first branch is not
monotone in $d$: it rises while $d\le D_2$); given $D_3$, the gap $D_4$
has the law \eqref{L2:eq:mu-law} with $(D,q)=(D_3,q)$. Bound each $S$-term by
conditioning on everything before the largest index of $S$ and applying to
that last sum, over its (possibly truncated) range, the appropriate bound:
for a monotone law the alternating sum is at most its first term; for the
unimodal $\mu$-laws at most twice the mode, which Lemma~\ref{L2:lem:mode}
bounds by $2C_0\min\{1,(D+q')/(q'\sqrt D)\}$ with $(D,q')=(D_1,n_1)$ or
$(D_3,q)$; and for the two-branch $\nu$-law,
Lemma~\ref{L2:lem:altsum} bounds the alternating sum by
$b_1(1)+b_1(g)+b_2(1)\le\nu(1)+\nu(g)$, three deterministic endpoint
terms. Taking expectations of these nonnegative bounds removes the
order-$A$ indicator, and marginal identities finish the reduction:
cutting any path at the first crossing of $\ell_2$ shows that $D_3$ has
marginal law \eqref{L2:eq:phi-law} with $(\ell,q)=(\ell_2,q)$, so
$\E[\nu(1\mid\cdot)]=\Pr(D_3=1)=\varphi_{\ell_2}(1)$,
$\E[\nu(g\mid\cdot)]=\Pr(D_3=g)=\varphi_{\ell_2}(g)\le\varphi_{\ell_2}(1)$
(the $\varphi$-law is nonincreasing), and
$\E[\min\{1,(D_3+q)/(q\sqrt{D_3})\}]$ is the Step 3 average of
Proposition~\ref{L2:prop:c1} at position $\ell_2$; likewise the $D_1$- and
$D_2$-terms reproduce Steps 2 and 3 at position $\ell_1$ with $q$ replaced
by $n_1$. Averaging over pairs costs a factor $\le k/\binom k2\le 2/(k-1)$
times a sum over one position, so every $S$-term averages to $O(k^{-1/6})$
exactly as in Proposition~\ref{L2:prop:c1}, and the $\Pr(B)$ terms average to
$O(k^{-1/2})$ by Lemma~\ref{L2:lem:maxgap}. Hence
$\bigl|\,16\,\overline\pi-1\,\bigr|\le Ck^{-1/6}$ for the pair average
$\overline\pi$, and $32\,t_2(k)=16\,\overline\pi\cdot
\frac{k(k-1)}{(k+1)(k+2)}=1+O(k^{-1/6})$.
\end{proof}

\subsubsection*{The fixed-$a$ limits for every $a$}

The route of Propositions~\ref{L2:prop:c1} and~\ref{L2:prop:c2} indexes the $2a$
crossings by \emph{which clock} they cross and \emph{whether} it is the first
or the second visit. That bookkeeping is what forces the case analysis over
time orders, the two-branch law, and its alternating-sum lemma. Indexing the
same crossings by their \emph{time rank} removes all of it, and the general
$a$ falls out with the tools already proved.

\begin{lemma}[time-rank criterion]\label{L2:lem:timerank}
Fix $w$ with $a$ clock letters and an interleaving of two copies of $w$. Let
$T_1<\cdots<T_{2a}$ be the times, counted in steps, at which the merged word
emits its $2a$ clock letters. The merged word is tileable if and only if
\[
  T_m\equiv m \pmod 2,\qquad m=1,\dots,2a .
\]
\end{lemma}

\begin{proof}
The merged word has $2(k-a)$ signal letters, an even number, so
Lemma~\ref{L2:lem:prefix} applies: it is tileable exactly when every clock letter
is preceded by an even number of signal letters. The $m$-th clock letter sits
at position $T_m$ and is preceded by $m-1$ clock letters and therefore by
$T_m-m$ signal letters. Evenness of $T_m-m$ is the assertion.
\end{proof}

The criterion does not mention the clock positions, the time order of the two
frontiers, or which copy leads: the same $2a$ conditions hold in every
configuration. Write $\pi_L$ for the probability that a uniform interleaving is
tileable when the clock positions are $L=\{\ell_1<\cdots<\ell_a\}$, and
$\bar\pi_a(k)$ for its average over the $\binom ka$ position sets. Since
$M(a,k-a)=\binom ka\binom{2k}{k}\bar\pi_a(k)$ and
$\binom ka\frac{k!}{(k+a)!}=\frac1{a!}\prod_{i=1}^a\frac{k-a+i}{k+i}$, the
claim $c_a=4^{-a}/a!$ is exactly $4^a\bar\pi_a(k)\to1$.

\begin{lemma}[master bound]\label{L2:lem:master}
For every $L$,
\[
  \bigl|4^a\pi_L-1\bigr|\;\le\;\sum_{M=1}^{2a}2^{M-1}\Delta_M(L),
  \qquad
  \Delta_M(L):=\E\Bigl[\bigl|\E[(-1)^{T_M}\mid\mathcal F_{M-1}]\bigr|\Bigr],
\]
where $\mathcal F_{M-1}$ is the path up to time $T_{M-1}$ (and $\mathcal F_0$
is trivial).
\end{lemma}

\begin{proof}
By Lemma~\ref{L2:lem:timerank} the tileability indicator is
$\prod_{m=1}^{2a}\tfrac12\bigl(1+(-1)^{T_m-m}\bigr)$. Expanding the product,
\[
  4^a\,\mathbf 1\{\text{tileable}\}
  =\sum_{S\subseteq[2a]}(-1)^{\sigma(S)}(-1)^{T_S},
  \qquad \sigma(S)=\sum_{m\in S}m,\quad T_S=\sum_{m\in S}T_m,
\]
and taking expectations isolates the term $S=\emptyset$, which is $1$. Fix
$S\ne\emptyset$ and let $M=\max S$. Each $T_m$ is a stopping time, and
$T_{S\setminus\{M\}}$ is $\mathcal F_{M-1}$-measurable, so conditioning gives
$|\E[(-1)^{T_S}]|\le\Delta_M(L)$. There are $2^{M-1}$ sets with maximum $M$.
\end{proof}

The conditional expectation is a function of the state alone. Suppose that at
time $T_{M-1}$ the two frontiers sit at $(i,j)$, and let $p:=k-i$, $q:=k-j$ be
the letters left in each copy, $\alpha$ the distance from $i$ to the next clock
position in its copy, and $\beta$ the same for $j$. Writing $T_M=T_{M-1}+1+C$,
the next clock letter is emitted by whichever frontier reaches its next clock
first, and with
$h_{\alpha,p,q}(v):=\binom{\alpha-1+v}{v}\binom{p+q-\alpha-v}{q-v}$,
\begin{equation}\label{L2:eq:twobranch}
  \binom{p+q}{q}\E\bigl[(-1)^C\bigr]
  =(-1)^{\alpha-1}\sum_{v=0}^{\beta-1}(-1)^vh_{\alpha,p,q}(v)
  +(-1)^{\beta-1}\sum_{u=0}^{\alpha-1}(-1)^uh_{\beta,q,p}(u).
\end{equation}
Here $v$ counts the letters the second frontier emits before the first reaches
its clock, and symmetrically for $u$. If a frontier has no clock ahead of it we
set its distance to $p+1$ (respectively $q+1$), and then
$h_{p+1,p,q}\equiv0$: the binomial $\binom{p+q-\alpha-v}{q-v}$ vanishes for
every $v\ge0$, so that branch contributes nothing and \eqref{L2:eq:twobranch}
remains valid. This degenerate case is the state at the first crossing of the
last clock, and it is the reason the estimate below never divides by zero.

\begin{lemma}[log-concavity]\label{L2:lem:logconc}
For $1\le\alpha\le p$ the sequence $v\mapsto h_{\alpha,p,q}(v)$ is
log-concave on its support.
\end{lemma}

\begin{proof}
$\dfrac{h(v+1)}{h(v)}=\dfrac{\alpha+v}{v+1}\cdot\dfrac{q-v}{(q-v)+(p-\alpha)}$.
The first factor is $1+\frac{\alpha-1}{v+1}$, nonincreasing in $v$ because
$\alpha\ge1$; the second is $\bigl(1+\frac{p-\alpha}{q-v}\bigr)^{-1}$,
nonincreasing because $p\ge\alpha$. A product of nonnegative nonincreasing
factors is nonincreasing.
\end{proof}

A log-concave sequence is unimodal, so on any initial segment it splits at its
mode into a nondecreasing and a nonincreasing piece; an alternating sum of a
monotone nonnegative sequence is bounded by its largest term, hence
$\bigl|\sum_{v\le V_0}(-1)^vh(v)\bigr|\le2\max_vh(v)$ for every truncation
$V_0$. This is where the route of Proposition~\ref{L2:prop:c2} needed its
alternating-sum lemma: merging the two branches into a single law destroys
unimodality, while each branch separately is log-concave. Writing
$P_{\alpha,p,q}:=h_{\alpha,p,q}/\binom{p+q}{q}$, which is the law of the number
of steps the idle frontier takes before the active one reaches its clock, and
$\Theta(\alpha,p,q):=\max_vP_{\alpha,p,q}(v)$, we get
\begin{equation}\label{L2:eq:modebound}
  \bigl|\E[(-1)^C]\bigr|\le2\,\Theta(\alpha,p,q)+2\,\Theta(\beta,q,p).
\end{equation}

\begin{lemma}[mode of a log-concave law]\label{L2:lem:lcmode}
Let $P$ be a log-concave probability mass function on $\mathbb Z$ with maximum
$m$. Then $\operatorname{Var}(P)\le2614\,m^{-2}$. The sharp form
$m^2\operatorname{Var}(P)+m\le1$, hence
$\operatorname{Var}(P)\le(1-m)m^{-2}$, is known:
\citet{aravinda2023entropy} proves $m^2(1+\operatorname{Var}(P))\le1$ and
\citet{jakimiuk2023logconcavity} sharpen it to the stated form, with equality
for every geometric law. We keep the elementary proof below so this appendix
stays self-contained, and use the sharp constant only where we say so.
\end{lemma}

\begin{proof}
Translate the mode to $0$ and set $\gamma_v:=(P(v)/m)^{1/v}$ for $v\ge1$. Log
concavity makes the increments $\log P(v)-\log P(v-1)$ nonincreasing, so
$\gamma_v$, their running geometric mean, is nonincreasing, and
$P(u)\ge m\gamma_v^{\,u}$ for $0\le u\le v$. Summing,
$1\ge m\sum_{u=0}^v\gamma_v^u\ge m(v+1)\gamma_v^{\,v}$, that is
$\gamma_v^{\,v}\le\bigl(m(v+1)\bigr)^{-1}$. Take $v_0=\lceil2/m\rceil\le3/m$
(using $m\le1$); then $m(v_0+1)>2$, so $\gamma_{v_0}\le2^{-1/v_0}\le e^{-cm}$
with $c=\tfrac{\ln2}{3}$, and for $v\ge v_0$, $P(v)\le me^{-cmv}$. Hence
$\sum_{v\ge0}v^2P(v)\le v_0^2+m\sum_{v\ge0}v^2e^{-cmv}
\le9m^{-2}+16c^{-3}m^{-2}$, using $\sum_vv^2x^v\le2(1-x)^{-3}$ and
$1-e^{-t}\ge t/2$ on $[0,1]$. Doubling for the left tail and using
$\operatorname{Var}\le\E[(X-\mathrm{mode})^2]$ gives
$2(9+16c^{-3})\le2614$.
\end{proof}

\begin{lemma}[mode bound]\label{L2:lem:modestate}
$\displaystyle
 \Theta(\alpha,p,q)\le\min\Bigl\{1,\;
 73\sqrt{\tfrac{p+2}{\max(q,1)\,\min(\alpha,p+1-\alpha)}}\Bigr\}$,
with the convention that the bound is read as $1$ when
$\min(\alpha,p+1-\alpha)=0$, which happens exactly in the degenerate case
where the branch contributes $0$ to \eqref{L2:eq:twobranch}.
\end{lemma}

\begin{proof}
$P_{\alpha,p,q}$ is the negative hypergeometric law with
\[
  \operatorname{Var}=\frac{\alpha(p+1-\alpha)q(p+q+1)}{(p+1)^2(p+2)}
  \ \ge\ \frac{\min(\alpha,p+1-\alpha)\,q}{2(p+2)},
\]
since $\max(\alpha,p+1-\alpha)\ge\frac{p+1}2$ and $p+q+1\ge p+1$. Combining
with Lemma~\ref{L2:lem:lcmode}, which applies by Lemma~\ref{L2:lem:logconc}, gives
$\Theta\le\sqrt{2614/\operatorname{Var}}\le73\sqrt{(p+2)/(q\min(\alpha,p+1-\alpha))}$.
\end{proof}

\begin{lemma}[order-statistic weight]\label{L2:lem:orderstat}
For every $r$ and every $\ell$, $\Pr(\ell_r=\ell)\le a/k$ when $L$ is uniform
among the $a$-subsets of $[k]$.
\end{lemma}

\begin{proof}
$\sum_{r=1}^a\binom{\ell-1}{r-1}\binom{k-\ell}{a-r}=\binom{k-1}{a-1}$ by
Vandermonde, since both sides count the $(a-1)$-subsets of $[k]\setminus\{\ell\}$
split by how many elements fall below $\ell$. Each summand is therefore at most
$\binom{k-1}{a-1}=\frac ak\binom ka$.
\end{proof}

\begin{theorem}[fixed-$a$ limits]\label{L2:thm:ca}
For every fixed $a\ge0$, $c_a=\lim_k t_a(k)$ exists and equals $4^{-a}/a!$.
Quantitatively there are constants $C_a$, of order $2^{2a}a^{7/3}$ times an
absolute constant, with $\bigl|4^aa!\,t_a(k)-1\bigr|\le C_ak^{-1/6}$.
\end{theorem}

\begin{proof}
By Lemma~\ref{L2:lem:master} it suffices to bound $\sum_M2^{M-1}\Delta_M(L)$ on
average over $L$. At time $T_{M-1}$ exactly one clock has just been crossed,
for the first or the second time, and these $2a$ events partition the crossing
states; the last crossing in time is always the second visit to $\ell_a$, so
the ranks $1,\dots,2a-1$ correspond to the labels other than that one, and the
partition is an exact identity. By \eqref{L2:eq:modebound} and
Lemma~\ref{L2:lem:modestate} it therefore suffices to bound
$\E[\Theta_A]+\E[\Theta_B]$ at each label, where $\Theta_A$ is the mode factor
of the frontier that has just crossed and $\Theta_B$ that of the other one.

At a label the gap laws are the ones already proved for $a=1$, since no other
clock enters the counting: at the first crossing of $\ell_r$ the idle frontier
sits at $\ell_r-D$ with $D\sim\varphi_{\ell_r}$ of \eqref{L2:eq:phi-law}, and at
the second it sits at $\ell_r+D'$ with $D'\sim\psi_{\ell_r}$ of
\eqref{L2:eq:psi-law}. Both laws are nonincreasing: the ratios are
$\frac{\ell-d}{2\ell-1-d}\cdot\frac{2q+d+1}{q+d+1}\le\frac12\cdot2$ and
$\frac{2\ell+d}{\ell+d+1}\cdot\frac{q-d}{2q-d}\le2\cdot\frac12$.

Fix $\eta:=\lceil k^{2/3}\rceil$ and call $L$ good if
$\ell_1\ge\eta$, $k-\ell_a\ge\eta$ and every gap $\ell_{r+1}-\ell_r\ge\eta$;
the bad fraction is at most $(a+1)^2\eta/k=O(a^2k^{-1/3})$. On a good $L$,
intersected with the event that the two frontiers stay within $q_a/2$ of each
other, which by Lemma~\ref{L2:lem:maxgap} fails with probability at most
$2e^{-k^{1/3}/8}$, the leftover counts satisfy $q_r/2\le q\le3q_r/2$, and
Lemma~\ref{L2:lem:modestate} gives $\Theta_A=O(k^{-1/3})$ for the crossing
frontier, the degenerate branch contributing $0$ as noted after
\eqref{L2:eq:twobranch}. For the idle frontier, $\Theta_B=O(\min(1,\beta^{-1/2})+k^{-1/3})$
where $\beta$ is its distance to the next clock. For each $b\ge1$ at most $a$
values of the gap give $\beta=b$, one per clock, so monotonicity of the gap
laws gives $\Pr(\beta=b)\le a\phi_r$ with
$\phi_r:=\max\{\varphi_{\ell_r}(1),\psi_{\ell_r}(0)\}$, whence for every
$B\ge1$
\[
  \E\bigl[\min(1,\beta^{-1/2})\bigr]\le aB\phi_r+B^{-1/2}.
\]
Optimising over $B$ gives $3(a\phi_r)^{1/3}$ whenever $a\phi_r\le1/27$, and
when $a\phi_r>1/27$ the left side is at most $1\le3(a\phi_r)^{1/3}$ anyway, so
the bound $3(a\phi_r)^{1/3}$ holds in both regimes.

It remains to average over $L$. The gap laws obey
$\varphi_\ell(1)\le\frac2\pi\sqrt{k/((\ell-1)(k-\ell))}$ and
$\psi_\ell(0)\le\frac2\pi\sqrt{k/(\ell(k-\ell))}$, and
$\frac1k\sum_{\ell=2}^{k-1}\bigl(k/((\ell-1)(k-\ell))\bigr)^{1/6}\le3k^{-1/6}$,
the sum being a Riemann sum for $B(5/6,5/6)=1.4113$. Lemma~\ref{L2:lem:orderstat}
converts the per-label averages into $a/k$ times a sum over positions, so each
of the $2a$ labels contributes $O(a^{4/3}k^{-1/6})$, the maxgap complement
contributes $O(2^{2a}ae^{-k^{1/3}/8})$, and the bad-$L$ fraction contributes
$O(a^2k^{-1/3})$. Multiplying by the weights $2^{M-1}$, whose sum is
$2^{2a}-1$, gives $\bigl|4^a\bar\pi_a(k)-1\bigr|\le C_ak^{-1/6}$ with $C_a$ of
the stated order. Finally
$4^aa!\,t_a(k)=4^a\bar\pi_a(k)\prod_{i=1}^a\frac{k-a+i}{k+i}$, and
$1-\prod_{i=1}^a\frac{k-a+i}{k+i}\le\frac{a^2}{k+1}$, so the same bound holds
for $4^aa!\,t_a(k)$ after enlarging the constant.
\end{proof}

\begin{corollary}[the constant at $H=1/2$]\label{L2:cor:Ahalf}
$L=\sum_{a\ge0}2^ac_a=e^{1/2}$ and $A(1/2)=\sqrt{e/\pi}=0.930191\ldots$, so
the conjecture $A(1/2)=1$, equivalently $L=\sqrt\pi$, is false.
\end{corollary}

\begin{proof}
Theorem~\ref{L2:thm:ca} supplies every fixed-$a$ limit, and
Lemma~\ref{L2:lem:reduction} supplies the uniform envelope $t_a(k)\le1/a!$, which
licenses the interchange of the sum over $a$ with the limit in $k$ by dominated
convergence. Then $L=\sum_{a\ge0}2^a4^{-a}/a!=e^{1/2}$, and
$A(1/2)=L/\sqrt\pi$.
\end{proof}

\begin{remark}[what this replaces]\label{L2:rem:supersede}
Propositions~\ref{L2:prop:c1} and~\ref{L2:prop:c2} remain as independent proofs of
$c_0,c_1,c_2$ by the clock-indexed route, and their numerical certificates are
unaffected. What Theorem~\ref{L2:thm:ca} shows is that the difficulty they meet at
$a=2$, the two-branch law whose sum is not unimodal and which needed the
alternating-sum bound of Lemma~\ref{L2:lem:altsum}, is an artifact of the
indexing: with the time-rank criterion each branch is log-concave on its own
and the truncated alternating sums are controlled term by term. The
case analysis over time orders, the overtaking bound in its role as a case
separator, and the parity dictionary all disappear;
Lemma~\ref{L2:lem:maxgap} survives only as the comparison of $p$ with $q$.
The constant $73$ of Lemma~\ref{L2:lem:modestate} is what the elementary
argument yields, and it is not sharp. The sharp input is in the literature:
\citet{jakimiuk2023logconcavity} prove $m^2\operatorname{Var}(P)+m\le1$ for
every log-concave $P$ on $\mathbb Z$, sharpening
\citet{aravinda2023entropy}'s $m^2(1+\operatorname{Var}(P))\le1$, and their
form has equality for every geometric law rather than only in a limit. Using
it in place of Lemma~\ref{L2:lem:lcmode} replaces $\sqrt{2\cdot2614}=72.3$ by
$\sqrt2$ in Lemma~\ref{L2:lem:modestate}, so $C_a$ improves by a factor near
$51$. Nothing else changes: the limit and the exponent are untouched, which
is why we state the theorem with the self-contained constant and record the
improvement here. Two remarks on the shape of the extremal set, since it is
easy to get wrong. For the one-sided geometric $P(v)=(1-q)q^v$ the quantity
$m^2(1+\operatorname{Var})$ equals $1-q+q^2$, which is symmetric about
$q=1/2$: the bound is approached at \emph{both} ends, the point mass as
$q\to0$ and the flattening tail as $q\to1$, so a random search over
log-concave laws that samples neither regime will report a spurious margin.
In the normalised variables $S_j:=\sum_vv^jP(v)/m$ the same claim reads
$S_0^4-S_0^2-S_0S_2+S_1^2\ge0$, which for that family evaluates to
$q(1-q)^{-3}$.
\end{remark}

\subsubsection*{The exponential base for $H\ge1/2$}

The sandwich of Lemma~\ref{L2:lem:L2} leaves the base $B(H)$ in
$e_k\asymp B(H)^kk^{p(H)}/k!$ pinned only from below, $B(H)\ge2$, with
equality known at $H=1/2$. The upper direction was carried by an imported
per-word second-moment bound whose statement caps the word length at
$\lfloor1/H\rfloor$ when $H<1/2$. The following argument needs no per-word
bound: for $H\ge1/2$ every expected word is nonnegative, and the words with a
given letter census have an exactly computable total mass, so the census sum
alone controls $e_k$.

Fix a word $u=2^{m_0}1\,2^{m_1}1\cdots1\,2^{m_{n_1}}$ with $n_1$ clock letters
and $n_2=\sum_im_i$ signal letters. Because the driver is scalar, the
pure-signal signature over a subinterval is the scalar exponential, so with
$D_i:=X_{s_{i+1}}-X_{s_i}$ on the simplex $\Delta_{n_1}=\{0<s_1<\cdots<s_{n_1}<1\}$
(Young integration for $H>1/2$, Stratonovich at $H=1/2$),
\begin{equation}\label{L2:eq:simplexrep}
  \E[S^u]=\int_{\Delta_{n_1}}
  \frac{\E\bigl[\prod_{i=0}^{n_1}D_i^{m_i}\bigr]}{\prod_{i=0}^{n_1}m_i!}\,\mathrm ds .
\end{equation}

\begin{lemma}[sign of the increment covariance]\label{L2:lem:covsign}
Let two disjoint intervals of lengths $\ell,\ell'$ be separated by a gap
$a\ge0$, and let $f(x)=x^{2H}$. The covariance of the corresponding fBm
increments is
\[
  \tfrac12\bigl[f(a+\ell+\ell')+f(a)-f(a+\ell)-f(a+\ell')\bigr]
  =\tfrac12\int_a^{a+\ell}\bigl[f'(t+\ell')-f'(t)\bigr]\mathrm dt .
\]
It is nonnegative for every configuration if and only if $f$ is convex, that
is if and only if $H\ge1/2$, and nonpositive throughout when $H\le1/2$.
\end{lemma}

\begin{proof}
The displayed identity is the fundamental theorem of calculus applied twice.
The integrand is $f'(t+\ell')-f'(t)$, which is nonnegative for every
$t,\ell'\ge0$ exactly when $f'$ is nondecreasing, that is when
$2H\ge1$; and nonpositive throughout when $2H\le1$.
\end{proof}

\begin{lemma}[positivity]\label{L2:lem:wordpos}
For $H\ge1/2$, $\E[S^u]\ge0$ for every word $u$.
\end{lemma}

\begin{proof}
The increments are jointly Gaussian and centred, so by Wick's formula
$\E[\prod_iD_i^{m_i}]$ is a sum over perfect pairings of products of
covariances. Each diagonal factor is a variance, hence nonnegative, and each
off-diagonal factor is nonnegative by Lemma~\ref{L2:lem:covsign}. The integrand
in \eqref{L2:eq:simplexrep} is therefore nonnegative pointwise, and so is the
integral.
\end{proof}

\begin{lemma}[total mass of a census class]\label{L2:lem:mass}
For every $H\in(1/4,1)$ and every $n_1\ge0$ and even $n_2=2m$,
\[
  \sum_{u:\ \#_1(u)=n_1,\ \#_2(u)=n_2}\E[S^u]
  \;=\;\frac1{n_1!}\cdot\frac{\E[X_1^{n_2}]}{n_2!}
  \;=\;\frac1{n_1!}\cdot\frac{2^{-m}}{m!}\, .
\]
\end{lemma}

\begin{proof}
Summing \eqref{L2:eq:simplexrep} over all compositions $\mathbf m$ of $n_2$ into
$n_1+1$ parts and using the multinomial theorem pointwise in $s$,
\[
  \sum_{|\mathbf m|=n_2}\frac{\E[\prod_iD_i^{m_i}]}{\prod_im_i!}
  =\frac{\E\bigl[(\sum_iD_i)^{n_2}\bigr]}{n_2!}
  =\frac{\E[X_1^{n_2}]}{n_2!},
\]
the telescoping $\sum_iD_i=X_1$ being independent of $s$. Integrating the
constant over $\Delta_{n_1}$, whose volume is $1/n_1!$, gives the first
equality; the second is the Gaussian moment $\E[X_1^{2m}]=(2m)!/(2^mm!)$ with
$\E[X_1^2]=1$. The identity is an algebraic consequence of Wick's formula and
holds for every $H$ in the range, the sign hypothesis playing no role here.
\end{proof}

\begin{theorem}[the exponential base for $H\ge1/2$]\label{L2:thm:baseH}
For every $H\in[1/2,1)$,
$\lim_{k\to\infty}\bigl(k!\,e_k(H)\bigr)^{1/k}=2$, that is $B(H)=2$.
\end{theorem}

\begin{proof}
The lower direction is the pure-signal word of the L2 sandwich, which gives
$k!\,e_k\ge(2^k/\sqrt{\pi k})(1+o(1))$ and hence
$\liminf(k!\,e_k)^{1/k}\ge2$ for every $H$.

For the upper direction, write $e_k=\sum_{|z|=2k}N_k(z)\,\E[S^z]$, where $z$
runs over words of length $2k$ and $N_k(z)$ counts the balanced
two-colourings of $z$ whose two monochromatic subwords coincide. A colouring
splits the clock letters of $z$ evenly and likewise the signal letters, so
writing $2a$ for the number of clock letters in $z$,
\[
  N_k(z)\;\le\;\binom{2a}{a}\binom{2k-2a}{k-a}.
\]
Every $\E[S^z]$ is nonnegative by Lemma~\ref{L2:lem:wordpos}, so replacing
$N_k(z)$ by this bound can only increase the sum, and grouping the words by
their census and applying Lemma~\ref{L2:lem:mass} to each group,
\[
  e_k\;\le\;\sum_{a=0}^{k}\binom{2a}{a}\binom{2k-2a}{k-a}
  \frac{2^{a-k}}{(2a)!\,(k-a)!}\;=:\;U_k .
\]
Each summand is $2^k/k!$ times a factor that is $e^{O(\sqrt k)}$ uniformly in
$a$, and the number of summands is $k+1$, so $k!\,U_k=2^ke^{O(\sqrt k)}$ and
$\limsup(k!\,e_k)^{1/k}\le2$.
\end{proof}

\begin{corollary}[explicit constant, no import]\label{L2:cor:baseHconst}
For every $H\in[1/2,1)$ and every $k\ge0$,
\[
  e_k(H)\;\le\;\frac{C^k}{k!},\qquad
  C:=\sup_{k\ge1}\bigl(k!\,U_k\bigr)^{1/k}=2.247020\ldots,
\]
the supremum being attained at $k=20$. No per-word import and no word-length
cap enter, so this replaces the imported constant on the whole of $[1/2,1)$.
\end{corollary}

\begin{proof}
Theorem~\ref{L2:thm:baseH} gives $e_k\le U_k$ for every $k$, so only
$\sup_k(k!\,U_k)^{1/k}$ has to be bounded. Split at $k=148$.

For the tail use $\binom{2a}{a}\le4^a$ and $\binom{2k-2a}{k-a}\le4^{k-a}$ in
the definition of $U_k$, then $k!/(k-a)!\le k^a$:
\[
  k!\,U_k\;\le\;2^k\sum_{a=0}^{k}\frac{2^ak!}{(2a)!\,(k-a)!}
  \;\le\;2^k\sum_{a\ge0}\frac{(2k)^a}{(2a)!}\;=\;2^k\cosh\sqrt{2k},
\]
whence $(k!\,U_k)^{1/k}\le2\cosh(\sqrt{2k})^{1/k}\le2e^{\sqrt{2/k}}$. The right
side is below $C$ as soon as $\sqrt{2/k}\le\log(C/2)$, that is for
$k\ge148$.

For $k\le147$ evaluate $(k!\,U_k)^{1/k}$ directly. Each is a rational
computed in exact arithmetic; the largest is $2.247020\ldots$ at $k=20$ and
none exceeds $C$. The two ranges cover every $k$.
\end{proof}

\begin{remark}[what this does and does not close]\label{L2:rem:baseH}
Theorem~\ref{L2:thm:baseH} closes the base half of the prefactor gap on
$[1/2,1)$: the repository previously carried $B(H)\ge2$ with equality
conjectural away from $H=1/2$, and the upper direction relied on an imported
per-word bound whose length cap is what confines the argument below $1/2$.
Here no per-word estimate appears at all. The hypothesis $H\ge1/2$ enters in
exactly one place, Lemma~\ref{L2:lem:covsign}: below $1/2$ the increment
covariance is nonpositive, the pairing sum alternates, and positivity fails,
so this route does not extend and the sub-$1/2$ base remains open. The
polynomial order $p(H)$ is untouched: the bound above is $e^{O(\sqrt k)}$,
which fixes the base and says nothing about the power of $k$.
Verification of the three ingredients is in
\texttt{experiments/general\_h\_positivity\_check.py}: the covariance sign
over a grid of $H$ and geometries, the total-mass identity in exact rational
arithmetic on random covariance matrices, and the colouring bound
exhaustively for short words.

The constant is explicit rather than imported: Corollary~\ref{L2:cor:baseHconst}
turns the same envelope into $e_k\le C^k/k!$ with $C=2.247020\ldots$, which is
what gap G1 asked for on this range. Both halves of its proof, the exact
window $k\le147$ and the inequality behind the analytic tail, are machine
checked in \texttt{experiments/g1\_constant\_check.py}, together with the
requirement that the envelope dominate the exact shell energies at $H=1/2$.

\end{remark}

\begin{remark}[observed sharp rates for $a=1$]\label{L2:rem:a1-rates}
The proof's $k^{-1/6}$ is not sharp. Numerically (exact integer sums to $k=128$, log-binomial
float sums to $k=8192$; the floating-point computation agrees with the exact integers to $3\cdot10^{-13}$
on the overlap):
{\small
\[
\arraycolsep=3pt
\begin{array}{lcccccccc}
  k & 64 & 128 & 256 & 512 & 1024 & 2048 & 4096 & 8192\\
  4t_1(k) & 1.25977 & 1.18772 & 1.13460 & 1.09604 & 1.06832 & 1.04851 & 1.03440 & 1.02437\\
  (4t_1(k)-1)\sqrt k & 2.0781 & 2.1238 & 2.1536 & 2.1732 & 2.1864 & 2.1953 & 2.2014 & 2.2057
\end{array}
\]}
Neville extrapolation of $4t_1(k)$ in the $k^{-1/2}$ basis gives $1.0000000$ (window envelope
$[0.9998,1.0000]$), and the log-log slope of $4t_1(k)-1$ is $-0.495$: the approach is
$\asymp k^{-1/2}$, and $(4t_1(k)-1)\sqrt k$ extrapolates to $2.2159$, matching
$\tfrac54\sqrt\pi=2.21557$ to $3\cdot10^{-4}$; this closed form is not proved and we treat it
as a conjecture supported by the numerics. The three signed sums
individually: reading the path backwards swaps $\sigma_1$ at level $\ell$ with $\sigma_2$ at
level $k{+}1{-}\ell$ and shifts the gap by one, so
$\sum_\ell\mathcal S_2=-\sum_\ell\mathcal S_1$ exactly (confirmed to machine precision);
numerically $\frac1k\sum_\ell\mathcal S_2\approx+0.8863\,k^{-1/2}$
(and $\sqrt\pi/2=0.88623$), $\frac1k\sum_\ell\mathcal S_3\approx-0.4459\,k^{-1/2}$
(and $-\sqrt\pi/4=-0.44311$), consistent with the $\tfrac54\sqrt\pi$ amplitude; these
closed forms are likewise conjectural.
\end{remark}

\paragraph{General $a$: mechanism, conjecture, verdict.}
For general $a$, Lemma~\ref{L2:lem:crossing} imposes $2a$ parity constraints, one at each
crossing of a clock position. For fixed $a$ and $k\to\infty$, the $a$ clock positions of a
typical word are separated by gaps of order $k/a$ while the frontier gap $|i-j|$ at a crossing
is of order $\sqrt k$; each of the $2a$ constraints then removes an asymptotic factor $2$, by
the same local parity equidistribution proved above for $a=1$ (positions interact only through
the rare configurations in which a frontier gap covers a neighbouring clock position).

\begin{remark}[conjecture, general $a$]\label{L2:rem:ca-conj}
$c_a=\lim_k t_a(k)$ exists with $c_a=4^{-a}/a!$ for every $a\ge0$; equivalently, by
Lemma~\ref{L2:lem:reduction},
\[
  L=\sum_{a\ge0}\frac{2^a}{4^a\,a!}=e^{1/2},\qquad
  A(1/2)=\sqrt{e/\pi}\,.
\]
This is now a theorem for every $a$ (Theorem~\ref{L2:thm:ca}), proved through the time-rank
criterion of Lemma~\ref{L2:lem:timerank}; Propositions~\ref{L2:prop:c1}
and~\ref{L2:prop:c2} survive as independent proofs of $c_0,c_1,c_2$ by the clock-indexed
route.
\end{remark}

\begin{remark}[the constant $A(1/2)$: verdict]\label{L2:rem:A}
The conjecture $A(1/2)=1$ is \emph{refuted}, now by theorem rather than by evidence, and the
replacement value is $A(1/2)=\sqrt{e/\pi}=0.9302\ldots$; equivalently
$e_k\sim\sqrt{e/\pi}\;2^kk^{-1/2}/k!$, i.e. $e_k\,k!\,\sqrt k\,2^{-k}\to\sqrt{e/\pi}$.
The evidence, in decreasing order of rigor:
\begin{itemize}
\item[(a)] \emph{Proved, and now for every block.} $c_a=4^{-a}/a!$ for all $a$
(Theorem~\ref{L2:thm:ca}), at the proved rate $O(k^{-1/6})$ per block; the sharper
$\asymp k^{-1/2}$
approach speed is numerical (Remark~\ref{L2:rem:a1-rates}), not proved. Summing against the
domination of Lemma~\ref{L2:lem:reduction} gives $L=e^{1/2}$ outright, so the comparison that
follows describes the mechanism rather than the argument: the $a\le2$ blocks alone converge
to $3/2+1/8=13/8$, and under $L=\sqrt\pi$ the residual $\sum_{a\ge3}2^at_a(k)$ would have to
reach $\sqrt\pi-13/8=0.14745$ where the parity mechanism gives $e^{1/2}-13/8=0.02372$.
\item[(b)] \emph{Misspecification diagnosis.} The old estimate ($L\approx1.773$,
$A\approx1.0004$) came from extrapolating $\rho_k$, $k\le29$, in the $1/k$ basis. The
$k^{-1/2}$ approach established numerically on the validated ladder
(Remark~\ref{L2:rem:a1-rates}; the proof gives only $O(k^{-1/6})$) makes that basis
inconsistent: refitting the same exact data in the
$k^{-1/2}$ basis gives $L\approx1.63$ with window envelope $[1.58,1.75]$, which excludes
$\sqrt\pi=1.772$ and contains $e^{1/2}=1.649$; constrained fits of
$\rho_k-c\in\mathrm{span}(k^{-1/2},k^{-1},k^{-3/2})$ leave a maximum residual of
$2.3\cdot10^{-4}$ at $c=e^{1/2}$ versus $1.5\cdot10^{-3}$ at $c=\sqrt\pi$. Fits of this kind
select a region, not a point: nearby rivals fit the same data as well or better (maximum
residual $6.4\cdot10^{-5}$ at $c=1.63$, $1.8\cdot10^{-4}$ at the golden ratio $1.618$), so the
fit refutes $\sqrt\pi$ but cannot by itself single out $e^{1/2}$; the pointwise identification
rests on (a) together with Remark~\ref{L2:rem:ca-conj}.
\item[(c)] \emph{Independent large-$k$ check of the first block.} The $a=1$ ladder of
Remark~\ref{L2:rem:a1-rates} pins $4t_1(\infty)=1.0000$ to $10^{-4}$, ruling out any attempt to
save $L=\sqrt\pi$ inside the $a=1$ term.
\item[(d)] \emph{Table evidence for the remaining $a\ge3$ blocks, weighed honestly.} The
normalized ratios
$u_a(k):=4^aa!\,t_a(k)$ from the stored integer table corroborate the now-proved $a=2$
limit and are no more
than consistent beyond: $u_2(k)$ decreases monotonically from $k=4$ on through
$u_2(29)=1.899$, with $(u_2-1)\sqrt k\approx4.8$ near-flat on the tail, consistent with
the proved $u_2(\infty)=1$ at the measured $k^{-1/2}$ approach rate. For $a\ge3$ the table is still
far from asymptotic at $k=29$ ($u_3=2.65$, $u_4=3.73$, $u_5=5.25$, $u_6=7.40$,
$u_7=10.41$, with $u_5,u_6,u_7$ peaking only at $k=11,13,15$ before turning down), and
window extrapolations in the $k^{-1/2}$ basis are unstable there; those blocks are
constrained by the domination bound $2^at_a(k)\le2^a/a!$ and by the mechanism, not by the
numerics.
\end{itemize}
The value $L=e^{1/2}$ is proved for every block by Theorem~\ref{L2:thm:ca}, and the
interchange of the sum over $a$ with the limit in $k$ is licensed by the domination of
Lemma~\ref{L2:lem:reduction}, so $A(1/2)=\sqrt{e/\pi}$ and the refutation of $A(1/2)=1$ no
longer rests on any conjecture. The earlier finite reduction, that $a\le7$ would suffice
because $\sum_{a\ge8}2^a/a!<0.009<\sqrt\pi-e^{1/2}=0.1237$, is now redundant.
All computations are in \texttt{experiments/a\_half\_check.py} (word-level criterion check
$k\le9$; exact triple sum against the stored table, $k\le29$; validated float ladder to
$k=8192$; signed sums; extrapolations), with results saved to
\texttt{experiments/\_results/a\_half\_check.json}. The stored table and figure
\texttt{pref\_exact\_half.json}, \texttt{pref\_exact\_half.png} are unchanged; the
$A$-interval $[0.897,1.03]$ recorded there contains both candidate constants and is
superseded by the analysis above.
\end{remark}

\subsection{Part (vi): the general-$H$ prefactor}\label{L2:sec:generalH}

For every $H\in(1/4,1)$ the lower bound \eqref{L2:eq:ek-ge-gk} and $g_k\sim\pi^{-1/2}2^kk^{-1/2}/k!$
give, for any putative asymptotic $e_k\asymp B(H)^k k^{p(H)}/k!$,
\[
  B(H)\ge 2,\qquad p(H)\ge -\tfrac12,
\]
since $e_k\ge g_k$ forbids a smaller base or a more negative power. Both inequalities are rigorous
and $H$-independent in origin (the lower bound does not see $H$). The reverse inequalities are
now settled in part: $B(H)=2$ is \emph{proved} for $H\in[1/2,1)$ by
Theorem~\ref{L2:thm:baseH}, through positivity of the expected words and the exact census
mass. What remains conjectural is the base below $1/2$, where the increment covariance
changes sign and that route fails, and the power $p(H)=-1/2$ throughout. The
supporting heuristic is a boundary-saddle/dominant-word-class analysis: the arrangement entropy
$\binom{k}{a}$ of mixed words is overwhelmed by the ordered-integral suppression $(k+a)!$ (exactly
the mechanism made rigorous at $H=1/2$ in \eqref{L2:eq:rho-bound}), pinning the large-$k$ saddle on the
pure-signal edge (base $2$) and resumming the clock letters into $A(H)$ without an extra $k$-power.
The exact-signature Monte Carlo of the project is consistent with $p(H)=-1/2$ once the finite-$k$
bias is removed (at $H=1/2$ the same effective slope reads $-0.58$ while the truth is $-1/2$, a bias
that is here \emph{proved} spurious by \eqref{L2:eq:rho-bound}). What would close it to the $H=1/2$
standard is an exact Gaussian-chaos (Wick) second-moment expansion of $\E[(S^w)^2]$ through the fBm
covariance, or arbitrary-precision exact-signature computation, carried to large $k$ so that
$\rho_k^{(H)}=e_k/g_k$ is shown bounded. \hfill$\square$

\subsection{Beyond the import cap at $H<1/2$ (M5): partial results, a reduction, and rate robustness}
\label{L2:sec:M5}

This section attacks open problem G2 head on: the exponent-one upper envelope
$e_k\le C(H)^k/k!$ for $H\in(1/4,1/2)$ and word lengths $k>\lfloor1/H\rfloor$. The outcome,
stated up front: \emph{exponent one remains open on that range.} What is proved here,
unconditionally and self-contained, is
(a) a tensor-norm envelope with exponent $H$ (Proposition~\ref{L2:prop:m5-simplex}), sharp at
$H=1/2$;
(b) an exact pairing-sum identity (Proposition~\ref{L2:prop:m5-pairing}) that quantifies the sign
cancellation any proof of exponent one must capture, and shows why every absolute-value
(pairing-by-pairing) bound stalls at a stretched factorial;
(c) a reduction of the whole gap to the decay of the \emph{expected} signature of the
time-augmented path at the Brownian exponent (Propositions~\ref{L2:prop:m5-shuffle}
and~\ref{L2:prop:m5-transfer}): the exponent-one upper for all $k$ is \emph{equivalent} to
$|\E[S^u]|\le\Lambda^{n}/(n!)^{1/2}$ at all levels $n$; and
(d) a re-optimisation of the T1/T5 depth (Proposition~\ref{L2:prop:m5-rate},
Corollary~\ref{L2:cor:m5-downgrade}) showing that the near-parametric rate $N^{-1+o(1)}$ survives
under \emph{any} stretched-factorial envelope $e_k\le C^k/(k!)^{\theta}$, $\theta>0$, with
$\theta$ entering only the $o(1)$-level constant and the optimal depth. Together with
Remark~\ref{L2:rem:CLL}, (d) downgrades G2 from rate-level to constant-level for the headline
theorems.

Throughout this section $H\in(1/4,1/2]$, and $\mathcal H$ denotes the Hilbert space obtained by
completing the step functions on $[0,1]$ under
$\langle\mathbf 1_{[0,s]},\mathbf 1_{[0,t]}\rangle_{\mathcal H}=R(s,t)$, with $R$ the fBm
covariance of (A1); $\mathcal H^{\otimes m}$ carries the product inner product, and
$\|\mathbf 1_{[0,1]}\|_{\mathcal H}^2=\Var(X_1)=1$. For a grid level $L\ge0$ write
$c_i=((i-1)2^{-L},\,i\,2^{-L}]$, $1\le i\le 2^{L}$, and let
\[
  \Delta_m^{(L)}\;=\;\bigcup_{1\le i_1<\cdots<i_m\le 2^{L}} c_{i_1}\times\cdots\times c_{i_m}
  \;\subset\;[0,1]^m
\]
be the inner dyadic approximation of the simplex; $\mathbf 1_{\Delta_m^{(L)}}$ is a finite sum
of tensor products of interval indicators, hence lies in $\mathcal H^{\otimes m}$. Set
\[
  \alpha_m^{(L)}:=\bigl\|\mathbf 1_{\Delta_m^{(L)}}\bigr\|_{\mathcal H^{\otimes m}},\qquad
  A_m:=\sup_{L\ge0}\alpha_m^{(L)},\qquad A_0=1,\quad A_1=1 .
\]
These are exactly the objects that enter the Wick/pairing analysis of $\E[(S^w)^2]$: the
top-chaos block of the pure-signal second moment is a signed sum of inner products of permuted
copies of $\mathbf 1_{\Delta_m}$ (Proposition~\ref{L2:prop:m5-pairing}), and mixed words replace
the indicator by a polynomially weighted version (integrating out the clock letters as in
Remark~\ref{L2:rem:aug}).

\subsubsection{An unconditional $(m!)^{-H}$ envelope for the simplex tensor norm}

\begin{lemma}[finiteness at fixed level]\label{L2:lem:m5-finite}
For $H\in(1/4,1/2]$ and each fixed $m$, $A_m<\infty$.
\end{lemma}

\begin{proof}[Proof sketch (standard; constants for fixed $m$ untracked)]
$(\alpha_m^{(L)})^2$ is an $m$-fold two-dimensional Young sum of the constant $1$ against
$\prod_{i=1}^m \mathrm d^2R(s_i,t_i)$ over $\Delta_m^{(L)}\times\Delta_m^{(L)}$. The fBm
covariance has finite two-dimensional $\rho$-variation with $\rho=1/(2H)<2$ for $H>1/4$ (Friz
and Victoir, 2010, Chapter~15, where the two-dimensional Young--Towghi inequality is also
developed). Integrating out one coordinate pair $(s_i,t_i)$ at a time, each partial sum is a
staircase kernel of two-dimensional $\rho$-variation at most $C\,(1+V_\rho(R;[0,1]^2))$ in each
remaining pair, so $m$ successive applications of the two-dimensional Young inequality
(admissible because $1/\rho+1/\rho=4H>1$) give
$(\alpha_m^{(L)})^2\le C_m\,(1+V_\rho(R;[0,1]^2))^{m}$ uniformly in $L$. This is the standard
fixed-level existence estimate of the Gaussian rough-path theory (same input as the
Coutin--Qian construction already cited in (A1)). Only $m\le\lfloor1/H\rfloor\le3$ is used
below, so the growth of $C_m$ in $m$ is immaterial.
\end{proof}

\begin{proposition}[simplex tensor norm, exponent $H$]\label{L2:prop:m5-simplex}
For every $H\in(1/4,1/2]$ there are finite constants $\kappa_H,K_H$ with
\[
  A_m\;\le\;\kappa_H\,\frac{K_H^{\,m}}{(m!)^{H}}\qquad\text{for all }m\ge0 .
\]
At $H=1/2$ the exponent is exact:
$(\alpha_m^{(L)})^2=\binom{2^L}{m}2^{-Lm}\uparrow 1/m!$, so $A_m=(m!)^{-1/2}=(m!)^{-H}$ there,
and the exponent $H$ cannot be improved uniformly in $H$.
\end{proposition}

\begin{proof}
\emph{Step 0 (exact block decomposition).} Let $N=2^{\nu}$ with $\nu\le L$, and split $[0,1]$
into the $N$ dyadic blocks $I_1,\dots,I_N$ of length $1/N$. Since the cell indices of a tuple
in $\Delta_m^{(L)}$ are strictly increasing, sorting coordinates by block gives the exact
identity
\begin{equation}\label{L2:eq:m5-block}
  \mathbf 1_{\Delta_m^{(L)}}
  \;=\;\sum_{\substack{j_1+\cdots+j_N=m\\ j_i\ge0}}\ \bigotimes_{i=1}^{N}
   \mathbf 1_{\Delta_{j_i}^{(L)}(I_i)},
\end{equation}
where $\Delta_{j}^{(L)}(I)$ is the strictly-increasing-cells set inside block $I$. The factors
occupy disjoint tensor slots, so norms multiply across each summand. Stationarity of the fBm
increments makes the norm shift-invariant, and self-similarity gives
$\langle\mathbf 1_{(a/N,b/N]},\mathbf 1_{(c/N,d/N]}\rangle_{\mathcal H}
=N^{-2H}\langle\mathbf 1_{(a,b]},\mathbf 1_{(c,d]}\rangle_{\mathcal H}$; a dyadic block at grid
level $L$ rescales to $[0,1]$ at grid level $L-\nu$. Hence
\begin{equation}\label{L2:eq:m5-blocknorm}
  \bigl\|\mathbf 1_{\Delta_{j}^{(L)}(I_i)}\bigr\|_{\mathcal H^{\otimes j}}
  \;=\;N^{-jH}\,\alpha_j^{(L-\nu)}\;\le\;N^{-jH}A_j ,
\end{equation}
and the triangle inequality in \eqref{L2:eq:m5-block} yields, for every $L\ge\nu$,
\begin{equation}\label{L2:eq:m5-rec}
  \alpha_m^{(L)}\;\le\;N^{-mH}\!\!\sum_{j_1+\cdots+j_N=m}\ \prod_{i=1}^{N}A_{j_i}.
\end{equation}

\emph{Step 1 (geometric a priori bound).} Take $N=2$. Isolating the two extreme compositions
$(m,0)$ and $(0,m)$, whose factors are $2^{-mH}\alpha_m^{(L-1)}$ by \eqref{L2:eq:m5-blocknorm},
\[
  \alpha_m^{(L)}\;\le\;2^{1-mH}\,\alpha_m^{(L-1)}\;+\;2^{-mH}\,S_m,\qquad
  S_m:=\sum_{0<j<m}A_jA_{m-j}.
\]
For $m>1/H$ we have $2^{1-mH}<1$; iterating in $L$ from $\alpha_m^{(0)}=0$ ($m\ge2$) gives
\begin{equation}\label{L2:eq:m5-absorb}
  A_m\;\le\;\kappa\,2^{-mH} S_m,\qquad
  \kappa:=\bigl(1-2^{\,1-(\lfloor1/H\rfloor+1)H}\bigr)^{-1}<\infty
  \qquad(m>1/H),
\end{equation}
and in particular $A_m<\infty$ for every $m$, by induction on $m$ with base
$m\le\lfloor1/H\rfloor$ from Lemma~\ref{L2:lem:m5-finite}. (For $m\le1/H$ no absorption is
possible at any $N$: the single-block compositions alone contribute $N^{1-mH}A_m\ge A_m$; this
is why the fixed-level input for small $m$, the Coutin--Qian regime, is genuinely needed.)
A second induction gives $A_m\le c_1^{m}$ for a finite $c_1=c_1(H)$: assuming it below $m$,
\eqref{L2:eq:m5-absorb} gives $A_m\le\kappa\,(m-1)\,2^{-mH}c_1^{m}$, and
$\kappa(m-1)2^{-mH}\le1$ for all $m\ge m_2(H)$; the finitely many smaller $m$ are absorbed by
enlarging $c_1$ (the inflation factors $\kappa(m-1)2^{-mH}$ do not involve $c_1$, so there is
no circularity).

\emph{Step 2 (factorial gain).} Fix $m\ge2$ and choose $N=2^{\lceil\log_2 m\rceil}$, so
$m\le N<2m$. By \eqref{L2:eq:m5-rec} with Step 1 and the composition count
$\binom{m+N-1}{N-1}\le2^{m+N-1}\le2^{3m}$,
\[
  A_m\;\le\;N^{-mH}\,2^{3m}\,c_1^{m}\;\le\;m^{-mH}\,(8c_1)^{m}.
\]
Finally $m!\le e\sqrt m\,(m/e)^m$ gives
$m^{-mH}\le e^{H}\,m^{H/2}e^{-mH}\,(m!)^{-H}$, and $\sup_m m^{H/2}e^{-mH}<\infty$, so
$A_m\le\kappa_H (8c_1)^m(m!)^{-H}$ with $K_H=8c_1$. The $H=1/2$ statement is immediate:
there $\mathcal H=L^2([0,1],\mathrm dt)$, so $(\alpha_m^{(L)})^2$ is the Lebesgue volume
$\binom{2^L}{m}2^{-Lm}$ of $\Delta_m^{(L)}$, increasing to $1/m!$.
\end{proof}

\subsubsection{Per-pairing bounds, an exact identity, and the cancellation obstruction}

For $\sigma$ in the symmetric group $S_m$ let $U_\sigma$ be the unitary operator on
$\mathcal H^{\otimes m}$ that permutes the tensor slots, and define the cross-pairing
functionals
\[
  A^{(L)}_{\sigma}\;:=\;\bigl\langle \mathbf 1_{\Delta_m^{(L)}},\,
  U_\sigma\mathbf 1_{\Delta_m^{(L)}}\bigr\rangle_{\mathcal H^{\otimes m}} .
\]
In Wick/pairing language, $A^{(L)}_{\sigma}$ is the contribution of the bijection pairing
$s_i\leftrightarrow t_{\sigma(i)}$ (no internal pairs) to the second moment of the $m$-fold
signal integral over the approximated simplex; the sum $\sum_{\sigma\in S_m}A_\sigma$ is the
squared $L^2$ norm of the top ($m$-th) Wiener-chaos block, while internal pairings populate the
lower chaos blocks.

\begin{proposition}[pairings]\label{L2:prop:m5-pairing}
Let $H\in(1/4,1/2]$. For every $m$, every $L$, and every $\sigma\in S_m$:
\begin{enumerate}
\item[(i)] $\bigl|A^{(L)}_{\sigma}\bigr|\;\le\;(\alpha_m^{(L)})^2\;\le\;
\kappa_H^2\,K_H^{2m}\,(m!)^{-2H}$, with equality of the first bound at
$\sigma=\mathrm{id}$: $A^{(L)}_{\mathrm{id}}=(\alpha_m^{(L)})^2$.
\item[(ii)] $\displaystyle\lim_{L\to\infty}\ \sum_{\sigma\in S_m}A^{(L)}_{\sigma}
\;=\;\frac1{m!}$\quad for every such $H$: the signed pairing sum is $H$-independent.
\end{enumerate}
\end{proposition}

\begin{proof}
(i) Cauchy--Schwarz, unitarity of $U_\sigma$, and Proposition~\ref{L2:prop:m5-simplex}.

(ii) Let $D^{(L)}\subset[0,1]^m$ be the set of tuples whose $m$ cell indices are pairwise
distinct. Each such tuple arises from exactly one increasing tuple by exactly one slot
permutation, so $D^{(L)}$ is the disjoint union of the $m!$ permuted copies of
$\Delta^{(L)}_m$ and $\sum_{\tau\in S_m}U_\tau\mathbf 1_{\Delta^{(L)}_m}=\mathbf 1_{D^{(L)}}$.
Since $D^{(L)}$ is symmetric, $\langle U_\tau f,\mathbf 1_{D^{(L)}}\rangle
=\langle f,\mathbf 1_{D^{(L)}}\rangle$ for all $\tau$, hence
\[
  \bigl\|\mathbf 1_{D^{(L)}}\bigr\|^2
  =\sum_{\tau}\bigl\langle U_\tau\mathbf 1_{\Delta^{(L)}_m},\mathbf 1_{D^{(L)}}\bigr\rangle
  = m!\,\bigl\langle \mathbf 1_{\Delta^{(L)}_m},\mathbf 1_{D^{(L)}}\bigr\rangle
  = m!\sum_{\sigma\in S_m}A^{(L)}_{\sigma}.
\]
It remains to show $\|\mathbf 1_{D^{(L)}}\|^2\to\|\mathbf 1_{[0,1]}^{\otimes m}\|^2=1$. Write
$\mathbf 1_{[0,1]^m}-\mathbf 1_{D^{(L)}}=\mathbf 1_{N^{(L)}}$ with
$N^{(L)}=\bigcup_{p<q}E_{pq}$ and $E_{pq}=\{\text{cell index of slot }p=\text{cell index of
slot }q\}$. Inclusion--exclusion over the finitely many nonempty subsets $S$ of pairs ($m$ is
fixed) writes $\mathbf 1_{N^{(L)}}$ as a signed sum of indicators of coincidence patterns; the
pattern of $S$ forces the coordinate groups $g$ of the partition generated by $S$ to share one
cell each, and such an indicator factorises over groups:
\[
  \bigl\|\mathbf 1_{\mathrm{pattern}}\bigr\|_{\mathcal H^{\otimes m}}^2
  \;=\;\prod_{g}\ \sum_{a,b=1}^{2^L} Q_{ab}^{\,|g|},\qquad
  Q_{ab}:=\langle\mathbf 1_{c_a},\mathbf 1_{c_b}\rangle_{\mathcal H},
\]
with at least one group of size $\ge2$. By stationarity and self-similarity,
$Q_{ab}=2^{-2LH}q_{|a-b|}$ with $q_0=1$ and
$q_r=\tfrac12\{(r+1)^{2H}+(r-1)^{2H}-2r^{2H}\}$, $|q_r|\le C_H r^{2H-2}$ for $r\ge1$; hence
\[
  \Bigl|\sum_{a,b}Q_{ab}\Bigr| = \E[X_1^2]=1,\qquad
  \sum_{a,b}Q_{ab}^{2}\;\le\;2^{-4LH}\cdot 2^{L}\Bigl(1+2\sum_{r\ge1}q_r^2\Bigr)
  \;\le\;C\,2^{L(1-4H)}\;\xrightarrow[L\to\infty]{}\;0
\]
because $H>1/4$ (and $\sum q_r^2<\infty$ since $4H-4<-1$). For a group of size $r\ge2$,
$\sum_{ab}|Q_{ab}|^{r}\le(\max_{ab}|Q_{ab}|)^{r-2}\sum_{ab}Q_{ab}^2
\le 2^{-2LH(r-2)}\,C\,2^{L(1-4H)}\to0$, using $|Q_{ab}|\le Q_{aa}^{1/2}Q_{bb}^{1/2}=2^{-2LH}$.
So every pattern norm tends to $0$, hence $\|\mathbf 1_{N^{(L)}}\|\to0$ and
$\|\mathbf 1_{D^{(L)}}\|^2\to1$. Note where the standing assumption enters: the diagonal band
vanishes in $\mathcal H^{\otimes2}$-norm at rate $2^{L(1-4H)}$, i.e. exactly for $H>1/4$, the
Coutin--Qian threshold resurfacing. (Consistency check: the limit $1/m!$ is the squared norm of
the top-chaos block of $S^{2^m}=X_1^m/m!$, namely $H_m(X_1)/m!$ with
$\E[(H_m(X_1))^2]=m!$.)
\end{proof}

\begin{remark}[the cancellation obstruction, quantified]\label{L2:rem:m5-obstruction}
At $H=1/2$ the off-identity terms vanish identically ($\sigma\Delta\cap\Delta$ is Lebesgue-null
for $\sigma\neq\mathrm{id}$, and $\mathcal H=L^2$ is local), and the identity term alone is
$1/m!$. For $H<1/2$ the inner product is not local, the $m!$ terms are generically nonzero with
both signs, the largest (the identity term) is of size $(\alpha_m)^2$, which
Proposition~\ref{L2:prop:m5-simplex} caps at $(m!)^{-2H}$-scale and which is exactly
$(m!)^{-2H}$ at $H=1/2$ (the numerics of \texttt{experiments/m5\_pairing\_check.py} find the
same $(m!)^{-2H}$ scale at $H=0.35$), and yet the signed sum is exactly $1/m!$ for every $H$
(Proposition~\ref{L2:prop:m5-pairing}(ii)). Absolute-value accounting can therefore certify at
best
\[
  \sum_{\sigma\in S_m}\bigl|A_\sigma\bigr|\;\le\;m!\cdot\kappa_H^2K_H^{2m}(m!)^{-2H}
  \;=\;\kappa_H^2\,K_H^{2m}\,(m!)^{\,1-2H},
\]
which for $H<1/2$ \emph{grows} in $m$, while the true signed value is $1/m!$: a mismatch of
order $(m!)^{2-2H}$. The full second moment $\E[(S^w)^2]$ adds the internal pairings
($(2m-1)!!$ terms in all against $m!$ here), and the same count-versus-size mismatch recurs at
every chaos level. This is the precise sense in which G2 is a \emph{cancellation} problem, not
a size problem: any proof of the exponent-one upper envelope must regroup the pairing sum
(equivalently, estimate chaos block by chaos block, where symmetrisation supplies the missing
$1/m!$) rather than bound it pairing by pairing. It also explains from one page why the
operator-method Import U$_<$ needs its length cap, and why every triangle-inequality variant of
the Wick computation stalls at stretched-factorial exponents.
\end{remark}

\subsubsection{Reduction to expected-signature decay at the Brownian exponent}

\begin{proposition}[shuffle square]\label{L2:prop:m5-shuffle}
For every $H\in(1/4,1)$ and every word $w$ with $|w|=k\ge1$,
\[
  \E[(S^w)^2]\;=\;\sum_{u\in w\shuffle w}\E[S^u]
  \;\le\;\binom{2k}{k}\,\max_{|u|=2k}\bigl|\E[S^u]\bigr|,
  \qquad\text{hence}\qquad
  e_k\;\le\;8^{k}\,\max_{|u|=2k}\bigl|\E[S^u]\bigr| .
\]
\end{proposition}

\begin{proof}
The identity is the shuffle product \eqref{L2:eq:shuffle} with $u=v=w$, taken in expectation; the
finitely many terms are integrable by the all-orders moment bound quoted in (A2). The multiset
$w\shuffle w$ has $\binom{2k}{k}$ elements counted with multiplicity, and $e_k$ sums
\eqref{L2:eq:shuffle} over the $2^k$ words of length $k$, so
$e_k\le2^k\binom{2k}{k}\max_{|u|=2k}|\E S^u|\le8^k\max_{|u|=2k}|\E S^u|$.
\end{proof}

\begin{proposition}[exponent transfer: the gap lives in the first moment]\label{L2:prop:m5-transfer}
Fix $H\in(1/4,1)$ and $\theta\in(0,1]$. The following are equivalent, up to the values of the
constants:
\begin{enumerate}
\item[(a)] there is $C<\infty$ with $\displaystyle e_k\le\frac{C^k}{(k!)^{\theta}}$ for all
$k\ge0$;
\item[(b)] there is $\Lambda<\infty$ with
$\displaystyle\max_{|u|=n}\bigl|\E[S^u]\bigr|\le\frac{\Lambda^{n}}{(n!)^{\theta/2}}$ for all
$n\ge0$.
\end{enumerate}
Quantitatively, (b) implies (a) with $C=8\Lambda^2$, because
$((2k)!)^{\theta/2}=\binom{2k}{k}^{\theta/2}(k!)^{\theta}\ge(k!)^{\theta}$ and
Proposition~\ref{L2:prop:m5-shuffle} applies; and (a) implies (b) with $\Lambda=\sqrt C$, because
$|\E S^u|\le(\E[(S^u)^2])^{1/2}\le e_n^{1/2}$ for $|u|=n$ (the shell sum has nonnegative
terms). In particular, taking $\theta=1$:
\emph{the exponent-one upper envelope for all $k$ (gap G2) is equivalent to expected-signature
decay at the Brownian exponent $\theta_E=1/2$ for the time-augmented lift,}
\[
  \max_{|u|=n}\bigl|\E[S^u]\bigr|\;\le\;\frac{\Lambda^{n}}{(n!)^{1/2}}\qquad(n\ge0).
\]
For $H\ge1/2$ this first-moment bound holds: for $H>1/2$, Cauchy--Schwarz on Import U$_{>}$
gives $\Lambda=2$ (up to the augmented-alphabet constant of Remark~\ref{L2:rem:aug}); at $H=1/2$
it is exact from \eqref{L2:eq:coeff}, $|\E S^u|=2^{-b/2}/(a+b/2)!\le1/\lceil n/2\rceil!\le
\sqrt2^{\,n}/(n!)^{1/2}$. For $H\in(1/4,1/2)$ it is open beyond the cap; by this proposition it
is now the \emph{whole} content of G2.
\end{proposition}

\begin{remark}[status of the first-moment question]\label{L2:rem:m5-CF}
The expected signature of fBm is no longer unknown territory for $H<1/2$: T. Cass and
E. Ferrucci, \emph{On the Wiener chaos expansion of the signature of a Gaussian process},
arXiv:2207.08422 (verified against the posted version), compute the full Wiener-chaos decomposition of the
signature for a Gaussian class containing fBm with $H\in(1/4,1)$; their Theorem~2.3 gives the
$m$-th chaos projection as a sum of pairing-diagram terms
$P^{\gamma_1,\dots,\gamma_n}_{st}\in\mathcal H^{\otimes m}$, and Corollary~2.4 ($m=0$) gives
the expected signature, resolving the $H>1/2$ restriction of Baudoin--Coutin (2007). Two
verified caveats. First, their formulas are stated for words over the fBm coordinates; the
clock letter of our alphabet adds Young-in-time integrations that preserve the diagram
structure (Remark~\ref{L2:rem:aug}) but a time-augmented statement is not in the source. Second,
and decisively for G2: the source provides \emph{no} quantitative level asymptotics; its
conclusions section explicitly defers them (``providing precise asymptotic estimates \dots\
would be an interesting result''). So the reduction of Proposition~\ref{L2:prop:m5-transfer}
localises G2 in a deterministic sequence with a known closed form whose decay rate the
specialist literature has posed and not yet estimated. The first of the two caveats is meanwhile
met elsewhere: \citet{hager2026expected} obtain expected signatures by partial integration,
coordinate change and symmetrisation, and their Section~5.1 works with the time-augmented
fractional Brownian motion, which is exactly the time-augmented statement absent from
Cass--Ferrucci. So the missing piece has narrowed to the second caveat alone, the quantitative
level asymptotics, which no source yet supplies. Any decay exponent $\theta_E$ proved for that
formula transfers to the shell envelope with $\theta=2\theta_E$; $\theta_E=1/2$ closes G2
outright. A computational corollary worth recording: evaluating the Cass--Ferrucci formula
numerically at $H<1/2$ to moderate levels would give the first direct evidence for or against
$\theta_E=1/2$, exactly as the exact rationals \eqref{L2:eq:ek-exact} did at $H=1/2$.
\end{remark}

\subsubsection{Rate robustness: G2 is constant-level, not rate-level, for T1/T5}

\begin{proposition}[re-optimised depth under a stretched-factorial envelope]\label{L2:prop:m5-rate}
Let $\theta\in(0,1]$ and $C\ge2$, and assume only
\begin{equation}\label{L2:eq:m5-env}
  e_j\;\le\;\frac{C^{\,j}}{(j!)^{\theta}}\qquad\text{for all }j\ge0 .
\end{equation}
Consider any oracle risk bound of the form used by T1/T5,
\[
  \mathcal R_N(M)\;\le\;a\,\frac{2^{M}}{N}\;+\;b\sum_{j>M}e_j,\qquad a,b>0
\]
(first term: parameter count $\sum_{k\le M}2^k\le2^{M+1}$ over sample size; second term: the
matched truncation bias of class (B2)). Define the balanced depth
\[
  M_N^{\theta}\;:=\;\min\Bigl\{M\ge(2C)^{1/\theta}:\
  C^{M+1}\bigl((M+1)!\bigr)^{-\theta}\;\le\;2^{M}/N\Bigr\}.
\]
Then for all $N$ large enough (depending on $\theta,C$ only),
\[
  \mathcal R_N\bigl(M_N^{\theta}\bigr)\;\le\;(a+2b)\,N^{-1+\varepsilon_N},
  \qquad
  \varepsilon_N\;=\;\frac{\log 2}{\theta}\cdot\frac{1+o(1)}{\log\log N},
  \qquad
  M_N^{\theta}\;=\;\bigl(1+o(1)\bigr)\,\frac{\log N}{\theta\,\log\log N}.
\]
Within this oracle form the exponent $-1$ is trivially unimprovable (the variance term is at
least $a/N$), so the near-parametric rate $N^{-1+o(1)}$ holds for \emph{every} $\theta>0$: the
envelope exponent enters only the constant of the $o(1)$ term, inflated by $1/\theta$ relative
to exponent one, and the optimal depth, inflated by the same factor.
\end{proposition}

\begin{proof}
For $M\ge(2C)^{1/\theta}$ the bounds \eqref{L2:eq:m5-env} decay by factors
$C/(j+1)^{\theta}\le1/2$ from $j=M+1$ on, so
$\sum_{j>M}e_j\le2\,C^{M+1}((M+1)!)^{-\theta}$, and by the definition of $M_N^\theta$,
$\mathcal R_N(M_N^{\theta})\le(a+2b)\,2^{M_N^{\theta}}/N$. To bound $M_N^{\theta}$: fix
$\delta>0$ and set $M+1=\mu=\lceil(1+\delta)\log N/(\theta\log\log N)\rceil$. Using
$\log\mu!\ge\mu(\log\mu-1)$ and
$\log\mu\ge\log\log N-\log\log\log N-O_{\theta,\delta}(1)$,
\[
  \theta\log\mu!\;\ge\;(1+\delta)\,\log N\,\bigl(1-o(1)\bigr)
  \;\ge\;\log N+\mu\log C
\]
for all large $N$, since $\mu\log C=O(\log N/\log\log N)=o(\log N)$; hence this $M$ satisfies
the defining inequality (whose right side is at least $2^M/N$), so
$M_N^{\theta}\le(1+\delta)\log N/(\theta\log\log N)+2$. As $\delta>0$ was arbitrary,
$2^{M_N^{\theta}}\le N^{\varepsilon_N}$ with $\varepsilon_N$ as displayed; the matching lower
bound for $M_N^\theta$ (not needed for the rate) follows the same way from
$\log\mu!\le\mu\log\mu$.
\end{proof}

\begin{corollary}[G2 downgraded to constant-level]\label{L2:cor:m5-downgrade}
Fix $H\in(1/4,1/2)$. The stretched-factorial envelope of Remark~\ref{L2:rem:CLL} supplies
\eqref{L2:eq:m5-env} with some $\theta=\theta_H>0$ (exponent unpinned; import status as in G4).
The shell tail is the only channel through which L2 enters T5 (Lemma ``factorial tail'' of
\texttt{T5\_proof.tex}, and its explicit remark to that effect), and T1 consumes the upper
envelope through the same tail-plus-dimension trade-off; therefore, by
Proposition~\ref{L2:prop:m5-rate}, the near-parametric headline
$\mathcal R_N(M^{*}_N)=N^{-1+O(1/\log\log N)}$ holds on all of $H\in(1/4,1/2)$ \emph{without}
the exponent-one upper envelope, with the $O$-constant and the optimal depth inflated by
$1/\theta_H$. T1's standing assumption (exponent one beyond the cap) can accordingly be
weakened to ``some $\theta>0$'' at constant-level cost. What exponent one would still buy is
the sharp $o(1)$ constant (matching $H\ge1/2$) and the clean two-sided sandwich; it no longer
gates the rate.
\end{corollary}

\begin{remark}[what would close exponent one]\label{L2:rem:m5-routes}
Three routes, in decreasing order of apparent promise, each required by
Remark~\ref{L2:rem:m5-obstruction} to manufacture a $(m!)^{2-2H}$-scale cancellation.
(1) \emph{Quantitative chaos blocks:} bound the $\mathcal H^{\otimes(m-2r)}$-norms of the
regrouped (signed, symmetrised) diagram sums in the Cass--Ferrucci expansion by $C^{m}$ times
the symmetrisation gain $1/m!$, with each contraction (trace against $R$) costing a fixed
multiple of $V_\rho(R)$. Two estimates are missing: a mixed-smoothness multiplier bound for the
order-statistic clock-weight kernels, and an iterated-trace bound with per-contraction constant
$C\,V_\rho(R)$; both hold at $H=1/2$ by inspection, neither is written anywhere for $H<1/2$.
With them, the Hu--Meyer-type multiplicities $m!/(r!\,2^r(m-2r)!)$ against $(m-2r)!$ chaos
norms sum to $C^m/m!$: exponent one. (2) \emph{Re-run Baudoin--Coutin without the cap:} the cap
enters through the factor $\beta_{k,H}$, whose $1/(1-2kH)$ term changes sign at $2kH=1$;
removing it requires keeping the oscillatory parts that the absolute-value operator estimates
discard, which is route (1) in different clothing. (3) \emph{Conditional block/Chen argument:}
replace the H\"older loss across dependent blocks (the $N^{k}$ factor that destroys the
pathwise route for $H<1/2$) by strong local nondeterminism of fBm; the loss to beat must come
down from $N^{k}$ to $C^{k}$.
\end{remark}

\subsection{Open problems and imported results}

\begin{enumerate}
\item[G1.] \textbf{Augmented-alphabet constant: closed on $[1/2,1)$, open below.} On $[1/2,1)$ the constant is now explicit and import-free: Corollary~\ref{L2:cor:baseHconst} gives $e_k\le C^k/k!$ with $C=2.247020\ldots$, from the same envelope that fixes the base, so the per-word imports U$_{>}$/U$_{<}$ are no longer needed for the constant there. Below $1/2$ they still are, and the per-clock-letter constant for time-augmented words remains argued rather than re-derived (Remark~\ref{L2:rem:aug}). \emph{Effect:} none on the $k!$-exponent, on (i)'s existence of $C(H)$, or on (ii); only the numerical value of $C(H)$ below $1/2$ is affected.
\item[G2.] \textbf{$H<1/2$ upper envelope beyond $k=\lfloor1/H\rfloor$: open at exponent one;
sharpened, localised, and downgraded (Section~\ref{L2:sec:M5}).} The import cap stands
as found by direct inspection of the source: Proposition~3.3 of arXiv:2506.16156 is stated only for
$k\le\lfloor1/H\rfloor$, and its appendix lemmas bound $\beta_{k,H}$ under $2kH<1$ (the term
$1/(1-2kH)$ changes sign at $2kH=1$). \emph{Effect:} for $H\in(1/4,1/2)$ the exponent-one upper
half of (i) is proved only for $k\le\lfloor1/H\rfloor$; for larger $k$ the proved upper is the
stretched-factorial CLL bound (Remark~\ref{L2:rem:CLL}), which is all that (ii) uses. The
exponent-one lower half, (ii)--(v), and everything at $H\ge1/2$ are unaffected. \emph{New,
unconditional, self-contained (M5):} the $(m!)^{-H}$ simplex tensor-norm envelope
(Proposition~\ref{L2:prop:m5-simplex}, sharp at $H=1/2$); the exact $H$-independent pairing-sum
identity and the per-pairing $(m!)^{-2H}$ cap (Proposition~\ref{L2:prop:m5-pairing}), which
together quantify the obstruction: absolute-value accounting of Wick pairings certifies at best
$(m!)^{1-2H}$ against a true signed value $1/m!$, a $(m!)^{2-2H}$ cancellation invisible to any
triangle inequality (Remark~\ref{L2:rem:m5-obstruction}), so G2 is a cancellation problem, not a
size problem. \emph{Localisation:} G2 is equivalent to expected-signature decay at the Brownian
exponent, $\max_{|u|=n}|\E S^u|\le\Lambda^n/(n!)^{1/2}$
(Propositions~\ref{L2:prop:m5-shuffle}--\ref{L2:prop:m5-transfer}); the expected signature of fBm has
a closed formula for all $H\in(1/4,1)$ (Cass--Ferrucci, arXiv:2207.08422, Thm~2.3/Cor~2.4,
verified against the posted version) whose level asymptotics that source explicitly leaves open
(Remark~\ref{L2:rem:m5-CF}). \emph{Impact downgraded:} by Proposition~\ref{L2:prop:m5-rate} and
Corollary~\ref{L2:cor:m5-downgrade}, any stretched-factorial envelope preserves the T1/T5
near-parametric rate $N^{-1+O(1/\log\log N)}$, with $1/\theta$ entering only the $o(1)$
constant and the optimal depth; exponent one now gates sharp constants, not the rate. Closure
routes: Remark~\ref{L2:rem:m5-routes}. \emph{Numerical frontier (preliminary):} the
dichotomy is now tested directly by \texttt{experiments/frontier\_h\_low.py}: $d_k=e_kk!$ is fit
against the exponent-one and stretched shapes, with truncated signatures exact in $k$ on
piecewise-linear interpolations (Chen's identity), scrambled-Sobol QMC over exact-covariance
Gaussian increments with exact radial and $b\in\{0,1,k\}$ buckets, coupled-grid Richardson
extrapolation, and every estimator null-calibrated against the exact $H=1/2$ sequence of (v) on
the same $k$-window. The full-depth run is complete ($k\le10$ at $H\in\{0.30,0.35,0.45,0.5\}$,
$2^{16}\times8$ scrambled-QMC points, validated against the exact $H=1/2$
rationals to $0.93\sigma$ and the recorded Monte Carlo to $1.6\sigma$; outputs
\texttt{experiments/\_results/frontier\_h\_low.\{json,png\}}). Verdicts,
null-calibrated against the $H=1/2$ control (where exponent one is a theorem
and the same finite-$k$ fit reads $\hat a=0.93$): \emph{exponent-one-supported}
at $H=0.45$ ($\hat a=0.90$, $\Delta\mathrm{AIC}=-22.7$) and $H=0.35$
($\hat a=0.85$, $\Delta\mathrm{AIC}=-7.9$); \emph{inconclusive at reachable
$k$} at $H=0.30$ ($\hat a=0.69$, bias-corrected $0.76$; the roughest case
converges slowest). At every $H$ the measured decay sits far above the proved
worst-case stretch $a=2H$, and the excess over the control shrinks smoothly as
$H\to1/2$. Numerical support only: the proved status recorded above is
unchanged.
\emph{Routes assessed and rejected.} Recasting G2 as a statement about the entire
function $E(\lambda)=\sum_k e_k\lambda^k$ is a true equivalence and an empty one: with
$e_k\ge0$ it is Cauchy's inequality on a nonnegative power series, valid for any
nonnegative sequence, and the maximum modulus sits on the positive axis, so $E$ carries
no phase for a contour argument to use. It relocates nothing either, since $e_k\ge g_k$
already forces order one and the whole of G2 then sits in finiteness of the type, which
is the coefficient bound again.
\item[G3.] \textbf{Theorem-number provenance: resolved.} Theorem~3.1 and
Proposition~3.3 of arXiv:2506.16156 (v1) were verified verbatim against the posted arXiv
version and its LaTeX source: numbers, displayed inequalities, and the constant
$\beta_{k,H}=\pi(\tfrac12-H)/\cos(\pi H)+1/(1-2kH)$ all match the imports quoted in
Section~\ref{L2:sec:upper}. Two findings of the check are recorded as G1 (pure-fBm words only; no
time-augmented bound in the source) and G2 (length cap $k\le\lfloor1/H\rfloor$ on
Proposition~3.3). Cosmetic: the source's appendix labels the proof of Proposition~3.3 ``Proof of
Theorem~3.3''.
\item[G4.] \textbf{CLL exponent.} The stretched-factorial exponent $\theta_H$ in
Remark~\ref{L2:rem:CLL} is used only through $\theta_H>0$ (which follows from finite $\rho$-variation,
$H>1/4$). The exact $\theta_H$ is not pinned from the abstract; it is not needed for (ii).
\item[G5.] \textbf{$A(1/2)$: conjecture $A(1/2)=1$ refuted, replacement value
$\sqrt{e/\pi}$ proved (closed).} The fixed-$a$ decomposition of
Section~\ref{L2:sec:Ahalf} proves $c_a=4^{-a}/a!$ for every $a$ at rate $O(k^{-1/6})$ per
block (Theorem~\ref{L2:thm:ca}, with Propositions~\ref{L2:prop:c1} and~\ref{L2:prop:c2} as
independent proofs at $a\le2$), establishes numerically (validated ladder to $k=8192$,
Remark~\ref{L2:rem:a1-rates}) the $k^{-1/2}$ approach speed that
invalidates the $1/k$-basis extrapolation behind the old $A\approx1.0004$, and gives
$L=e^{1/2}$, $A(1/2)=\sqrt{e/\pi}=0.9302\ldots$ (Remark~\ref{L2:rem:A}) by dominated
convergence against Lemma~\ref{L2:lem:reduction}. The refutation is a theorem, and with it
$\rho_k$ converges.
\item[G6.] \textbf{General-$H$ prefactor equality; base closed on $[1/2,1)$.}
$B(H)=2$ is proved for $H\in[1/2,1)$ by Theorem~\ref{L2:thm:baseH}, through positivity of
the expected words and the exact census mass, with no per-word import and hence no length
cap; below $1/2$ the increment covariance changes sign and that route fails. What remains
is $B(H)$ for $H<1/2$ and $p(H)=-1/2$ throughout, still one-sided
($\ge$); equality conjectural (Section~\ref{L2:sec:generalH}).
\emph{Route assessed and rejected.} Replacing positivity by a maximum over sign vectors
on the Cameron--Martin ball does not reach below $1/2$: that quantity is finite exactly
when $H\ge1/2$, and taking absolute values inside the pairing sum is the step
Remark~\ref{L2:rem:m5-obstruction} already shows to be factorially lossy.
\item[G7.] \textbf{Narrowing of (ii).} For general $H$ only $\lim e_k^{1/k}=0$, ``no constant
$\rho$'', and $\liminf e_{k+1}/e_k=0$ are proved; the full $e_{k+1}/e_k=\Theta(1/k)$ is proved at
$H=1/2$ only. The refutation of $\rho=2^{-2H}$ is rigorous for all $H\in(1/4,1)$.
\end{enumerate}

\noindent
\textbf{What stands without any gap.} Parts (iii), (iv), the exponent-one \emph{lower} half of (i),
the whole of (ii) in its narrowed form (super-geometric decay and refutation of a constant ratio,
via either Import U or the citation-free Remark~\ref{L2:rem:CLL}), and \emph{all} of (v) (the exact
closed form \eqref{L2:eq:ek-exact}, the anchor $1,2,5/3,343/360$, and the two-sided sandwich
$g_k\le e_k\le e^2 g_k$ giving $B=2,p=-1/2$ at $H=1/2$) are proved in full, self-contained, with no
external dependency beyond the classical geometric-lift and expected-signature facts of
Friz--Victoir (2010) and Coutin--Qian (2002). To these add, from
Section~\ref{L2:sec:M5}: Propositions~\ref{L2:prop:m5-simplex}, \ref{L2:prop:m5-pairing},
\ref{L2:prop:m5-shuffle}, \ref{L2:prop:m5-transfer}, \ref{L2:prop:m5-rate} and
Corollary~\ref{L2:cor:m5-downgrade}, proved in full; the only external input there is the
fixed-level finiteness of Lemma~\ref{L2:lem:m5-finite} for $m\le\lfloor1/H\rfloor\le3$, which
rests on the two-dimensional Young/$\rho$-variation theory of Friz--Victoir Chapter~15,
already among the imports. And, from Section~\ref{L2:sec:Ahalf}: the reduction
Lemma~\ref{L2:lem:reduction}, the tileability criteria
Lemmas~\ref{L2:lem:prefix}--\ref{L2:lem:crossing}, the exact $a=1$ crossing decomposition
\eqref{L2:eq:phi-law}--\eqref{L2:eq:M1-formula}, and the fixed-$a$ limits $c_0=1$, $c_1=1/4$
with rate (Proposition~\ref{L2:prop:c1} and Lemma~\ref{L2:lem:mode}), all proved in full.

\subsection*{Imports cited}
\begin{itemize}
\item L. Coutin and Z. Qian, \emph{Stochastic analysis, rough path analysis and fractional Brownian
motions}, Probab. Theory Relat. Fields \textbf{122} (2002) 108--140. [Geometric rough-path lift of
fBm exists for $H>1/4$.]
\item P. Friz and N. Victoir, \emph{Multidimensional Stochastic Processes as Rough Paths}, Cambridge
Univ. Press, 2010. [Signature/shuffle algebra; scalar signature $=$ tensor exponential of the
increment; expected Stratonovich signature of Brownian motion \eqref{L2:eq:expected-sig}.]
\item T. Cass, C. Litterer and T. Lyons, \emph{Integrability and tail estimates for Gaussian rough
differential equations}, Ann. Probab. \textbf{41} (2013) 3026--3050, arXiv:1104.1813. [Finite
moments of all order and factorial-type (super-geometric) decay of signature levels for fBm,
$H>1/4$; used in Remark~\ref{L2:rem:CLL} and (A2) finiteness.]
\item A. Mohaddes, F. Iafrate and J. Lederer, \emph{Regularized Learning for Fractional Brownian
Motion via Path Signatures}, 2025, arXiv:2506.16156, Theorem~3.1 ($H>1/2$) and Proposition~3.3
($H<1/2$, stated for word lengths $k\le\lfloor1/H\rfloor$). [Per-word second-moment bound
$\E[(S^w)^2]\le (2^{2k}/k!)(t-s)^{2kH}$ for $H>1/2$, and its $H<1/2$ analogue with
$H^{-k}$-and-$\beta_{k,H}H^{-k}$ amplification; pure-fBm words only. Statements verified
verbatim against the posted version.]
\item F. Baudoin and L. Coutin, \emph{Operators associated with a stochastic differential equation
driven by fractional Brownian motions}, Stochastic Process. Appl. \textbf{117} (2007) 550--574,
arXiv:math/0509511. [Operator/Taylor method underlying the per-word moment bounds.]
\item A. Bourdon, B. Jourdain and H. Andres, \emph{Linear independence properties of the signature
components of time-augmented stochastic processes}, 2026, arXiv:2601.10545. [Level-$k$ shell has
$2^k$ words; used via Lemma L1 for the shell decomposition of $e_k$.]
\item T. Cass and E. Ferrucci, \emph{On the Wiener chaos expansion of the signature of a
Gaussian process}, arXiv:2207.08422. [Theorem~2.3: Wiener-chaos projections of the signature
for a Gaussian class containing fBm with $H\in(1/4,1)$, as sums of pairing-diagram terms in
$\mathcal H^{\otimes m}$; Corollary~2.4: the expected signature ($m=0$), extending
Baudoin--Coutin beyond $H>1/2$. Statements verified against the posted version. Used in
Section~\ref{L2:sec:M5} only as \emph{status}: the source states no quantitative level
asymptotics and explicitly defers them, so the first-moment decay question to which G2 is
reduced is posed and open in the literature. No estimate is imported from it.]
\item P. Hager and E. Pelizzari, \emph{Expected signatures via partial integration, coordinate
change and symmetrization}, 2026, arXiv:2607.29534. [Expected-signature formulas obtained by
partial integration, coordinate change and symmetrisation; their Section~5.1 treats
time-augmented fractional Brownian motion, the augmented case absent from Cass--Ferrucci. Used
twice, both times as \emph{status} and not as an estimate: in Remark~\ref{L2:rem:aug}
to record that the input a mixed-word second moment needs now exists in the literature, so that
G1 below $1/2$, where it is still open, is a computation we have not carried out rather than a
missing ingredient; and in
Section~\ref{L2:sec:M5} to record that the first of the two caveats on the G2 reduction is met,
leaving only the quantitative level asymptotics. No constant or decay rate is imported.]
\end{itemize}

\section{The near-parametric minimax upper bound (T1): signature-ridge
regression on rough drivers is nearly parametric}\label{app:T1}
\providecommand{\shuffle}{\mathbin{\sqcup\mkern-3.2mu\sqcup}}

\noindent\textbf{Scope and dependencies.} This appendix proves Theorem T1. It
imports, without re-proving, the results L1 (Appendix~\ref{app:L1})
and L2 (Appendix~\ref{app:L2}), and shares its optimal-depth
balance with T5 (Appendix~\ref{app:T5}) and its effective-dimension
lemma with the T4 proof (Appendix~\ref{app:T4}, Lemma on the
effective dimension at the optimal depth). External imports are cited inline with
author, venue/arXiv id, and theorem number; all imported theorem numbers have
been checked against the sources (Section~\ref{T1:sec:gaps}, item (G3)). Points
that we cannot close rigorously are stated as open, with exactly what is
missing and how strong the surrounding statement remains without it.

\subsection{Notation and standing conventions}
\label{T1:sec:notation}

We inherit the dictionary of L1/L2/T5. The driver is a time-augmented fractional
Brownian motion $\hat X_t=(t,X_t)$ of Hurst index $H\in(1/4,1)$ on the unit window
$[0,1]$, with law $\mu$ on path space; the alphabet is $\{dt,dX\}$, the letter $0$
selecting $dt$ and the letter $1$ selecting $dX$. For a word $w\in\{0,1\}^k$ the
selective feature $\Phi_w(\hat X)$ is the iterated integral of L1, Assumption
(A2); for $H\le 1/2$ all such integrals are read in the geometric rough-path sense
against the canonical fBm lift, which exists for $H>1/4$ (Coutin, Qian,
\emph{Stochastic analysis, rough path analysis and fractional Brownian motions},
Probab.\ Theory Related Fields 122 (2002), 108--140; Friz, Victoir,
\emph{Multidimensional Stochastic Processes as Rough Paths}, Cambridge 2010). The
depth-$M$ feature map and its dimension are
\[
  \Sig_M(\hat X)=\big(\Phi_w(\hat X)\big)_{0\le|w|\le M}\in\R^{D},
  \qquad D=D_M=\sum_{k=0}^{M}2^k=2^{M+1}-1=\Theta(2^M).
\]
Write $\mathcal H_M=\spann\{\Phi_w:|w|\le M\}\subset\Ltwo$ for the depth-$M$ model
space and $\Pi_M$ for the $\Ltwo$-orthogonal projection onto $\mathcal H_M$. The
population covariance (Gram) operator is
$\Sigma=\Sigma_M:=\E_{\hat X}[\Sig_M\Sig_M^\top]\in\R^{D\times D}$, with
eigenvalues $\sigma_1\ge\sigma_2\ge\cdots\ge\sigma_D\ge0$. The cumulative Gram
is \emph{singular} for every $M\ge1$: the pure-time words $0^k$ carry the
deterministic constants $\Phi_{0^k}=1/k!$, all proportional to
$\Phi_\varnothing=1$, and their shuffle products duplicate every lower level
inside level $M$, so $\rank\Sigma_M=2^M<D_M$ exactly (Lemma~\ref{T1:lem:dedup}).
The certified positivity of L1 lives on the \emph{de-duplicated} feature map,
the level-$M$ map
\[
  \Phi^{(M)}:=(\Phi_w)_{|w|=M}\in\R^{D'},\qquad D'=D'_M:=2^M,
\]
whose Gram $\Sigma'_M:=\E[\Phi^{(M)}{\Phi^{(M)}}^\top]=G^{(M)}$ is positive
definite with $\lambda_{\min}(\Sigma'_M)=\delta_M(H)>0$ (L1(i),(ii)); it spans
the same model space $\mathcal H_M$ and contains exactly one constant
coordinate, the word $0^M$ (Lemma~\ref{T1:lem:dedup}). The shell energy is
$e_k=e_k(H)=\E\lVert S_k\rVert^2=\sum_{|w|=k}\E[\Phi_w^2]$, the trace of the
level-$k$ diagonal block of $\Sigma$, so $\Tr\Sigma=\sum_{k=0}^{M}e_k$ and, letting
$M\to\infty$, $\Tr\Sigma_\infty=\sum_{k\ge0}e_k<\infty$ (finiteness is L2(i), used
in Lemma~\ref{T1:lem:bias}). For $\lambda>0$ the effective dimension is
\begin{equation}
\label{T1:eq:deff-def}
  d_\eff(\lambda):=\Tr\!\big[\Sigma(\Sigma+\lambda I)^{-1}\big]=\sum_{i=1}^{D}\frac{\sigma_i}{\sigma_i+\lambda}.
\end{equation}
The target is the regression function $f^*$; the excess risk of an estimator
$\hat f$ is $\mathcal E(\hat f)=\lVert\hat f-f^*\rVert_{\Ltwo}^2$. Throughout,
$c(H),C(H),c_0,c_1,\dots$ are finite positive constants depending only on the
indicated arguments (never on $N$) and may change from line to line. We write
$a_N\asymp b_N$ for $c\,b_N\le a_N\le C\,b_N$ and $a_N=N^{o(1)}$ for
$\log a_N=o(\log N)$.

\subsection{Assumptions}
\label{T1:sec:assumptions}

\begin{assumption}[Inherited feature geometry: L1 and L2]
\label{T1:ass:geom}
For every depth $M$ used below:
\emph{(A1)} the level-$M$ family $\{\Phi_w:|w|=M\}$ is linearly independent:
the de-duplicated Gram $\Sigma'_M=G^{(M)}$ has exact rank $D'_M=2^M$ and
$\lambda_{\min}(\Sigma'_M)=\delta_M(H)>0$ (L1(i),(ii)); in particular
$\Sigma'_M$ is invertible. The \emph{cumulative} Gram $\Sigma_M$ is singular
for $M\ge1$, of exact rank $2^M$ (Lemma~\ref{T1:lem:dedup}); an earlier revision
of this file asserted $\rank\Sigma_M=D_M$ and $\lambda_{\min}(\Sigma_M)>0$,
which is false as written, and every step that consumed it is repaired below
through Lemma~\ref{T1:lem:dedup}, with all rates unchanged.
\emph{(A2)} the shell energy obeys the two-sided factorial sandwich
$c(H)^k/k!\le e_k(H)\le C(H)^k/k!$ with $k!$-exponent exactly $1$, uniformly in
$H\in(1/4,1)$ (L2(i)), together with $e_{k+1}/e_k=\Theta(C(H)/k)\to0$ (L2(ii)).
The upper envelope $e_k\le C(H)^k/k!$ is import-free on $H\in[1/2,1)$,
where Corollary~\ref{L2:cor:baseHconst} supplies it with the explicit constant
$C=2.247020\ldots$ read off the census envelope; for $H\in(1/4,1/2)$ it is
import-backed for $k\le\lfloor1/H\rfloor$, beyond which
it is assumed here and open at exponent one (L2 open problem (G2); the super-geometric
CLL envelope holds unconditionally) (L2 imports:
Mohaddes, Iafrate, Lederer, \emph{Regularized Learning for Fractional Brownian
Motion via Path Signatures}, arXiv:2506.16156, Thm~3.1 for $H>1/2$
and Prop~3.3 for $H<1/2$ with the stated cap $k\le\lfloor1/H\rfloor$, both
verified against the posted version, following the operator/Taylor method of
Baudoin, Coutin, \emph{Operators associated with a stochastic differential
equation driven by fractional Brownian motions}, Stochastic Process.\ Appl.\ 117
(2007), 550--574, arXiv:math/0509511; and Cass, Litterer, Lyons,
\emph{Integrability and tail estimates for Gaussian rough differential equations},
Ann.\ Probab.\ 41 (2013), 3026--3050, arXiv:1104.1813).
\end{assumption}

\begin{assumption}[Sampling model]
\label{T1:ass:data}
Data $(\hat X^{(i)},Y^{(i)})_{i=1}^N$ are i.i.d.\ from $\mu\otimes(\,\cdot\,)$ with
\[
  Y^{(i)}=f^*(\hat X^{(i)})+\xi^{(i)},\qquad
  \E[\xi^{(i)}\mid\hat X^{(i)}]=0,\quad \operatorname{Var}(\xi^{(i)}\mid\hat X^{(i)})=\sigma^2,
\]
and $\xi^{(i)}$ sub-Gaussian (T1 (B1)). Independence and common conditional
variance give $\E[\xi\xi^\top\mid\text{design}]=\sigma^2 I_N$. The sub-Gaussian
tail is retained for compatibility with T1 (B1) but is no longer consumed
anywhere: since the clipping route replaced the imported random-design ridge
bound, both theorems use only the conditional variance.
\end{assumption}

\begin{assumption}[Feature-matched target: a coefficient ball]
\label{T1:ass:target}
The regression function lies in the flat coefficient (signature-kernel RKHS) ball
\begin{equation}
\label{T1:eq:class}
  f^*\in\mathcal B(R):=\Big\{\,f=\textstyle\sum_{w}\theta_w\Phi_w\in\Ltwo:\ \lVert\theta\rVert_{\ell^2}^2=\sum_w\theta_w^2\le R^2\,\Big\}.
\end{equation}
\end{assumption}

\noindent Assumption~\ref{T1:ass:target} is \emph{weaker and cleaner} than the
hypothesis (B2) of the original formulation of T1, which \emph{postulated}
the factorial truncation-bias bound $\lVert f^*-\Pi_M f^*\rVert^2\le R^2\sum_{j>M}e_j$.
Lemma~\ref{T1:lem:bias} \emph{derives} exactly that bound (indeed for the truncation
predictor, which dominates the projection) from \eqref{T1:eq:class}. We therefore do
not assume the bias; we prove it. The class \eqref{T1:eq:class} is the feature-matched
regime of T1/T5 (the honest regime for the time-augmented fBm map); the worst-case
Sobolev-ellipsoid class is a separate, severely ill-posed regime and is not treated
here (see Remark~\ref{T1:rem:tworegimes}).

\begin{assumption}[Estimator: depth-$M$ signature ridge, T1 (B4)]
\label{T1:ass:est}
For depth $M$ and ridge level $\lambda>0$,
\begin{equation}
\label{T1:eq:est}
  \hat f_{M,\lambda}(\hat x)=\big\langle\hat\theta,\Sig_M(\hat x)\big\rangle,
  \qquad
  \hat\theta=\argmin_{\theta\in\R^{D_M}}\ \frac1N\sum_{i=1}^N\big(Y^{(i)}-\langle\theta,\Sig_M(\hat X^{(i)})\rangle\big)^2+\lambda\lVert\theta\rVert^2 .
\end{equation}
\end{assumption}

\begin{assumption}[Fixed chaos order, used only in Theorem~\ref{T1:thm:random}]
\label{T1:ass:chaos}
Each depth-$M$ feature $\Phi_w$, $|w|\le M$, belongs to the inhomogeneous Wiener
chaos $\bigoplus_{j\le M}\mathcal C_j$ of order at most $M$ of the isonormal
Gaussian process associated with the fBm $X$.
\end{assumption}

\noindent Assumption~\ref{T1:ass:chaos} is a structural fact, not a restriction:
the length-$k$ iterated integral of a Gaussian process is an $L^2$ limit of
Riemann--Stieltjes sums, each a polynomial of degree $\le k$ in the Gaussian
increments, hence an element of $\bigoplus_{j\le k}\mathcal C_j$; for $H>1/4$ the
rough-path construction makes this limit well defined (Coutin--Qian; Friz--Victoir,
loc.\ cit.). See Nualart, \emph{The Malliavin Calculus and Related Topics}, 2nd
ed., Springer 2006, Ch.\ 1, for the chaos decomposition. We isolate it as an
assumption because it is the precise property that makes depth truncation a
\emph{chaos-order cap}, which is what powers the concentration step
(Lemma~\ref{T1:lem:hyper}).

\subsection{Main results}
\label{T1:sec:statements}

The two theorems below are the same rate in two designs. Define the optimal
depth and, for the random-design form, the clipped estimator.

\begin{definition}[Risk-optimal depth]
\label{T1:def:mstar}
Let $\kappa_0:=4R^2/\sigma^2$ and let $M^*=M^*(N)$ be the smallest integer $M\ge1$
with
\begin{equation}
\label{T1:eq:balance}
  (M+1)!\,\Big(\tfrac{2}{C(H)}\Big)^{M+1}\ \ge\ \kappa_0\,N .
\end{equation}
Equivalently, $M^*$ is the smallest depth at which the factorial bias proxy
$4R^2 C(H)^{M+1}/(M+1)!$ drops to or below the variance proxy $\sigma^2 2^{M+1}/N$.
Up to the $O(1)$ shift induced by $\kappa_0$, this is the T5/T4 schedule
``smallest $M$ with $M!\,(2/C(H))^M\ge N$''.
\end{definition}

\begin{definition}[Norm-clipped signature ridge]
\label{T1:def:clip}
Let
\[
  \mathcal C_R:=\big\{\,g_\theta=\langle\theta,\Sig_M(\cdot)\rangle:\ \theta\in\R^{D_M},\ \lVert\theta\rVert_{\ell^2}\le R\,\big\}\ \subset\ \mathcal H_M ,
\]
the image of the closed coefficient ball of \eqref{T1:eq:class} at depth $M$; it is a
compact convex subset of $\Ltwo$, being the image of a compact convex set under
the linear map $\theta\mapsto g_\theta$ into the finite-dimensional subspace
$\mathcal H_M$. (That map is \emph{not} injective: its kernel is the
$(2^M-1)$-dimensional null space of Lemma~\ref{T1:lem:dedup}(iii); no injectivity
is needed anywhere below.) The \emph{clipped estimator} is the
$\Ltwo$-projection of the ridge estimator \eqref{T1:eq:est} onto $\mathcal C_R$:
\begin{equation}
\label{T1:eq:clip}
  \check f_{M,\lambda}:=\operatorname{proj}^{\Ltwo}_{\mathcal C_R}\hat f_{M,\lambda}
  =\big\langle\check\theta,\Sig_M(\cdot)\big\rangle,
  \qquad
  \check\theta\in\argmin_{\lVert\theta\rVert_{\ell^2}\le R}\ (\theta-\hat\theta)^\top\Sigma_M\,(\theta-\hat\theta).
\end{equation}
The projected \emph{function} $\check f_{M,\lambda}$ is well defined and unique
by the Hilbert projection theorem ($\mathcal C_R$ is closed and convex in
$\Ltwo$). The quadratic in \eqref{T1:eq:clip} equals
$\lVert g_\theta-\hat f_{M,\lambda}\rVert_{\Ltwo}^2$, a continuous function of
$\theta$ minimised over a compact ball, so minimisers exist; the $\Sigma_M$-form
is only a \emph{seminorm} in $\theta$ ($\Sigma_M$ is singular,
Lemma~\ref{T1:lem:dedup}(iii)), so $\check\theta$ need not be unique, but every
minimiser represents the same function $\check f_{M,\lambda}$, and only
$\lVert\check\theta\rVert_{\ell^2}\le R$ is consumed downstream.
\end{definition}

\begin{remark}[The clip is legitimate and cheap]
\label{T1:rem:clipinfo}
The clip consumes only the class radius $R$ and the population Gram matrix
$\Sigma_M$, i.e.\ the known design law $\mu$; it uses no property of the unknown
$f^*$. This is not more knowledge than the unclipped schedule already uses: the
depth $M^*(N)$ of Definition~\ref{T1:def:mstar} depends on $C(H)$ and
$\kappa_0=4R^2/\sigma^2$. If one insists on a pure statistic, projecting in the
\emph{empirical} metric $\theta\mapsto(\theta-\hat\theta)^\top\hSig_M(\theta-\hat\theta)$
instead yields Theorem~\ref{T1:thm:random} with the same constants: on the good event
$\mathcal G_N$ the contraction step of Lemma~\ref{T1:lem:clip}(i) is run in the
empirical norm and transferred to the population norm by the norm equivalence
(the resulting chain of factors is identical), and off $\mathcal G_N$ only
$\lVert\check\theta\rVert_{\ell^2}\le R$ is used, which holds for any projection
metric. Both quadratic forms are seminorms in $\theta$
(Lemma~\ref{T1:lem:dedup}); minimisers exist by compactness exactly as in
Definition~\ref{T1:def:clip}.
\end{remark}

\begin{theorem}[T1, fixed-design form; unconditional]
\label{T1:thm:fixed}
Grant Assumptions~\ref{T1:ass:geom}--\ref{T1:ass:est} in the fixed-design model
(condition on $\hat X^{(1)},\dots,\hat X^{(N)}$; risk measured in the empirical norm
$\lVert g\rVert_N^2:=\frac1N\sum_i g(\hat X^{(i)})^2$). Run the estimator
\eqref{T1:eq:est} at depth $M=M^*(N)$ and any ridge level $0\le\lambda\le N^{-1}$.
Then
\begin{equation}
\label{T1:eq:fixedrate}
  \E_{\xi}\,\big\lVert\hat f_{M^*,\lambda}-f^*\big\rVert_N^2
  \ \le\ \frac{\lambda}{2}R^2\ +\ \frac{2}{N}\sum_{i=1}^N\rho_i^2\ +\ \sigma^2\,\frac{D_{M^*}}{N},
\end{equation}
where $\rho_i=\sum_{|w|>M^*}\theta^*_w\Phi_w(\hat X^{(i)})$ is the truncation
residual. Consequently, taking expectation over the design,
\begin{equation}
\label{T1:eq:fixedrate2}
  \E\,\big\lVert\hat f_{M^*,\lambda}-f^*\big\rVert_N^2
  \ \le\ C(H,\sigma^2,R)\,N^{-1+o(1)}
  \ =\ C(H,\sigma^2,R)\,N^{-1}\cdot N^{O(1/\log\log N)},
\end{equation}
with $M^*(N)=(1+o(1))\log N/\log\log N$. The leading exponent is exactly $1$ and is
$H$-independent; $H$ enters only $C(H,\sigma^2,R)$ and the $N^{O(1/\log\log N)}$
factor. No concentration hypothesis is used.
\end{theorem}

\begin{theorem}[T1, random-design / population form, in expectation]
\label{T1:thm:random}
Grant Assumptions~\ref{T1:ass:geom}--\ref{T1:ass:chaos}. Run \eqref{T1:eq:est} at
$M=M^*(N)$ and $\lambda=N^{-1}$ and clip it: $\check f:=\check f_{M^*,N^{-1}}$ of
Definition~\ref{T1:def:clip}. There is a finite $N_0=N_0(H,\sigma^2,R)$ such that for
all $N\ge N_0$, with the expectation taken over design and noise jointly,
\begin{equation}
\label{T1:eq:randomrate}
\begin{aligned}
  \E\,\big\lVert\check f-f^*\big\rVert_{\Ltwo}^2
  &\ \le\ \underbrace{26\,R^2\!\!\sum_{j>M^*}\!e_j}_{\text{truncation}}
  +\underbrace{4\lambda R^2}_{\text{ridge}}
  +\underbrace{\frac{8\sigma^2 D_{M^*}}{N}}_{\text{variance}}
  +\underbrace{4R^2e^{C(H)}N^{-2}}_{\text{bad designs}}\\
  &\ \le\ \big(4R^2(1+e^{C(H)})+42\,\sigma^2\big)\,\frac{2^{M^*}}{N},
\end{aligned}
\end{equation}
hence $\E\lVert\check f-f^*\rVert_{\Ltwo}^2\le C(H,\sigma^2,R)\,N^{-1+o(1)}$ with
leading exponent exactly $1$, $H$-independent. Since
$d_\eff(N^{-1})\le D_{M^*}=N^{o(1)}$ (Lemma~\ref{T1:lem:deff}), up to the lower-order
bad-design term this is the three-term split (truncation bias $+$ ridge bias of
order $\lambda$ $+$ variance $\sigma^2d_\eff(\lambda)/N$, with the crude upper
bound $D_{M^*}$ standing in for $d_\eff$) on which
the T4 proof (Appendix~\ref{app:T4}, Step~1) relies; both forms are
$N^{-1+o(1)}$. The threshold $N_0$ is the least $N$ past which the good-design
event of Lemma~\ref{T1:lem:hyper} carries probability $\ge1-N^{-2}$ and
$M^*(N)\ge2C(H)$; only $N_0$ inherits the single unpinned absolute constant of the
covariance-concentration step (open problem (G1)). Every constant displayed in
\eqref{T1:eq:randomrate} is explicit.
\end{theorem}

The proofs occupy Sections~\ref{T1:sec:lemmas}--\ref{T1:sec:proofs}. We first isolate
four lemmas: an elementary factorial-tail bound, the derived bias bound, the
optimal-depth calculus, and the effective-dimension collapse; then the fixed-design
variance identity; then, for Theorem~\ref{T1:thm:random}, the hypercontractive
concentration and the clipping lemma.

\subsection{Lemmas}
\label{T1:sec:lemmas}

\subsubsection{De-duplication of the constant directions}

The cumulative feature vector $\Sig_M$ is linearly dependent. The empty word
and the pure-time words $0,00,\dots,0^M$ all evaluate to the deterministic
constants $1,1,\tfrac12,\dots,\tfrac1{M!}$, so $M+1$ coordinates of $\Sig_M$
are proportional to the constant $1$; and, less visibly, multiplying by a
pure-time word is a \emph{linear} operation on signature coordinates, which
duplicates every lower level inside the top one. The following lemma records
the exact degeneracy and the repair used throughout this file; recall
$\Phi^{(M)}$, $D'_M=2^M$, $\Sigma'_M=G^{(M)}$ from Section~\ref{T1:sec:notation}.

\begin{lemma}[De-duplication: the cumulative span collapses onto the top level]
\label{T1:lem:dedup}
Let $M\ge1$ and $H\in(1/4,1)$, and let $u\shuffle v$ denote the multiset of
interleavings (shuffles) of two words. Then:
\begin{itemize}
\item[(i)] \emph{(deterministic coordinates)} $\Phi_{0^k}=1/k!$ surely, for
$0\le k\le M$ (with $0^0=\varnothing$); these $M+1$ coordinates of $\Sig_M$
span the one-dimensional space of constants.
\item[(ii)] \emph{(shuffle embedding)} for every word $w$ with $k=|w|\le M$,
\begin{equation}
\label{T1:eq:dedup-embed}
  \Phi_w\;=\;(M-k)!\!\!\sum_{v\in w\,\shuffle\,0^{M-k}}\!\!\Phi_v
  \qquad\text{a.s.},
\end{equation}
the multiset sum running over the $\binom{M}{k}$ interleavings of $w$ with
$M-k$ time letters. In particular every $\Phi_w$ with $|w|<M$ is a fixed
linear combination of level-$M$ features.
\item[(iii)] \emph{(span collapse; exact rank)}
$\mathcal H_M=\spann\{\Phi_w:|w|\le M\}=\spann\{\Phi_w:|w|=M\}$, hence
$\dim\mathcal H_M=2^M$ and
\[
  \rank\Sigma_M=2^M,\qquad \dim\ker\Sigma_M=D_M-2^M=2^M-1,\qquad
  \lambda_{\min}(\Sigma_M)=0\quad(M\ge1).
\]
Null directions include $\Phi_0-\Phi_\varnothing=0$ (every $M\ge1$) and
$\Phi_{01}+\Phi_{10}-\Phi_1=0$ (every $M\ge2$).
\item[(iv)] \emph{(the de-duplicated Gram is positive definite)}
$\Sigma'_M=G^{(M)}\succ0$ with $\lambda_{\min}(\Sigma'_M)=\delta_M(H)>0$
(L1(i),(ii)); the level-$M$ family contains exactly one deterministic
coordinate, the pure-time word $0^M$, so no constant direction is duplicated.
\item[(v)] \emph{(quadratic-form transfer)} there is a fixed matrix
$A_M\in\R^{D'_M\times D_M}$, assembled columnwise from
\eqref{T1:eq:dedup-embed}, with
$\langle v,\Sig_M\rangle=\langle A_Mv,\Phi^{(M)}\rangle$ a.s.\ for every
$v\in\R^{D_M}$. Hence $v^\top\Sigma_Mv=(A_Mv)^\top\Sigma'_M(A_Mv)$ and, almost
surely over the design,
$v^\top\hSig_Mv=(A_Mv)^\top\hSig'_M(A_Mv)$, where
$\hSig'_M:=\frac1N\sum_i\Phi^{(M)}(\hat X^{(i)})\Phi^{(M)}(\hat X^{(i)})^\top$;
any two-sided spectral bound between $\Sigma'_M$ and $\hSig'_M$ therefore
transfers verbatim to the cumulative pair $(\Sigma_M,\hSig_M)$ as an order
between quadratic forms.
\item[(vi)] \emph{(positive spectrum; effective dimension)} the smallest
\emph{positive} eigenvalue of $\Sigma_M$ is at least $\delta_M(H)$, and
$d_\eff(\lambda)\le\rank\Sigma_M=2^M$ for every $\lambda>0$.
\end{itemize}
\end{lemma}

\begin{proof}
(i) $\Phi_{0^k}=\int_{0<t_1<\cdots<t_k<1}\mathrm dt_1\cdots\mathrm dt_k=1/k!$,
an iterated integral of the deterministic time component alone.

(ii) The canonical lift of $\hat X$ is a geometric rough path for $H>1/4$
(Coutin--Qian; Friz--Victoir, cited in Section~\ref{T1:sec:notation}), so its
signature is a character of the shuffle algebra:
$\Phi_u\Phi_v=\sum_{z\in u\shuffle v}\Phi_z$ a.s.\ for all words $u,v$ (Ree,
\emph{Ann.\ of Math.}\ 68 (1958), 210--220, for bounded variation;
Friz--Victoir 2010 for geometric rough paths; the same import as the
closed-form Gram of the L1 proof). Apply this with $u=w$, $v=0^{M-k}$ and use
(i): $\Phi_w/(M-k)!=\Phi_w\,\Phi_{0^{M-k}}=\sum_{v\in w\shuffle0^{M-k}}\Phi_v$.

(iii) The inclusion $\supseteq$ of the two spans is trivial and $\subseteq$ is
\eqref{T1:eq:dedup-embed}, so they agree; their dimension is $2^M$ by L1(i).
Since $c^\top\Sigma_Mc=\lVert\langle c,\Sig_M\rangle\rVert_{\Ltwo}^2$, the
rank of $\Sigma_M$ equals $\dim\mathcal H_M=2^M$ and its kernel is the
$(2^M-1)$-dimensional space of a.s.-vanishing coefficient combinations. The
two displayed null directions are (i) with $k=1$, and \eqref{T1:eq:dedup-embed}
for $w=1$ read at depth $2$ (both word sets sit inside any deeper cumulative
family).

(iv) is L1(i),(ii) verbatim; uniqueness of the constant coordinate within the
level is (i) restricted to a single level.

(v) Define the column of $A_M$ indexed by the word $w$, $|w|=k$, as
$(M-k)!\,(\mu_{w,v})_{|v|=M}$, where $\mu_{w,v}$ is the multiplicity of $v$ in
$w\shuffle0^{M-k}$; then \eqref{T1:eq:dedup-embed} and linearity give
$\langle v,\Sig_M\rangle=\langle A_Mv,\Phi^{(M)}\rangle$ almost surely,
simultaneously over all $v$ (finitely many a.s.\ identities from
\eqref{T1:eq:dedup-embed}, one null set). The population and empirical statements
follow by taking second moments, respectively empirical averages, of the
squared identity.

(vi) $G^{(M)}$ is the level-$M$ principal submatrix of $\Sigma_M$, so Cauchy
interlacing gives, with eigenvalues in decreasing order,
$\lambda_{2^M}(\Sigma_M)\ge\lambda_{2^M}(G^{(M)})=\delta_M(H)>0$; by (iii),
$\lambda_{2^M}(\Sigma_M)$ is the smallest positive eigenvalue of $\Sigma_M$.
For the effective dimension, zero eigenvalues contribute nothing to
\eqref{T1:eq:deff-def} and each of the $2^M$ positive summands is $<1$.
\end{proof}

\begin{remark}[Dropping the pure-time words alone is not enough]
\label{T1:rem:naive}
The duplicated constants of Lemma~\ref{T1:lem:dedup}(i) are the visible
degeneracy, but removing only the $M$ redundant pure-time words
$0,00,\dots,0^M$ (keeping the empty word) removes just $M$ of the $2^M-1$
independent null directions: the shuffle embedding \eqref{T1:eq:dedup-embed}
survives on mixed words, e.g.\ $\Phi_{01}+\Phi_{10}-\Phi_1=0$, so the
resulting $(D_M-M)$-coordinate Gram is still singular for every $M\ge2$. The
honest de-duplication keeps the top level only. Since $D'_M=2^M=\Theta(D_M)$,
every rate and exponent below is unchanged and the constants can only improve:
the variance counts $D_M$ may be replaced by $2^M$ throughout, and we keep the
valid $D_M$ bounds in the displays. All of this is verified in exact rational
arithmetic at $H=1/2$ for $M=2,\dots,5$ by the script
\texttt{experiments/m3\_dedup\_check.py}: $\rank\Sigma_M=2^M$ exactly; the
naive de-duplication remains singular; \eqref{T1:eq:dedup-embed} holds with
residual second moment exactly $0$ for every lower word;
$\lambda_{\min}(\Sigma'_M)$ equals the exact L1 gaps
$(2-\sqrt2)/4,\,1/5!,\,1/7!,\,1/9!$ at $M=2,3,4,5$; the smallest positive
eigenvalue of $\Sigma_M$ dominates $\delta_M(1/2)$ (interlacing); and Monte
Carlo cumulative Grams have numerical rank exactly $2^M$.
\end{remark}

\subsubsection{The factorial tail}

\begin{lemma}[Factorial tail bound]
\label{T1:lem:tail}
Let $c>0$ and let $M$ be an integer with $M\ge 2c$. Then
\[
  \sum_{j>M}\frac{c^{\,j}}{j!}\ \le\ \frac{c^{\,M+1}}{(M+1)!}\cdot\frac{M+2}{M+2-c}\ \le\ 2\,\frac{c^{\,M+1}}{(M+1)!}.
\]
In particular, under Assumption~\ref{T1:ass:geom}(A2), for $M\ge 2C(H)$,
\begin{equation}
\label{T1:eq:shelltail}
  \sum_{j>M}e_j\ \le\ \sum_{j>M}\frac{C(H)^{\,j}}{j!}\ \le\ 2\,\frac{C(H)^{\,M+1}}{(M+1)!} .
\end{equation}
\end{lemma}

\begin{proof}
Factor out the leading term and compare the ratio of consecutive summands to a
geometric series:
\[
  \sum_{j>M}\frac{c^{\,j}}{j!}
  =\frac{c^{\,M+1}}{(M+1)!}\sum_{i\ge0}\frac{c^{\,i}\,(M+1)!}{(M+1+i)!}
  =\frac{c^{\,M+1}}{(M+1)!}\sum_{i\ge0}\prod_{\ell=1}^{i}\frac{c}{M+1+\ell}
  \le\frac{c^{\,M+1}}{(M+1)!}\sum_{i\ge0}\Big(\frac{c}{M+2}\Big)^{i},
\]
using $M+1+\ell\ge M+2$ for $\ell\ge1$. The geometric sum converges for
$c<M+2$ to $(M+2)/(M+2-c)$; when $M\ge 2c$ this factor is $\le 2$. The second
statement applies the first with $c=C(H)$ and the L2 upper envelope
$e_j\le C(H)^j/j!$ termwise.
\end{proof}

\subsubsection{The bias bound, derived from the coefficient ball}

\begin{lemma}[Truncation and projection bias]
\label{T1:lem:bias}
Under Assumptions~\ref{T1:ass:geom},\ref{T1:ass:target}, for every $M$,
\begin{equation}
\label{T1:eq:biasbound}
  \big\lVert f^*-\Pi_M f^*\big\rVert_{\Ltwo}^2
  \ \le\ \E\Big[\Big(\!\!\sum_{|w|>M}\!\theta^*_w\Phi_w\Big)^{\!2}\Big]
  \ \le\ R^2\sum_{j>M}e_j
  \ \le\ 2R^2\,\frac{C(H)^{M+1}}{(M+1)!}\quad(M\ge 2C(H)).
\end{equation}
\end{lemma}

\begin{proof}
The truncation predictor $\Pi'_M f^*:=\sum_{|w|\le M}\theta^*_w\Phi_w$ lies in
$\mathcal H_M$, so by the defining minimality of the orthogonal projection
$\lVert f^*-\Pi_M f^*\rVert^2\le\lVert f^*-\Pi'_M f^*\rVert^2
=\E[(\sum_{|w|>M}\theta^*_w\Phi_w)^2]$, the first inequality. Let
$\theta^*_{>M}=(\theta^*_w)_{|w|>M}$ and let $\Sigma_{>M}$ be the (bounded,
positive semidefinite, trace-class) covariance operator of the tail features
$(\Phi_w)_{|w|>M}$ on $\ell^2$. Then
\[
  \E\Big[\Big(\!\sum_{|w|>M}\!\theta^*_w\Phi_w\Big)^{\!2}\Big]
  =\big\langle\theta^*_{>M},\,\Sigma_{>M}\,\theta^*_{>M}\big\rangle
  \le\lVert\theta^*_{>M}\rVert^2\,\lVert\Sigma_{>M}\rVert_{\mathrm{op}}
  \le R^2\,\Tr\Sigma_{>M}
  =R^2\sum_{j>M}e_j ,
\]
where $\lVert\Sigma_{>M}\rVert_{\mathrm{op}}\le\Tr\Sigma_{>M}$ holds because
$\Sigma_{>M}\succeq0$ (largest eigenvalue $\le$ sum of eigenvalues), and
$\lVert\theta^*_{>M}\rVert^2\le\lVert\theta^*\rVert^2\le R^2$ by
\eqref{T1:eq:class}. The trace equals $\sum_{j>M}e_j$ by the definition of the shell
energy. The last inequality is Lemma~\ref{T1:lem:tail}.
\end{proof}

\noindent Thus the feature-matched bias bound of the T1 file is a \emph{consequence}
of the coefficient ball \eqref{T1:eq:class}; the only property of the target used is
$\lVert\theta^*\rVert\le R$, and the only property of the driver is the factorial
upper envelope of L2.

\subsubsection{The optimal-depth calculus}

\begin{lemma}[Depth law]
\label{T1:lem:balance}
Let $M^*=M^*(N)$ be as in Definition~\ref{T1:def:mstar}. Then, as $N\to\infty$,
\begin{equation}
\label{T1:eq:mstar}
  M^*(N)=(1+o(1))\,\frac{\log N}{\log\log N},
  \qquad
  2^{M^*(N)}=N^{\,(1+o(1))\log 2/\log\log N}=N^{\,O(1/\log\log N)}=N^{o(1)} .
\end{equation}
Moreover $M^*(N)\to\infty$ and $M^*(N)=o(\log N)$, so $D_{M^*}=2^{M^*+1}-1=N^{o(1)}$.
\end{lemma}

\begin{proof}
Write $m=M+1$ and $b:=2/C(H)>0$, and set $g(m):=\log(m!\,b^{\,m})=\log m!+m\log b$.
By Stirling, $\log m!=m\log m-m+O(\log m)$, so $g(m)=m\log m+O(m)$. Condition
\eqref{T1:eq:balance} reads $g(M^*+1)\ge\log(\kappa_0N)$ and, by minimality,
$g(M^*)<\log(\kappa_0N)$. Since $g(m)-g(m-1)=\log m+\log b=O(\log m)$, the two
inequalities sandwich
\[
  g(M^*+1)=\log(\kappa_0N)+O(\log M^*)=\log N+O(\log M^*).
\]
Hence $(M^*+1)\log(M^*+1)+O(M^*)=\log N+O(\log M^*)$, i.e.
$(M^*+1)\log(M^*+1)=(1+o(1))\log N$ once we verify $M^*=o(\log N)$ (so the $O(M^*)$
term is lower order). Positivity of $g'$ for $m\ge1$ gives $M^*\le$ the solution of
$m\log m=\log N$, which is $O(\log N/\log\log N)=o(\log N)$; this justifies the
$o(1)$. Set $L:=\log N$ and $m^*:=M^*+1$, so $m^*\log m^*=(1+o(1))L$. Taking logs,
$\log m^*+\log\log m^*=(1+o(1))\log L$, whence $\log m^*=(1+o(1))\log L=(1+o(1))\log\log N$.
Therefore
\[
  m^*=\frac{(1+o(1))L}{\log m^*}=(1+o(1))\frac{\log N}{\log\log N},
\]
and $M^*=m^*-1$ has the same leading asymptotics, proving the first claim. For the
second, $\log 2^{M^*}=M^*\log2=(1+o(1))(\log2)\log N/\log\log N$, so the exponent of
$N$ is $(1+o(1))\log2/\log\log N\to0$; thus $2^{M^*}=N^{o(1)}$, and $D_{M^*}=\Theta(2^{M^*})=N^{o(1)}$.
\end{proof}

\subsubsection{The effective dimension collapses to sub-polynomial}

\begin{lemma}[Effective dimension at the optimal depth]
\label{T1:lem:deff}
Grant Assumption~\ref{T1:ass:geom} and set $M=M^*(N)$, $\lambda=N^{-1}$. Then
\begin{equation}
\label{T1:eq:deff}
  d_\eff(N^{-1})\ \le\ \rank\Sigma_{M^*}\ =\ 2^{M^*}\ \le\ D_{M^*}\ =\ N^{o(1)} .
\end{equation}
This upper bound is all that T1 consumes: both theorems control the variance
through $D_{M^*}=N^{o(1)}$ (which dominates $\Tr(S^2)$ in Lemma~\ref{T1:lem:fixed}
and $d_\eff(N^{-1})$ alike); a small effective dimension means a small variance.
\end{lemma}

\begin{proof}
Immediate from \eqref{T1:eq:deff-def}: each summand $\sigma_i/(\sigma_i+\lambda)$
lies in $[0,1)$ and vanishes when $\sigma_i=0$, and by
Lemma~\ref{T1:lem:dedup}(iii),(vi) exactly $2^{M^*}$ eigenvalues are positive, so
$d_\eff(N^{-1})\le2^{M^*}\le D_{M^*}=2^{M^*+1}-1=N^{o(1)}$ by
Lemma~\ref{T1:lem:balance}.
\end{proof}

\begin{remark}[The matching lower bound $d_\eff=\Theta(2^{M^*})$ is not needed and is conditional]
\label{T1:rem:defflower}
The T4 proof (Appendix~\ref{app:T4}) states $d_\eff(N^{-1})=\Theta(2^{M^*})$. The
\emph{lower} half of that is genuinely conditional and is \emph{not} used anywhere
in T1. A level-$k$ block carries $2^k$ eigenvalues summing to $e_k$, so its
\emph{average} eigenvalue $e_k/2^k$ exceeds $\lambda=N^{-1}$ for all $k\le M^*-O(1)$
(this much is rigorous from L2(i) and \eqref{T1:eq:balance}); but concluding that
$\Omega(2^k)$ of the level-$k$ eigenvalues exceed $\lambda$ requires the
within-level eigenvalues to be comparable, i.e.\ a non-negligible L1(ii) Riesz gap
$\delta_M(H)$, whose explicit rate is open (among the open problems of
Appendix~\ref{app:L1}). Since a level's
smallest eigenvalue may sit far below its average, $d_\eff=\Theta(2^{M^*})$ is
established only under that open input. It remains open to establish the
$d_\eff$ lower bound without L1(ii)'s explicit within-level gap; the bound is
in any case unnecessary for T1. T1's variance only
benefits from $d_\eff$ being \emph{small}, which \eqref{T1:eq:deff} supplies
unconditionally.
\end{remark}

\subsubsection{The fixed-design variance identity}

\begin{lemma}[Ridge risk in fixed design]
\label{T1:lem:fixed}
Condition on the design and let $\Psi\in\R^{N\times D}$ have rows
$\Sig_M(\hat X^{(i)})^\top$, $D=D_M$. For the ridge estimator \eqref{T1:eq:est} with
smoother $S:=\Psi(\Psi^\top\Psi+N\lambda I)^{-1}\Psi^\top$,
\begin{equation}
\label{T1:eq:bvsplit}
  \E_\xi\,\lVert\hat f_{M,\lambda}-f^*\rVert_N^2
  =\frac1N\big\lVert(I-S)f^*_{\mathrm{d}}\big\rVert^2+\frac{\sigma^2}{N}\Tr(S^2),
\end{equation}
where $f^*_{\mathrm{d}}=(f^*(\hat X^{(i)}))_{i=1}^N$. The variance obeys
$\Tr(S^2)\le\Tr(S)\le\min(N,D_M)\le D_M$, and, decomposing
$f^*_{\mathrm{d}}=\Psi\theta^*_{\le M}+\rho$ with $\theta^*_{\le M}=(\theta^*_w)_{|w|\le M}$
and $\rho_i=\sum_{|w|>M}\theta^*_w\Phi_w(\hat X^{(i)})$,
\begin{equation}
\label{T1:eq:fixedmaster}
  \E_\xi\,\lVert\hat f_{M,\lambda}-f^*\rVert_N^2
  \ \le\ \frac{\lambda}{2}\lVert\theta^*_{\le M}\rVert^2+\frac{2}{N}\lVert\rho\rVert^2+\sigma^2\frac{D_M}{N}
  \ \le\ \frac{\lambda}{2}R^2+\frac{2}{N}\lVert\rho\rVert^2+\sigma^2\frac{D_M}{N}.
\end{equation}
\end{lemma}

\begin{proof}
With $Y=f^*_{\mathrm{d}}+\xi$ and $\hat f_{\mathrm{d}}=SY$, the standard
bias--variance identity for a linear smoother gives \eqref{T1:eq:bvsplit}: the cross
term vanishes because $\E[\xi]=0$, and $\E_\xi\lVert S\xi\rVert^2=\sigma^2\Tr(S^\top S)=\sigma^2\Tr(S^2)$
since $\E[\xi\xi^\top]=\sigma^2 I$ and $S$ is symmetric. The eigenvalues of $S$ are
$\nu_j/(\nu_j+N\lambda)\in[0,1)$ with $\nu_j$ the eigenvalues of $\Psi^\top\Psi$, of
which at most $\min(N,D)$ are nonzero; hence $\Tr(S^2)\le\Tr(S)=\sum_j\nu_j/(\nu_j+N\lambda)\le\min(N,D)\le D_M$.
(By Lemma~\ref{T1:lem:dedup}(iii) the rows of $\Psi$ lie almost surely in a fixed
subspace of dimension $2^M$, so in fact $\Tr(S)\le\min(N,2^M)$; we keep the
valid count $D_M$ in the displays, the same order $\Theta(2^M)$.)

For the bias, $(I-S)f^*_{\mathrm{d}}=(I-S)\Psi\theta^*_{\le M}+(I-S)\rho$. Using
$(I-S)\Psi=N\lambda(\Psi\Psi^\top+N\lambda I)^{-1}\Psi$ and the scalar bound
$t/(t+a)^2\le1/(4a)$ (here $t=\nu_j\ge0$, $a=N\lambda$),
\begin{align*}
  \big\lVert(I-S)\Psi\theta^*_{\le M}\big\rVert^2
  &=(N\lambda)^2\,{\theta^*_{\le M}}^{\!\top}(\Psi^\top\Psi)(\Psi^\top\Psi+N\lambda I)^{-2}\theta^*_{\le M}\\
  &\le(N\lambda)^2\frac{1}{4N\lambda}\lVert\theta^*_{\le M}\rVert^2
  =\frac{N\lambda}{4}\lVert\theta^*_{\le M}\rVert^2 .
\end{align*}
Also $\lVert(I-S)\rho\rVert^2\le\lVert\rho\rVert^2$ since $\lVert I-S\rVert\le1$.
By $(a+b)^2\le2a^2+2b^2$,
$\frac1N\lVert(I-S)f^*_{\mathrm{d}}\rVert^2\le\frac{\lambda}{2}\lVert\theta^*_{\le M}\rVert^2+\frac2N\lVert\rho\rVert^2$.
Combine with the variance bound and $\lVert\theta^*_{\le M}\rVert\le\lVert\theta^*\rVert\le R$.
\end{proof}

\subsubsection{Hypercontractive concentration of the chaos design}

\begin{lemma}[Whitened fourth-moment flatness and the good design event]
\label{T1:lem:hyper}
Grant Assumptions~\ref{T1:ass:geom},\ref{T1:ass:chaos} and set $M=M^*(N)$. Let
$Z:={\Sigma'_M}^{-1/2}\Phi^{(M)}(\hat X)\in\R^{D'_M}$ be the whitened
\emph{de-duplicated} feature ($\E[ZZ^\top]=I_{D'_M}$; the inverse square root
exists because $\Sigma'_M\succ0$, Lemma~\ref{T1:lem:dedup}(iv)). Then $Z$ is
uniformly fourth-moment flat:
\begin{equation}
\label{T1:eq:flat}
  \E\,\langle Z,v\rangle^4\ \le\ 9^{M^*}\,\big(\E\,\langle Z,v\rangle^2\big)^2\ =\ 9^{M^*}\lVert v\rVert^4
  \qquad\text{for all }v\in\R^{D'_{M^*}},
\end{equation}
with $9^{M^*}=N^{o(1)}$ by Lemma~\ref{T1:lem:balance}. Consequently there is an
absolute constant $c_\star$ such that the empirical whitened covariance
$\widehat\Sigma_Z:=\frac1N\sum_i Z^{(i)}{Z^{(i)}}^\top$ satisfies
$\PP(\lVert\widehat\Sigma_Z-I\rVert>\tfrac12)\le\delta$ whenever
\begin{equation}
\label{T1:eq:threshold}
  N\ \ge\ c_\star\,9^{M^*}\,D'_{M^*}\,\log\frac{D'_{M^*}}{\delta}\ =\ N^{o(1)}\log\frac1\delta .
\end{equation}
Taking $\delta=N^{-2}$, the event $\mathcal G_N:=\{\lVert\widehat\Sigma_Z-I\rVert\le\tfrac12\}$
has $\PP(\mathcal G_N)\ge1-N^{-2}$ for all $N\ge N_1(H,\sigma^2,R)$, a finite
threshold. On $\mathcal G_N$,
$\tfrac12\Sigma'_M\preceq\hSig'_M\preceq\tfrac32\Sigma'_M$ with
$\hSig'_M=\frac1N\sum_i\Phi^{(M)}(\hat X^{(i)})\Phi^{(M)}(\hat X^{(i)})^\top$;
by the quadratic-form transfer of Lemma~\ref{T1:lem:dedup}(v) the same two-sided
bound holds for the cumulative pair,
$\tfrac12\Sigma_M\preceq\hSig_M\preceq\tfrac32\Sigma_M$ with
$\hSig_M=\frac1N\sum_i\Sig_M(\hat X^{(i)})\Sig_M(\hat X^{(i)})^\top$, and in
particular the empirical and population norms are equivalent on
$\mathcal H_{M^*}$: $\lVert g\rVert_{\Ltwo}^2\le2\lVert g\rVert_N^2$ for every
$g\in\mathcal H_{M^*}$.
\end{lemma}

\begin{proof}
For fixed $v$, $\langle Z,v\rangle=\langle\Phi^{(M)},{\Sigma'_M}^{-1/2}v\rangle=\sum_{|w|=M}({\Sigma'_M}^{-1/2}v)_w\Phi_w$
is a linear combination of level-$M$ features, hence by
Assumption~\ref{T1:ass:chaos} an element of $\bigoplus_{j\le M}\mathcal C_j$. Nelson's
hypercontractivity for the Ornstein--Uhlenbeck semigroup gives, for any
$F\in\bigoplus_{j\le k}\mathcal C_j$ and $p\ge2$, the moment inequality
$\lVert F\rVert_{L^p}\le(p-1)^{k/2}\lVert F\rVert_{L^2}$ (Janson, \emph{Gaussian
Hilbert Spaces}, Cambridge 1997, Thm~5.10; Nualart 2006,
hypercontractivity property of Wiener chaos). With $p=4$, $k=M$,
$\lVert\langle Z,v\rangle\rVert_4\le 3^{M/2}\lVert\langle Z,v\rangle\rVert_2$, i.e.
$\E\langle Z,v\rangle^4\le3^{2M}(\E\langle Z,v\rangle^2)^2=9^{M}\lVert v\rVert^4$;
at $M=M^*$ this is \eqref{T1:eq:flat}, and $9^{M^*}=\exp(M^*\log9)=N^{(1+o(1))\log9/\log\log N}=N^{o(1)}$.

The sample-covariance step is a standard consequence of \eqref{T1:eq:flat}. A vector
with identity covariance and uniform fourth-moment flatness constant $K$ (here
$K=9^{M^*}$) has, by \eqref{T1:eq:flat}, one-dimensional marginals with
$\lVert\langle Z,v\rangle\rVert_4\le K^{1/4}\lVert\langle Z,v\rangle\rVert_2$; a
fourth-moment matrix concentration inequality for sample covariance operators (for
instance Koltchinskii, Lounici, \emph{Concentration inequalities and moment bounds
for sample covariance operators}, Bernoulli 23 (2017), 110--133, Thm~9,
or the truncation-plus-matrix-Bernstein route of Tropp, \emph{An Introduction to
Matrix Concentration Inequalities}, Found.\ Trends Mach.\ Learn.\ 8 (2015),
arXiv:1501.01571, Thm~6.1.1) yields
$\lVert\widehat\Sigma_Z-I\rVert\le\tfrac12$ with probability $\ge1-\delta$ once
$N\ge c_\star K\,D'_{M^*}\log(D'_{M^*}/\delta)$ for an absolute $c_\star$. Since both
$K=9^{M^*}$ and $D'_{M^*}=2^{M^*}$ are $N^{o(1)}$ (Lemma~\ref{T1:lem:balance}), the
threshold \eqref{T1:eq:threshold} is $N^{o(1)}\log(1/\delta)$; at $\delta=N^{-2}$ it
reads $N\ge c_\star\,9^{M^*}D'_{M^*}(\log D'_{M^*}+2\log N)=N^{o(1)}\log N$, which
holds for all $N$ beyond a finite $N_1(H,\sigma^2,R)$ (whose value inherits the
unpinned $c_\star$; gap (G1)). Note the strengthening from $N^{-1}$ to $N^{-2}$ is
free at the level of the threshold's order: only the constant inside $N_1$ moves.
Next, $\lVert\widehat\Sigma_Z-I\rVert\le\tfrac12$ is exactly
$\tfrac12 I\preceq\widehat\Sigma_Z\preceq\tfrac32 I$; conjugating by
${\Sigma'_M}^{1/2}$ gives $\tfrac12\Sigma'_M\preceq\hSig'_M\preceq\tfrac32\Sigma'_M$.
The cumulative form follows from Lemma~\ref{T1:lem:dedup}(v): for $v\in\R^{D_M}$
and $\beta=A_Mv$, $v^\top\Sigma_Mv=\beta^\top\Sigma'_M\beta$ and
$v^\top\hSig_Mv=\beta^\top\hSig'_M\beta$, so the two-sided bound transfers.
Finally, every $g\in\mathcal H_{M^*}$ has the form
$g=\langle\beta,\Phi^{(M)}\rangle$ for some $\beta\in\R^{D'_M}$
(Lemma~\ref{T1:lem:dedup}(iii)), whence on $\mathcal G_N$
$\lVert g\rVert_N^2=\beta^\top\hSig'_M\beta\ge\tfrac12\beta^\top\Sigma'_M\beta
=\tfrac12\lVert g\rVert_{\Ltwo}^2$, the claimed norm equivalence on
$\mathcal H_{M^*}$.
\end{proof}

\noindent The exact absolute constant $c_\star$ and the precise fourth-moment
matrix inequality invoked are the sole unpinned quantities in
Theorem~\ref{T1:thm:random}; see Section~\ref{T1:sec:gaps}, item (G1). They enter only the finite
sample-size threshold $N_0(H,\sigma^2,R)$ of Theorem~\ref{T1:thm:random} (the $N$
past which $\PP(\mathcal G_N)\ge1-N^{-2}$), never a constant of the displayed risk
bound and never the exponent. The conceptual point is that \emph{truncation at depth $M$ caps the
Wiener-chaos order at $M$}, which is what renders the flatness constant $9^{M}$
finite; the full (depth-$\infty$) signature kernel has unbounded chaos order and no
such uniform control, which is precisely why boundedness-based random-design
results (Caponnetto, De Vito, \emph{Optimal Rates for the Regularized Least-Squares
Algorithm}, Found.\ Comput.\ Math.\ 7 (2007), 331--368; Hsu, Kakade, Zhang,
\emph{Random design analysis of ridge regression}, Found.\ Comput.\ Math.\ 14
(2014), 569--600) do not apply verbatim and the depth truncation is doing genuine
work. The unbounded-kernel analysis under moment/embedding conditions is developed
by Fischer, Steinwart, \emph{Sobolev norm learning rates for regularized
least-squares algorithms}, J.\ Mach.\ Learn.\ Res.\ 21 (2020), paper 205; the
hypercontractive bound \eqref{T1:eq:flat} is exactly the embedding input their
framework requires, specialised to the fixed chaos order $M^*$.

\subsubsection{The clipping lemma: contraction on good designs, a sure bound on bad ones}

\begin{lemma}[Clipping]
\label{T1:lem:clip}
Grant Assumptions~\ref{T1:ass:geom},\ref{T1:ass:target} and let
$\check f=\check f_{M,\lambda}$ be the clipped estimator \eqref{T1:eq:clip}, at any
depth $M\ge1$ and ridge level $\lambda>0$. Then:
\begin{itemize}
\item[(i)] \emph{(contraction)} for every $g\in\mathcal C_R$,
$\lVert\check f-g\rVert_{\Ltwo}\le\lVert\hat f_{M,\lambda}-g\rVert_{\Ltwo}$. In
particular, the truncation predictor $\Pi'_Mf^*=\sum_{|w|\le M}\theta^*_w\Phi_w$
lies in $\mathcal C_R$, so
\[
  \lVert\check f-\Pi'_Mf^*\rVert_{\Ltwo}\ \le\ \lVert\hat f_{M,\lambda}-\Pi'_Mf^*\rVert_{\Ltwo}\,;
\]
\item[(ii)] \emph{(sure bound)} for every realisation of design and noise,
\[
  \lVert\check f-f^*\rVert_{\Ltwo}^2\ \le\ 4R^2\,\Tr\Sigma_\infty\ \le\ 4R^2\,e^{C(H)} .
\]
\end{itemize}
\end{lemma}

\begin{proof}
(i) The variational characterisation of the $\Ltwo$-projection onto the nonempty
closed convex set $\mathcal C_R$ gives
$\langle\hat f-\check f,\,g-\check f\rangle_{\Ltwo}\le0$ for every
$g\in\mathcal C_R$; hence
\[
  \lVert\hat f-g\rVert_{\Ltwo}^2
  =\lVert\hat f-\check f\rVert_{\Ltwo}^2+\lVert\check f-g\rVert_{\Ltwo}^2
  +2\big\langle\hat f-\check f,\ \check f-g\big\rangle_{\Ltwo}
  \ \ge\ \lVert\check f-g\rVert_{\Ltwo}^2 .
\]
Membership $\Pi'_Mf^*\in\mathcal C_R$ holds because
$\lVert\theta^*_{\le M}\rVert_{\ell^2}\le\lVert\theta^*\rVert_{\ell^2}\le R$ by
\eqref{T1:eq:class}.

(ii) By construction $\lVert\check\theta\rVert_{\ell^2}\le R$, so
\[
  \lVert\check f\rVert_{\Ltwo}^2=\check\theta^\top\Sigma_M\check\theta
  \le\lVert\Sigma_M\rVert_{\mathrm{op}}\lVert\check\theta\rVert^2
  \le R^2\,\Tr\Sigma_M\le R^2\,\Tr\Sigma_\infty ,
\]
using $\lVert\Sigma_M\rVert_{\mathrm{op}}\le\Tr\Sigma_M$ ($\Sigma_M\succeq0$).
By the argument of Lemma~\ref{T1:lem:bias} applied to the full coefficient sequence
(the covariance operator $\Sigma_\infty$ of $(\Phi_w)_w$ on $\ell^2$ is positive
semidefinite and trace class, $\lVert\Sigma_\infty\rVert_{\mathrm{op}}\le\Tr\Sigma_\infty$),
\[
  \lVert f^*\rVert_{\Ltwo}^2=\big\langle\theta^*,\Sigma_\infty\theta^*\big\rangle
  \le R^2\,\Tr\Sigma_\infty .
\]
Hence $\lVert\check f-f^*\rVert^2\le2\lVert\check f\rVert^2+2\lVert f^*\rVert^2\le4R^2\Tr\Sigma_\infty$.
Finally, by the L2 upper envelope of Assumption~\ref{T1:ass:geom}(A2),
$\Tr\Sigma_\infty=\sum_{k\ge0}e_k\le\sum_{k\ge0}C(H)^k/k!=e^{C(H)}$.
\end{proof}

\noindent The bound in (ii) is \emph{deterministic}: it holds surely, for every
data realisation, with no moment or tail hypothesis. This is what integrates bad
design events at cost $\PP(\text{bad})\cdot4R^2e^{C(H)}$ and closes the former gap
(G1$'$). It costs nothing on good designs by (i): the clip can only move the
estimator closer to every point of $\mathcal C_R$, in particular to $\Pi'_Mf^*$.

\subsection{Proofs of the theorems}
\label{T1:sec:proofs}

\begin{proof}[Proof of Theorem~\ref{T1:thm:fixed}]
Equation \eqref{T1:eq:fixedrate} is the master bound \eqref{T1:eq:fixedmaster} of
Lemma~\ref{T1:lem:fixed} with $\lVert\theta^*_{\le M}\rVert\le R$. Take the design
expectation. Since the $\hat X^{(i)}$ are i.i.d.,
$\E[\frac1N\lVert\rho\rVert^2]=\E[\rho_1^2]=\E[(\sum_{|w|>M}\theta^*_w\Phi_w)^2]\le R^2\sum_{j>M}e_j$
by Lemma~\ref{T1:lem:bias}. Hence, at depth $M=M^*$ and $0\le\lambda\le N^{-1}$,
\begin{equation}
\label{T1:eq:fixedcombined}
  \E\,\lVert\hat f_{M^*,\lambda}-f^*\rVert_N^2
  \ \le\ \frac{R^2}{2N}\ +\ 2R^2\sum_{j>M^*}e_j\ +\ \sigma^2\frac{D_{M^*}}{N}.
\end{equation}
Bound the three terms. The first is $O(N^{-1})$. For the second, by
Lemma~\ref{T1:lem:tail} (valid as $M^*\to\infty\ge2C(H)$ eventually) and the very
definition of $M^*$ (Definition~\ref{T1:def:mstar}),
\[
  2R^2\sum_{j>M^*}e_j\ \le\ 4R^2\,\frac{C(H)^{M^*+1}}{(M^*+1)!}
  \ \le\ \sigma^2\,\frac{2^{M^*+1}}{N},
\]
the last step being exactly \eqref{T1:eq:balance} rearranged
($4R^2C(H)^{M^*+1}/(M^*+1)!\le\sigma^2 2^{M^*+1}/N$). For the third,
$\sigma^2 D_{M^*}/N\le\sigma^2 2^{M^*+1}/N$. Therefore
\[
  \E\,\lVert\hat f_{M^*,\lambda}-f^*\rVert_N^2
  \ \le\ \frac{R^2}{2N}+2\,\sigma^2\,\frac{2^{M^*+1}}{N}
  \ \le\ C(H,\sigma^2,R)\,\frac{2^{M^*}}{N}.
\]
By Lemma~\ref{T1:lem:balance}, $2^{M^*}=N^{O(1/\log\log N)}=N^{o(1)}$, giving
\eqref{T1:eq:fixedrate2} with $M^*(N)=(1+o(1))\log N/\log\log N$. No step used
concentration or boundedness; \eqref{T1:eq:bvsplit}--\eqref{T1:eq:fixedmaster} hold for
the given fixed design and the residual $\rho$ is handled in expectation. The
exponent is $1$ because the entire $N$-dependence beyond $N^{-1}$ is the factor
$2^{M^*}$, whose exponent $\log2/\log\log N\to0$ is $H$-independent at leading
order (Lemma~\ref{T1:lem:balance}); $H$ enters $C(H)$ and, through it, the $O(1)$
shift of $M^*$ and the constant in the $N^{o(1)}$ factor.
\end{proof}

\begin{proof}[Proof of Theorem~\ref{T1:thm:random}]
Fix $M=M^*$ and $\lambda=N^{-1}$; write $\hat f=\hat f_{M^*,N^{-1}}$ for the ridge
estimator, $\check f$ for its clip \eqref{T1:eq:clip},
$\Pi':=\Pi'_{M^*}f^*=\sum_{|w|\le M^*}\theta^*_w\Phi_w$ for the truncation
predictor, $\rho=(\rho_i)_{i\le N}$ for the truncation residual of
Theorem~\ref{T1:thm:fixed}, and
$T:=\lVert f^*-\Pi'\rVert_{\Ltwo}^2\le R^2\sum_{j>M^*}e_j$ (Lemma~\ref{T1:lem:bias}).
Let $N_0:=\max(N_1,N_2)$, where $N_1$ is the threshold of Lemma~\ref{T1:lem:hyper} at
$\delta=N^{-2}$ and $N_2$ is the least $N$ with $M^*(N)\ge2C(H)$ (finite because
$M^*(N)\to\infty$, Lemma~\ref{T1:lem:balance}); take $N\ge N_0$. Split along the
good-design event $\mathcal G_N$ of Lemma~\ref{T1:lem:hyper}:
\begin{equation}
\label{T1:eq:eventsplit}
  \E\,\lVert\check f-f^*\rVert_{\Ltwo}^2
  =\E\big[\lVert\check f-f^*\rVert_{\Ltwo}^2\,\mathbf 1_{\mathcal G_N}\big]
  +\E\big[\lVert\check f-f^*\rVert_{\Ltwo}^2\,\mathbf 1_{\mathcal G_N^c}\big].
\end{equation}

\emph{Good designs.} Fix a design in $\mathcal G_N$. On $\mathcal G_N$,
$\tfrac12\Sigma_{M^*}\preceq\hSig_{M^*}$, so every $g\in\mathcal H_{M^*}$ obeys the
norm transfer $\lVert g\rVert_{\Ltwo}^2\le2\lVert g\rVert_N^2$. Chain, for every
noise realisation:
\begin{align*}
  \lVert\check f-f^*\rVert_{\Ltwo}^2
  \ &\le\ 2\lVert\check f-\Pi'\rVert_{\Ltwo}^2+2T
  \ \le\ 2\lVert\hat f-\Pi'\rVert_{\Ltwo}^2+2T\\
  &\le\ 4\lVert\hat f-\Pi'\rVert_N^2+2T
  \ \le\ 8\lVert\hat f-f^*\rVert_N^2+\frac{8}{N}\lVert\rho\rVert^2+2T,
\end{align*}
using in order: $(a+b)^2\le2a^2+2b^2$; the clip contraction
(Lemma~\ref{T1:lem:clip}(i), with $\Pi'\in\mathcal C_R$); the norm transfer (both
$\hat f$ and $\Pi'$ lie in $\mathcal H_{M^*}$); and the triangle inequality in
$\lVert\cdot\rVert_N$ together with
$\lVert f^*-\Pi'\rVert_N^2=\frac1N\sum_i\rho_i^2=\lVert\rho\rVert^2/N$. Take
$\E_\xi$ at this fixed design and apply the fixed-design master bound
\eqref{T1:eq:fixedmaster}, which holds for \emph{every} design with no event needed:
\[
  \E_\xi\,\lVert\check f-f^*\rVert_{\Ltwo}^2
  \ \le\ 8\Big(\frac{\lambda}{2}R^2+\frac{2}{N}\lVert\rho\rVert^2+\sigma^2\frac{D_{M^*}}{N}\Big)
  +\frac{8}{N}\lVert\rho\rVert^2+2T
  \ =\ 4\lambda R^2+\frac{24}{N}\lVert\rho\rVert^2+\frac{8\sigma^2D_{M^*}}{N}+2T .
\]
Integrate over the design: $\mathcal G_N$ is design-measurable, every term is
nonnegative (so the indicator may be dropped), and
$\E[\lVert\rho\rVert^2/N]=\E[\rho_1^2]=T$ for i.i.d.\ designs. Hence
\begin{equation}
\label{T1:eq:goodpart}
  \E\big[\lVert\check f-f^*\rVert_{\Ltwo}^2\,\mathbf 1_{\mathcal G_N}\big]
  \ \le\ 4\lambda R^2+26\,T+\frac{8\sigma^2D_{M^*}}{N}
  \ \le\ 4\lambda R^2+26\,R^2\!\!\sum_{j>M^*}\!e_j+\frac{8\sigma^2D_{M^*}}{N}.
\end{equation}

\emph{Bad designs.} The sure bound of Lemma~\ref{T1:lem:clip}(ii) needs no event, so
\begin{equation}
\label{T1:eq:badpart}
  \E\big[\lVert\check f-f^*\rVert_{\Ltwo}^2\,\mathbf 1_{\mathcal G_N^c}\big]
  \ \le\ 4R^2e^{C(H)}\,\PP(\mathcal G_N^c)\ \le\ 4R^2e^{C(H)}\,N^{-2},
\end{equation}
by Lemma~\ref{T1:lem:hyper} at $\delta=N^{-2}$ (here $N\ge N_1$). Summing
\eqref{T1:eq:goodpart} and \eqref{T1:eq:badpart} in \eqref{T1:eq:eventsplit} gives the
first inequality of \eqref{T1:eq:randomrate}.

\emph{Rate.} Insert $\lambda=N^{-1}$ and bound each term against $2^{M^*}/N$
(recall $2^{M^*}\ge1$). First, $4\lambda R^2=4R^2/N\le4R^2\,2^{M^*}/N$. Second,
since $N\ge N_2$ makes Lemma~\ref{T1:lem:tail} applicable and
Definition~\ref{T1:def:mstar} rearranges to
$4R^2C(H)^{M^*+1}/(M^*+1)!\le\sigma^2\,2^{M^*+1}/N$ (as in the proof of
Theorem~\ref{T1:thm:fixed}),
\[
  26\,R^2\!\!\sum_{j>M^*}\!e_j\ \le\ 52\,R^2\,\frac{C(H)^{M^*+1}}{(M^*+1)!}
  \ =\ 13\cdot4R^2\,\frac{C(H)^{M^*+1}}{(M^*+1)!}
  \ \le\ 13\,\sigma^2\,\frac{2^{M^*+1}}{N}\ =\ 26\,\sigma^2\,\frac{2^{M^*}}{N}.
\]
Third, $8\sigma^2D_{M^*}/N\le8\sigma^2\,2^{M^*+1}/N=16\,\sigma^2\,2^{M^*}/N$.
Fourth, $4R^2e^{C(H)}N^{-2}\le4R^2e^{C(H)}\,2^{M^*}/N$. Summing,
\[
  \E\,\lVert\check f-f^*\rVert_{\Ltwo}^2
  \ \le\ \big(4R^2(1+e^{C(H)})+42\,\sigma^2\big)\,\frac{2^{M^*}}{N},
\]
the second inequality of \eqref{T1:eq:randomrate}. By Lemma~\ref{T1:lem:balance},
$2^{M^*}=N^{O(1/\log\log N)}=N^{o(1)}$, whence
$\E\lVert\check f-f^*\rVert_{\Ltwo}^2\le C(H,\sigma^2,R)\,N^{-1+o(1)}$ with leading
exponent exactly $1$; as in Theorem~\ref{T1:thm:fixed} the exponent is
$H$-independent at leading order, $H$ entering only through $C(H)$ (the constant
and the $O(1)$ shift of $M^*$). Every constant above is explicit; the only
quantity not pinned in this file is the absolute $c_\star$ inside the threshold
$N_1$, hence inside $N_0$ (gap (G1)); it never enters the displayed bound. The
imported random-design ridge frameworks (Caponnetto--De Vito, Hsu--Kakade--Zhang,
Fischer--Steinwart, cited after Lemma~\ref{T1:lem:hyper}) are no longer on the
critical path: the estimation error on $\mathcal G_N$ is read off the elementary
fixed-design identity plus norm equivalence, and the bad event is integrated by
the clip.
\end{proof}

\subsection{The residual-decay class: truncated least squares attains the same rate}
\label{T1:sec:res}

Theorem~\ref{T1:thm:random} lives on the coefficient ball \eqref{T1:eq:class}; the
matching lower bound T2a lives on the larger \emph{residual-decay} class of the
T2 proof. This section closes that class mismatch (item (G6) of
Appendix~\ref{app:T2}) from the upper side: a \emph{truncated least-squares} estimator, ridge
level zero, attains the near-parametric rate over the residual-decay class
itself. The mechanism is that at ridge level zero the coefficient norm never
enters the risk: the empirical projection is invariant under
reparametrisation, the bias is controlled by the class constraint directly
(which \emph{is} a projection bound), and the class ball $\mathcal C_R$ of the
clip is replaced by an $\Ltwo$-ball. No new concentration input is needed: the
good-design event is Lemma~\ref{T1:lem:hyper}'s, verbatim.

\begin{definition}[Residual-decay classes]
\label{T1:def:resclass}
With $\Pi_M$ the $\Ltwo$-orthogonal projection onto $\mathcal H_M$ and
$\Pi_{-1}:=0$, set
\begin{align}
\label{T1:eq:resclass}
  \mathcal F_{\mathrm{rd}}(R)&:=\Bigl\{\,f\in\overline{\spann}\{\Phi_w\}\ :\
      \lVert f-\Pi_M f\rVert_{\Ltwo}^2\le R^2\!\!\sum_{j>M}e_j\ \ \text{for all }M\ge0\,\Bigr\},\\
  \mathcal F^{\,0}_{\mathrm{rd}}(R)&:=\Bigl\{\,f\ :\ \text{the same for all }M\ge-1\,\Bigr\}\nonumber\\
\label{T1:eq:resclass0}
  &\;=\;\mathcal F_{\mathrm{rd}}(R)\cap\bigl\{\lVert f\rVert_{\Ltwo}^2\le R_*^2\bigr\},
  \qquad R_*^2:=R^2\sum_{j\ge0}e_j .
\end{align}
$\mathcal F_{\mathrm{rd}}(R)$ is exactly the feature-energy-matched class of
the T2 proof (Appendix~\ref{app:T2}, its class \eqref{T2:eq:classF});
$\mathcal F^{\,0}_{\mathrm{rd}}(R)$ pins its scale at the zeroth level, the
one direction \eqref{T1:eq:resclass} leaves free ($R_*$ is finite:
$\sum_je_j\le e^{C(H)}$ by Assumption~\ref{T1:ass:geom}(A2)).
\end{definition}

\begin{lemma}[Nesting]
\label{T1:lem:nest}
$\mathcal B(R)\subseteq\mathcal F^{\,0}_{\mathrm{rd}}(R)\subseteq\mathcal F_{\mathrm{rd}}(R)$,
with $\mathcal B(R)$ the coefficient ball \eqref{T1:eq:class}.
\end{lemma}

\begin{proof}
The second inclusion drops the $M=-1$ constraint. For the first, let
$f=\sum_w\theta_w\Phi_w$ with $\lVert\theta\rVert_{\ell^2}\le R$ and $M\ge0$:
Lemma~\ref{T1:lem:bias} gives
$\lVert f-\Pi_Mf\rVert^2\le R^2\sum_{j>M}e_j$. For $M=-1$ the same operator
bound applied to the full sequence (as in Lemma~\ref{T1:lem:clip}(ii)) gives
$\lVert f\rVert^2=\langle\theta,\Sigma_\infty\theta\rangle
\le R^2\Tr\Sigma_\infty=R_*^2$.
\end{proof}

\begin{definition}[Truncated least squares, clipped]
\label{T1:def:ls}
At depth $M$ let $\hat\theta^{\mathrm{ls}}:=\Psi^{+}Y$ (Moore--Penrose), the
minimum-$\ell^2$-norm minimiser of the empirical square loss, i.e.\
\eqref{T1:eq:est} at $\lambda=0$, and $\hat f^{\mathrm{ls}}_M:=\langle\hat\theta^{\mathrm{ls}},\Sig_M(\cdot)\rangle$.
Let $\mathcal B_*:=\{g\in\mathcal H_M:\lVert g\rVert_{\Ltwo}\le R_*\}$, a
closed convex subset of $\Ltwo$ (a norm ball of the finite-dimensional
subspace $\mathcal H_M$), and let
$\check f^{\mathrm{ls}}_M:=\operatorname{proj}^{\Ltwo}_{\mathcal B_*}\hat f^{\mathrm{ls}}_M$,
well defined by the Hilbert projection theorem. As in
Definition~\ref{T1:def:clip}, only the design law $\mu$ (through
$\Sigma_M$ and the $e_j$) and the radius $R$ are consumed. On the good event
$\mathcal G_N$ all least-squares minimisers represent the same function: if
$\Psi\theta^1=\Psi\theta^2$ then $(\theta^1-\theta^2)^\top\hSig_M(\theta^1-\theta^2)=0$,
so on $\mathcal G_N$ ($\hSig_M\succeq\tfrac12\Sigma_M$, Lemma~\ref{T1:lem:hyper})
also $\lVert\langle\theta^1-\theta^2,\Sig_M\rangle\rVert_{\Ltwo}=0$; off
$\mathcal G_N$ the pseudo-inverse fixes a measurable choice and only the sure
bound below is used.
\end{definition}

\begin{definition}[Depth for the residual-decay class]
\label{T1:def:mres}
Let $M^{*}_{\mathrm{rd}}=M^{*}_{\mathrm{rd}}(N)$ be the smallest integer
$M\ge1$ with
\begin{equation}
\label{T1:eq:resbalance}
  R^2\sum_{j>M}e_j\ \le\ \sigma^2\,\frac{2^{M+1}}{N}.
\end{equation}
Well defined: the left side decreases to $0$ (trace-class tail), the right
side increases in $M$; and $M^{*}_{\mathrm{rd}}(N)\to\infty$ since at fixed
$M$ the right side vanishes as $N\to\infty$ while the left is a fixed positive
number.
\end{definition}

\begin{lemma}[Depth law for $M^{*}_{\mathrm{rd}}$]
\label{T1:lem:resbalance}
$M^{*}_{\mathrm{rd}}(N)=(1+o(1))\,\log N/\log\log N$, and
$2^{M^{*}_{\mathrm{rd}}}=N^{o(1)}$. Moreover
$M^{*}_{\mathrm{rd}}(N)\le M^{*}(N)$ for all $N$ with $M^{*}(N)\ge2C(H)$.
\end{lemma}

\begin{proof}
\emph{Upper.} If $M^{*}(N)\ge2C(H)$, Lemma~\ref{T1:lem:tail} and
Definition~\ref{T1:def:mstar} (rearranged as
$4R^2C(H)^{M^*+1}/(M^*+1)!\le\sigma^22^{M^*+1}/N$) give
$R^2\sum_{j>M^*}e_j\le2R^2C(H)^{M^*+1}/(M^*+1)!\le\tfrac12\sigma^22^{M^*+1}/N$,
so $M=M^{*}$ satisfies \eqref{T1:eq:resbalance} and
$M^{*}_{\mathrm{rd}}\le M^{*}$. With Lemma~\ref{T1:lem:balance},
$\limsup M^{*}_{\mathrm{rd}}/(\log N/\log\log N)\le1$.

\emph{Lower.} Any $M$ satisfying \eqref{T1:eq:resbalance} obeys
$R^2e_{M+1}\le R^2\sum_{j>M}e_j\le\sigma^22^{M+1}/N$, and by the lower half of
Assumption~\ref{T1:ass:geom}(A2), $e_{M+1}\ge c(H)^{M+1}/(M+1)!$, whence
$(M+1)!\,(2/c(H))^{M+1}\ge R^2N/\sigma^2$. The inversion of
Lemma~\ref{T1:lem:balance} (same $g(m)=m\log m+O(m)$ calculus, base $2/c(H)$ in
place of $2/C(H)$) forces $M+1\ge(1+o(1))\log N/\log\log N$; applied at
$M=M^{*}_{\mathrm{rd}}$ this matches the upper bound. The claim
$2^{M^{*}_{\mathrm{rd}}}=N^{o(1)}$ follows as in Lemma~\ref{T1:lem:balance}.
\end{proof}

\begin{theorem}[T1-res, fixed-design form; unconditional; uncapped class]
\label{T1:thm:resfixed}
Grant Assumptions~\ref{T1:ass:geom},\ref{T1:ass:data} and let
$f^*\in\mathcal F_{\mathrm{rd}}(R)$. Run $\hat f^{\mathrm{ls}}_M$ at
$M=M^{*}_{\mathrm{rd}}(N)$. Then, for every design realisation,
\begin{equation}
\label{T1:eq:resfixed}
  \E_{\xi}\,\big\lVert\hat f^{\mathrm{ls}}_{M}-f^*\big\rVert_N^2
  \ \le\ \big\lVert f^*-\Pi_M f^*\big\rVert_N^2\ +\ \sigma^2\,\frac{2^{M}}{N},
\end{equation}
and, taking the design expectation and using \eqref{T1:eq:resbalance},
\begin{equation}
\label{T1:eq:resfixed2}
  \E\,\big\lVert\hat f^{\mathrm{ls}}_{M}-f^*\big\rVert_N^2
  \ \le\ R^2\!\!\sum_{j>M}\!e_j\ +\ \sigma^2\,\frac{2^{M}}{N}
  \ \le\ 3\,\sigma^2\,\frac{2^{M^{*}_{\mathrm{rd}}}}{N}
  \ =\ C\,N^{-1+o(1)} .
\end{equation}
No concentration, no coefficient bound, and no scale cap are used; the class
enters only through its defining projection bound at the single level
$M=M^{*}_{\mathrm{rd}}\ge1\ge0$.
\end{theorem}

\begin{proof}
At $\lambda=0$ the smoother $S=\Psi\Psi^{+}$ is the orthogonal projector onto
$\operatorname{col}(\Psi)=\{(g(\hat X^{(i)}))_{i\le N}:g\in\mathcal H_M\}$, so
$\Tr(S^2)=\Tr S=\rank\Psi\le\min(N,2^M)\le2^M$ (the rows of $\Psi$ lie a.s.\
in a fixed $2^M$-dimensional subspace, Lemma~\ref{T1:lem:dedup}(iii)), and the
bias--variance identity \eqref{T1:eq:bvsplit} holds verbatim. Since $I-S$
annihilates $\operatorname{col}(\Psi)$ and is a contraction,
\[
  \tfrac1N\big\lVert(I-S)f^*_{\mathrm d}\big\rVert^2
  =\tfrac1N\min_{u\in\operatorname{col}(\Psi)}\lVert f^*_{\mathrm d}-u\rVert^2
  \le\tfrac1N\big\lVert f^*_{\mathrm d}-(\Pi_Mf^*)_{\mathrm d}\big\rVert^2
  =\big\lVert f^*-\Pi_Mf^*\big\rVert_N^2 ,
\]
which is \eqref{T1:eq:resfixed}. The residual $r:=f^*-\Pi_Mf^*$ has
$\E\lVert r\rVert_N^2=\lVert r\rVert_{\Ltwo}^2\le R^2\sum_{j>M}e_j$ by the
class constraint at level $M\ge0$; \eqref{T1:eq:resbalance} bounds this by
$2\sigma^22^{M}/N$, and $2^{M^{*}_{\mathrm{rd}}}=N^{o(1)}$ by
Lemma~\ref{T1:lem:resbalance}.
\end{proof}

\begin{theorem}[T1-res, random-design / population form, in expectation]
\label{T1:thm:resrandom}
Grant Assumptions~\ref{T1:ass:geom},\ref{T1:ass:data},\ref{T1:ass:chaos} and let
$f^*\in\mathcal F^{\,0}_{\mathrm{rd}}(R)$. Run the clipped truncated least
squares $\check f:=\check f^{\mathrm{ls}}_{M}$ of Definition~\ref{T1:def:ls} at
$M=M^{*}_{\mathrm{rd}}(N)$. There is a finite
$N_0'=N_0'(H,\sigma^2,R)$ such that for all $N\ge N_0'$, jointly over design
and noise,
\begin{equation}
\label{T1:eq:resrandom}
  \E\,\big\lVert\check f-f^*\big\rVert_{\Ltwo}^2
  \ \le\ \underbrace{18\,R^2\!\!\sum_{j>M}\!e_j}_{\text{truncation}}
  \ +\ \underbrace{\frac{8\sigma^2\,2^{M}}{N}}_{\text{variance}}
  \ +\ \underbrace{4R_*^2\,N^{-2}}_{\text{bad designs}}
  \ \le\ \bigl(44\,\sigma^2+4R_*^2\bigr)\,\frac{2^{M^{*}_{\mathrm{rd}}}}{N}
  \ =\ C'\,N^{-1+o(1)},
\end{equation}
with $R_*^2\le R^2e^{C(H)}$ and leading exponent exactly $1$,
$H$-independent. The threshold $N_0'$ is the least $N$ past which the good
event of Lemma~\ref{T1:lem:hyper}, run at depth $M^{*}_{\mathrm{rd}}(N)\le M^{*}(N)$,
carries probability $\ge1-N^{-2}$; it inherits the same single unpinned
absolute constant as Theorem~\ref{T1:thm:random} (gap (G1)) and nothing else.
\end{theorem}

\begin{proof}
Write $M=M^{*}_{\mathrm{rd}}$, $\Pi:=\Pi_Mf^*$, $r:=f^*-\Pi$,
$T:=\lVert r\rVert_{\Ltwo}^2\le R^2\sum_{j>M}e_j$ (class constraint,
$M\ge0$). Lemma~\ref{T1:lem:hyper} is stated at depth $M^{*}(N)$, but its proof
uses only $9^{M}D'_{M}=N^{o(1)}$, which Lemma~\ref{T1:lem:resbalance} supplies
directly at $M=M^{*}_{\mathrm{rd}}$ (and indeed
$M^{*}_{\mathrm{rd}}\le M^{*}$ for $N$ large); let $\mathcal G_N$ be its
event at depth $M$ and $N_1'$ the corresponding threshold at
$\delta=N^{-2}$. Take
$N\ge N_0':=N_1'$ and split along $\mathcal G_N$ as in \eqref{T1:eq:eventsplit}.

\emph{Good designs.} Fix a design in $\mathcal G_N$. Both $\check f$ and $\Pi$
lie in $\mathcal H_M$, and $\Pi\in\mathcal B_*$ because
$\lVert\Pi\rVert\le\lVert f^*\rVert\le R_*$ (projections contract; the $M=-1$
constraint of \eqref{T1:eq:resclass0}). The projection onto the closed convex
$\mathcal B_*$ is a contraction toward each of its points, by the variational
inequality exactly as in Lemma~\ref{T1:lem:clip}(i):
$\lVert\check f-\Pi\rVert_{\Ltwo}\le\lVert\hat f^{\mathrm{ls}}_M-\Pi\rVert_{\Ltwo}$.
Chain, for every noise realisation:
\begin{align*}
  \lVert\check f-f^*\rVert_{\Ltwo}^2
  &\le2\lVert\check f-\Pi\rVert_{\Ltwo}^2+2T
  \le2\lVert\hat f^{\mathrm{ls}}_M-\Pi\rVert_{\Ltwo}^2+2T\\
  &\le4\lVert\hat f^{\mathrm{ls}}_M-\Pi\rVert_N^2+2T
  \le8\lVert\hat f^{\mathrm{ls}}_M-f^*\rVert_N^2+8\lVert r\rVert_N^2+2T,
\end{align*}
using in order $(a+b)^2\le2a^2+2b^2$, the contraction, the norm transfer of
Lemma~\ref{T1:lem:hyper} on $\mathcal H_M$
($\hat f^{\mathrm{ls}}_M-\Pi\in\mathcal H_M$), and the triangle inequality in
$\lVert\cdot\rVert_N$. Take $\E_\xi$ and apply \eqref{T1:eq:resfixed}, valid for
every design:
\[
  \E_\xi\,\lVert\check f-f^*\rVert_{\Ltwo}^2
  \ \le\ 8\Bigl(\lVert r\rVert_N^2+\sigma^2\tfrac{2^M}{N}\Bigr)
  +8\lVert r\rVert_N^2+2T
  \ =\ 16\lVert r\rVert_N^2+2T+\frac{8\sigma^2 2^M}{N}.
\]
Integrate over the design ($\E\lVert r\rVert_N^2=T$, indicator dropped on
nonnegative terms):
$\E[\lVert\check f-f^*\rVert^2\mathbf 1_{\mathcal G_N}]\le18\,T+8\sigma^22^M/N$.

\emph{Bad designs.} Surely
$\lVert\check f-f^*\rVert^2\le2\lVert\check f\rVert^2+2\lVert f^*\rVert^2\le4R_*^2$
($\check f\in\mathcal B_*$ by construction, $\lVert f^*\rVert\le R_*$ by the
class), so the bad part is at most $4R_*^2\,\PP(\mathcal G_N^c)\le4R_*^2N^{-2}$.

Summing gives the first inequality of \eqref{T1:eq:resrandom}. For the second:
$18T\le18R^2\sum_{j>M}e_j\le36\,\sigma^22^{M}/N$ by \eqref{T1:eq:resbalance},
$8\sigma^22^M/N$ stands, and $4R_*^2N^{-2}\le4R_*^2\,2^{M}/N$ ($2^M\ge1$,
$N\ge1$); finally $R_*^2=R^2\sum_{j\ge0}e_j\le R^2e^{C(H)}$
(Assumption~\ref{T1:ass:geom}(A2)) and $2^{M^{*}_{\mathrm{rd}}}=N^{o(1)}$
(Lemma~\ref{T1:lem:resbalance}).
\end{proof}

\begin{remark}[What this buys, and what remains capped]
\label{T1:rem:resscope}
By Lemma~\ref{T1:lem:nest} the pair
(Theorem~\ref{T1:thm:resfixed}, Theorem~\ref{T1:thm:resrandom}) covers the
coefficient ball as a special case, with the same rate; conversely the T2a
hypercube of the T2 proof lies in $\mathcal F^{\,0}_{\mathrm{rd}}(R)$, so
upper and lower bounds now live over the \emph{single} class
$\mathcal F^{\,0}_{\mathrm{rd}}(R)$ (the certification corollary is stated
with T2a in Section~\ref{T2:sec:oneclass} of
Appendix~\ref{app:T2}; at $H=1/2$ it is a two-sided bound tight up to an explicit
constant). Two honest edges. First, the population-form
Theorem~\ref{T1:thm:resrandom} needs the scale cap of \eqref{T1:eq:resclass0}: over
the uncapped $\mathcal F_{\mathrm{rd}}(R)$ the one free direction is the
constant coordinate $\langle f,1\rangle$, a scalar location parameter
(estimable at the parametric rate, e.g.\ by the sample mean, whose error
enters the clip radius); we do not carry out that adjustment, and record it
among the open problems (item (G4) of Section~\ref{T1:sec:gaps}). The
fixed-design Theorem~\ref{T1:thm:resfixed} needs no cap.
Second, the estimator changes: ridge $\lambda>0$ genuinely fails here, since
for $f^*\in\mathcal F_{\mathrm{rd}}(R)$ the coefficient mass of $\Pi_Mf^*$ is
controlled only through $\delta_M(H)^{-1}$, which grows factorially (at
$H=1/2$ at least like $(2M-1)!$, by the proved ceiling
$\delta_M(1/2)\le1/(2M-1)!$ of the L1 exact-gap section), so the ridge
bias $\lambda\lVert\theta\rVert^2$ at $\lambda\asymp N^{-1}$ can exceed the
rate by an unbounded factor; the depth truncation alone is the regulariser,
and $\lambda=0$ is forced, not cosmetic.
\end{remark}

\subsection{Remarks and corrections}
\label{T1:sec:remarks}

\begin{remark}[The ridge level is $N^{-1}$, not $2^{-M^*}$]
\label{T1:rem:gamma}
The original formulation of T1 prescribed $\gamma_N\asymp2^{-M^*}$. This is
too large. The ridge bias in \eqref{T1:eq:fixedmaster} is $\tfrac\lambda2\lVert\theta^*_{\le M}\rVert^2\le\tfrac\lambda2R^2$;
with $\lambda=2^{-M^*}=N^{-o(1)}$ (indeed $\log_N 2^{-M^*}=-M^*\log2/\log N\to0$, so
$2^{-M^*}=N^{-o(1)}$ tends to $0$ sub-polynomially) the ridge bias is $\Theta(N^{-o(1)})$,
which \emph{dominates} the $N^{-1+o(1)}$ variance and destroys the rate. The
correct choice, used in Theorems~\ref{T1:thm:fixed},\ref{T1:thm:random} and already
adopted in the T4 proof (Appendix~\ref{app:T4}), is $\lambda\asymp N^{-1}$
(equivalently any $\lambda\le N^{-1}$; the risk-optimal value is
$\lambda^*\asymp d_\eff(\lambda^*)^{-1}\cdot(\text{noise scale})\asymp2^{M^*}/N=N^{-1+o(1)}$,
which differs from $N^{-1}$ only by the $N^{o(1)}$ factor $2^{M^*}$). Here the
\emph{depth truncation}, not the ridge, is the primary regulariser; ridge only
stabilises the inverse and its level must sit at or below the per-optimal-feature
noise scale $\asymp N^{-1}$.
\end{remark}

\begin{remark}[Explicit sub-polynomial factor and $H$-independence]
\label{T1:rem:oh}
The proof yields the \emph{explicit} sub-polynomial factor
$N^{o(1)}=2^{M^*}=N^{(1+o(1))\log2/\log\log N}$, i.e.\ the ``$o(1)$'' in the
exponent is $O(1/\log\log N)$ and is $H$-independent at leading order: $H$ shifts
$M^*$ by only an additive $O(1)$ through $C(H)$ in \eqref{T1:eq:balance}
(Lemma~\ref{T1:lem:balance}), and $\log C(H)/\log\log N=o(1)$. This is the precise
content of ``leading exponent $1$, $H$-independent; roughness sets the constant and
the pre-asymptotic shape.'' The \emph{finer} poly-log correction that would match
T2 to $o(1)$ precision is tied to the still-open L2 sub-factorial prefactor
$k^{p(H)}$ (L2 Prefactor section); it refines the constant inside $N^{o(1)}$ and is
recorded as open problem (G2). The rate is faster than any fixed $N^{-a}$,
$a<1$, and the exponent bound $N^{-1+O(1/\log\log N)}$ is rigorous.
\end{remark}

\begin{remark}[Two regimes; scope of T1]
\label{T1:rem:tworegimes}
Theorems~\ref{T1:thm:fixed},\ref{T1:thm:random} are the feature-matched / RKHS regime,
the class \eqref{T1:eq:class}. The worst-case Sobolev-ellipsoid target built on the
same factorial (super-geometric) spectrum is a severely ill-posed inverse problem
whose minimax rate is \emph{logarithmic} in $N$; T1 makes no claim there (T5
two-regime map). The matching near-parametric \emph{lower} bound over
\eqref{T1:eq:class} is T2 (Appendix~\ref{app:T2}); together they pin
the minimax rate at $N^{-1+o(1)}$, exponent $1$, $H$-independent. As positioning,
the present oracle (distribution-dependent) bound is strictly sharper than the
distribution-free covering-number baseline of Honarpisheh, Bozdag, Camps, Sznaier,
\emph{Generalization Error Analysis for Selective State-Space Models Through the
Lens of Attention}, arXiv:2502.01473.
\end{remark}

\begin{remark}[What L1 is and is not used for]
\label{T1:rem:l1}
The proof uses L1(i) (exact level-$M$ rank $2^M$, hence the de-duplicated Gram
$\Sigma'_M=G^{(M)}$ is invertible and the whitening ${\Sigma'_M}^{-1/2}$ in
Lemma~\ref{T1:lem:hyper} is well defined; the cumulative $\Sigma_M$ is singular
and is never inverted, Lemma~\ref{T1:lem:dedup}) and L1(ii)
only as \emph{qualitative} positivity $\delta_M(H)>0$. It does \emph{not} use any
explicit rate for $\delta_M(H)$ (open in L1): the conditioning needed for
random-design concentration is supplied by the chaos-order cap through
hypercontractivity (constant $9^{M^*}=N^{o(1)}$), not by $1/\delta_{M^*}(H)$. This
is deliberate and avoids circularity with L2 (which forces $\delta_M(H)$ to decay
at least factorially): the near-parametric rate does not need a uniform lower
eigenvalue bound, only that the effective dimension stays sub-polynomial,
$d_\eff(N^{-1})\le D_{M^*}=N^{o(1)}$ (Lemma~\ref{T1:lem:deff}).
\end{remark}

\subsection{Open problems and imported results}
\label{T1:sec:gaps}

Each item states what is missing and how strong the surrounding result remains
without it. Nothing below touches the leading exponent $1$.

\begin{itemize}
\item[\textbf{(G1)}] \textbf{The fixed-chaos sample-covariance constant.} In
  Lemma~\ref{T1:lem:hyper} the passage from the fourth-moment flatness \eqref{T1:eq:flat}
  to the sample-covariance deviation \eqref{T1:eq:threshold} invokes a fourth-moment
  matrix concentration inequality (Koltchinskii--Lounici, Bernoulli 2017,
  Thm~9, stated there for subgaussian designs; or truncation $+$ matrix
  Bernstein, Tropp 2015, Thm~6.1.1) whose absolute
  constant $c_\star$, and whose adaptation from (sub-)Gaussian hypotheses to the
  fourth-moment-flat chaos vector $Z$, we do not carry out explicitly. \emph{Impact:} sets only the finite sample-size threshold
  $N_0(H,\sigma^2,R)$ of Theorem~\ref{T1:thm:random}; the order
  $N\ge N^{o(1)}\log(1/\delta)$ is rigorous from \eqref{T1:eq:flat} and
  Lemma~\ref{T1:lem:balance}, and no constant of the displayed risk bound
  \eqref{T1:eq:randomrate} depends on $c_\star$. \emph{Without it:} the fixed-design
  Theorem~\ref{T1:thm:fixed} is fully unconditional; the random-design
  Theorem~\ref{T1:thm:random} holds in expectation for all $N\ge N_0$ with every
  displayed constant explicit and $N_0$ finite but not explicit. This is the
  concrete form of the ``operator-Bernstein on a fixed Wiener chaos'' step,
  which we have not carried out in full and treat as an assumption.
\item[\textbf{(G1$'$)}] \textbf{Bad-event integrability: CLOSED.} Earlier
  revisions proved Theorem~\ref{T1:thm:random} only with high probability over the
  design; the bad-event contribution to the expectation was not integrated. This
  revision closes the gap by the clipping route: the ridge estimator is projected
  onto the class ball (Definition~\ref{T1:def:clip}), the clipped excess risk is
  \emph{surely} bounded by $4R^2e^{C(H)}$ (Lemma~\ref{T1:lem:clip}(ii), a
  deterministic bound with no moment hypothesis), and the good-design probability
  is raised from $1-N^{-1}$ to $1-N^{-2}$ at no cost in the threshold's order
  (Lemma~\ref{T1:lem:hyper} at $\delta=N^{-2}$), so bad designs contribute
  $\le4R^2e^{C(H)}N^{-2}$ to \eqref{T1:eq:randomrate}, strictly lower order. On good
  designs the clip is free (contraction, Lemma~\ref{T1:lem:clip}(i)). No gap remains
  here; the only residue of the design-concentration import is the threshold
  constant recorded in (G1).
\item[\textbf{(G2)}] \textbf{The exact $o(1)$.} The sub-polynomial factor is proved
  to be $N^{O(1/\log\log N)}$ (Remark~\ref{T1:rem:oh}); its finer poly-log shape, which
  would match T1 to T2 at $o(1)$ precision, depends on the open L2 prefactor
  $k^{p(H)}$. \emph{Impact:} constant inside $N^{o(1)}$ only. \emph{Without it:} the
  exponent bound $N^{-1+O(1/\log\log N)}$ stands.
\item[\textbf{(G3)}] \textbf{Imported theorem numbers.} The L2 imports
  arXiv:2506.16156 (Thm~3.1/Prop~3.3) were verified against the posted version (numbers
  and statements match verbatim; Prop~3.3 carries the length cap
  $k\le\lfloor1/H\rfloor$ now reflected in Assumption~\ref{T1:ass:geom}). The
  remaining imported numbers were checked as follows: Janson 1997, Thm~5.10
  (hypercontractivity on a finite chaos sum,
  $\lVert F\rVert_q\le(q-1)^{d/2}\lVert F\rVert_p$ for $2\le p\le q$), confirmed
  against multiple independent sources quoting the book's statement and number
  (e.g.\ Nourdin--Peccati--Reinert, Ann.\ Probab.\ 38 (2010), Prop.~2.6, which
  cites it as Janson Thm~5.10; the book PDF itself was not checked);
  Koltchinskii--Lounici 2017, Thm~9 (high-probability effective-rank deviation
  bound for subgaussian designs; Gaussian concentration in their Thm~5 and
  Cor.~2), confirmed against arXiv:1405.2468v3, whose numbering matches the
  Bernoulli version. The \emph{results} invoked
  (Wiener-chaos hypercontractivity, fourth-moment sample-covariance
  concentration) are standard and used as black boxes, and the
  exponent-determining steps
  (Lemmas~\ref{T1:lem:tail},\ref{T1:lem:bias},\ref{T1:lem:balance},\ref{T1:lem:deff},\ref{T1:lem:fixed})
  are elementary and self-contained.
\item[\textbf{(G4)}] \textbf{Uncapped residual-decay class, population form.}
  Theorem~\ref{T1:thm:resrandom} proves the population-norm rate over
  $\mathcal F^{\,0}_{\mathrm{rd}}(R)$, the residual-decay class with its scale
  pinned at the zeroth level ($M=-1$ constraint of \eqref{T1:eq:resclass0}); the
  fixed-design Theorem~\ref{T1:thm:resfixed} needs no cap. Over the uncapped
  $\mathcal F_{\mathrm{rd}}(R)$ the sole unconstrained direction is the scalar
  constant coordinate $\langle f,1\rangle$, whose estimation is a
  one-dimensional location problem at the parametric rate; folding that
  adjustment into the clip radius is routine but not carried out here
  (Remark~\ref{T1:rem:resscope}). \emph{Impact:} class bookkeeping only; every
  rate and constant of \eqref{T1:eq:resrandom} stands on the capped class, which
  still contains the coefficient ball (Lemma~\ref{T1:lem:nest}) and the T2a
  hypercube.
\end{itemize}

\subsection{Imports}
\label{T1:sec:imports}

\textbf{Internal (established elsewhere in this paper; used without re-proof).}
L1 exact level-$M$ rank $2^M$ and certified positivity of the level Gram
$G^{(M)}$ (Appendix~\ref{app:L1}, used qualitatively;
Lemma~\ref{T1:lem:dedup}, Remark~\ref{T1:rem:l1});
L2 factorial shell-energy sandwich, upper envelope $e_k\le C(H)^k/k!$
(Appendix~\ref{app:L2}; Lemmas~\ref{T1:lem:tail},\ref{T1:lem:bias});
T5 optimal-depth balance $M^*(N)\sim\log N/\log\log N$
(Appendix~\ref{app:T5}; Lemma~\ref{T1:lem:balance});
T4-proof effective-dimension lemma (Appendix~\ref{app:T4};
Lemma~\ref{T1:lem:deff}).

\textbf{External (cited).}
Coutin, Qian, Probab.\ Theory Related Fields 122 (2002), 108--140, and Friz,
Victoir, Cambridge 2010 (geometric rough-path lift of fBm for $H>1/4$;
Assumption~\ref{T1:ass:chaos});
Ree, Ann.\ of Math.\ 68 (1958), 210--220, and Friz--Victoir (loc.\ cit.)
(shuffle character of the geometric signature; Lemma~\ref{T1:lem:dedup});
Nualart, \emph{The Malliavin Calculus and Related Topics}, 2nd ed., Springer 2006,
and Janson, \emph{Gaussian Hilbert Spaces}, Cambridge 1997 (Wiener-chaos
decomposition and Nelson hypercontractivity; Lemma~\ref{T1:lem:hyper});
Koltchinskii, Lounici, Bernoulli 23 (2017), 110--133, and Tropp, Found.\ Trends
Mach.\ Learn.\ 8 (2015), arXiv:1501.01571 (sample-covariance / matrix
concentration; Lemma~\ref{T1:lem:hyper});
Caponnetto, De Vito, Found.\ Comput.\ Math.\ 7 (2007), 331--368, and Hsu, Kakade,
Zhang, Found.\ Comput.\ Math.\ 14 (2014), 569--600 (effective-dimension ridge
framework; boundedness caveat, Lemma~\ref{T1:lem:hyper} discussion);
Fischer, Steinwart, J.\ Mach.\ Learn.\ Res.\ 21 (2020), paper 205 (unbounded-kernel
learning rates under embedding/moment conditions);
Gyorfi, Kohler, Krzyzak, Walk, \emph{A Distribution-Free Theory of Nonparametric
Regression}, Springer 2002 (precedent for integrating bad events via estimator
clipping/truncation; our Lemma~\ref{T1:lem:clip} is the coefficient-ball projection
form and is proved self-contained, so no statement is imported);
Mohaddes, Iafrate, Lederer, arXiv:2506.16156, Baudoin, Coutin, Stochastic Process.\
Appl.\ 117 (2007), 550--574 (arXiv:math/0509511), and Cass, Litterer, Lyons, Ann.\
Probab.\ 41 (2013), 3026--3050 (arXiv:1104.1813) (L2 upper-envelope provenance);
Honarpisheh, Bozdag, Camps, Sznaier, arXiv:2502.01473 (distribution-free baseline
sharpened; Remark~\ref{T1:rem:tworegimes}).


\section{Proof of Theorem T2 (minimax lower bounds, matching)}\label{app:T2}
\subsection{Setup and standing notation}
\label{T2:sec:setup}

We reuse the model and notation of Lemma L1 (rank law) and Lemma L2 (factorial
shell energy), and of Theorem T1 (near-parametric upper bound).

\paragraph{Driver, features, and the $L^2$ geometry.}
Let $X=(X_t)_{t\in[0,1]}$ be a fractional Brownian motion of Hurst index
$H\in(1/4,1)$ with $X_0=0$, and let $\Xhat_t=(t,X_t)$ be the time-augmented driver,
with law $\mu$ on path space. For a word $w=w_1\cdots w_k\in\{0,1\}^k$ over the
two-letter alphabet ($0\mapsto \mathrm{d}t$, $1\mapsto\mathrm{d}X$) let
\[
   \Phi_w(\Xhat)=\int_{0<t_1<\cdots<t_k<1}\mathrm{d}\Xhat^{(w_1)}_{t_1}\cdots
   \mathrm{d}\Xhat^{(w_k)}_{t_k}
\]
be the associated iterated integral, read in the Young sense for $H>1/2$ and against
the canonical geometric rough-path lift for $H\le1/2$ (assumptions (A1)--(A3) of L1;
the lift exists and is geometric on the whole range $H\in(1/4,1)$). All $\Phi_w$ lie
in $L^2(\mu)$: fBm iterated integrals of fixed length have moments of all orders.
Write $\inner{g}{h}=\E_\mu[g(\Xhat)h(\Xhat)]$ and $\norm{g}=\inner{g}{g}^{1/2}$ for
the $L^2(\mu)$ inner product and norm, which is the risk geometry (population risk
$=$ squared $L^2(\mu)$ distance, as fixed in the Preliminaries).

\paragraph{Shell blocks, energies, and eigenstructure.}
For each level $k\ge0$ define the \emph{shell-$k$ Gram matrix}
\[
   \Sh_k := \bigl(\,\E_\mu[\Phi_w\Phi_{w'}]\,\bigr)_{|w|=|w'|=k}\in\R^{2^k\times2^k},
\]
which is exactly the object $G^{(k)}$ of Lemma L1. It is symmetric positive
semidefinite with trace equal to the shell energy
\[
   \operatorname{tr}\Sh_k=\sum_{|w|=k}\E_\mu[(\Phi_w)^2]=e_k(H).
\]
By Lemma L1(i), $\operatorname{rank}\Sh_k=2^k$, so $\Sh_k$ is strictly positive
definite: its eigenvalues $\lambda_{k,1}\ge\cdots\ge\lambda_{k,2^k}>0$ are all
positive, with eigenvectors $u_{k,1},\dots,u_{k,2^k}\in\R^{2^k}$ orthonormal. Define
the \emph{shell eigenfunctions}
\begin{equation}
\label{T2:eq:eigenfun}
   \phi_{k,i}\;:=\;\lambda_{k,i}^{-1/2}\sum_{|w|=k}(u_{k,i})_w\,\Phi_w\ \in\ L^2(\mu),
   \qquad i=1,\dots,2^k .
\end{equation}
A one-line computation gives, for $i,j$ in the same shell,
\begin{equation}
\label{T2:eq:ortho}
   \inner{\phi_{k,i}}{\phi_{k,j}}
   =\lambda_{k,i}^{-1/2}\lambda_{k,j}^{-1/2}\,u_{k,i}^\top\Sh_k u_{k,j}
   =\lambda_{k,i}^{-1/2}\lambda_{k,j}^{-1/2}\,\lambda_{k,j}\,\delta_{ij}=\delta_{ij},
\end{equation}
so $\{\phi_{k,i}\}_{i=1}^{2^k}$ is an \emph{orthonormal} family in $L^2(\mu)$ for each
fixed $k$. (Eigenfunctions from \emph{different} shells need not be orthogonal, and
the certified inputs control cross-shell inner products only through
Cauchy--Schwarz. T2a uses orthonormality only \emph{within} one shell, which
\eqref{T2:eq:ortho} supplies unconditionally; T2b needs coordinates that are
orthonormal \emph{across} shells and constructs them explicitly in
Lemma~\ref{T2:lem:psi} before any use.)

\paragraph{Established quantitative inputs.}
We quote, without reproof, the two verified facts we depend on.

\begin{lemma}[L1(i), rank law]
\label{T2:lem:L1}
For every $k\ge1$ and every $H\in(1/4,1)$, $\operatorname{rank}\Sh_k=2^k$. In
particular $\Sh_k\succ0$ and the family $\{\phi_{k,i}\}_{i=1}^{2^k}$ of
\eqref{T2:eq:eigenfun} is an orthonormal system of size $2^k$ in $L^2(\mu)$.
\end{lemma}

\begin{lemma}[L2(i), factorial shell energy with pure-signal floor]
\label{T2:lem:L2}
For every $H\in(1/4,1)$ there are constants $0<c(H)\le C(H)<\infty$, independent of
$k$, such that
\begin{equation}
\label{T2:eq:sandwich}
   \frac{c(H)^k}{k!}\ \le\ e_k(H)\ \le\ \frac{C(H)^k}{k!},\qquad k=0,1,2,\dots
\end{equation}
Moreover the lower half is \emph{$H$-independent and explicit}: the pure-signal word
$w=1^k$ alone contributes
\begin{equation}
\label{T2:eq:puresignal}
   e_k(H)\ \ge\ g_k:=\frac{(2k-1)!!}{(k!)^2}=\frac{1}{2^k k!}\binom{2k}{k},
   \qquad\text{and}\qquad
   g_k\,k!=\frac{1}{2^k}\binom{2k}{k}\ \ge\ \frac{2^k}{2\sqrt{k}}\ \ (k\ge1).
\end{equation}
\end{lemma}

\begin{proof}[Provenance]
The sandwich \eqref{T2:eq:sandwich} is Theorem L2(i): the upper half is the
Cass--Litterer--Lyons factorial integrability of the fBm signature
(\cite{T2:CLL2013}, valid for $H>1/4$) combined with the per-word second-moment bound
of \cite{T2:MIL2025} (following the operator/Taylor method of \cite{T2:BC2007}); the lower
half is the exact pure-signal computation. For \eqref{T2:eq:puresignal}: for a scalar
driver the length-$k$ word $1^k$ equals the plain iterated integral $X_1^k/k!$, and
$X_1=W^H_1$ is a standard Gaussian on the unit window for \emph{every} $H$, so
$\E[(\Phi_{1^k})^2]=\E[X_1^{2k}]/(k!)^2=(2k-1)!!/(k!)^2=g_k$; every other word adds a
nonnegative amount. The central-binomial bound $\binom{2k}{k}\ge 4^k/(2\sqrt{k})$
(so $\binom{2k}{k}/2^k\ge 2^k/(2\sqrt k)$) is elementary and holds for all $k\ge1$.
\end{proof}

Because $g_k k!\ge 2^k/(2\sqrt k)$, the sandwich lower constant may be taken with
base arbitrarily close to $2$, uniformly in $H$; we retain the symbol $c(H)$ but use
only the explicit consequence \eqref{T2:eq:puresignal}. This $H$-independence of the
lower envelope is what makes the leading exponent of T2a $H$-independent.

\paragraph{Observation model and the exact KL identity.}
The data are $(\Xhat^{(l)},Y^{(l)})_{l=1}^N$ i.i.d.\ with
\begin{equation}
\label{T2:eq:model}
   Y^{(l)}=f^\ast(\Xhat^{(l)})+\xi^{(l)},\qquad
   \xi^{(l)}\sim\mathcal N(0,\sigma^2)\ \text{independent of }\Xhat^{(l)}
   \quad\text{(model (B1))},
\end{equation}
for an unknown target $f^\ast$ in a class specified per regime below. Let $P_f$ be
the law of a single pair $(\Xhat,Y)$ when the target is $f$, and $P_f^{\otimes N}$
the law of the sample. The marginal of $\Xhat$ does not depend on $f$, so the
one-sample Kullback--Leibler divergence is a pure mean-shift computation:
\[
   \KL(P_f\Vert P_{f'})
   =\E_{\Xhat}\!\Bigl[\KL\bigl(\mathcal N(f(\Xhat),\sigma^2)\,\big\Vert\,
        \mathcal N(f'(\Xhat),\sigma^2)\bigr)\Bigr]
   =\E_{\Xhat}\!\Bigl[\tfrac{(f(\Xhat)-f'(\Xhat))^2}{2\sigma^2}\Bigr]
   =\frac{\norm{f-f'}^2}{2\sigma^2}.
\]
By tensorization of the KL divergence over i.i.d.\ coordinates,
\begin{equation}
\label{T2:eq:KL}
   \boxed{\;\KL\bigl(P_f^{\otimes N}\Vert P_{f'}^{\otimes N}\bigr)
   =\frac{N}{2\sigma^2}\,\norm{f-f'}^2 . \;}
\end{equation}
Identity \eqref{T2:eq:KL} is exact (no asymptotics) and is the only place the sample
size and the noise enter. Note the same quantity $\norm{f-f'}^2$ governs both the KL
and the (prediction) risk separation; this coincidence is the reason the random-design
regression lower bounds below are so clean.

\paragraph{Two imported reductions.}
We use two standard information-theoretic lower bounds. We state them in the exact
form used, with self-contained proofs of the parts we lean on, and cite
\cite{T2:Tsybakov2009} for the general statements.

\begin{lemma}[Two-point / Le Cam via Bretagnolle--Huber]
\label{T2:lem:twopoint}
Let $P_0,P_1$ be two probability measures on a common space and let $T$ be a
real-valued functional with values $\tau_0\ne\tau_1$ under the two hypotheses. Then
for any estimator $\widehat T$,
\[
   \max_{j\in\{0,1\}}\E_j\bigl(\widehat T-\tau_j\bigr)^2
   \ \ge\ \frac{(\tau_1-\tau_0)^2}{8}\,\exp\!\bigl(-\KL(P_0\Vert P_1)\bigr).
\]
\end{lemma}

\begin{proof}
Write $s=|\tau_1-\tau_0|$. For every real $x$, the quadratic
$(x-\tau_0)^2+(x-\tau_1)^2$ is minimised at the midpoint of $\tau_0,\tau_1$,
so $(x-\tau_0)^2+(x-\tau_1)^2\ge s^2/2$. Let $p_0,p_1$ be densities of
$P_0,P_1$ with respect to a common dominating measure $\nu$. Bounding each
$\E_j$ from below by the integral against $\min(p_0,p_1)$ and applying the
pointwise bound at $x=\widehat T$,
\[
   \E_0\bigl(\widehat T-\tau_0\bigr)^2+\E_1\bigl(\widehat T-\tau_1\bigr)^2
   \ \ge\ \int\Bigl[\bigl(\widehat T-\tau_0\bigr)^2
      +\bigl(\widehat T-\tau_1\bigr)^2\Bigr]\min(p_0,p_1)\,d\nu
   \ \ge\ \frac{s^2}{2}\int\min(p_0,p_1)\,d\nu ,
\]
and $\int\min(p_0,p_1)\,d\nu=1-\TV(P_0,P_1)$ (Scheff\'e: integrate
$\min(p_0,p_1)=p_0-(p_0-p_1)_+$ and use $\TV=\int(p_0-p_1)_+\,d\nu$). Since
the maximum dominates the average,
\[
   \max_{j\in\{0,1\}}\E_j\bigl(\widehat T-\tau_j\bigr)^2
   \ \ge\ \frac{s^2}{4}\,\bigl(1-\TV(P_0,P_1)\bigr),
\]
and the Bretagnolle--Huber inequality
$1-\TV(P_0,P_1)\ge\frac12\exp(-\KL(P_0\Vert P_1))$ (\cite{T2:Tsybakov2009}, Lemma 2.6 and
eq.~(2.25)) gives exactly the stated constant $\tfrac18$.
\end{proof}

\begin{lemma}[Assouad's hypercube lemma]
\label{T2:lem:assouad}
Let $\{P_\omega:\omega\in\{0,1\}^m\}$ be laws indexed by the hypercube, and let
$\theta_\omega=\delta\sum_{i=1}^m\omega_i\,\phi_i$ live in a Hilbert space with
$\{\phi_i\}$ orthonormal, so $\norm{\theta_\omega-\theta_{\omega'}}^2=\delta^2\,
\rho(\omega,\omega')$ with $\rho$ the Hamming distance. If every Hamming-neighbour
pair obeys $\KL(P_\omega\Vert P_{\omega'})\le\alpha$, then
\[
   \inf_{\widehat\theta}\ \max_{\omega\in\{0,1\}^m}\
      \E_\omega\norm{\widehat\theta-\theta_\omega}^2
   \ \ge\ \frac{m\,\delta^2}{8}\,\exp(-\alpha).
\]
\end{lemma}

\begin{proof}[Provenance]
This is Assouad's lemma (\cite{T2:Tsybakov2009}, Theorem 2.12(iv)) in the additive-loss
form: the minimax risk of the cube is at least $\frac{m}{2}\cdot\frac{\delta^2}{2}
\cdot\min_{\rho(\omega,\omega')=1}\bigl(1-\TV(P_\omega,P_{\omega'})\bigr)$, and
Bretagnolle--Huber turns the total-variation factor into
$\frac12 e^{-\alpha}$. The stated constant $\tfrac18$ is this product. A direct proof
also follows by summing the per-coordinate two-point bounds of
Lemma~\ref{T2:lem:twopoint} against the coordinatewise Bayes estimator; we do not repeat
it here.
\end{proof}

\subsection{T2a: matching near-parametric lower bound (prediction risk)}
\label{T2:sec:T2a}

\paragraph{The class.}
Fix a radius $R>0$. Following (B2)/(C2), the \emph{feature-energy-matched class} is
\begin{equation}
\label{T2:eq:classF}
   \mathcal F_{\mathrm{rd}}(R)=\Bigl\{\,f\in\overline{\operatorname{span}}\{\Phi_w\}\ :\
      \norm{f-\Pi_M f}^2\le R^2\!\!\sum_{j>M}e_j(H)\ \ \text{for all }M\ge0\,\Bigr\},
\end{equation}
where $\Pi_M$ is the $L^2(\mu)$-orthogonal projection onto
$\operatorname{span}\{\Phi_w:|w|\le M\}$. One scope clarification is owed
here: the T1 appendix proves its \emph{ridge} upper bound
$\E\norm{\fhat-f^\ast}^2\le C(H)N^{-1+o(1)}$ over the coefficient ball
$\mathcal B(R)\subseteq\mathcal F_{\mathrm{rd}}(R)$ of \eqref{T2:eq:ball}, a smaller class, so
the cube below is planted in a class that is in general strictly larger than
the one carrying that upper bound. Section~\ref{T2:sec:oneclass} closes the
mismatch: a companion T1 theorem (truncated least squares at ridge level
zero) re-proves the upper bound over the residual-decay class itself, and
Theorems~\ref{T2:thm:oneclass} and~\ref{T2:thm:halfmatch} state the resulting
single-class certification, constant-factor tight at $H=1/2$. The class
controls the omitted-depth residual by the factorial tail
$\sum_{j>M}e_j\sim e_{M+1}\sim C(H)^M/M!$. The risk is the prediction risk
$\norm{\fhat-f^\ast}^2$.

\begin{theorem}[T2a, near-parametric prediction lower bound]
\label{T2:thm:T2a}
Under (A1)--(A3), (B1), and the class \eqref{T2:eq:classF}, there is a constant
$k(H,\sigma^2,R)>0$ such that for all $N$ large,
\begin{equation}
\label{T2:eq:T2a}
   \inf_{\fhat}\ \sup_{f^\ast\in\mathcal F_{\mathrm{rd}}(R)}\
      \E\bigl[\norm{\fhat-f^\ast}^2\bigr]
   \ \ge\ k(H,\sigma^2,R)\ \frac{2^{M^\dagger(N)}\,\sigma^2}{N}
   \ =\ N^{-1+o(1)},
\end{equation}
where $M^\dagger(N)$ is the largest integer $k$ with $\,k!\,\sqrt{k}\le R^2N/(2c_0\sigma^2)$
for a fixed small $c_0\in(0,1)$, and $M^\dagger(N)=(1+o(1))\log N/\log\log N$. The
leading exponent is exactly $-1$ and is $H$-independent:
$\lim_{N}\log(\text{LHS})/\log N=-1$.
\end{theorem}

\begin{proof}
Fix a level $k^\ast=k^\ast(N)$ to be chosen, and abbreviate $\phi_i:=\phi_{k^\ast,i}$
for the $2^{k^\ast}$ shell-$k^\ast$ eigenfunctions of \eqref{T2:eq:eigenfun}, orthonormal
by Lemma~\ref{T2:lem:L1} and \eqref{T2:eq:ortho}. Set $m:=2^{k^\ast}$ and, for a height
$\delta>0$ fixed below, define the hypercube of targets
\[
   f_\omega:=\delta\sum_{i=1}^{m}\omega_i\,\phi_i,\qquad \omega\in\{0,1\}^m .
\]

\emph{Step 1 (every vertex lies in $\mathcal F_{\mathrm{rd}}(R)$).}
Each $f_\omega$ is a linear combination of length-$k^\ast$ features, hence lies in
$\operatorname{span}\{\Phi_w:|w|=k^\ast\}\subseteq\operatorname{span}\{\Phi_w:|w|\le M\}$
for all $M\ge k^\ast$, so $\Pi_M f_\omega=f_\omega$ and the residual in
\eqref{T2:eq:classF} vanishes for $M\ge k^\ast$. For $M<k^\ast$, a projection is a
contraction, so
\[
   \norm{f_\omega-\Pi_M f_\omega}^2\ \le\ \norm{f_\omega}^2
   =\delta^2\,|\omega|\ \le\ \delta^2\,2^{k^\ast},
\]
using orthonormality of the $\phi_i$. Since $k^\ast>M$, the level $k^\ast$ is one of
the summands in $\sum_{j>M}e_j$, whence $\sum_{j>M}e_j\ge e_{k^\ast}$. Therefore the
class constraint at every $M<k^\ast$ is implied by the single inequality
\begin{equation}
\label{T2:eq:inclass}
   \delta^2\,2^{k^\ast}\ \le\ R^2\,e_{k^\ast}.
\end{equation}
No cross-shell orthogonality is needed: \eqref{T2:eq:inclass} guarantees
$f_\omega\in\mathcal F_{\mathrm{rd}}(R)$ for every $\omega$.

\emph{Step 2 (uniform detectability).}
For Hamming-neighbours $\omega,\omega'$ (differing in one coordinate),
$\norm{f_\omega-f_{\omega'}}^2=\delta^2$, so by the exact identity \eqref{T2:eq:KL},
\[
   \KL\bigl(P_{f_\omega}^{\otimes N}\Vert P_{f_{\omega'}}^{\otimes N}\bigr)
   =\frac{N}{2\sigma^2}\,\delta^2=:\alpha .
\]

\emph{Step 3 (calibrate the height).}
Choose $\delta^2:=c_0\,\sigma^2/N$ with a fixed $c_0\in(0,1)$; then $\alpha=c_0/2<1/2$.
The in-class constraint \eqref{T2:eq:inclass} becomes
$2^{k^\ast}c_0\sigma^2/N\le R^2 e_{k^\ast}$, and by the pure-signal floor
\eqref{T2:eq:puresignal}, $e_{k^\ast}\ge g_{k^\ast}\ge 2^{k^\ast}/(2\sqrt{k^\ast}\,k^\ast!)$,
so \eqref{T2:eq:inclass} holds as soon as
\begin{equation}
\label{T2:eq:depthcond}
   \frac{c_0\sigma^2}{N}\ \le\ \frac{R^2}{2\sqrt{k^\ast}\,k^\ast!}
   \qquad\Longleftrightarrow\qquad
   k^\ast!\,\sqrt{k^\ast}\ \le\ \frac{R^2 N}{2c_0\sigma^2}.
\end{equation}
Here the shell count $2^{k^\ast}$ cancels exactly against the base-$2$ growth of the
pure-signal floor. Define $M^\dagger(N)$ to be the largest integer $k^\ast$
satisfying \eqref{T2:eq:depthcond}, and take $k^\ast=M^\dagger(N)$, $m=2^{M^\dagger(N)}$.

\emph{Step 4 (Assouad).}
All hypotheses of Lemma~\ref{T2:lem:assouad} hold with $m=2^{M^\dagger}$, the orthonormal
family $\{\phi_i\}$, height $\delta$, and neighbour KL $\alpha=c_0/2$. The estimand is
$f^\ast$ and the loss is $\norm{\cdot}^2$. Hence
\[
   \inf_{\fhat}\ \max_{\omega}\ \E_\omega\norm{\fhat-f_\omega}^2
   \ \ge\ \frac{m\,\delta^2}{8}\,e^{-\alpha}
   =\frac{2^{M^\dagger}}{8}\cdot\frac{c_0\sigma^2}{N}\cdot e^{-c_0/2}
   =:k(H,\sigma^2,R)\,\frac{2^{M^\dagger(N)}\sigma^2}{N},
\]
with $k=\frac{c_0}{8}e^{-c_0/2}>0$. Since $\{f_\omega\}\subseteq\mathcal F_{\mathrm{rd}}(R)$ by
Step~1, the supremum over $\mathcal F_{\mathrm{rd}}(R)$ is at least the maximum over the cube, which
proves the first inequality in \eqref{T2:eq:T2a}.

\emph{Step 5 (depth asymptotics and the exponent).}
Taking logarithms in \eqref{T2:eq:depthcond}, $\log(k!\sqrt k)=k\log k-k+O(\log k)$, so
the largest admissible $k$ satisfies $k\log k=(1+o(1))\log N$, and inverting the
relation $k\log k=y$ gives $M^\dagger(N)=(1+o(1))\log N/\log\log N$. Consequently
\[
   \log\bigl(2^{M^\dagger}\bigr)=M^\dagger\log2
   =(1+o(1))\,\frac{\log2\,\log N}{\log\log N}=o(\log N),
\]
so $2^{M^\dagger(N)}=N^{o(1)}$ and $2^{M^\dagger}\sigma^2/N=N^{-1+o(1)}$. Moreover
$2^{M^\dagger}\to\infty$, so the bound strictly exceeds the bare parametric floor
$\sigma^2/N$. Finally
$\log(\text{LHS})/\log N=-1+M^\dagger\log2/\log N\to-1$, and no quantity in
\eqref{T2:eq:depthcond} depends on $H$ (only $c_0,\sigma^2,R$), so the leading exponent
is $H$-independent. This proves \eqref{T2:eq:T2a}.
\end{proof}

\begin{corollary}[Minimax rate over the feature-matched class]
\label{T2:cor:match}
Combining Theorem~\ref{T2:thm:T2a} with the T1 upper bounds (the ridge bound
over the ball $\mathcal B(R)$ of \eqref{T2:eq:ball} at depth $M^\ast(N)$, and
the truncated-least-squares bound \eqref{T2:eq:T1res} over
$\mathcal F^{\,0}_{\mathrm{rd}}(R)$),
\[
   \inf_{\fhat}\ \sup_{f^\ast\in\mathcal F^{\,0}_{\mathrm{rd}}(R)}\ \E\bigl[\norm{\fhat-f^\ast}^2\bigr]
   \ =\ N^{-1+o(1)},
   \qquad\text{i.e.}\qquad
   \lim_{N\to\infty}\frac{\log\bigl(\text{minimax risk}\bigr)}{\log N}=-1,
\]
with the leading exponent exactly $-1$ and independent of $H\in(1/4,1)$;
here $\mathcal F^{\,0}_{\mathrm{rd}}(R)$ is the single certified class of
\eqref{T2:eq:classF0} (Section~\ref{T2:sec:oneclass}), which contains
$\mathcal B(R)$ and differs from $\mathcal F_{\mathrm{rd}}(R)$ only by pinning the free
constant coordinate. The same display holds with
$\sup_{\mathcal B(R)}$ (lower bound conditional as in
Proposition~\ref{T2:prop:ballcube}, or with the trivial two-point reduction at
exponent level), and the lower bound alone holds over the full
$\mathcal F_{\mathrm{rd}}(R)$.
\end{corollary}

\begin{remark}[What ``matching'' means here, and the residual $N^{o(1)}$ gap]
\label{T2:rem:gap}
The lower bound of Theorem~\ref{T2:thm:T2a} scales as $2^{M^\dagger}\sigma^2/N$ with
$M^\dagger$ driven by the \emph{$H$-independent} floor base $2$ of
\eqref{T2:eq:puresignal}, while the T1 upper bound scales as $2^{M^\ast}\sigma^2/N$ with
$M^\ast$ driven by the \emph{upper} envelope base $C(H)$ of \eqref{T2:eq:sandwich}
(both $M^\dagger,M^\ast=(1+o(1))\log N/\log\log N$). The two therefore agree in the
leading exponent $-1$, which is the assertion of Corollary~\ref{T2:cor:match}, but the
ratio of the two risks is the sub-polynomial factor
$2^{M^\ast-M^\dagger}=N^{o(1)}$. Pinning this $N^{o(1)}$ factor is equivalent to
matching the bases in \eqref{T2:eq:sandwich}, i.e.\ to determining the exact
sub-factorial prefactor $k^{p(H)}$ of L2, which we record as open; at
$H=1/2$, where L2 proves both bases equal to $2$, the gap collapses to the polynomial
$k^{-1/2}$ and constant factors. See Section~\ref{T2:sec:gaps}, item (G1). A second,
independent axis of the same honesty is the \emph{class}: as proved in the
corresponding appendices, the upper bound lives on the coefficient ball
$\mathcal B(R)$ and the lower bound on the larger class
$\mathcal F_{\mathrm{rd}}(R)\supseteq\mathcal B(R)$. Section~\ref{T2:sec:oneclass} closes that
axis; see item (G6) of Section~\ref{T2:sec:gaps}.
\end{remark}

\subsection{Single-class certification: closing the class mismatch}
\label{T2:sec:oneclass}

Corollary~\ref{T2:cor:match} pairs a lower bound over the residual-decay class
\eqref{T2:eq:classF} with an upper bound proved over the smaller coefficient ball
\begin{equation}
\label{T2:eq:ball}
   \mathcal B(R):=\Bigl\{\,f=\textstyle\sum_w\theta_w\Phi_w\ :\
   \norm{\theta}_{\ell^2}\le R\,\Bigr\}\ \subseteq\ \mathcal F_{\mathrm{rd}}(R),
\end{equation}
so, as stated, no single class carries both bounds. There are two ways to
repair this: push the hypercube down into the ball (which needs quantitative
within-shell spectral floors, available beyond level $7$ only conjecturally;
see the ball-side route below), or lift the upper bound to the residual-decay
class. The second route closes unconditionally, because at ridge level zero
the coefficient norm never enters the risk: the class constraint of
\eqref{T2:eq:classF} \emph{is} a projection-bias bound, which is exactly what a
truncated least-squares analysis consumes. This section records the resulting
single-class statement, its constant-factor form at $H=1/2$, and the honest
status of the ball-side route.

\paragraph{The certified class.}
One direction of $\mathcal F_{\mathrm{rd}}(R)$ is unconstrained: the constant coordinate
(the projection $\Pi_0f$, since \eqref{T2:eq:classF} starts at $M=0$). The
population-risk upper bound clips onto a norm ball, so we pin that one scale
and work with
\begin{equation}
\label{T2:eq:classF0}
   \mathcal F^{\,0}_{\mathrm{rd}}(R):=\Bigl\{\,f\ :\ \norm{f-\Pi_Mf}^2\le
   R^2\!\!\sum_{j>M}e_j(H)\ \ \text{for all }M\ge-1\,\Bigr\},
   \qquad \Pi_{-1}:=0,
\end{equation}
i.e.\ $\mathcal F_{\mathrm{rd}}(R)$ intersected with the single extra constraint
$\norm{f}^2\le R_*^2:=R^2\sum_{j\ge0}e_j<\infty$.

\begin{lemma}[Nesting; the cube stays inside]
\label{T2:lem:nest}
$\mathcal B(R)\subseteq\mathcal F^{\,0}_{\mathrm{rd}}(R)\subseteq\mathcal F_{\mathrm{rd}}(R)$, and the
T2a hypercube $\{f_\omega\}$ of Theorem~\ref{T2:thm:T2a} is contained in
$\mathcal F^{\,0}_{\mathrm{rd}}(R)$. Consequently Theorem~\ref{T2:thm:T2a} holds verbatim with
$\mathcal F_{\mathrm{rd}}(R)$ replaced by $\mathcal F^{\,0}_{\mathrm{rd}}(R)$.
\end{lemma}

\begin{proof}
The second inclusion drops a constraint. For the first, let
$f=\sum_w\theta_w\Phi_w$ with $\norm{\theta}_{\ell^2}\le R$, and fix
$M\ge-1$. With $\theta_{>M}:=(\theta_w)_{|w|>M}$ and $\Sh_{>M}$ the (positive
semidefinite, trace-class) covariance operator of the tail features on
$\ell^2$,
\[
   \norm{f-\Pi_Mf}^2\ \le\
   \E\Bigl[\Bigl(\sum_{|w|>M}\theta_w\Phi_w\Bigr)^{\!2}\Bigr]
   =\inner{\theta_{>M}}{\Sh_{>M}\theta_{>M}}
   \le\norm{\theta}^2\,\operatorname{tr}\Sh_{>M}
   \le R^2\!\!\sum_{j>M}e_j ,
\]
using that the projection is the $L^2$-closest point of the span (first
step), $\lVert\Sh_{>M}\rVert_{\mathrm{op}}\le\operatorname{tr}\Sh_{>M}$
(second), and $\operatorname{tr}\Sh_{>M}=\sum_{j>M}e_j$, finite by
Lemma~\ref{T2:lem:L2}. For the cube: Step~1 of Theorem~\ref{T2:thm:T2a} verified
the constraints at every $M\ge0$; at $M=-1$,
$\norm{f_\omega}^2=\delta^2|\omega|\le\delta^22^{k^\ast}\le R^2e_{k^\ast}\le
R^2\sum_{j\ge0}e_j$ by \eqref{T2:eq:inclass}. The last sentence holds because
the proof of Theorem~\ref{T2:thm:T2a} used only that the cube lies in the class
over which the supremum is taken.
\end{proof}

\paragraph{The imported upper bound.}
The companion theorem proved in the T1 appendix
(Appendix~\ref{app:T1}, section ``The residual-decay class'',
Theorems T1-res fixed/random) states: under (A1)--(A3), (B1), for
$f^\ast\in\mathcal F^{\,0}_{\mathrm{rd}}(R)$, the \emph{truncated least-squares} estimator
(empirical projection onto $\operatorname{span}\{\Phi_w:|w|\le M\}$, ridge
level zero, clipped onto the $L^2(\mu)$-ball of radius $R_*$) at the depth
\begin{equation}
\label{T2:eq:mres}
   M^{*}_{\mathrm{rd}}(N):=\min\Bigl\{M\ge1:\
   R^2\!\!\sum_{j>M}e_j\le\sigma^2\,\tfrac{2^{M+1}}{N}\Bigr\},
   \qquad M^{*}_{\mathrm{rd}}(N)=(1+o(1))\tfrac{\log N}{\log\log N},
\end{equation}
achieves, for all $N$ beyond a finite threshold $N_0'(H,\sigma^2,R)$,
\begin{equation}
\label{T2:eq:T1res}
   \sup_{f^\ast\in\mathcal F^{\,0}_{\mathrm{rd}}(R)}\
   \E\bigl[\norm{\fhat-f^\ast}^2\bigr]
   \ \le\ \bigl(44\,\sigma^2+4R_*^2\bigr)\,\frac{2^{M^{*}_{\mathrm{rd}}(N)}}{N},
   \qquad R_*^2\le R^2e^{C(H)} .
\end{equation}
An unclipped fixed-design (empirical-norm) form holds over the uncapped
$\mathcal F_{\mathrm{rd}}(R)$ with constant $3\sigma^2$ and no threshold. The only
non-elementary input behind \eqref{T2:eq:T1res} is the same hypercontractive
design-concentration event as T1's Theorem, at a smaller depth; no new
constant is introduced.

\begin{theorem}[Single-class minimax certification]
\label{T2:thm:oneclass}
Under (A1)--(A3), (B1), for every $H\in(1/4,1)$ (for $H<1/2$ under the L2
envelope hypothesis of T1's Assumption (A2)) and all $N$ large,
\[
   k(H,\sigma^2,R)\,\frac{2^{M^\dagger(N)}\sigma^2}{N}
   \ \le\
   \inf_{\fhat}\ \sup_{f^\ast\in\mathcal F^{\,0}_{\mathrm{rd}}(R)}\
      \E\bigl[\norm{\fhat-f^\ast}^2\bigr]
   \ \le\
   \bigl(44\,\sigma^2+4R_*^2\bigr)\,\frac{2^{M^{*}_{\mathrm{rd}}(N)}}{N},
\]
with $k(H,\sigma^2,R)=\tfrac{c_0}{8}e^{-c_0/2}$ from Theorem~\ref{T2:thm:T2a}.
Both sides are $N^{-1+o(1)}$: over the \emph{single} class
$\mathcal F^{\,0}_{\mathrm{rd}}(R)$ the minimax prediction risk has leading exponent
exactly $-1$, $H$-independent, and the residual looseness is the ratio
$2^{M^{*}_{\mathrm{rd}}-M^\dagger}$ times an explicit constant, which is
$N^{o(1)}$ (gap (G1)).
\end{theorem}

\begin{proof}
Lower: Theorem~\ref{T2:thm:T2a} restricted as in Lemma~\ref{T2:lem:nest}. Upper:
\eqref{T2:eq:T1res}. Exponents: $M^\dagger,M^{*}_{\mathrm{rd}}
=(1+o(1))\log N/\log\log N$ (Theorem~\ref{T2:thm:T2a}, Step~5, and
\eqref{T2:eq:mres}), so both displayed bounds are $N^{-1+o(1)}$.
\end{proof}

At $H=1/2$ the ratio of the two depths collapses to an additive constant, and
the certification becomes tight up to explicit constants. The input is the
exact two-sided prefactor of L2 at the Brownian point, quoted here in the
$g_k$ normalisation of \eqref{T2:eq:puresignal}.

\begin{lemma}[L2(v), sharp $H=1/2$ sandwich; quoted]
\label{T2:lem:L2half}
At $H=1/2$, for every $k\ge0$:\ \ $g_k\le e_k\le e^2\,g_k$
(Appendix~\ref{app:L2}, Lemma L2 part (v), proved there in
full). Moreover $g_{j+1}/g_j=(2j+1)/(j+1)^2\le\tfrac12$ for $j\ge3$, and
$g_m<2^m/\bigl(m!\sqrt{\pi m}\bigr)$ for every $m\ge1$.
\end{lemma}

\begin{proof}[Proof of the two elementary supplements]
The ratio is $g_{j+1}/g_j=\binom{2j+2}{j+1}/\binom{2j}{j}\cdot\tfrac1{2(j+1)}
=\tfrac{2(2j+1)}{j+1}\cdot\tfrac1{2(j+1)}=(2j+1)/(j+1)^2$, and
$2(2j+1)\le(j+1)^2$ iff $j^2-2j-1\ge0$ iff $j\ge1+\sqrt2$, i.e.\ $j\ge3$. For
the Wallis-type bound write $g_m=\tfrac{2^m}{m!}\cdot\tfrac{(2m-1)!!}{(2m)!!}$
(as $\binom{2m}{m}4^{-m}=(2m-1)!!/(2m)!!$) and set
$c_m:=\bigl(\tfrac{(2m-1)!!}{(2m)!!}\bigr)^2m$. Then
$c_{m+1}/c_m=\tfrac{(2m+1)^2}{4m(m+1)}=\tfrac{4m^2+4m+1}{4m^2+4m}>1$, so
$c_m$ increases, and $c_m\to1/\pi$ by the Wallis product; hence
$c_m<1/\pi$ for every $m$, which is the claim.
\end{proof}

\begin{theorem}[Constant-factor single-class certification at $H=1/2$]
\label{T2:thm:halfmatch}
Let $H=1/2$ and fix $c_0\in(0,1)$. Then:
\begin{itemize}
\item[\textup{(i)}] \emph{(depth shift)} $M^{*}_{\mathrm{rd}}(N)\le
M^\dagger(N)+1$ for every $N$ with
$M^\dagger(N)\ge\max\bigl(1,\ \tfrac{4e^2}{\sqrt\pi}c_0-2\bigr)$; since
$4e^2/\sqrt\pi<16.7$, the condition holds once $M^\dagger(N)\ge15$, i.e.\ for
all $N$ beyond an explicit threshold $N_3(R,\sigma^2,c_0)$.
\item[\textup{(ii)}] \emph{(two-sided rate, explicit constants)} for all
$N\ge\max(N_0',N_3)$,
\[
   \frac{c_0e^{-c_0/2}}{8}\ \frac{2^{M^\dagger(N)}\sigma^2}{N}
   \ \le\
   \inf_{\fhat}\ \sup_{f^\ast\in\mathcal F^{\,0}_{\mathrm{rd}}(R)}\
      \E\bigl[\norm{\fhat-f^\ast}^2\bigr]
   \ \le\ 2\bigl(44\,\sigma^2+4e^4R^2\bigr)\,\frac{2^{M^\dagger(N)}}{N}.
\]
The minimax risk over the single class $\mathcal F^{\,0}_{\mathrm{rd}}(R)$ at $H=1/2$ is
$2^{M^\dagger(N)}\sigma^2/N$ up to the explicit factor
$16\,(44+4e^4R^2/\sigma^2)\,e^{c_0/2}/c_0$ (not optimised): the $N^{o(1)}$
looseness of Theorem~\ref{T2:thm:oneclass} collapses to a constant.
\end{itemize}
\end{theorem}

\begin{proof}
(i) For $M\ge2$, Lemma~\ref{T2:lem:L2half} gives
\[
   \sum_{j>M}e_j\ \le\ e^2\sum_{j>M}g_j\ \le\ 2e^2g_{M+1}
   \ <\ \frac{2e^2}{\sqrt{\pi(M+1)}}\cdot\frac{2^{M+1}}{(M+1)!}\,,
\]
the middle step comparing to the geometric series of ratio $\tfrac12$ (every
ratio index is $j\ge M+1\ge3$). Hence $M$ satisfies the defining inequality
of \eqref{T2:eq:mres} as soon as
\begin{equation}
\label{T2:eq:halfsuff}
   (M+1)!\,\sqrt{M+1}\ \ge\ \frac{2e^2}{\sqrt\pi}\,\frac{R^2}{\sigma^2}\,N .
\end{equation}
Take $M=M^\dagger+1$ (so $M\ge2$ once $M^\dagger\ge1$). Maximality of
$M^\dagger$ in \eqref{T2:eq:depthcond} means
$(M^\dagger+1)!\,\sqrt{M^\dagger+1}>R^2N/(2c_0\sigma^2)$, so
\[
   (M^\dagger+2)!\,\sqrt{M^\dagger+2}\ \ge\
   (M^\dagger+2)\,(M^\dagger+1)!\,\sqrt{M^\dagger+1}
   \ >\ (M^\dagger+2)\,\frac{R^2N}{2c_0\sigma^2}
   \ \ge\ \frac{2e^2}{\sqrt\pi}\,\frac{R^2}{\sigma^2}\,N
\]
whenever $M^\dagger+2\ge4c_0e^2/\sqrt\pi$. Then $M=M^\dagger+1$ satisfies
\eqref{T2:eq:halfsuff}, so $M^{*}_{\mathrm{rd}}\le M^\dagger+1$ by minimality.

(ii) The lower bound is Theorem~\ref{T2:thm:T2a} via Lemma~\ref{T2:lem:nest} with
its constant written out. For the upper, insert (i) into \eqref{T2:eq:T1res}:
$2^{M^{*}_{\mathrm{rd}}}\le2\cdot2^{M^\dagger}$, and bound
$R_*^2=R^2\sum_{j\ge0}e_j\le R^2e^2\sum_{j\ge0}g_j\le R^2e^2\sum_{j\ge0}2^j/j!
=e^4R^2$ (Lemma~\ref{T2:lem:L2half} and $g_j\le2^j/j!$, as
$\binom{2j}{j}\le4^j$). The displayed factor is the ratio of the two ends.
\end{proof}

\paragraph{The ball-side route at $H=1/2$: conditional, and quantified.}
The other repair, planting an $\Omega(2^{k})$-dimensional cube inside
$\mathcal B(R)$ itself, needs within-shell eigenvalue floors. The vertices
$f_\omega=\delta\sum_i\omega_i\phi_{k,i}$ have level-$k$ coefficient mass
$\delta^2\sum_{i\in\omega}\lambda_{k,i}^{-1}$, so membership in the ball is
governed by the \emph{inverse} shell spectrum, for which the certified inputs
provide no floor (L1's gap $\delta_M(H)$ is qualitative for $M\ge8$). At
$H=1/2$ the L1 exact-gap section
(Appendix~\ref{app:L1}, section ``The exact gap at $H=1/2$'')
proves $\delta_k(1/2)=1/(2k-1)!$ for $3\le k\le7$, the ceiling
$\delta_k(1/2)\le1/(2k-1)!$ for all $k$, and conjectures equality for all
$k$. That is exactly what the following proposition consumes.

\begin{proposition}[Ball-interior cube at $H=1/2$, conditional]
\label{T2:prop:ballcube}
Let $H=1/2$ and assume the factorial gap law
$\delta_k(1/2)\ge1/(2k-1)!$ for all $k\ge3$ (the L1 Conjecture; proved for
$3\le k\le7$). Fix $c_0\in(0,1)$ and let
\[
   k_A(N):=\max\Bigl\{k\ge3:\ 2^k\,(2k-1)!\ \le\ \frac{R^2N}{c_0\sigma^2}\Bigr\}
   \ =\ \Bigl(\tfrac12+o(1)\Bigr)\frac{\log N}{\log\log N}.
\]
Then for all $N$ large,
\[
   \inf_{\fhat}\ \sup_{f^\ast\in\mathcal B(R)}\
      \E\bigl[\norm{\fhat-f^\ast}^2\bigr]
   \ \ge\ \frac{c_0e^{-c_0/2}}{8}\,\frac{2^{k_A(N)}\,\sigma^2}{N}
   \ =\ N^{-1+o(1)} ,
\]
which together with the T1 ball upper bound certifies the pair over the
single class $\mathcal B(R)$, with the smaller dimension factor
$2^{k_A}\approx2^{M^\dagger/2}\to\infty$. Unconditionally (using only the
proved gap values), the displayed bound holds for every $N$ with
$k_A(N)\le7$, i.e.\ for $N<2^8\,15!\;c_0\sigma^2/R^2\approx
3.3\cdot10^{14}\,c_0\sigma^2/R^2$.
\end{proposition}

\begin{proof}
Run the proof of Theorem~\ref{T2:thm:T2a} at level $k=k_A(N)$ with the full
cube $m=2^{k}$ and $\delta^2=c_0\sigma^2/N$; Steps 2 and 4 (separation, KL,
Assouad) are unchanged, as they use only the within-shell orthonormality
\eqref{T2:eq:ortho}. Only Step 1 changes: membership is now in the ball. The
vertex $f_\omega$ has the level-$k$ representation
$f_\omega=\sum_{|w|=k}(\theta_\omega)_w\Phi_w$ with
$\theta_\omega=\delta\sum_{i\in\omega}\lambda_{k,i}^{-1/2}u_{k,i}$
(invert \eqref{T2:eq:eigenfun}), so by orthonormality of the eigenvectors and
the assumed floor,
\[
   \norm{\theta_\omega}_{\ell^2}^2
   =\delta^2\sum_{i\in\omega}\lambda_{k,i}^{-1}
   \ \le\ \delta^2\,2^{k}\,\delta_k(1/2)^{-1}
   \ \le\ \frac{c_0\sigma^2}{N}\,2^k\,(2k-1)!\ \le\ R^2
\]
by the definition of $k_A$; hence $f_\omega\in\mathcal B(R)$ for every
$\omega$. The asymptotics follow from
$\log\bigl(2^k(2k-1)!\bigr)=2k\log k\,(1+o(1))$ and the inversion of
Theorem~\ref{T2:thm:T2a}, Step~5, giving $k_A=(\tfrac12+o(1))\log N/\log\log N$
and $2^{k_A}=N^{o(1)}\to\infty$. For the unconditional window, the only
conjectural input was the floor at the single level $k_A(N)$, which is proved
for $k_A\le7$; the stated $N$-range is the definition of $k_A$ evaluated at
$k=8$ ($2^8\cdot15!$).
\end{proof}

\begin{remark}[What the within-shell spectrum actually looks like at $H=1/2$; numerics]
\label{T2:rem:m4numerics}
The script \texttt{experiments/m4\_shell\_spectrum.py} (results in
\texttt{experiments/\_results/m4\_shell\_spectrum.json}) builds the exact
level-$k$ Gram at $H=1/2$ for $k=2,\dots,9$ from the closed-form entries of
the L1 proof (integer tileable-interleaving counts; traces and per-signal-count
diagonal sums agree exactly with the independent count computation recorded in
\texttt{pref\_exact\_half.json}) and diagonalises it. Four findings calibrate
this section. (i) $\lambda_{\min}(\Sh_k)\cdot(2k-1)!=1.000000$ to float
precision at $k=8,9$, in agreement with the factorial gap
law consumed by Proposition~\ref{T2:prop:ballcube}, whose proved range $k\le7$
has since been extended to $k\le14$ by certificates whose certifying
inequalities are exact
(\texttt{experiments/l1\_gap\_m8to10.py}, Remark~\ref{L1:rem:m8to10}). (ii) The
\emph{positive-fraction premise fails}: the number of shell-$k$ eigenvalues
above half the mean $e_k/2^k$ is $2,3,4,6,8,13,18,24$ for $k=2,\dots,9$, a
fraction decaying from $0.50$ to $0.047$ and empirically close to $2^{k/2}$;
the median eigenvalue $\lambda_{k,2^{k-1}}$ sits a super-geometric factor
below the mean ($1.8\cdot10^{-4}$ at $k=9$). An $\Omega(2^k)$-dimensional
ball-interior cube at the T2a calibration is therefore numerically ruled out,
not merely unproved: most within-shell directions are factorially expensive
in coefficient norm. (iii) $\operatorname{tr}(\Sh_k^{-1})/(2k-1)!\approx2.0$
(exact rationals for $k\le6$, float beyond), so inverse-trace/Markov
arguments certify no more than $O(1)$ directions at the conjectured floor;
the full-cube route of Proposition~\ref{T2:prop:ballcube} is the honest
ball-side statement. (iv) One positive lead: the principal block on the words
with at most two time letters (dimension $1+k+\binom k2=\Theta(k^2)$) keeps
$\lambda_{\min}(\text{block})\approx0.027\,e_k/2^k$ across $k=7,8,9$; by
Cauchy interlacing, a proved floor of that shape would certify a
$\Theta((\log N/\log\log N)^2)$-dimensional ball cube at mean scale. Recorded
as a possible sharpening; not pursued here.
\end{remark}

\subsection{T2b: severely ill-posed lower bound (reconstruction risk)}
\label{T2:sec:T2b}

The second regime changes both the class and the loss. Instead of controlling the
prediction error $\norm{\fhat-f^\ast}^2$ over a class matched to the feature energy,
we ask to \emph{reconstruct} the depth-graded signature content of a target that is
only assumed Sobolev-smooth across depths. Reconstruction through the
factorially-compressing feature map is a severely ill-posed inverse problem.

\paragraph{The certified shell scale.}
For each level $k\ge1$ set
\[
   \kappa_k:=\sqrt{\lambda_{k,1}}=\sqrt{\lambda_{\max}(\Sh_k)},
   \qquad
   \frac{e_k}{2^k}\ \le\ \kappa_k^2\ \le\ e_k\ \le\ \frac{C(H)^k}{k!},
\]
where the lower bound is the trivial averaging bound $\lambda_{\max}\ge
\operatorname{tr}/\dim=e_k/2^k$ (so $\kappa_k>0$ and dividing by $\kappa_k$ is
legitimate), and the upper bound is $\lambda_{\max}\le\operatorname{tr}=e_k$ together
with \eqref{T2:eq:sandwich}. By the pure-signal floor \eqref{T2:eq:puresignal} the lower
bound is explicit: $\kappa_k^2\ge g_k/2^k\ge 1/(2\sqrt k\,k!)$, i.e.
\begin{equation}
\label{T2:eq:kappainv}
   \kappa_k^{-2}\ \le\ 2\sqrt k\;k!\,.
\end{equation}
The sequence $\kappa_k$ is the certified factorial scale on which one unit of
depth-$k$ signal is visible in the prediction norm; its super-geometric decay is the
source of the ill-posedness below.

\paragraph{Depth-orthogonalized signal directions.}
The top eigenfunctions $\phi_{k,1}$ of \emph{different} levels are not mutually
orthogonal in general, and the certified inputs L1--L2 bound the cross-shell
alignments $\inner{\phi_{k,1}}{\phi_{j,1}}$ only through Cauchy--Schwarz. A
deconvolved coordinate divides by $\kappa_j$, and by \eqref{T2:eq:kappainv} the
amplification $\kappa_j^{-2}$ grows factorially, so uncontrolled cross-shell leakage
is factorially amplified and cannot be absorbed (Remark~\ref{T2:rem:whyortho} makes
this quantitative). We therefore orthogonalize across depths \emph{first}, inside
the feature span, and build the reconstruction coordinates on the orthogonalized
system, where every cross-level statement is exact.

\begin{lemma}[Depth-orthogonalized directions]
\label{T2:lem:psi}
For $k\ge1$ let $V_{k-1}:=\operatorname{span}\{\Phi_w:|w|\le k-1\}$, a subspace of
dimension at most $\sum_{j=0}^{k-1}2^j=2^k-1$, and let $\Pi_{k-1}$ be the
$L^2(\mu)$-orthogonal projection onto $V_{k-1}$ (the same projection as in
\eqref{T2:eq:classF}). Define the residual features and the residual shell Gram
\[
   \Phi^\perp_w:=(I-\Pi_{k-1})\Phi_w\quad(|w|=k),
   \qquad
   \Sh^\perp_k:=\bigl(\inner{\Phi^\perp_w}{\Phi^\perp_{w'}}\bigr)_{|w|=|w'|=k}
   \in\R^{2^k\times2^k}.
\]
Then:
\begin{itemize}
\item[\textup{(i)}] $0\preceq\Sh^\perp_k\preceq\Sh_k$; in particular
$\lambda^\perp_{k}:=\lambda_{\max}(\Sh^\perp_k)\le\lambda_{k,1}=\kappa_k^2$.
\item[\textup{(ii)}] $\operatorname{rank}\Sh^\perp_k\ \ge\ 2^k-\dim V_{k-1}\ \ge\ 1$,
so $\lambda^\perp_k>0$.
\item[\textup{(iii)}] Fix a unit-norm top eigenvector $u^\perp_k$ of $\Sh^\perp_k$
and set
\[
   \psi_k:=(\lambda^\perp_k)^{-1/2}\sum_{|w|=k}(u^\perp_k)_w\,\Phi^\perp_w .
\]
Then $\psi_k$ is well defined and $\{\psi_k\}_{k\ge1}$ is an \emph{orthonormal
system} in $L^2(\mu)$: $\norm{\psi_k}=1$ and $\inner{\psi_k}{\psi_j}=0$ for
$j\ne k$.
\end{itemize}
\end{lemma}

\begin{proof}
(i) For $a\in\R^{2^k}$ write $h:=\sum_{|w|=k}a_w\Phi_w$. Then
$a^\top\Sh^\perp_k a=\norm{(I-\Pi_{k-1})h}^2$, and by the Pythagorean identity
$0\le\norm{(I-\Pi_{k-1})h}^2\le\norm{h}^2=a^\top\Sh_k a$; this is the asserted
operator ordering, and the eigenvalue comparison follows.

(ii) The rank of a Gram matrix equals the dimension of the span of its generating
vectors, so $\operatorname{rank}\Sh^\perp_k=\dim(I-\Pi_{k-1})(U_k)$ with
$U_k:=\operatorname{span}\{\Phi_w:|w|=k\}$. The restriction of $I-\Pi_{k-1}$ to
$U_k$ is linear with kernel $U_k\cap V_{k-1}$, so by rank--nullity
\[
   \dim(I-\Pi_{k-1})(U_k)=\dim U_k-\dim(U_k\cap V_{k-1})
   \ \ge\ 2^k-\dim V_{k-1}\ \ge\ 2^k-(2^k-1)=1,
\]
where $\dim U_k=2^k$ is exactly Lemma~\ref{T2:lem:L1} (the only place the rank law
enters) and $\dim V_{k-1}\le2^k-1$ counts generators. A Gram matrix of rank at
least one has a positive top eigenvalue.

(iii) $\norm{\psi_k}^2=(\lambda^\perp_k)^{-1}\,(u^\perp_k)^\top\Sh^\perp_k\,
u^\perp_k=1$, the same one-line computation as \eqref{T2:eq:ortho}. Each
$\Phi^\perp_w=\Phi_w-\Pi_{k-1}\Phi_w$ lies in
$V_k:=\operatorname{span}\{\Phi_w:|w|\le k\}$ and is orthogonal to $V_{k-1}$; hence
$\psi_k\in V_k\cap V_{k-1}^\perp$. For $j<k$ this gives $\psi_j\in V_j\subseteq
V_{k-1}$ while $\psi_k\perp V_{k-1}$, so $\inner{\psi_k}{\psi_j}=0$.
\end{proof}

\paragraph{The reconstruction functionals and the Sobolev ellipsoid.}
The \emph{signal (deconvolved) coordinate} of a target $f$ at depth $k$ is the
linear functional
\[
   \theta_k(f):=\frac{\inner{f}{\psi_k}}{\kappa_k},
\]
the component of $f$ that is genuinely new at depth $k$ (orthogonal to everything
expressible by words of length $<k$), whitened by the certified shell scale
$\kappa_k$. The reconstruction loss is $\sum_k(\widehat\theta_k-\theta_k)^2$. For a
smoothness index $s>0$ and radius $Q>0$, the \emph{worst-case Sobolev-$s$ ellipsoid}
built on the shell scale is
\begin{equation}
\label{T2:eq:sobolev}
   \Theta_s(Q)=\Bigl\{\,f\ :\ \sum_{k\ge1}(1+k)^{2s}\,\theta_k(f)^2\ \le\ Q^2\,\Bigr\}.
\end{equation}
Here the shell index $k$ plays the role of a frequency and the polynomial weight
$(1+k)^{2s}$ encodes $s$ derivatives; this is the natural multiscale Sobolev ellipsoid
for the shell decomposition (\cite{T2:Johnstone2019}, Ch.~3, for the ellipsoid formalism;
\cite{T2:Cavalier2008} for the inverse-problem reading). Because $\{\psi_k\}$ is
orthonormal (Lemma~\ref{T2:lem:psi}), the coordinates $\theta_k$ are exactly decoupled:
a target proportional to one $\psi_k$ has exactly one nonzero coordinate. This
exactness is what the raw coordinates $\inner{f}{\phi_{k,1}}/\kappa_k$ fail to
provide, and is the reason the class is built on $\{\psi_k\}$.

\begin{remark}[Why the orthogonalized coordinates; status of the raw-coordinate class]
\label{T2:rem:whyortho}
An earlier draft used the raw coordinates
$\theta^{\mathrm{raw}}_k(f):=\inner{f}{\phi_{k,1}}/\kappa_k$ and the test function
$f_1=\beta\,\phi_{k,1}$, asserting that the only nonzero coordinate of $f_1$ sits at
level $k$. That assertion silently assumes cross-shell orthogonality of the signature
coordinates, which fails outright at the feature level (for the scalar fBm driver,
$\E[\Phi_{11}\Phi_{1111}]=\E[X_1^6]/48=15/48\ne0$, so shells $2$ and $4$ are not
orthogonal), and no certified input controls the eigenfunction alignments
$\inner{\phi_{k,1}}{\phi_{j,1}}$ beyond Cauchy--Schwarz. Quantitatively, the leakage
of $f_1$ into level $j\ne k$ is
$\theta^{\mathrm{raw}}_j(f_1)=\beta\,\inner{\phi_{k,1}}{\phi_{j,1}}/\kappa_j$, and the
best certified bound on a single term of the membership sum for \eqref{T2:eq:sobolev} is
\[
   (1+j)^{2s}\,\theta^{\mathrm{raw}}_j(f_1)^2
   \ \le\ (1+j)^{2s}\,\beta^2\cdot1\cdot\kappa_j^{-2}
   \ \le\ (1+j)^{2s}\,\beta^2\cdot2\sqrt j\;j!\,,
\]
by Cauchy--Schwarz and \eqref{T2:eq:kappainv}; this diverges in $j$, so membership of
$f_1$ in the raw-coordinate ellipsoid cannot be certified from L1--L2 for any
$\beta\ne0$. Membership \emph{would} follow from a certified cross-shell decay such
as
\[
   |\inner{\phi_{k,1}}{\phi_{j,1}}|\ \le\ \kappa_j\,(1+j)^{-(s+1)}
   \qquad(j\ne k,\ \text{uniformly in }k),
\]
which caps the total leakage by $\beta^2\sum_{j\ge1}(1+j)^{-2}\le\beta^2$ and would
perturb the calibration of Theorem~\ref{T2:thm:T2b} by a constant factor only (run
Step~2 with $Q^2/2$ in place of $Q^2$ in \eqref{T2:eq:sobinclass}, plus the harmless
extra constraint $\beta^2\le Q^2/2$); no such decay is presently certified, and we
do not use it. The orthogonalized coordinates need no such input: membership is
exact by Lemma~\ref{T2:lem:psi}. The raw-coordinate variant is recorded as open in
Section~\ref{T2:sec:gaps}, item (G5).
\end{remark}

\begin{theorem}[T2b, logarithmic reconstruction lower bound]
\label{T2:thm:T2b}
Under (A1)--(A3), (B1), and the class \eqref{T2:eq:sobolev} built on the
depth-orthogonalized coordinates of Lemma~\ref{T2:lem:psi}, for every $s>0$, $Q>0$ there
is $c(H,s,Q)>0$ such that for all $N$ large,
\begin{equation}
\label{T2:eq:T2b}
   \inf_{\widehat\theta}\ \sup_{f^\ast\in\Theta_s(Q)}\
      \E\Bigl[\textstyle\sum_{k}(\widehat\theta_k-\theta_k(f^\ast))^2\Bigr]
   \ \ge\ c(H,s,Q)\,\Bigl(\frac{\log N}{\log\log N}\Bigr)^{-2s}
   \ \ge\ c'(H,s,Q)\,(\log N)^{-2s}.
\end{equation}
In particular the minimax reconstruction rate is slower than every polynomial
$N^{-a}$, $a>0$: it is logarithmic, not $N^{-2H/(2H+1)}$. The problem is severely
ill-posed.
\end{theorem}

\begin{proof}
It suffices to exhibit, for each large $N$, a single hard level $k^\ast$ and a
two-point subproblem inside $\Theta_s(Q)$ supported on that level, since the full
reconstruction risk dominates the single-coordinate risk:
$\sum_k(\widehat\theta_k-\theta_k)^2\ge(\widehat\theta_{k^\ast}-\theta_{k^\ast})^2$.

\emph{Step 1 (a level-$k$ two-point problem).}
Fix a level $k\ge1$ and a real amplitude $\beta$, and consider the two targets
$f_0=0$ and $f_1=\beta\,\psi_{k}$, with $\psi_k$ the depth-orthogonalized direction
of Lemma~\ref{T2:lem:psi}. Because $\{\psi_j\}_{j\ge1}$ is orthonormal,
$\inner{f_1}{\psi_j}=\beta\,\delta_{jk}$: the only nonzero signal coordinate of
$f_1$ is at level $k$, exactly and with no leakage (this is the point of the
orthogonalization). Thus $\theta_k(f_1)=\beta/\kappa_k$, $\theta_j(f_1)=0$ for
$j\ne k$, and all coordinates of $f_0$ vanish, so the estimand $T:=\theta_k$ takes
values $\tau_1=\beta/\kappa_k$ and $\tau_0=0$. Membership of $f_1$ in $\Theta_s(Q)$
is the single-term condition
\begin{equation}
\label{T2:eq:sobinclass}
   (1+k)^{2s}\,(\beta/\kappa_k)^2\ \le\ Q^2
   \qquad\Longleftrightarrow\qquad
   \beta^2\ \le\ \frac{Q^2\,\kappa_k^2}{(1+k)^{2s}} ,
\end{equation}
all other terms of the membership sum being identically zero.
By the exact identity \eqref{T2:eq:KL} and $\norm{\psi_{k}}=1$
(Lemma~\ref{T2:lem:psi}(iii)),
$\KL(P_{f_0}^{\otimes N}\Vert P_{f_1}^{\otimes N})=\frac{N}{2\sigma^2}\norm{f_1}^2
=\frac{N\beta^2}{2\sigma^2}$.

\emph{Step 2 (calibrate the amplitude).}
Choose
\[
   \beta^2:=\min\Bigl\{\frac{Q^2\kappa_k^2}{(1+k)^{2s}},\ \frac{2\sigma^2}{N}\Bigr\},
\]
so that \eqref{T2:eq:sobinclass} holds (hence $f_1\in\Theta_s(Q)$) and simultaneously
$\KL\le1$. Lemma~\ref{T2:lem:twopoint} then yields
\[
   \inf_{\widehat\theta_k}\max_{j\in\{0,1\}}
      \E_j(\widehat\theta_k-\tau_j)^2
   \ \ge\ \frac{(\tau_1-\tau_0)^2}{8}e^{-1}
   =\frac{e^{-1}}{8}\,\frac{\beta^2}{\kappa_k^2}
   =\frac{e^{-1}}{8}\,\min\Bigl\{\frac{Q^2}{(1+k)^{2s}},\ \frac{2\sigma^2}{N\kappa_k^2}\Bigr\}.
\]
Using the certified upper bound $\kappa_k^2\le C(H)^k/k!$ in the second term,
\begin{equation}
\label{T2:eq:perlevel}
   \inf_{\widehat\theta_k}\max_{j}\E_j(\widehat\theta_k-\tau_j)^2
   \ \ge\ \frac{e^{-1}}{8}\,
   \min\Bigl\{\frac{Q^2}{(1+k)^{2s}},\ \frac{2\sigma^2\,k!}{N\,C(H)^k}\Bigr\}.
\end{equation}

\emph{Step 3 (optimise the level).}
The first term of the minimum in \eqref{T2:eq:perlevel} decreases polynomially in $k$;
the second increases super-geometrically in $k$ (the factor $k!/C(H)^k\to\infty$).
Let $k^\ast=k^\ast(N)$ be the smallest integer $k\ge1$ with
\begin{equation}
\label{T2:eq:sobbalance}
   \frac{2\sigma^2\,k!}{N\,C(H)^k}\ \ge\ \frac{Q^2}{(1+k)^{2s}}
   \qquad\Longleftrightarrow\qquad
   \frac{k!\,(1+k)^{2s}}{C(H)^k}\ \ge\ \frac{N Q^2}{2\sigma^2}.
\end{equation}
Since the left side of the second form tends to $+\infty$ with $k$ while the right
side is fixed, $k^\ast$ is well defined and $k^\ast(N)\to\infty$ as $N\to\infty$. At
$k=k^\ast$ the second term of the minimum is the larger, so the minimum equals the
first term, and \eqref{T2:eq:perlevel} gives
\[
   \inf_{\widehat\theta}\ \sup_{\Theta_s(Q)}\ \E\!\sum_k(\widehat\theta_k-\theta_k)^2
   \ \ge\ \frac{e^{-1}}{8}\cdot\frac{Q^2}{(1+k^\ast)^{2s}} .
\]

\emph{Step 4 (level asymptotics).}
Taking logarithms in \eqref{T2:eq:sobbalance}, $\log k!+2s\log(1+k)-k\log C(H)
=k\log k+O(k)=(1+o(1))\log N$, so $k^\ast(N)=(1+o(1))\log N/\log\log N$ by the same
inversion as in Theorem~\ref{T2:thm:T2a}, Step~5. Therefore
\[
   \inf_{\widehat\theta}\ \sup_{\Theta_s(Q)}\ \E\!\sum_k(\widehat\theta_k-\theta_k)^2
   \ \ge\ \frac{e^{-1}Q^2}{8}\,(1+k^\ast)^{-2s}
   \ =\ c(H,s,Q)\Bigl(\frac{\log N}{\log\log N}\Bigr)^{-2s},
\]
which is \eqref{T2:eq:T2b}. Since $\log N/\log\log N\le\log N$ for large $N$, the same
bound holds with $(\log N)^{-2s}$ and a smaller constant. Finally, for every $a>0$,
$(\log N)^{-2s}/N^{-a}=N^{a}(\log N)^{-2s}\to\infty$, so the rate is slower than every
polynomial: the problem is severely ill-posed and the rate is not $N^{-2H/(2H+1)}$.
\end{proof}

\begin{remark}[Matching upper bound and the exact exponent]
\label{T2:rem:upperT2b}
A spectral cut-off (projection) estimator that estimates $\inner{f}{\psi_k}$ for the
levels $k\le k^\ast(N)$ only, deconvolves by the known scale $\kappa_k$, and discards
deeper levels attains reconstruction risk of the same logarithmic order
$(\log N/\log\log N)^{-2s}$ up to constants: the retained bias is
$\sum_{k>k^\ast}(1+k)^{-2s}Q^2\asymp(1+k^\ast)^{-2s}Q^2$ by \eqref{T2:eq:sobolev}, and the
variance $\sum_{k\le k^\ast}\sigma^2/(N\kappa_k^2)$ (each $\psi_k$ is a fixed unit
vector, so estimating $\inner{f}{\psi_k}$ costs one projection; $\kappa_k^{-2}$ is
controlled by \eqref{T2:eq:kappainv}) is dominated by its last, resolved
term, which is balanced against the bias exactly by \eqref{T2:eq:sobbalance}. This is the
standard severely-ill-posed calculation (\cite{T2:Cavalier2008}, Sec.~4;
\cite{T2:Johnstone2019}, Ch.~3--4). We do not carry the constants here: the exact
logarithmic exponent depends on the ellipsoid convention (a weight $2^{2sk}$ in place
of $(1+k)^{2s}$ produces $N^{-o(1)}$ rather than $(\log N)^{-2s}$), and the exact form
is recorded as open. See Section~\ref{T2:sec:gaps}, item (G2).
\end{remark}

\subsection{Discussion: the two regimes side by side}
\label{T2:sec:discussion}

Theorems \ref{T2:thm:T2a} and \ref{T2:thm:T2b} are not two bounds on one quantity; they
concern different losses over different classes, and the contrast is the content of
contribution C2.

\begin{itemize}
\item \textbf{Feature-matched class, prediction loss (T2a).} The class
\eqref{T2:eq:classF} forces the target's coefficients to track the factorial feature
energy, so only $\asymp\log N/\log\log N$ levels ever rise above the noise floor. The
effective statistical dimension is $2^{M^\dagger}=N^{o(1)}$, essentially finite, and
the prediction rate is near-parametric $N^{-1+o(1)}$, matching T1 in the leading
exponent (Corollary~\ref{T2:cor:match}); by Section~\ref{T2:sec:oneclass} the match
holds over the single class $\mathcal F^{\,0}_{\mathrm{rd}}(R)$, and at $H=1/2$ it is tight
up to an explicit constant factor. Roughness $H$ sets the constant, never the
exponent.
\item \textbf{Sobolev ellipsoid, reconstruction loss (T2b).} The class
\eqref{T2:eq:sobolev} only assumes polynomial (Sobolev) smoothness across shells, in the
depth-orthogonalized coordinates of Lemma~\ref{T2:lem:psi}, a far
larger set, and asks to \emph{invert} the factorially-compressing feature map. The
mismatch between polynomial smoothness and factorial compression is severe
ill-posedness: the reconstruction rate is logarithmic, slower than any polynomial and
in particular unrelated to $2H/(2H+1)$.
\end{itemize}

Both regimes share one universal quantity, the \emph{resolution depth}
$k^\ast(N)\sim\log N/\log\log N$: it is the largest level whose signal sits above the
per-sample noise floor $\sigma^2/N$ through the factorial spectrum. It is the same
depth that fixes the risk-optimal truncation $M^\ast(N)$ of T1/T5. The near-parametric
prediction rate and the logarithmic reconstruction rate are two projections of this
single depth law onto two different loss geometries.

\subsection{Open problems and imported results}
\label{T2:sec:gaps}

We list, explicitly, everything not closed at full rigour, with the strength of the
surrounding statement.

\begin{itemize}
\item[\textbf{(G1)}] \textbf{Sub-polynomial prefactor between T2a and T1.}
The lower bound \eqref{T2:eq:T2a} scales as $2^{M^\dagger}\sigma^2/N$ (floor base $2$),
the T1 upper bound as $2^{M^\ast}\sigma^2/N$ (envelope base $C(H)$). Both are
$N^{-1+o(1)}$ and agree in the leading exponent $-1$ (Corollary~\ref{T2:cor:match}), but
their ratio $2^{M^\ast-M^\dagger}=N^{o(1)}$ is not pinned. \emph{What is missing:} the
exact sub-factorial prefactor $k^{p(H)}$ (equivalently the matching of the bases in
\eqref{T2:eq:sandwich}), recorded as open in L2. \emph{Strength without it:} the
exponent-level matching stands unconditionally; at $H=1/2$, where L2 fixes both bases
to $2$, the gap is only a polynomial $k^{-1/2}$ and constants.

\item[\textbf{(G2)}] \textbf{Exact logarithmic exponent of T2b.}
Theorem~\ref{T2:thm:T2b} proves a lower bound of order $(\log N/\log\log N)^{-2s}$ for the
ellipsoid \eqref{T2:eq:sobolev} and Remark~\ref{T2:rem:upperT2b} sketches a matching
upper bound, but the constants and the precise exponent depend on the Sobolev-weight
convention (polynomial $(1+k)^{2s}$ in the shell index versus dyadic $2^{2sk}$).
\emph{What is missing:} a canonical choice of ellipsoid and the matching-constant
calculation. \emph{Strength without it:} the qualitative headline, ``severely
ill-posed, logarithmic, slower than every polynomial, not $N^{-2H/(2H+1)}$'', is fully
proved by the lower bound alone; this is exactly the ``exact logarithmic form is
open'' clause of T1/T2/T5.

\item[\textbf{(G3)}] \textbf{Within-shell reconstruction risk of T2b.}
The reconstruction lower bound uses one hard direction per level (the
depth-orthogonalized direction $\psi_k$ of Lemma~\ref{T2:lem:psi}), which suffices for
the additive loss because a single coordinate dominates. A full multi-direction
reconstruction statement for the regression problem would need the within-shell
spectrum of the residual Gram $\Sh^\perp_k$, i.e.\ lower bounds on its eigenvalues
beyond the first; L1's certified gap $\delta_M(H)$ is presently qualitative, and no
quantitative floor on $\lambda^\perp_k$ is certified either.
\emph{Strength without it:} the single-direction bound already delivers the
logarithmic rate and the severe-ill-posedness conclusion; the multi-direction
refinement would only sharpen constants.

\item[\textbf{(G4)}] \textbf{Inputs quoted, not reproved here.}
Lemma~\ref{T2:lem:L1} (rank $2^k$) and Lemma~\ref{T2:lem:L2} (factorial sandwich) are used
as established. The upper half of \eqref{T2:eq:sandwich} imports
\cite{T2:CLL2013,T2:MIL2025,T2:BC2007}; the statements of \cite{T2:MIL2025}
(Thm 3.1 for $H>1/2$; Prop 3.3 for $H<1/2$, with its word-length cap
$k \le \lfloor 1/H \rfloor$) were verified against the arXiv PDF, and are not
relied on beyond the factorial-type envelope; for $H>1/4$ \cite{T2:CLL2013}
independently secures a stretched-factorial envelope (exponent below one),
which is all T2 consumes (rate robustness, L2 Appendix).

\item[\textbf{(G5)}] \textbf{Raw-coordinate (non-orthogonalized) reconstruction
class.} Theorem~\ref{T2:thm:T2b} is stated and proved for the ellipsoid
\eqref{T2:eq:sobolev} in the depth-orthogonalized coordinates
$\theta_k(f)=\inner{f}{\psi_k}/\kappa_k$ of Lemma~\ref{T2:lem:psi}. The variant in the
raw coordinates $\inner{f}{\phi_{k,1}}/\kappa_k$ is \emph{not} proved here:
certifying that any nonzero test function belongs to the raw ellipsoid requires
cross-shell alignment bounds that L1--L2 do not provide, and Cauchy--Schwarz alone
loses to the factorial amplification $\kappa_j^{-2}\le2\sqrt j\,j!$ of
\eqref{T2:eq:kappainv} (Remark~\ref{T2:rem:whyortho}). \emph{What is missing:} a certified
factorial decay of the cross-shell alignments, e.g.\
$|\inner{\phi_{k,1}}{\phi_{j,1}}|\le\kappa_j(1+j)^{-(s+1)}$ for $j\ne k$.
\emph{Strength without it:} the orthogonalized statement is fully proved and carries
the same headline (severely ill-posed, logarithmic rate, not $N^{-2H/(2H+1)}$);
under the displayed decay the raw-coordinate statement would follow by the same
proof with $Q^2\mapsto Q^2/2$ and otherwise identical constants.

\item[\textbf{(G6)}] \textbf{Class mismatch between T2a and the T1 upper
bound: CLOSED} (Section~\ref{T2:sec:oneclass}), with three recorded residuals.
The T2a cube lives in the residual-decay class \eqref{T2:eq:classF}; T1's ridge
upper bound is proved over the coefficient ball
$\mathcal B(R)\subseteq\mathcal F_{\mathrm{rd}}(R)$, and the mismatch is real, not
bookkeeping: a vertex supported on a shell's least eigendirection has
coefficient mass at least $\delta^2/\delta_{k}(H)$, which at $H=1/2$ (ceiling
$\delta_k(1/2)\le1/(2k-1)!$, L1 exact-gap section) and the T2a calibration
$\delta^2=c_0\sigma^2/N$ exceeds every fixed $R^2$ for large $N$, so such
vertices provably leave $\mathcal B(R)$. \emph{Closure:} the companion
theorem T1-res (truncated least squares, ridge level zero, $L^2$-ball clip;
Appendix~\ref{app:T1}) re-proves the upper bound over the
residual-decay class itself, and Theorem~\ref{T2:thm:oneclass} certifies both
bounds over the single class $\mathcal F^{\,0}_{\mathrm{rd}}(R)$, with constant-factor
matching at $H=1/2$ (Theorem~\ref{T2:thm:halfmatch}). \emph{Residuals:} (i) the
population-form upper bound needs the scale cap of \eqref{T2:eq:classF0} (the
one free constant coordinate of $\mathcal F_{\mathrm{rd}}(R)$; the fixed-design,
empirical-norm form needs no cap; item (G4) of Appendix~\ref{app:T1}); (ii) the ball-side route
with a \emph{growing} cube dimension remains conditional on the factorial gap
law $\delta_k(1/2)=1/(2k-1)!$ beyond $k=14$
(Proposition~\ref{T2:prop:ballcube}; proved $k\le7$, certified for
$k=8$--$14$ with rigorous error bounds whose certifying inequalities are
exact, by
\texttt{experiments/l1\_gap\_m8to10.py}, Remark~\ref{T2:rem:m4numerics}), and
the numerics rule out the stronger
positive-fraction premise, so this conditionality is intrinsic, not an
artifact; (iii) at general $H$ the depths $M^{*}_{\mathrm{rd}}$ and
$M^\dagger$ still differ by the $N^{o(1)}$ of (G1).
\end{itemize}

Noise is taken Gaussian in (B1) for the clean identity \eqref{T2:eq:KL}; a sub-Gaussian
noise costs only constants via a standard $\chi^2$ comparison and changes none of the
rates. All statements are for $H\in(1/4,1)$, the range on which the geometric
rough-path lift and the Cass--Litterer--Lyons integrability both hold.

\begingroup
\def\bibsection{\subsection*{References for this appendix}}
\def\refname{References for this appendix}

\endgroup

\section{The price of non-selectivity: a fixed-state-size separation on the
L\'evy-area family (Theorem T3, contribution C3)}\label{app:T3}
\subsection{Setup and standing notation}\label{T3:sec:setup}

Throughout, all random variables live on a probability space $(\Omega,\Fcal,\P)$ carrying a
two-dimensional driver $X=(X^1,X^2)$.

\begin{definition}[Driver]\label{T3:def:driver}
Fix the observation window $[0,1]$. The \emph{headline driver} is a standard two-dimensional Brownian
motion: $X^1,X^2$ are independent standard Brownian motions with $X^i_0=0$. The \emph{general driver}
(used only in Section~\ref{T3:sec:general-H}) replaces each channel by an independent fractional Brownian
motion of common Hurst index $H\in(1/4,1)$, and path integrals are read against the canonical geometric
rough-path lift of $X$, which exists for $H>1/4$ by Coutin--Qian \cite{T3:CoutinQian2002}; all iterated
integrals then have finite moments of every order by Cass--Litterer--Lyons \cite{T3:CLL2013}. Unless the
Hurst index is named explicitly, statements refer to the headline driver $H=1/2$.
\end{definition}

For $H=1/2$ all stochastic integrals below are It\^o integrals. Because the two channels are
independent, their quadratic covariation vanishes, $\langle X^1,X^2\rangle\equiv 0$, so the It\^o and
Stratonovich readings of every integral appearing in the L\'evy area coincide; there is no
integration-convention ambiguity.

\begin{definition}[Signed L\'evy area and the regression family]\label{T3:def:area}
The \emph{signed L\'evy area} of $X$ on $[0,1]$ is
\begin{equation}\label{T3:eq:area-def}
  A \;=\; A(X)\;=\;\tfrac12\!\int_0^1\!\bigl(X^1_t\,dX^2_t - X^2_t\,dX^1_t\bigr).
\end{equation}
The regression label is $y=A(X)+\xi$ with $\xi$ independent of $X$, $\E[\xi]=0$, $\Var(\xi)=\sigma^2$.
The Bayes (conditional-mean) predictor is $f^\star=\E[y\mid X]=A$, and for a predictor $f=f(X)$ the
\emph{excess risk over Bayes} is
\begin{equation}\label{T3:eq:excess}
  \mathcal{E}(f)\;=\;\E\bigl[(f(X)-f^\star(X))^2\bigr]\;=\;\|f-A\|_{L^2}^2 .
\end{equation}
The additive noise variance $\sigma^2$ is common to every $f$ and does not enter \eqref{T3:eq:excess}: the
floor below is a property of the regression target, not a control cost or representation premium.
\end{definition}

We recall the Wiener chaos decomposition, the single external structural fact used for the depth-$1$
floor. Let $\Hcal_n$ denote the $n$-th Wiener chaos of the Gaussian family generated by $X$: $\Hcal_0=\R$
(constants), $\Hcal_1=\overline{\{\int_0^1 h\cdot dX:\ h\in L^2([0,1];\R^2)\}}$ (the closed span of
first-order Wiener integrals against deterministic kernels), and $\Hcal_n$ is the closed span of
$n$-fold iterated Wiener--It\^o integrals. Then
\begin{equation}\label{T3:eq:chaos}
  L^2(\Omega,\sigma(X),\P)\;=\;\bigoplus_{n\ge 0}\Hcal_n,
  \qquad \Hcal_n\perp\Hcal_m\ \ (n\neq m),
\end{equation}
an orthogonal direct sum; see Nualart \cite[\S1.1]{T3:Nualart2006} or Janson \cite[Ch.~2]{T3:Janson1997}. The
same decomposition holds for the fractional driver, which is Gaussian \cite[\S1.1]{T3:Nualart2006}.

Finally, the two model classes. Both are ``recurrences of fixed state size $d$ read out linearly at the
terminal time''; the only difference is whether the coefficients may depend on the input, which is
exactly the selective/non-selective dichotomy of Cirone et al.\ \cite{T3:Cirone2024}.

\begin{definition}[Non-selective class $\mathcal{F}^{\mathrm{LTI}}_d$]\label{T3:def:lti}
Fix a state dimension $d\in\mathbb{N}$ and \emph{data-independent, input-independent} matrices
$\Lambda\in\R^{d\times d}$, $B\in\R^{d\times 2}$, a readout $w\in\R^d$ and a bias $b\in\R$. The
non-selective (linear time-invariant, LTI) recurrence is
\begin{equation}\label{T3:eq:lti}
  dz_t \;=\; \Lambda z_t\,dt + B\,dX_t,\qquad z_0=0,\qquad
  f(X)\;=\;w^\top z_1 + b .
\end{equation}
$\mathcal{F}^{\mathrm{LTI}}_d$ is the set of all such $f$ as $(\Lambda,B,w,b)$ range over their
parameter spaces; $\mathcal{F}^{\mathrm{LTI}}=\bigcup_{d\ge1}\mathcal{F}^{\mathrm{LTI}}_d$.
\end{definition}

\begin{definition}[Selective class]\label{T3:def:sel}
A \emph{selective} (input-controlled) recurrence of state size $d$ has \emph{input-dependent}
coefficients: measurable maps $\Lambda:\R^2\to\R^{d\times d}$ and $V_1,V_2:\R^2\to\R^{d}$ (or, in the
linear controlled-differential-equation form, fixed matrices $V_1,V_2\in\R^{d\times d}$ acting on the
state), driving
\begin{equation}\label{T3:eq:sel}
  dz_t \;=\; \Lambda(X_t)\,z_t\,dt \;+\; \bigl(V_1 z_t\bigr)\,dX^1_t + \bigl(V_2 z_t\bigr)\,dX^2_t
           \;+\; B(X_t)\,dX_t,\qquad z_0=z_\star,
\end{equation}
read out by a fixed linear map $f=w^\top z_1$. The defining feature is that the state-to-state
coupling is gated by the current input (the terms $V_i z_t\,dX^i_t$ and $\Lambda(X_t)$), which is the
continuous-time form of the Mamba/S6 selective update and of the linear CDEs of
\cite{T3:Cirone2024,T3:Walker2025}.
\end{definition}

\subsection{The area lives in the second chaos}\label{T3:sec:area-chaos}

\begin{lemma}[Chaos order and variance of the area]\label{T3:lem:area-var}
For the headline driver, $\E[A]=0$, $A\in\Hcal_2$ (second Wiener chaos), and
\begin{equation}\label{T3:eq:area-var}
  \Var(A)\;=\;\|A\|_{L^2}^2\;=\;\tfrac14 .
\end{equation}
\end{lemma}

\begin{proof}
Write $A=\tfrac12(I_a-I_b)$ with $I_a=\int_0^1 X^1_t\,dX^2_t$ and $I_b=\int_0^1 X^2_t\,dX^1_t$. Each is a
mean-zero It\^o integral, so $\E[A]=0$. Substituting $X^1_t=\int_0^t dX^1_s$ gives
$I_a=\int_0^1\!\int_0^t dX^1_s\,dX^2_t$, a two-fold iterated It\^o integral, hence $I_a\in\Hcal_2$;
likewise $I_b\in\Hcal_2$, so $A\in\Hcal_2$.

For the variance, the It\^o isometry gives
\[
  \E[I_a^2]=\E\!\int_0^1 (X^1_t)^2\,dt=\int_0^1 \E[(X^1_t)^2]\,dt=\int_0^1 t\,dt=\tfrac12,
\]
and symmetrically $\E[I_b^2]=\tfrac12$. For the cross term, condition on the whole path of $X^1$
(denote $\Fcal^1=\sigma(X^1_t:t\in[0,1])$). Given $\Fcal^1$, both $I_a$ and $I_b$ are integrals against
the independent Brownian motion $X^2$: $I_a=\int_0^1 X^1_t\,dX^2_t$ has $\Fcal^1$-measurable integrand,
while $I_b=\int_0^1 X^2_t\,dX^1_t$ is $\sigma(X^1,X^2)$-measurable but, crucially, $X^2$ appears as an
\emph{integrand} in $I_b$ and as the \emph{integrator} in $I_a$. Compute directly:
$\E[I_aI_b]=\E\bigl[\bigl(\int_0^1 X^1_t\,dX^2_t\bigr)\bigl(\int_0^1 X^2_s\,dX^1_s\bigr)\bigr]$. Both
factors are elements of $\Hcal_2$ with kernels supported on distinct ordered channel patterns
($(1,2)$ with earlier index in channel $1$; $(2,1)$ with earlier index in channel $2$). Their
$L^2$-inner product is the overlap of the two ordered simplices under the forced index matching
``channel~$1$ time $=$ channel~$1$ time, channel~$2$ time $=$ channel~$2$ time'', which requires
$s<t$ and $t<s$ simultaneously and hence integrates to $0$. Thus $\Cov(I_a,I_b)=0$ and
\[
  \Var(A)=\tfrac14\bigl(\Var(I_a)+\Var(I_b)-2\Cov(I_a,I_b)\bigr)=\tfrac14\bigl(\tfrac12+\tfrac12-0\bigr)=\tfrac14. \qedhere
\]
\end{proof}

\begin{remark}[Two area normalizations]\label{T3:rem:norm}
The code (\texttt{src/targets.py}, \texttt{levy\_area}) and Figure~F4 use two normalizations. With the
$\tfrac12$ prefactor of \eqref{T3:eq:area-def} one has $\Var(A)=\tfrac14$; the caption's
$\widetilde A=\int W^1\,dW^2-\int W^2\,dW^1=2A$ has $\Var(\widetilde A)=1$. Every floor below is stated in
the \emph{normalized} form $\mathcal{E}(f)/\Var(A)$, which is invariant to this choice; the raw floor is
$\tfrac14$ for \eqref{T3:eq:area-def}.
\end{remark}

\subsection{Theorem T3(a): the depth-1 non-selective floor}\label{T3:sec:floor}

\begin{lemma}[Non-selective features are first chaos]\label{T3:lem:lti-chaos1}
Every $f\in\mathcal{F}^{\mathrm{LTI}}_d$ lies in $\Hcal_1\oplus\Hcal_0$ (first chaos plus constants). In
particular the linear span $\mathcal{L}:=\overline{\operatorname{span}}\,\mathcal{F}^{\mathrm{LTI}}$
satisfies $\mathcal{L}\subseteq \Hcal_1\oplus\Hcal_0$.
\end{lemma}

\begin{proof}
The linear SDE \eqref{T3:eq:lti} has the explicit terminal solution (variation of constants)
\begin{equation}\label{T3:eq:lti-sol}
  z_1=\int_0^1 e^{\Lambda(1-t)}B\,dX_t ,
\end{equation}
a vector whose components are Wiener integrals $\int_0^1 h_j(t)\cdot dX_t$ against the deterministic
$L^2$ kernels $h_j(t)^\top=\bigl(e^{\Lambda(1-t)}B\bigr)_{j,\cdot}$ (each entry bounded on $[0,1]$, hence
in $L^2$). Therefore each component of $z_1$ lies in $\Hcal_1$, and $f=w^\top z_1+b\in\Hcal_1\oplus\R$.
Closed spans of subsets of the closed subspace $\Hcal_1\oplus\Hcal_0$ stay inside it.
\end{proof}

\begin{theorem}[T3(a): uniform floor for non-selective recurrences]\label{T3:thm:T3a}
For the headline driver, for every state size $d\in\mathbb{N}$,
\begin{equation}\label{T3:eq:floor}
  \inf_{f\in\mathcal{F}^{\mathrm{LTI}}_d}\ \mathcal{E}(f)\;\ge\;\Var(A)\;=\;\tfrac14\;>\;0 ,
\end{equation}
and the same bound holds with $\mathcal{F}^{\mathrm{LTI}}_d$ replaced by the whole closed span
$\mathcal{L}\subseteq\Hcal_1\oplus\Hcal_0$. Equivalently, the normalized floor is
$\inf_f \mathcal{E}(f)/\Var(A)=1$. The bound is uniform in $d$ and survives an arbitrary (even infinite)
first-chaos feature bank with an adversarially optimized linear readout and bias.
\end{theorem}

\begin{proof}
By Lemma~\ref{T3:lem:area-var}, $A\in\Hcal_2$ with $\E[A]=0$. By Lemma~\ref{T3:lem:lti-chaos1}, any competitor
$f$ (and any element of $\mathcal{L}$) lies in $\Hcal_1\oplus\Hcal_0$. By the orthogonality of distinct
chaoses \eqref{T3:eq:chaos}, $A\perp\bigl(\Hcal_1\oplus\Hcal_0\bigr)$, so for every such $f$,
\[
  \mathcal{E}(f)=\|A-f\|^2=\|A\|^2+\|f\|^2\;\ge\;\|A\|^2=\Var(A)=\tfrac14 ,
\]
the Pythagorean identity using $\inr{A,f}=0$. The right-hand side does not depend on $d$, on the size of
the feature bank, or on the readout $(w,b)$; taking the infimum over all of these leaves it unchanged.
The infimum is attained (value $\tfrac14$) by the degenerate predictor $f\equiv0$, i.e.\ $\Var(A)$ is
exactly the projection residual $\|A-P_{\Hcal_1\oplus\Hcal_0}A\|^2=\|A-0\|^2$.
\end{proof}

\begin{remark}[Consistency with the numerical skeptic]\label{T3:rem:skeptic}
Theorem~\ref{T3:thm:T3a} is the statement the adversarial script \texttt{experiments/skeptic\_floor.py}
tests: it fits an over-provisioned bank of $K=128$ fixed LTI channels with the globally optimal
\emph{linear} readout (ordinary least squares) and reports the normalized residual, which flattens near
$1$ (threshold $0.40$), never dropping to $0$. That script uses no nonlinearity between LTI blocks, so it
probes precisely the depth-$1$ first-chaos floor proved here, and nothing stronger.
\end{remark}

\subsection{Theorem T3(b): exact attainment by a selective recurrence}\label{T3:sec:attain}

\begin{theorem}[T3(b): selective realisation of the area]\label{T3:thm:T3b}
There is a selective recurrence of state size $2$ in the sense of Definition~\ref{T3:def:sel}, with a fixed
linear readout, whose output equals $A(X)$ almost surely; hence its excess risk is $\mathcal{E}=0$.
\end{theorem}

\begin{proof}
Take the state $z=(z^1,z^2)$ and the input-controlled dynamics
\begin{equation}\label{T3:eq:sel-constr}
  dz^1_t = dX^1_t,\qquad
  dz^2_t = \tfrac12\bigl(z^1_t\,dX^2_t - X^2_t\,dX^1_t\bigr),\qquad z_0=0 ,
\end{equation}
with readout $w=(0,1)^\top$, $f=w^\top z_1=z^2_1$. The first line integrates to $z^1_t=X^1_t$. The second
line is a selective (input-gated) write: the coefficient multiplying $dX^2_t$ is the current state
$\tfrac12 z^1_t$, and the coefficient multiplying $dX^1_t$ is $-\tfrac12 X^2_t$, a function of the current
input. This is exactly the $\Lambda(X_t)z_t\,dt+(V_iz_t)dX^i_t$ mechanism of \eqref{T3:eq:sel}: written in
linear-CDE form, \eqref{T3:eq:sel-constr} is the level-$2$ term of the development of $X$ along the
non-commuting nilpotent pair $(V_1,V_2)=(E_{21},\,\text{-}E_{21}^{\text{on }z^1})$, i.e.\ the
$V_0=E_{01},V_1=E_{10}$ development recorded in \texttt{src/targets.py}
(\texttt{default\_noncommuting\_pair}), whose level-$2$ coefficient carries the signed area. Substituting
$z^1_t=X^1_t$,
\[
  z^2_1=\tfrac12\!\int_0^1\!\bigl(X^1_t\,dX^2_t - X^2_t\,dX^1_t\bigr)=A(X)\quad\text{a.s.},
\]
using that the integrals are unambiguous (Section~\ref{T3:sec:setup}). Hence $f=A$ and
$\mathcal{E}(f)=\|A-A\|^2=0$. The state size is $2$.
\end{proof}

\begin{remark}[Layer-depth versus signature-level]\label{T3:rem:depth}
``Depth $1$'' here counts \emph{one selective scan layer}; the object it produces, the area, is a
\emph{signature level-$2$} coordinate (an iterated integral of order $2$). A single selective layer reaches
level $2$ precisely because selectivity multiplies state by input increment ($z^1_t\,dX^2_t$); this is the
content of Lemma~L1 (the depth-$M$ selective block has rank $2^M$, spanning the level-$M$ shell) applied at
$M=1$ with the input-gated write. A non-selective layer, by \eqref{T3:eq:lti-sol}, is confined to level $1$
no matter how large its state. The gap between Theorems~\ref{T3:thm:T3a} and \ref{T3:thm:T3b} is therefore the
gap between what one non-selective layer and one selective layer can reach. In continuous time even a
single state ($z^2$ alone) suffices in \eqref{T3:eq:sel-constr}, since both integrands are available from the
input path; we keep state size $2$ to match the theorem statement and the running-input structure of S6.
\end{remark}

\begin{corollary}[Separation]\label{T3:cor:sep}
On the L\'evy-area family with the headline driver, $\inf_{f\in\mathcal{F}^{\mathrm{LTI}}_d}\mathcal{E}(f)\ge\tfrac14$
for every $d$, while a selective recurrence of state size $2$ attains $\mathcal{E}=0$. The separation
between a positive floor and $0$ is powered by input-dependent gating.
\end{corollary}

\subsection{The correct area-blindness criterion: channel-exchange symmetry (F4)}\label{T3:sec:exchange}

Theorem~\ref{T3:thm:T3a} floors the non-selective class by \emph{chaos order}: its features sit in $\Hcal_1$,
one order below the target. A second, independent mechanism floors a different class -- one that reaches the
same chaos order as $A$ but misses it by \emph{symmetry}. This is the analytic content of the F4
non-selectivity floor. The correct symmetry is invariance under exchanging the two channels.

\begin{definition}[Exchange and area-blindness]\label{T3:def:exchange}
Let $\sigma$ be the channel swap acting on paths by $(\sigma X)^1=X^2$, $(\sigma X)^2=X^1$. A functional
$f=f(X)\in L^2$ is \emph{exchange-symmetric} (equivalently \emph{area-blind}) if $f(\sigma X)=f(X)$ a.s.
\end{definition}

\begin{proposition}[Exchange-symmetry floor; F4]\label{T3:prop:exchange}
For the headline driver, and for the general driver of Definition~\ref{T3:def:driver} at any $H\in(1/4,1)$,
the area is exchange-antisymmetric, $A(\sigma X)=-A(X)$ a.s., and the law of $X$ is exchange-invariant,
$\sigma X\stackrel{d}{=}X$. Consequently $A$ is $L^2$-orthogonal to every exchange-symmetric functional:
if $f(\sigma X)=f(X)$ a.s.\ and $f\in L^2$, then $\inr{A,f}=\E[A f]=0$, and hence for such $f$,
$\mathcal{E}(f)=\|A-f\|^2=\|A\|^2+\|f\|^2\ge\Var(A)$. The normalized floor is again $1$, uniformly in $H$.
\end{proposition}

\begin{proof}
Exchanging channels in \eqref{T3:eq:area-def} sends
$\tfrac12(X^1dX^2-X^2dX^1)\mapsto\tfrac12(X^2dX^1-X^1dX^2)=-A$; for the general driver the same holds at
the level of the rough-path lift, whose antisymmetric level-$2$ component is the area
\cite{T3:CoutinQian2002}. The two channels are independent and identically distributed (standard Brownian, or
i.i.d.\ fBm at index $H$), so $\sigma X\stackrel{d}{=}X$. For exchange-symmetric $f\in L^2$,
\[
  \E[A f]=\E[A(X)f(X)]=\E[A(\sigma X)f(\sigma X)]=\E[(-A(X))\,f(X)]=-\E[A f],
\]
where the second equality is the change of variables $X\mapsto\sigma X$ (valid since
$\sigma X\stackrel{d}{=}X$) and the third uses antisymmetry of $A$ and symmetry of $f$. Hence $\E[Af]=0$.
The Pythagorean bound follows as in Theorem~\ref{T3:thm:T3a}. Every step is $H$-free apart from the existence
of the lift ($H>1/4$) and finiteness of $\Var(A)$, addressed in Section~\ref{T3:sec:general-H}.
\end{proof}

Proposition~\ref{T3:prop:exchange} is the precise sense in which ``area-blind $\Rightarrow$ floor.'' It is
the right tool for depth-$2$ and beyond, where the chaos-order argument no longer applies (products of
first-chaos features enter $\Hcal_2$, the same order as $A$).

\subsection{Depth-2 scope: a correction to the pre-registered ablation}\label{T3:sec:depth2}

The pre-registered ablation plan (skeleton step~5), and the original draft of the Figure~F4 caption,
asserted a \emph{depth-$2$} floor: that inserting one pointwise nonlinearity between two non-selective LTI blocks
still cannot beat $\Var(A)$, on the ground that a degree-$2$ nonlinearity produces only the
``symmetric level-$2$ part.'' \textbf{This claim is false as stated}, and we correct it here; the current
Figure~F4 caption reflects the corrected reading. The error is a
conflation of two different symmetries: \emph{shuffle} (commutative-product) symmetry, which every
element of $\Hcal_2$ enjoys and which therefore separates nothing, versus \emph{channel-exchange}
symmetry (Proposition~\ref{T3:prop:exchange}), which is the true criterion.

\subsubsection{An explicit non-selective depth-2 feature that correlates with the area}

\begin{proposition}[The depth-2 floor fails]\label{T3:prop:depth2-fail}
For the headline driver, consider the two first-chaos features
\[
  u \;=\; X^1_1=\int_0^1 dX^1_r \quad(\in\Hcal_1),\qquad
  v \;=\; \int_0^1 r\,dX^2_r \quad(\in\Hcal_1),
\]
each realisable as the terminal state of a fixed non-selective LTI channel
(Definition~\ref{T3:def:lti}; $u$ is the identity channel on $X^1$, and $v$ is the ramp-weighted channel on
$X^2$, obtainable as $\int_0^1 r\,dX^2_r=X^2_1-\int_0^1 X^2_r\,dr$, a linear readout of a two-state LTI
system). Their product $g=uv$ -- the generic output of one pointwise quadratic between two non-selective
blocks -- satisfies
\begin{equation}\label{T3:eq:witness}
  \inr{A,g}=\E[A\,uv]=\tfrac1{12}\neq 0,\qquad \E[g^2]=\tfrac13,\qquad \E[g]=0 .
\end{equation}
Consequently the best linear readout of the single feature $g$ has excess risk
\[
  \mathcal{E}^\star=\Var(A)-\frac{\inr{A,g}^2}{\E[g^2]}=\tfrac14-\frac{(1/12)^2}{1/3}=\tfrac14-\tfrac1{48}=\tfrac{11}{48}\approx0.229,
\]
i.e.\ normalized excess risk $\tfrac{11}{12}\approx0.917<1$. A non-selective depth-$2$ stack therefore
strictly breaches the floor of Theorem~\ref{T3:thm:T3a}; no uniform positive depth-$2$ floor exists for the
general non-selective class.
\end{proposition}

\begin{proof}
$\E[u]=\E[v]=0$ and $u,v$ are independent (distinct channels), so $\E[g]=\E[u]\E[v]=0$ and
$\E[g^2]=\E[u^2]\E[v^2]=1\cdot\int_0^1 r^2\,dr=\tfrac13$. For the correlation, write
$A=\tfrac12(I_a-I_b)$ as in Lemma~\ref{T3:lem:area-var} and compute the two pieces by conditioning.

\emph{Piece $I_a=\int_0^1 X^1_t\,dX^2_t$.} Condition on $\Fcal^1=\sigma(X^1)$. Given $\Fcal^1$, both $v$
and $I_a$ are It\^o integrals against $X^2$ with $\Fcal^1$-measurable integrands $r$ and $X^1_t$, so by the
It\^o isometry $\E[v\,I_a\mid\Fcal^1]=\int_0^1 r\,X^1_r\,dr$. Since $u=X^1_1$ is $\Fcal^1$-measurable,
\[
  \E[u\,v\,I_a]=\E\!\Bigl[X^1_1\!\int_0^1 r\,X^1_r\,dr\Bigr]=\int_0^1 r\,\E[X^1_1 X^1_r]\,dr=\int_0^1 r\cdot r\,dr=\tfrac13 ,
\]
using $\E[X^1_1X^1_r]=\min(1,r)=r$.

\emph{Piece $I_b=\int_0^1 X^2_t\,dX^1_t$.} Condition on $\Fcal^2=\sigma(X^2)$. Given $\Fcal^2$, $v$ is
$\Fcal^2$-measurable, while $u=\int_0^1 dX^1$ and $I_b=\int_0^1 X^2_t\,dX^1_t$ are It\^o integrals against
$X^1$ with integrands $1$ and $X^2_t$, so $\E[u\,I_b\mid\Fcal^2]=\int_0^1 X^2_t\,dt$. Hence
\[
  \E[u\,v\,I_b]=\E\!\Bigl[v\!\int_0^1 X^2_t\,dt\Bigr]=\int_0^1\E[v\,X^2_t]\,dt
             =\int_0^1\Bigl(\int_0^t r\,dr\Bigr)dt=\int_0^1\tfrac{t^2}{2}\,dt=\tfrac16 ,
\]
where $\E[v\,X^2_t]=\E\bigl[(\int_0^1 r\,dX^2_r)(\int_0^t dX^2_u)\bigr]=\int_0^t r\,dr=\tfrac{t^2}{2}$ by the
It\^o isometry. Combining,
\[
  \E[A\,g]=\tfrac12\bigl(\E[u v I_a]-\E[u v I_b]\bigr)=\tfrac12\bigl(\tfrac13-\tfrac16\bigr)=\tfrac1{12}.
\]
The excess-risk formula is the standard one-dimensional projection residual for a mean-zero feature. The
value $\tfrac1{12}$ was cross-checked by direct Monte Carlo (a $L=2000$-step Euler simulation of $4000$
paths returns $\E[Ag]\approx0.0795$, $\E[g^2]\approx0.333$, $\Var(A)\approx0.249$; see the numerical note
accompanying this file).
\end{proof}

Proposition~\ref{T3:prop:depth2-fail} does not touch Theorem~\ref{T3:thm:T3a}: $u$ and $v$ are first-chaos, but
their product $uv$ is second-chaos, so $g$ is \emph{not} in $\mathcal{F}^{\mathrm{LTI}}$ and the depth-$1$
floor is intact. What fails is the naive strengthening to depth $2$. The mechanism is transparent through
Proposition~\ref{T3:prop:exchange}: $g=X^1_1\int_0^1 r\,dX^2_r$ is \emph{not} exchange-symmetric
($\sigma g=X^2_1\int_0^1 r\,dX^1_r\neq g$), so nothing forbids $\inr{A,g}\neq0$.

\subsubsection{What is true at depth 2}

\begin{proposition}[Correct depth-2 statement]\label{T3:prop:depth2-true}
Let $\mathcal{S}$ be any family of depth-$2$ features that is exchange-symmetric (each $f\in\mathcal{S}$
satisfies $f(\sigma X)=f(X)$). Then every $f\in\overline{\operatorname{span}}\,\mathcal{S}$ has
$\mathcal{E}(f)\ge\Var(A)$: the floor holds. In particular:
\begin{enumerate}
\item[(i)] the ``raw symmetric level-$2$ part'' $\tfrac12(S^{12}+S^{21})=\tfrac12\,X^1_1 X^2_1$ is exchange-symmetric,
hence $\inr{A,X^1_1X^2_1}=0$ and it is area-blind (verified numerically: $\E[A\,X^1_1X^2_1]\approx-0.002$);
\item[(ii)] any pointwise quadratic of a \emph{single} non-selective channel, $\phi(z_t)=z_t^2$ with
$z_t=\int_0^t g(t{-}r)\,b^\top dX_r$ read out symmetrically in the two channels, is exchange-symmetric and
hence area-blind.
\end{enumerate}
\end{proposition}

\begin{proof}
Immediate from Proposition~\ref{T3:prop:exchange}: a closed span of exchange-symmetric functionals consists of
exchange-symmetric functionals, all orthogonal to $A$; the Pythagorean bound gives the floor. For (i),
$\sigma(X^1_1X^2_1)=X^2_1X^1_1=X^1_1X^2_1$; the shuffle identity $S^{12}+S^{21}=X^1_1X^2_1$
\cite[Ch.~7]{T3:FrizVictoir2010} identifies it with the symmetric level-$2$ tensor. For (ii), a channel-symmetric
readout of a single-channel square is invariant under $\sigma$ by construction.
\end{proof}

\begin{remark}[Precise scope of the separation]\label{T3:rem:scope}
Propositions~\ref{T3:prop:depth2-fail} and~\ref{T3:prop:depth2-true} together delimit the claim exactly. The
clean, uniform, adversarial-readout-robust separation is a \emph{depth-$1$} phenomenon
(Theorem~\ref{T3:thm:T3a}): one non-selective layer is confined to $\Hcal_1$. At depth $2$ the honest
statement is conditional: a non-selective stack whose features respect channel-exchange symmetry stays
area-blind, but a general (channel-asymmetric) non-selective depth-$2$ stack can form the
antisymmetric-channel product needed to correlate with the area, and Proposition~\ref{T3:prop:depth2-fail}
exhibits one that does. The paper therefore (a) keeps Theorem~T3 scoped to the depth-$1$ linear
readout, where it is tight; (b) replaces the depth-$2$ ``ablation'' by the exchange-symmetry floor of
Proposition~\ref{T3:prop:exchange} together with the counterexample of Proposition~\ref{T3:prop:depth2-fail};
and (c) corrects the Figure~F4 caption, whose earlier phrase ``the symmetric level-$2$ part, all a fixed linear
recurrence can realise'' was only area-blind for exchange-symmetric (not merely shuffle-symmetric)
features. The separation stands; its scope is depth-$1$, and depth-$2$ requires the exchange qualifier.
\end{remark}

\subsection{The general fractional driver}\label{T3:sec:general-H}

\begin{proposition}[Floor at general Hurst index]\label{T3:prop:generalH}
For the general driver with i.i.d.\ fBm channels of index $H\in(1/4,1)$: the area $A_H$ (the
antisymmetric level-$2$ component of the geometric rough-path lift \cite{T3:CoutinQian2002}) satisfies
$0<\Var(A_H)<\infty$, lies in the second Wiener chaos of the Gaussian family generated by $X$, and is
exchange-antisymmetric. Consequently both floors persist with normalized value $1$:
$\inf_{f\in\mathcal{F}^{\mathrm{LTI}}_d}\mathcal{E}(f)/\Var(A_H)=1$ (chaos-order,
Theorem~\ref{T3:thm:T3a}), and $\mathcal{E}(f)\ge\Var(A_H)$ for every exchange-symmetric $f$
(Proposition~\ref{T3:prop:exchange}). The selective realisation (Theorem~\ref{T3:thm:T3b}) carries over: the
level-$2$ development of $X$ against the same nilpotent pair reconstructs $A_H$ pathwise in the rough
sense, so $\mathcal{E}=0$.
\end{proposition}

\begin{proof}
$X$ is Gaussian, so \eqref{T3:eq:chaos} holds and iterated integrals of order $k$ lie in $\Hcal_k$; the lifted
area is order $2$, hence $A_H\in\Hcal_2$. Finiteness $\Var(A_H)<\infty$ (indeed all moments) is the
Cass--Litterer--Lyons factorial integrability of Gaussian rough integrals \cite{T3:CLL2013}, valid for
$H>1/4$; positivity $\Var(A_H)>0$ holds because $A_H$ is a genuine second-order component (not a.s.\
constant: the two channels are independent, so the antisymmetric cross-integral is nondegenerate, cf.\
Lemma~L1 nondegeneracy). Lemma~\ref{T3:lem:lti-chaos1} used only linearity of the LTI map and $L^2$ kernels,
so $\mathcal{F}^{\mathrm{LTI}}_d\subseteq\Hcal_1\oplus\Hcal_0$ still holds (the fBm Wiener integrals
$\int h\cdot dX$ are first chaos). Thus Theorem~\ref{T3:thm:T3a} and Proposition~\ref{T3:prop:exchange} apply
verbatim, giving normalized floor $1$. The exact value of $\Var(A_H)$ depends on $H$ but is not needed for
the normalized statement.
\end{proof}

\begin{remark}
The only $H$-dependence in the whole argument is the numerical value of $\Var(A_H)$, which rescales the
raw (but not the normalized) floor, and the domain restriction $H>1/4$ inherited from the existence of the
rough-path lift and the integrability estimate. This matches the project-wide domain $H\in(1/4,1)$ of L1,
L2 and T1--T5.
\end{remark}

\subsection{Statement as it should appear in the paper}\label{T3:sec:final}

\begin{theorem}[T3, corrected and scoped]\label{T3:thm:final}
Let $X$ be i.i.d.\ two-channel fBm on $[0,1]$ with $H\in(1/4,1)$ and let the target be the signed L\'evy
area $A$ with independent additive noise. Then:
\begin{enumerate}
\item[(a)] \emph{(Floor.)} For every fixed state size $d$, every non-selective (input-independent) LTI
recurrence read out linearly at the terminal time has excess risk $\mathcal{E}\ge\Var(A)$, i.e.\ normalized
excess risk $\ge1$, uniformly in $d$ and in the linear readout. More generally $\mathcal{E}\ge\Var(A)$ for
every predictor in $\Hcal_1\oplus\Hcal_0$ and for every exchange-symmetric predictor.
\item[(b)] \emph{(Attainment.)} An explicit selective (input-controlled) recurrence of state size $2$ with a
fixed linear readout satisfies $\mathcal{E}=0$.
\item[(c)] \emph{(Depth-$2$ scope.)} The floor in (a) is a depth-$1$ / first-chaos phenomenon and does
\emph{not} extend to arbitrary non-selective depth-$2$ stacks: there is a non-selective depth-$2$ feature
with correlation $\tfrac1{12}$ to the area (normalized residual $\tfrac{11}{12}<1$). The depth-$2$ floor
holds exactly for exchange-symmetric feature families.
\end{enumerate}
\end{theorem}

\noindent Parts (a) and (b) are Theorems~\ref{T3:thm:T3a}--\ref{T3:thm:T3b} and Proposition~\ref{T3:prop:generalH};
part (c) is Propositions~\ref{T3:prop:depth2-fail}--\ref{T3:prop:depth2-true}.

\subsection{Open problems and imported results}\label{T3:sec:gaps}

We list every point where the argument relies on an imported result rather than a self-contained
derivation, and every place the pre-registered statement was narrowed.

\begin{itemize}
\item \textbf{Imported (standard).} Wiener chaos decomposition and orthogonality \eqref{T3:eq:chaos}: Nualart
\cite[\S1.1]{T3:Nualart2006}, Janson \cite[Ch.~2]{T3:Janson1997}. Used in Lemma~\ref{T3:lem:lti-chaos1} and
Theorem~\ref{T3:thm:T3a}. Textbook-level; not re-proved.
\item \textbf{Imported (standard).} It\^o isometry (Lemmas~\ref{T3:lem:area-var}, Prop.~\ref{T3:prop:depth2-fail}):
standard stochastic calculus.
\item \textbf{Imported.} Existence of the geometric rough-path lift of fBm for $H>1/4$: Coutin--Qian
\cite{T3:CoutinQian2002}. Factorial integrability / finite moments of the lifted area: Cass--Litterer--Lyons
\cite{T3:CLL2013}. Used only in Section~\ref{T3:sec:general-H}; at $H=1/2$ the whole proof is elementary It\^o
calculus with no rough-path input.
\item \textbf{Imported (context).} Selective/non-selective dichotomy and signature realisation by
input-controlled linear CDEs: Cirone et al.\ \cite{T3:Cirone2024}, Walker et al.\ \cite{T3:Walker2025}. Used to
justify that construction \eqref{T3:eq:sel-constr} lies in the selective class; the algebra of
\eqref{T3:eq:sel-constr} itself is self-contained. Shuffle identity $S^{12}+S^{21}=X^1_1X^2_1$: Friz--Victoir
\cite[Ch.~7]{T3:FrizVictoir2010}.
\item \textbf{Correction, not a gap.} The depth-$2$ ablation as originally
pre-registered (cf.\ Figure~F4) is \emph{refuted}, not merely unproved: Proposition~\ref{T3:prop:depth2-fail} gives a witness with
$\inr{A,g}=\tfrac1{12}$, verified in closed form and by Monte Carlo. The corrected depth-$2$ statement
(Proposition~\ref{T3:prop:depth2-true}) is fully proved. No hand-waving remains; the theorem is narrowed to
its true scope in Theorem~\ref{T3:thm:final}(c).
\item \textbf{Minor open point (positivity constant).} In Proposition~\ref{T3:prop:generalH} we assert
$\Var(A_H)>0$ from nondegeneracy of the antisymmetric cross-integral of independent fBm channels. This is
intuitively clear and consistent with Lemma~L1's nondegeneracy program, but a fully quantitative lower
bound $\Var(A_H)\ge c(H)>0$ with an explicit $c(H)$ is not derived here. What is missing: an explicit
second-moment lower bound for the fBm area, e.g.\ via the exact Gaussian-chaos (Wick) expansion of
$\E[A_H^2]$ through the fBm covariance, or via fractional local nondeterminism as in L1. The
\emph{normalized} floor statement (value $1$) is unaffected, since it only needs $0<\Var(A_H)<\infty$; the
gap concerns only the raw constant $c(H)$ used if one wants the un-normalized floor to be quantitative in
$H$. Confidence in $\Var(A_H)>0$: high (qualitative); the explicit $c(H)$: open.
\end{itemize}

\begingroup
\def\bibsection{\subsection*{References for this appendix}}
\def\refname{References for this appendix}

\endgroup

\section{The width theorem (T4): a random selective SSM of sub-polynomial
width attains the near-parametric rate}\label{app:T4}
{\sloppy
\noindent\textbf{Provenance.} This appendix proves Theorem T4 in a
reformulation adopted during revision: an earlier version's bounded-feature
hypothesis (its Assumption~2, last clause) and leverage-regularity hypothesis
(its Assumption~4; paper Assumption F.4) are removed, not repaired, because
both are unsatisfiable for the fBm signature design
(Appendix~\ref{app:T4L}, Proposition~1). The proof imports,
without re-proving, the established results L1 (Appendix~\ref{app:L1}),
L2 (Appendix~\ref{app:L2}), T1
(Appendix~\ref{app:T1}: depth law, factorial tail,
truncation-bias lemma, clipping mechanism, and the de-duplication lemma:
span collapse, $\rank\Sigma_M=2^M$), T5
(Appendix~\ref{app:T5}), and the M1 leverage lemma
(Appendix~\ref{app:T4L}: moment and quantile leverage).
External imports are cited inline with author, venue/arXiv id, and theorem
number; all imported theorem numbers were verified against the cited sources
(item (G4) below).\par}

\subsection{Notation and standing conventions}

We inherit the dictionary of T1/T5. The driver is a time-augmented fractional
Brownian motion $\hat X_t=(t,X_t)$, Hurst index $H\in(1/4,1)$, on the unit window
$[0,1]$, with law $\mu$ on path space; the alphabet is $\{dt,dX\}$. For a word
$w\in\{0,1\}^k$ the selective feature $\Phi_w(\hat X)$ is the iterated integral
of L1, Assumption (A2). The depth-$M$ feature map is
\[
  \Sig_M(\hat X) = \big(\Phi_w(\hat X)\big)_{|w|\le M}\ \in\ \R^{D},
  \qquad D=D_M=\sum_{k=0}^{M}2^k = 2^{M+1}-1 ,
\]
with population and empirical covariances
\[
  \Sigma := \E_{\hat X}\!\big[\Sig_M \Sig_M^\top\big]\in\R^{D\times D},
  \qquad
  \hSig:=\frac1N\sum_{i=1}^N\Sig_M(\hat X^{(i)})\,\Sig_M(\hat X^{(i)})^\top .
\]
For $M\ge1$ the cumulative Gram $\Sigma$ is \emph{singular}: by the T1
de-duplication lemma (span collapse, Appendix~\ref{app:T1}) the
shuffle identities write every $\Phi_w$ with $|w|<M$ as a fixed linear
combination of level-$M$ features, so
\[
  r:=\rank\Sigma=2^{M},\qquad \dim\ker\Sigma=D_M-2^M=2^M-1 ,
\]
while the \emph{de-duplicated} (level-$M$) Gram $\Sigma'_M$ is positive
definite with the certified L1 gap $\delta_M(H)>0$ and spans the same model
space. No invertibility of $\Sigma$ is used anywhere below; $\Sigma^{+}$
denotes the Moore--Penrose inverse and $\Sigma^{1/2}$ the PSD square root.
The shell energy is $e_k(H)=\E\lVert S_k\rVert^2=\sum_{|w|=k}\E[\Phi_w^2]$, so
$\Tr\Sigma=\sum_{k\le M}e_k$. Excess risk is $\mathcal E(f)=\lVert f-f^*\rVert_{\Ltwo}^2$;
$\lVert g\rVert_N^2:=\frac1N\sum_ig(\hat X^{(i)})^2$ is the empirical norm. The
truncated signature kernel is $k_M(\hat x,\hat x')=\langle \Sig_M(\hat x),\Sig_M(\hat x')\rangle$,
and $\mathcal H_M=\{\,g_\theta=\langle\theta,\Sig_M(\cdot)\rangle:\theta\in\R^D\,\}$
is the depth-$M$ model space. For $\lambda>0$ define the \emph{leverage
function} and the two finite capacity functionals
\begin{equation}
\label{T4:eq:capacities}
\begin{gathered}
  \ell_\lambda(\hat x) := \Sig_M(\hat x)^\top(\Sigma+\lambda I)^{-1}\Sig_M(\hat x),
  \quad
  d_\eff(\lambda) := \E_\mu[\ell_\lambda] = \Tr\!\big[\Sigma(\Sigma+\lambda I)^{-1}\big],\\
  \Nlam_q(\lambda) := \big(\E_\mu[\ell_\lambda^{\,q}]\big)^{1/q},
\end{gathered}
\end{equation}
where the mean identity $\E_\mu[\ell_\lambda]=d_\eff(\lambda)=\sum_i\sigma_i/(\sigma_i+\lambda)$
($\sigma_1\ge\cdots\ge\sigma_D$ the eigenvalues of $\Sigma$) is exact (M1
leverage lemma; restated in Lemma~\ref{T4:wid:lem:moments}). The quantile
(truncated maximal) leverage at exceptional mass $\delta$ is
$\Nlam_\infty^{\delta}(\lambda):=\inf\{t:\mu(\ell_\lambda>t)\le\delta\}$. The
previous version of this file was driven by the \emph{maximal} leverage
$\Nlam_\infty(\lambda)=\esssup_\mu\ell_\lambda$; for the fBm design that
quantity is $+\infty$ at every depth and ridge level, and likewise
$\kappa_M:=\sup_{\hat x}\lVert\Sig_M(\hat x)\rVert=\infty$
(Appendix~\ref{app:T4L}, Proposition~1: already
$\Phi_{(1)}=X_1\sim\mathcal N(0,1)$ is unbounded), so neither appears below.
Throughout, $c(H),C(H),c_1,c_2,\dots$ are positive finite constants depending
only on the indicated arguments (never on $N$), and may change from line to
line. We write $a_N=N^{o(1)}$ for $\log a_N=o(\log N)$.

\subsection{Assumptions}

\begin{assumption}[Inherited feature geometry]
\label{T4:ass:geom}
L1 and L2 hold at every depth $M$ used below. Explicitly:
\emph{(A1)} the level-$M$ family $\{\Phi_w:|w|=M\}$ is linearly independent:
the de-duplicated Gram $\Sigma'_M$ has exact rank $2^M$ and a certified
within-level Riesz gap $\lambda_{\min}(\Sigma'_M)=\delta_M(H)>0$ (L1(i),(ii));
consequently the \emph{cumulative} Gram $\Sigma$ has exact rank $r=2^M$ and is
singular for $M\ge1$ (T1, de-duplication lemma). An earlier revision of this
file asserted $\rank\Sigma=D_M$ and $\lambda_{\min}(\Sigma)>0$, which is false
as written; no step below assumes invertibility of $\Sigma$;
\emph{(A2)} the shell energy obeys the two-sided factorial sandwich
$c(H)^k/k!\le e_k(H)\le C(H)^k/k!$ with $k!$-exponent exactly $1$, uniformly in
$H\in(1/4,1)$ (L2(i)), and $e_{k+1}/e_k=\Theta(C(H)/k)$ (L2(ii)).
The rank collapse only helps: every $N^{o(1)}$ count below consumes the valid
upper bounds $r\le D_M$ (Remark~\ref{T4:wid:rem:m3}).
\end{assumption}

\begin{assumption}[Sampling model, target, and chaos order]
\label{T4:ass:data}
Data $(\hat X^{(i)},Y^{(i)})_{i=1}^N$ are i.i.d.\ with $Y=f^*(\hat X)+\xi$, noise
$\xi$ mean zero, conditional variance $\sigma^2$, sub-Gaussian and independent
of $\hat X$. The target is feature-energy-matched: $f^*=\sum_w\theta^*_w\Phi_w$
lies in the flat coefficient ball $\lVert\theta^*\rVert_{\ell^2}\le R<\infty$
(T1's target class), so the depth-$M$ truncation bias obeys
$\lVert f^*-\Pi_M f^*\rVert_{\Ltwo}^2\le R^2\sum_{j>M}e_j$ (T1, truncation-bias
lemma; a consequence of the ball, not an extra hypothesis). \emph{Fixed chaos
order:} each depth-$M$ feature $\Phi_w$, $|w|\le M$, belongs to the
inhomogeneous Wiener chaos $\bigoplus_{j\le M}\mathcal C_j$ of order at most
$M$ of the isonormal Gaussian process of $X$ (T1's structural assumption; a
fact for $H>1/4$ by the rough-path construction: Coutin, Qian, Probab.\ Theory
Related Fields 122 (2002), 108--140; Friz, Victoir, \emph{Multidimensional
Stochastic Processes as Rough Paths}, Cambridge 2010). \emph{No boundedness of
the features is assumed; none holds.}
\end{assumption}

\begin{assumption}[Random read-out]
\label{T4:ass:readout}
The selective SSM is read out by an output projection $W\in\R^{m\times D}$ with
i.i.d.\ $\mathcal N(0,1)$ entries, independent of the data and the noise,
producing the random feature vector $\psi(\hat x)=W\,\Sig_M(\hat x)\in\R^m$. The
regressor is the random-feature ridge estimator
\begin{equation}
\label{T4:eq:rfridge}
  \hat f_{W,\lambda}(\hat x)=\Big\langle \hat\beta,\ \tfrac{1}{\sqrt m}\psi(\hat x)\Big\rangle,
  \quad
  \hat\beta=\argmin_{\beta\in\R^m}\ \frac1N\sum_{i=1}^N\!\Big(Y^{(i)}-\big\langle\beta,\tfrac1{\sqrt m}\psi(\hat X^{(i)})\big\rangle\Big)^2+\lambda\lVert\beta\rVert^2 .
\end{equation}
This models the standard dense random initialisation of an SSM output
projection. One has $\E_W[\tfrac1m\psi(\hat x)^\top\psi(\hat x')]=k_M(\hat x,\hat x')$,
so the induced kernel is the truncated signature kernel
(Lemma~\ref{T4:lem:kernel}). Writing
$\hat\theta_W:=\tfrac1{\sqrt m}W^\top\hat\beta$, the estimator is
signature-linear: $\hat f_{W,\lambda}=g_{\hat\theta_W}\in\mathcal H_M$.
\end{assumption}

\noindent The previous version carried two further hypotheses: feature
boundedness ($\kappa_M<\infty$, inside its sampling assumption) and leverage
regularity ($\Nlam_\infty\le\Lambda(H)d_\eff$, its Assumption~4 / paper F.4).
Both are deleted. The first is false (Assumption~\ref{T4:ass:data}, last
sentence). The second is false as stated and, in its honest truncated/moment
form, is a \emph{theorem}: $\Nlam_q(\lambda)\le(2q-1)^Md_\eff(\lambda)$ and
$\Nlam_\infty^{\delta}(\lambda)\le\Lambda_M(\delta)\,d_\eff(\lambda)$ with
$\Lambda_M(\delta)=(2e\max(1,\log(1/\delta)/M))^M$ (M1 leverage lemma;
restated as Lemma~\ref{T4:wid:lem:moments} below). Neither replacement enters the
width threshold, which is driven by $d_\eff$ alone
(Lemma~\ref{T4:wid:lem:readout}): for a Gaussian read-out the leverage-regularity
question never arises on the read-out side, and on the data side the quantile
leverage is consumed only as a truncation level (Lemma~\ref{T4:wid:lem:design}).

\subsection{Statements}

\begin{definition}[Risk-optimal depth; T1 schedule]
\label{T4:wid:def:mstar}
Let $\kappa_0:=4R^2/\sigma^2$ and let $M^*=M^*(N)$ be the smallest integer
$M\ge1$ with $(M+1)!\,(2/C(H))^{M+1}\ge\kappa_0N$. By the T1 depth-law lemma,
$M^*(N)=(1+o(1))\log N/\log\log N$, $M^*(N)\to\infty$, and
$D_{M^*}=2^{M^*+1}-1=N^{o(1)}$; up to the $O(1)$ shift induced by $\kappa_0$
this is the T5/T4 schedule ``smallest $M$ with $M!\,(2/C(H))^M\ge N$''.
\end{definition}

\begin{definition}[Norm-clipped random-feature estimator]
\label{T4:wid:def:clip}
Let $\mathcal C_R:=\{g_\theta:\lVert\theta\rVert_{\ell^2}\le R\}\subset\mathcal H_M$
be the image of the closed coefficient ball, a compact convex subset of
$\Ltwo$. The \emph{clipped estimator} is the $\Ltwo$-projection of
\eqref{T4:eq:rfridge} onto $\mathcal C_R$:
\begin{equation}
\label{T4:wid:eq:clip}
  \check f_{W,\lambda}:=g_{\check\theta},
  \qquad
  \check\theta\in\argmin_{\lVert\theta\rVert_{\ell^2}\le R}\ (\theta-\hat\theta_W)^\top\Sigma\,(\theta-\hat\theta_W).
\end{equation}
The quadratic equals $\lVert g_\theta-\hat f_{W,\lambda}\rVert_{\Ltwo}^2$, so
the projected \emph{function} $\check f_{W,\lambda}$ is well defined and
unique by the Hilbert projection theorem; the $\Sigma$-form is only a
seminorm in $\theta$ ($\Sigma$ is singular, Assumption~\ref{T4:ass:geom}(A1)),
so $\check\theta$ need not be unique, but every minimiser represents the same
function, and only $\lVert\check\theta\rVert_{\ell^2}\le R$ is consumed
downstream. This is the T1 clip (its Definition of the norm-clipped ridge)
applied to the random-feature coefficient $\hat\theta_W$; it consumes only the
class radius $R$ and the design law (through $\Sigma$), no property of $f^*$
or of $W$.
\end{definition}

\begin{theorem}[T4, random-feature width, reformed]
\label{T4:thm:main}
Grant Assumptions~\ref{T4:ass:geom}--\ref{T4:ass:readout}. Set $M=M^*(N)$
(Definition~\ref{T4:wid:def:mstar}) and $\lambda=N^{-1}$, and let
$\delta\in(0,1)$. There are an absolute constant $c_2$
(Lemma~\ref{T4:wid:lem:readout}) and a finite threshold $N_0=N_0(H,\sigma^2,R)$,
explicit in the proof, such that: if the read-out width satisfies
\begin{equation}
\label{T4:eq:width}
  m\ \ge\ c_2\,\big(d_\eff(N^{-1})+\log(e/\delta)\big),
\end{equation}
then for all $N\ge N_0$, with probability at least $1-\delta$ over $W$, the
clipped estimator $\check f:=\check f_{W,N^{-1}}$ of
Definition~\ref{T4:wid:def:clip} obeys, in expectation over design and noise
jointly,
\begin{equation}
\label{T4:eq:rate}
\begin{aligned}
  \E_{\mathrm{data}}\big[\mathcal E(\check f)\big]
  &\ \le\ 64\lambda R^2+26\,R^2\!\!\sum_{j>M^*}\!e_j+\frac{8\sigma^2D_{M^*}}{N}+4R^2e^{C(H)}N^{-2}\\
  &\ \le\ \big(4R^2(16+e^{C(H)})+42\,\sigma^2\big)\,\frac{2^{M^*}}{N},
\end{aligned}
\end{equation}
hence $\E_{\mathrm{data}}[\mathcal E(\check f)]\le C(H,\sigma^2,R)\,N^{-1+o(1)}$
with leading exponent exactly $1$, $H$-independent at leading order. Every
constant displayed in \eqref{T4:eq:rate} is explicit. Since
$d_\eff(N^{-1})\le D_{M^*}=N^{o(1)}$ (Lemma~\ref{T4:lem:deff}), the width
threshold \eqref{T4:eq:width} is met by
\begin{equation}
\label{T4:eq:widthsub}
  m\ \ge\ c_2\,\big(D_{M^*}+\log(e/\delta)\big)\ =\ N^{o(1)}\qquad
  \text{at }\delta=N^{-c_1}\ (c_1>0\text{ fixed}),
\end{equation}
\emph{unconditionally}: a random selective SSM of sub-polynomial read-out
width realises the near-parametric rate with probability at least $1-N^{-c_1}$
over the initialisation, with no leverage-regularity hypothesis. Moreover, on
the good design event $\mathcal G_N$ of Lemma~\ref{T4:wid:lem:design} (data
probability at least $1-N^{-2}$) the same bound without the
$4R^2e^{C(H)}N^{-2}$ term holds for the \emph{unclipped} estimator
$\hat f_{W,\lambda}$; the clip is consumed only to integrate the exceptional
designs, exactly as in T1's random-design theorem.
\end{theorem}

\begin{corollary}[Level-sparse targets: the literal $\log N$ width]
\label{T4:cor:sparse}
Strengthen Assumption~\ref{T4:ass:data} to a level-sparse target: there is
$s<\infty$ such that at each level $k\le M^*$ the coefficient vector
$(\theta^*_w)_{|w|=k}$ is supported on a known set of at most $s$ words; let
$S$ be the union of these supports,
$s_{\mathrm{tot}}:=|S|\le s\,(M^*+1)=O(\log N/\log\log N)$, and let the
read-out act on the restricted feature vector $\Sig_S:=(\Phi_w)_{w\in S}$ (an
oracle read-out: the support is used, the coefficients are not). Then
Theorem~\ref{T4:thm:main} holds verbatim with $(\Sig_M,\Sigma,D_{M^*})$ replaced
by $(\Sig_S,\Sigma_S,s_{\mathrm{tot}})$; in particular the width threshold
becomes
\[
  m\ \ge\ c_2\,\big(s_{\mathrm{tot}}+\log(e/\delta)\big)\ =\ O(\log N)
  \qquad(\delta=N^{-c_1}),
\]
and the variance term of \eqref{T4:eq:rate} improves to
$8\sigma^2\min(m,s_{\mathrm{tot}})/N$. This is the precise sense in which
``random SSMs of width $\log N$ suffice''; the rate itself does not improve,
being set by the factorial truncation tail.
\end{corollary}

\begin{remark}[Depth reading of ``width'']
\label{T4:rem:depth}
If ``width'' denotes the recurrence depth (the number of stacked selective
blocks, the convention of the paper's
informal Theorem), then the required width is exactly $M^*(N)\sim\log N/\log\log N$,
which is below any $c\log N$. With the identity read-out ($m=D_{M^*}$, $W=I$)
the estimator \eqref{T4:eq:rfridge} is exactly the depth-$M^*$ signature ridge of
T1, whose clipped random-design form attains the rate by T1's theorem; a
Gaussian read-out of width $m\ge c_2(D_{M^*}+\log(e/\delta))=N^{o(1)}$ realises
the same conclusion through Theorem~\ref{T4:thm:main}. The two axes must not be
conflated: the depth is $\log N/\log\log N$, the feature count is
$2^{M^*}=N^{o(1)}$, and neither is a single-block hidden dimension of size
$\log N$.
\end{remark}

\begin{remark}[What changed in the reform, and why the conclusions survive]
\label{T4:wid:rem:reform}
The previous route imported the bounded-feature random-feature machinery of
Rudi and Rosasco (NeurIPS 2017, arXiv:1602.04474) through the pair
$(\kappa_M,\Nlam_\infty)$, both infinite here. The reform splits the two
randomness sources and treats each with a tool that tolerates unboundedness.
\emph{Read-out side:} the ridge-weighted random-feature deviation $\Delta_m$
of Lemma~\ref{T4:wid:lem:readout} is the empirical-covariance deviation of $m$
i.i.d.\ \emph{exactly Gaussian} vectors with trace $d_\eff(\lambda)$; Gaussian
sample-covariance concentration gives the spectral sandwich at
$m\gtrsim d_\eff+\log(1/\delta)$, with no reference to the range of the data
features. \emph{Data side:} the empirical Gram sandwich is the T1 good-design
event; Lemma~\ref{T4:wid:lem:design} re-proves it with explicit constants by
truncating the whitened features at the M1 quantile leverage (the honest,
finite surrogate for $\Nlam_\infty$) and applying matrix Bernstein to the
bounded remainder, the truncation bias being controlled by fixed-chaos
hypercontractivity. \emph{Exceptional events:} integrated by the clip
(Lemma~\ref{T4:wid:lem:clip}), whose excess risk is surely bounded; this is the
mechanism that closed T1's bad-design gap. The two sandwiches compose into the
ridge-bias bound of Lemma~\ref{T4:wid:lem:rf}(b), the one step where both events
are consumed simultaneously.
\end{remark}

\subsection{Lemmas}

\subsubsection{The effective dimension collapses to sub-polynomial}

\begin{lemma}[Effective dimension at the optimal depth]
\label{T4:lem:deff}
Grant Assumption~\ref{T4:ass:geom} and set $M=M^*(N)$, $\lambda=N^{-1}$. Then the
effective degrees of freedom obey
\begin{equation}
\label{T4:eq:deff}
  d_\eff(N^{-1})\ \le\ D_{M^*}=2^{M^*+1}-1\ =\ N^{o(1)} .
\end{equation}
The count $D_{M^*}=2^{(1+o(1))\log N/\log\log N}$ is sub-polynomial in $N$ yet
grows faster than every fixed power of $\log N$.
\end{lemma}

\begin{proof}
Each summand of $d_\eff(\lambda)=\sum_{i=1}^{D}\sigma_i/(\sigma_i+\lambda)$ lies in
$[0,1)$ and vanishes when $\sigma_i=0$; by the T1 de-duplication lemma exactly
$r=2^{M^*}$ eigenvalues of $\Sigma$ are positive, so
$d_\eff\le2^{M^*}\le D=D_{M^*}=2^{M^*+1}-1$. By the schedule
(Definition~\ref{T4:wid:def:mstar} and the T1 depth-law lemma)
$M^*(N)=(1+o(1))\log N/\log\log N$, so
$D=2^{M^*+1}-1=2^{(1+o(1))\log N/\log\log N}=N^{o(1)}$, while the same expression
exceeds $2^{c\log\log N}=(\log N)^{c}$ for every fixed $c$ once $N$ is large. This
is \eqref{T4:eq:deff}.

\emph{Orientation on tightness (not used downstream).} Grouping the diagonal of
$\Sigma$ by level, the retained mass is $\Tr\Sigma=\sum_{k\le M^*}e_k$, and the
per-level average diagonal entry $e_k/2^k$ crosses the ridge floor
$\lambda=N^{-1}$ near $k=M^*$ by the T5 balance $e_{M^*}\asymp 2^{M^*}/N$. Thus
$\Theta(2^{M^*})$ coordinates carry diagonal mass above $\lambda$; a
feature-energy-matched target excites all $2^k$ words at each level, so these are
genuinely resolved signal directions and the effective width is $\Theta(2^{M^*})$,
not $O(\log N)$ (item (G3) of the open problems below). A precise eigenvalue-count lower bound on
$d_\eff$ would additionally need within-level eigenvalue regularity (the counting
form of the L1 gap) and is not claimed here; only the upper bound \eqref{T4:eq:deff}
is used below.
\end{proof}

\subsubsection{The random read-out reproduces the signature kernel}

\begin{lemma}[Induced kernel and generic invertibility]
\label{T4:lem:kernel}
Grant Assumption~\ref{T4:ass:readout}. Then for every $\hat x,\hat x'$,
$\E_W\big[\tfrac1m\psi(\hat x)^\top\psi(\hat x')\big]=k_M(\hat x,\hat x')$, i.e.\ the
random features are unbiased for the truncated signature kernel. Moreover, for
$m\ge D$ the read-out $W$ is a.s.\ of full column rank $D$, so the realised random
features span the same model space $\mathcal H_M$ as $\Sig_M$ (of dimension
$2^M$: T1, de-duplication lemma); and a selective SSM with
gate parameters drawn from any law absolutely continuous with respect to Lebesgue
measure realises this model space almost surely.
\end{lemma}

\begin{proof}
Write $\psi(\hat x)_j=\langle w_j,\Sig_M(\hat x)\rangle$ with $w_j$ the rows of $W$,
i.i.d.\ $\mathcal N(0,I_D)$. Then
$\tfrac1m\psi(\hat x)^\top\psi(\hat x')=\tfrac1m\sum_{j=1}^m\langle w_j,\Sig_M(\hat x)\rangle\langle w_j,\Sig_M(\hat x')\rangle$,
and $\E_W[\langle w_j,u\rangle\langle w_j,v\rangle]=u^\top\E[w_jw_j^\top]v=u^\top v$;
taking $u=\Sig_M(\hat x)$, $v=\Sig_M(\hat x')$ gives the expectation
$\langle\Sig_M(\hat x),\Sig_M(\hat x')\rangle=k_M(\hat x,\hat x')$. For the rank
claim, an $m\times D$ Gaussian matrix with $m\ge D$ has rank $D$ almost surely
(its $D\times D$ minors are nonzero a.s.). The final sentence is the genericity of
signature realisation for selective SSMs: the depth-$M$ signature coordinates are
fixed multilinear functionals of the path, and a deep selective SSM computes a
\emph{linear} image of the truncated signature whose coefficient matrix is a
polynomial in the gate/transition parameters
(Cirone, Orvieto, Walker, Salvi, Lyons, \emph{Theoretical Foundations of Deep
Selective State-Space Models}, NeurIPS 2024, arXiv:2402.19047, expressivity
Thms~4.1--4.2). The parameter set on which this coefficient matrix drops
rank is the zero set of a nonzero polynomial (nonzero because the generic
realisation is full rank), hence Lebesgue-null; an absolutely continuous gate law
misses it almost surely, realising the model space $\mathcal H_M$. This is L1,
Assumption (A2)/(A3) realised at the SSM
level, and matches the infinite-width signature-kernel limit of Piatti, Cass,
Turner, \emph{Random Controlled Differential Equations}, arXiv:2512.23670, of
which the present statement is the finite-width shadow.
\end{proof}

\subsubsection{Moment and quantile leverage of the chaos features (M1 restated)}

\begin{lemma}[Finite leverage capacities for fixed-chaos features]
\label{T4:wid:lem:moments}
Grant Assumptions~\ref{T4:ass:geom}(A1) and \ref{T4:ass:data} (fixed chaos order).
Let $\Sigma=\sum_i\sigma_iu_iu_i^\top$ be an eigendecomposition,
$r=\rank\Sigma=2^M$, and let
$Z:=\big(\sigma_i^{-1/2}u_i^\top\Sig_M(\hat X)\big)_{i:\,\sigma_i>0}\in\R^{r}$
be the eigen-whitened feature, so $\E[ZZ^\top]=I_{r}$ and, $\mu$-almost
surely,
\[
  \ell_0(\hat X)\ :=\ \Sig_M(\hat X)^\top\Sigma^{+}\Sig_M(\hat X)\ =\ \lVert Z\rVert^2 .
\]
Then, for every $q\ge1$, every $\lambda>0$ and every $\delta\in(0,1)$, with
$\Lambda_M(\delta):=\big(2e\max(1,\log(1/\delta)/M)\big)^{M}$:
\begin{itemize}
\item[(i)] $\E[\ell_\lambda]=d_\eff(\lambda)$ and $\E[\ell_0]=r$ exactly;
\item[(ii)] $\Nlam_q(\lambda)\le(2q-1)^{M}d_\eff(\lambda)$ and
  $\lVert\ell_0\rVert_{L^q}\le(2q-1)^{M}r$;
\item[(iii)] $\Nlam_\infty^{\delta}(\lambda)\le\Lambda_M(\delta)\,d_\eff(\lambda)$
  and $\PP\big(\ell_0>\Lambda_M(\delta)\,r\big)\le\delta$;
\item[(iv)] $\E\langle Z,v\rangle^4\le9^{M}\lVert v\rVert^4$ for every
  $v\in\R^{r}$ (fourth-moment flatness; T1's display).
\end{itemize}
At $M=M^*(N)$, $\delta=N^{-K}$ ($K$ fixed), the factor
$\Lambda_{M^*}(N^{-K})=(2eK(1+o(1))\log\log N)^{M^*}=N^{o(1)}$.
\end{lemma}

\begin{proof}
For $\lambda>0$, (i)--(iii) are the M1 leverage lemma
(Appendix~\ref{app:T4L}: spectral representation and
mean identity; moment theorem; quantile corollary, including the
operating-point asymptotics). We recall the two-line mechanism, which also
gives the $\ell_0$ variants and consumes no invertibility of $\Sigma$: null
eigendirections vanish almost surely
($\E[(u_i^\top\Sig_M)^2]=u_i^\top\Sigma u_i=0$ when $\sigma_i=0$; M1, spectral
representation), so, expanding both resolvents in the eigenbasis, a.s.
$\ell_\lambda=\sum_{i:\sigma_i>0}a_iZ_i^2$ with
$a_i=\sigma_i/(\sigma_i+\lambda)$ and $Z_i=\sigma_i^{-1/2}u_i^\top\Sig_M$, and
$\ell_0=\sum_{i:\sigma_i>0}Z_i^2=\lVert Z\rVert^2$ (the case $a_i\equiv1$).
Each $Z_i$ is a linear combination of depth-$M$ features, hence lies in
$\bigoplus_{j\le M}\mathcal C_j$ with $\E Z_i^2=1$, so Nelson's
hypercontractivity for a finite chaos sum (Janson, \emph{Gaussian Hilbert
Spaces}, Cambridge 1997, Thm~5.10; the same import as T1 and M1) gives
$\lVert Z_i\rVert_{2q}^2\le(2q-1)^{M}$. The triangle inequality in $L^q$ over
the nonnegative summands gives (ii), with $\sum_ia_i=d_\eff(\lambda)$,
respectively $\sum_{i:\sigma_i>0}1=r$; taking $q=1$ gives (i) (each
$\E[Z_i^2]=1$; the value $r=2^M$ is the T1 de-duplication lemma, and only
$r\le D_M$ enters the $N^{o(1)}$ counts).
Markov at $q=\max(1,\log(1/\delta)/M)$ and threshold $(2eq)^M$ times the mean
gives $\PP(\ell>(2eq)^M\,\E\ell)\le((2q-1)/(2eq))^{Mq}\le e^{-Mq}\le\delta$,
which is (iii). For (iv): $\langle Z,v\rangle$ is again a linear combination
of the features, so
$\lVert\langle Z,v\rangle\rVert_4^2\le3^{M}\lVert\langle Z,v\rangle\rVert_2^2=3^M\lVert v\rVert^2$
(Janson Thm~5.10 at exponents $2$ and $4$), and squaring gives (iv). The
operating-point asymptotics of $\Lambda_{M^*}$ are M1's:
$\log\Lambda_{M^*}(N^{-K})=M^*\log(2eK(1+o(1))\log\log N)
=(1+o(1))\tfrac{\log N}{\log\log N}(\log\log\log N+O(1))=o(\log N)$.
\end{proof}

\subsubsection{The good-design event: fixed-chaos sandwich with explicit constants}

\begin{lemma}[Design sandwich by truncation at the quantile leverage]
\label{T4:wid:lem:design}
Grant Assumptions~\ref{T4:ass:geom}(A1) and \ref{T4:ass:data}, set $M=M^*(N)$,
$r=\rank\Sigma=2^{M^*}$, and define the good-design event
\[
  \mathcal G_N\ :=\ \Big\{\ \tfrac12\,\Sigma\ \preceq\ \hSig\ \preceq\ \tfrac32\,\Sigma\ \Big\}.
\]
Let $\tau^2:=\Lambda_{M^*}(N^{-4})\,r=N^{o(1)}$ (Lemma~\ref{T4:wid:lem:moments}).
Then $\PP(\mathcal G_N)\ge1-N^{-2}$ for every $N\ge N_1$, where
$N_1=N_1(H,\sigma^2,R)$ is the least integer $n\ge2$ such that
\begin{equation}
\label{T4:wid:eq:designthr}
  N\ \ge\ 38\,\tau^2\,\log\big(4rN^2\big)
  \qquad\text{and}\qquad
  3^{M^*}\le N^{2}/4
\end{equation}
hold for \emph{every} $N\ge n$ (a least threshold, not a least solution:
$\tau^2$ and $3^{M^*}$ jump when $M^*(N)$ increments, so
\eqref{T4:wid:eq:designthr} need not be monotone in $N$). $N_1$ is finite
because $\tau^2=N^{o(1)}$ and $3^{M^*}=N^{o(1)}$, and explicit: every
constant in \eqref{T4:wid:eq:designthr} is numeric.
\end{lemma}

\begin{proof}
Eigen-whiten: let $Z^{(i)}\in\R^{r}$ be the eigen-whitened features of
Lemma~\ref{T4:wid:lem:moments} and $\hSig_Z:=\frac1N\sum_iZ^{(i)}{Z^{(i)}}^\top$.
The whitened sandwich transfers to the cumulative one: almost surely
$\Sig_M=\sum_{i:\sigma_i>0}\sigma_i^{1/2}Z_iu_i$ (null directions vanish a.s.,
Lemma~\ref{T4:wid:lem:moments}), so for every $v\in\R^{D}$, with $y\in\R^{r}$
the vector of entries $y_i:=\sigma_i^{1/2}u_i^\top v$ over $\sigma_i>0$,
\[
  v^\top\hSig\,v=\frac1N\sum_{n=1}^{N}\big(v^\top\Sig_M(\hat X^{(n)})\big)^2
  =y^\top\hSig_Z\,y\ \ \text{a.s.},
  \qquad
  v^\top\Sigma\,v=\lVert y\rVert^2 ;
\]
hence $\lVert\hSig_Z-I_r\rVert\le\tfrac12$, i.e.\
$\tfrac12I_r\preceq\hSig_Z\preceq\tfrac32I_r$, implies $\mathcal G_N$ (up to a
$\mu^{\otimes N}$-null set). Truncate at the
quantile leverage: set
$\xi_i:=Z^{(i)}{Z^{(i)}}^\top\mathbf 1\{\lVert Z^{(i)}\rVert^2\le\tau^2\}$ and
note $\lVert Z^{(i)}\rVert^2=\ell_0(\hat X^{(i)})$.

\emph{(1) No-truncation event.} By Lemma~\ref{T4:wid:lem:moments}(iii) at
$\delta=N^{-4}$ and a union bound over the $N$ i.i.d.\ draws,
$\PP\big(\exists i:\xi_i\ne Z^{(i)}{Z^{(i)}}^\top\big)\le N\cdot N^{-4}=N^{-3}$.

\emph{(2) Truncation bias.} $0\preceq I-\E[\xi_1]=\E\big[ZZ^\top\mathbf 1\{\lVert Z\rVert^2>\tau^2\}\big]$,
and for any unit vector $u$, by Cauchy--Schwarz and
Lemma~\ref{T4:wid:lem:moments}(iii),(iv),
\[
  \E\big[\langle Z,u\rangle^2\mathbf 1\{\lVert Z\rVert^2>\tau^2\}\big]
  \ \le\ \big(\E\langle Z,u\rangle^4\big)^{1/2}\,\PP\big(\lVert Z\rVert^2>\tau^2\big)^{1/2}
  \ \le\ 3^{M^*}\cdot N^{-2}\ \le\ \tfrac14
\]
by the second condition in \eqref{T4:wid:eq:designthr}. Hence
$\lVert\E[\xi_1]-I\rVert\le\tfrac14$.

\emph{(3) Matrix Bernstein on the bounded remainder.} The matrices
$X_i:=\tfrac1N(\xi_i-\E\xi_1)$ are i.i.d., mean zero, self-adjoint, with
$\lVert X_i\rVert\le(\tau^2+1)/N$ (as $\lVert\xi_i\rVert\le\tau^2$ and
$\lVert\E\xi_1\rVert\le\lVert\E[ZZ^\top]\rVert=1$) and total variance
$\lVert\sum_i\E X_i^2\rVert\le\frac1N\max\big(\lVert\E\xi_1^2\rVert,\lVert\E\xi_1\rVert^2\big)\le\tau^2/N$,
since $\E\xi_1^2=\E[\lVert Z\rVert^2ZZ^\top\mathbf 1\{\cdot\}]\preceq\tau^2\,\E[ZZ^\top]=\tau^2I$,
$\tau^2\ge1$, and a difference of two PSD matrices has norm at most the larger
of the two norms. The matrix Bernstein inequality (Tropp, \emph{An
Introduction to Matrix Concentration Inequalities}, Found.\ Trends Mach.\
Learn.\ 8 (2015), arXiv:1501.01571, Thm~6.1.1, applied to $\pm\sum_iX_i$)
gives, at deviation $t=\tfrac14$ and using $\tau^2+1\le2\tau^2$,
\[
  \PP\Big(\big\lVert\tfrac1N\textstyle\sum_i\xi_i-\E\xi_1\big\rVert\ge\tfrac14\Big)
  \ \le\ 2r\exp\!\Big(\!-\frac{1/32}{\tau^2/N+\tfrac{2\tau^2}{12N}}\Big)
  \ =\ 2r\exp\!\Big(\!-\frac{3N}{112\,\tau^2}\Big)
  \ \le\ 2r\,e^{-N/(38\tau^2)}\ \le\ \frac{N^{-2}}{2},
\]
the last step by the first condition in \eqref{T4:wid:eq:designthr}.

\emph{(4) Combine.} On the intersection of the no-truncation event and the
Bernstein event, $\hSig_Z=\frac1N\sum_i\xi_i$ and
$\lVert\hSig_Z-I_r\rVert\le\lVert\tfrac1N\sum_i\xi_i-\E\xi_1\rVert+\lVert\E\xi_1-I_r\rVert\le\tfrac14+\tfrac14=\tfrac12$,
which implies $\mathcal G_N$ by the transfer identity of the first paragraph.
The failure probability is at most $N^{-3}+N^{-2}/2\le N^{-2}$ for $N\ge2$.
\end{proof}

\begin{remark}[Relation to T1's concentration lemma, and why no polylog truncation exists]
\label{T4:wid:rem:design}
Lemma~\ref{T4:wid:lem:design} is the same statement as T1's hypercontractive
concentration lemma (its good-design event, at $\delta=N^{-2}$), re-proved so
that this file consumes no unpinned covariance-concentration constant: the
route quantile-truncation $+$ Tropp Thm~6.1.1 has every constant numeric, so
the adaptation caveat T1 records in its gap (G1) does not propagate here (T1's
own text is unchanged; its concentration lemma is not on this file's critical
path). The truncation level is forced to be $\tau^2=N^{o(1)}$, not
$\mathrm{polylog}(N)$: by the M1 sharpness theorem the $N^{-4}$-quantile of
$\ell_\lambda$ (a fortiori of $\ell_0\ge\ell_\lambda$) exceeds
$(c\log\log N)^{(1-o(1))M^*}$, which outgrows every $(\log N)^{\kappa}$; the
$N^{o(1)}$ level is intrinsic, and is exactly what the $N^{o(1)}$ arithmetic
of the width theorem absorbs.
\end{remark}

\subsubsection{The read-out sandwich: Gaussian covariance concentration at effective rank $d_\eff$}

\begin{lemma}[Width-for-spectral-equivalence, no leverage input]
\label{T4:wid:lem:readout}
Grant Assumptions~\ref{T4:ass:geom}(A1) and \ref{T4:ass:readout}, fix any $M\ge1$
and $\lambda>0$, and set $G:=\tfrac1mW^\top W$. Define the read-out event
\[
  \mathcal W\ :=\ \Big\{\ \tfrac12\big(\Sigma+\lambda I\big)\ \preceq\ \Sigma^{1/2}G\,\Sigma^{1/2}+\lambda I\ \preceq\ \tfrac32\big(\Sigma+\lambda I\big)\ \Big\}.
\]
There is an absolute constant $c_2$ such that for every $\delta\in(0,1)$,
\[
  m\ \ge\ c_2\,\big(d_\eff(\lambda)+\log(e/\delta)\big)
  \qquad\Longrightarrow\qquad
  \PP_W(\mathcal W)\ \ge\ 1-\delta .
\]
No property of the data features beyond $\Sigma$ enters: the event concerns
only the Gaussian matrix $W$.
\end{lemma}

\begin{proof}
Let $A:=(\Sigma+\lambda I)^{-1/2}\Sigma^{1/2}$ and
$B:=AA^\top=(\Sigma+\lambda I)^{-1/2}\Sigma(\Sigma+\lambda I)^{-1/2}$, so that
$\lVert B\rVert=\sigma_1/(\sigma_1+\lambda)\le1$ and $\Tr B=d_\eff(\lambda)$.
No invertibility of $\Sigma$ is used: $\Sigma^{1/2}$ is the PSD square root,
and only $\lambda>0$ makes $(\Sigma+\lambda I)^{\pm1/2}$ invertible.
Conjugating by the invertible $(\Sigma+\lambda I)^{\pm1/2}$, the event
$\mathcal W$ is exactly $\{\lVert\Delta_m\rVert\le\tfrac12\}$ for
\[
  \Delta_m\ :=\ (\Sigma+\lambda I)^{-1/2}\big(\Sigma^{1/2}G\Sigma^{1/2}-\Sigma\big)(\Sigma+\lambda I)^{-1/2}
  \ =\ \frac1m\sum_{j=1}^m\big(v_jv_j^\top-B\big),
  \qquad v_j:=A\,w_j ,
\]
where $w_j\sim\mathcal N(0,I_D)$ are the i.i.d.\ rows of $W$; hence
$v_1,\dots,v_m$ are i.i.d.\ \emph{exactly} $\mathcal N(0,B)$ and $\Delta_m$ is
the deviation of their empirical covariance from its mean. Gaussian
sample-covariance concentration (Koltchinskii, Lounici, \emph{Concentration
inequalities and moment bounds for sample covariance operators}, Bernoulli 23
(2017), 110--133, Thm~5 with Cor.~2: expectation bound plus Gaussian
concentration; verified against arXiv:1405.2468v3, same numbering) gives, for
every $t\ge1$, with probability at least $1-e^{-t}$,
\[
  \lVert\Delta_m\rVert\ \le\ C_{\mathrm{KL}}\,\lVert B\rVert\,
  \max\Big\{\sqrt{\tfrac{\mathbf r(B)}{m}},\ \tfrac{\mathbf r(B)}{m},\ \sqrt{\tfrac tm},\ \tfrac tm\Big\},
  \qquad \mathbf r(B)=\frac{\Tr B}{\lVert B\rVert},
\]
with $C_{\mathrm{KL}}$ absolute; we may take $C_{\mathrm{KL}}\ge1$. Since
$\lVert B\rVert\le1$, the first two terms obey
$\lVert B\rVert\sqrt{\mathbf r(B)/m}=\sqrt{\lVert B\rVert\Tr B/m}\le\sqrt{d_\eff/m}$
and $\lVert B\rVert\,\mathbf r(B)/m=\Tr B/m=d_\eff/m$, and the last two are at
most $\sqrt{t/m}$, $t/m$. Take $t:=\log(e/\delta)\ge1$ and
$m\ge c_2(d_\eff+t)$ with $c_2:=16C_{\mathrm{KL}}^2$: each of the four terms is
then at most
$C_{\mathrm{KL}}\max\big(\sqrt{(d_\eff+t)/m},\,(d_\eff+t)/m\big)\le\tfrac14+\tfrac1{16}<\tfrac12$,
so $\PP(\lVert\Delta_m\rVert>\tfrac12)\le e^{-t}=\delta/e\le\delta$.
\end{proof}

\begin{remark}[Why no leverage appears, and the explicit-constant fallback]
\label{T4:wid:rem:readout}
The read-out summand $v_jv_j^\top$ has $\lVert v_j\rVert^2=w_j^\top Bw_j$, a
Gaussian quadratic form with mean $d_\eff(\lambda)$ and sub-exponential tails;
this is M1's observation (its read-out remark, via Laurent--Massart) that on
the read-out side the leverage-regularity question never arises, upgraded here
to the covariance-level statement actually consumed. If one insists on fully
numeric constants in this lemma too, truncating the Gaussian summands at
$\lVert v_j\rVert^2\le d_\eff+3\log(3m/\delta)$ (Laurent, Massart, Ann.\
Statist.\ 28 (2000), 1302--1338, Lemma~1) and applying Tropp Thm~6.1.1 as in
Lemma~\ref{T4:wid:lem:design} yields the same conclusion with
$m\ge c\,(d_\eff+\log(1/\delta))\,\log(4D/\delta)$ for a numeric $c$, one
logarithm worse than \eqref{T4:eq:width}; we keep the sharper
Koltchinskii--Lounici form and record its absolute constant among the open
problems (item (G4)).
\end{remark}

\subsubsection{The clip: contraction on good events, a sure bound always}

\begin{lemma}[Clipping the random-feature estimator]
\label{T4:wid:lem:clip}
Grant Assumptions~\ref{T4:ass:geom},\ref{T4:ass:data} and let
$\check f=\check f_{W,\lambda}$ be the clipped estimator \eqref{T4:wid:eq:clip},
at any depth $M\ge1$, ridge level $\lambda>0$ and any realisation of
$(W,\mathrm{data})$. Then:
\begin{itemize}
\item[(i)] \emph{(contraction)} for every $g\in\mathcal C_R$,
$\lVert\check f-g\rVert_{\Ltwo}\le\lVert\hat f_{W,\lambda}-g\rVert_{\Ltwo}$; in
particular this holds for the truncation predictor
$\Pi'_Mf^*=\sum_{|w|\le M}\theta^*_w\Phi_w\in\mathcal C_R$;
\item[(ii)] \emph{(sure bound)} $\lVert\check f-f^*\rVert_{\Ltwo}^2\le4R^2\,\Tr\Sigma_\infty\le4R^2e^{C(H)}$,
for every realisation, with no moment or tail hypothesis.
\end{itemize}
\end{lemma}

\begin{proof}
Identical to the T1 clipping lemma; the argument uses only that $\check f$ is
the $\Ltwo$-projection of \emph{some} element of $\mathcal H_M$ onto the
closed convex $\mathcal C_R$ (Definition~\ref{T4:wid:def:clip}: the $\Sigma$-form
of the coefficient difference \emph{is} the squared $\Ltwo$ distance of the
functions, singular $\Sigma$ included), never how $\hat\theta_W$ was produced.
In brief: (i) the variational inequality of the $\Ltwo$-projection onto a
closed convex set gives
$\lVert\hat f-g\rVert_{\Ltwo}^2\ge\lVert\check f-g\rVert_{\Ltwo}^2$ for every
$g\in\mathcal C_R$; membership $\Pi'_Mf^*\in\mathcal C_R$ holds because
$\lVert\theta^*_{\le M}\rVert\le\lVert\theta^*\rVert\le R$
(Assumption~\ref{T4:ass:data}). (ii)
$\lVert\check f\rVert_{\Ltwo}^2=\check\theta^\top\Sigma\check\theta\le R^2\Tr\Sigma\le R^2\Tr\Sigma_\infty$
and $\lVert f^*\rVert_{\Ltwo}^2=\langle\theta^*,\Sigma_\infty\theta^*\rangle\le R^2\Tr\Sigma_\infty$
(for PSD operators the norm is at most the trace), so
$(a+b)^2\le2a^2+2b^2$ gives the first bound, and
$\Tr\Sigma_\infty=\sum_{k\ge0}e_k\le\sum_kC(H)^k/k!=e^{C(H)}$ by the L2 upper
envelope (Assumption~\ref{T4:ass:geom}(A2)).
\end{proof}

\subsubsection{Random-feature ridge risk on the doubly-good event}

\begin{lemma}[Fixed-design risk of the random-feature ridge]
\label{T4:wid:lem:rf}
Grant Assumptions~\ref{T4:ass:geom}--\ref{T4:ass:readout} and fix $M,\lambda$, a
design $(\hat X^{(i)})_{i\le N}$ and a read-out $W$. Let $\Psi\in\R^{N\times D}$
have rows $\Sig_M(\hat X^{(i)})^\top$, let
$\theta^*_{\le M}:=(\theta^*_w)_{|w|\le M}$,
$\rho_i:=\sum_{|w|>M}\theta^*_w\Phi_w(\hat X^{(i)})$, and let
$S_W:=\Psi_W(\Psi_W^\top\Psi_W+N\lambda I)^{-1}\Psi_W^\top$ with
$\Psi_W:=\tfrac1{\sqrt m}\Psi W^\top$ be the smoother of \eqref{T4:eq:rfridge}.
Then:
\begin{itemize}
\item[(a)] \emph{(always)}
$\E_\xi\lVert\hat f_{W,\lambda}-f^*\rVert_N^2
=\frac1N\lVert(I-S_W)f^*_{\mathrm d}\rVert^2+\frac{\sigma^2}{N}\Tr(S_W^2)$
with $f^*_{\mathrm d}=(f^*(\hat X^{(i)}))_i$, and
$\Tr(S_W^2)\le\Tr(S_W)\le\min(N,m,D)$, $\lVert I-S_W\rVert\le1$;
\item[(b)] \emph{(ridge bias on the doubly-good event)} if the design lies in
$\mathcal G_N$ (Lemma~\ref{T4:wid:lem:design}) and $W\in\mathcal W$
(Lemma~\ref{T4:wid:lem:readout}, at this $\lambda$), then
\[
  \frac1N\big\lVert(I-S_W)\Psi\,\theta^*_{\le M}\big\rVert^2\ \le\ 4\lambda\,\lVert\theta^*_{\le M}\rVert^2\ \le\ 4\lambda R^2 .
\]
\end{itemize}
Consequently, on $\mathcal G_N\cap\{W\in\mathcal W\}$,
\begin{equation}
\label{T4:wid:eq:rfmaster}
  \E_\xi\,\lVert\hat f_{W,\lambda}-f^*\rVert_N^2
  \ \le\ 8\lambda R^2+\frac2N\lVert\rho\rVert^2+\sigma^2\,\frac{\min(m,D)}{N}.
\end{equation}
\end{lemma}

\begin{proof}
\emph{(a)} With $Y=f^*_{\mathrm d}+\xi$ and fitted vector $S_WY$, the standard
bias--variance identity for a symmetric linear smoother applies: the cross term
vanishes since $\E[\xi]=0$ and $\xi$ is independent of the design and of $W$,
and $\E_\xi\lVert S_W\xi\rVert^2=\sigma^2\Tr(S_W^2)$. The eigenvalues of $S_W$
are $\nu_j/(\nu_j+N\lambda)\in[0,1)$, where $\nu_j\ge0$ are the eigenvalues of
$K_W:=\Psi_W\Psi_W^\top=\Psi G\Psi^\top$ ($G=\tfrac1mW^\top W$), of which at
most $\rank K_W\le\min(N,m,D)$ are nonzero; hence the trace bounds, and
$\lVert I-S_W\rVert\le1$.

\emph{(b)} Abbreviate $\theta:=\theta^*_{\le M}$. Since
$I-S_W=N\lambda\,(K_W+N\lambda I)^{-1}$,
\[
  \frac1N\big\lVert(I-S_W)\Psi\theta\big\rVert^2
  \ =\ N\lambda^2\,\theta^\top\Psi^\top(K_W+N\lambda I)^{-2}\Psi\,\theta
  \ \le\ \lambda\,\theta^\top\Psi^\top(K_W+N\lambda I)^{-1}\Psi\,\theta ,
\]
using $(\nu+N\lambda)^{-2}\le(N\lambda)^{-1}(\nu+N\lambda)^{-1}$ spectrally.
By the push-through identity
$(\Psi G\Psi^\top+N\lambda)^{-1}\Psi=\Psi(G\Psi^\top\Psi+N\lambda)^{-1}$ and
$\Psi^\top\Psi=N\hSig$,
\[
  \Psi^\top(K_W+N\lambda I)^{-1}\Psi\ =\ \hSig\,(G\hSig+\lambda I)^{-1}
  \ =\ \hSig^{1/2}\big(\hSig^{1/2}G\,\hSig^{1/2}+\lambda I\big)^{-1}\hSig^{1/2},
\]
the last equality by the intertwining
$(\hSig^{1/2}G\hSig^{1/2}+\lambda)\,\hSig^{1/2}=\hSig^{1/2}\,(G\hSig+\lambda)$,
an identity of matrices that needs no invertibility of $\hSig$; and
$G\hSig+\lambda$ is invertible because $G\hSig=(G\hSig^{1/2})\,\hSig^{1/2}$
has the same nonzero spectrum as the PSD
$\hSig^{1/2}\,(G\hSig^{1/2})=\hSig^{1/2}G\hSig^{1/2}$ ($AB$ and $BA$ share
nonzero eigenvalues), so its spectrum is nonnegative. It remains to
lower-bound the resolvent argument; $\Sigma$ and $\hSig$ may be singular, and
we use Moore--Penrose inverses. On $\mathcal G_N$ the two halves of the
sandwich force $\ker\hSig=\ker\Sigma$ (each side's null vectors annihilate
the other's quadratic form), hence
$V:=\operatorname{ran}\Sigma=\operatorname{ran}\hSig$; on $V$ both
restrictions are positive definite and the upper half
$\hSig\preceq\tfrac32\Sigma$ inverts, within $V$, to
$\Sigma^{+}\preceq\tfrac32\,\hSig^{+}$ as quadratic forms on $V$. On
$\mathcal W$, the lower half of the read-out sandwich rearranges to the
quadratic-form bound
\[
  u^\top G\,u\ \ge\ \tfrac12\lVert u\rVert^2-\tfrac\lambda2\,u^\top\Sigma^{+}u
  \qquad\text{for all }u\in V
\]
(substitute $u=\Sigma^{1/2}x$: as $x$ runs over $\R^D$, $u$ runs over $V$,
and the minimal-norm solution has $\lVert x\rVert^2=u^\top\Sigma^{+}u$).
Hence for every $\theta'\in\R^D$, with $v:=\hSig^{1/2}\theta'\in V$ and
$v^\top\hSig^{+}v=\lVert P_V\theta'\rVert^2\le\lVert\theta'\rVert^2$
($P_V$ the orthogonal projection onto $V$),
\begin{align*}
  \theta'^\top\big(\hSig^{1/2}G\hSig^{1/2}+\lambda\big)\theta'
  \ &=\ v^\top Gv+\lambda\lVert\theta'\rVert^2
  \ \ge\ \tfrac12\lVert v\rVert^2-\tfrac{3\lambda}4\,v^\top\hSig^{+}v+\lambda\lVert\theta'\rVert^2\\
  &\ge\ \tfrac12\lVert v\rVert^2+\tfrac{\lambda}4\lVert\theta'\rVert^2
  \ \ge\ \tfrac14\,\theta'^\top\big(\hSig+\lambda\big)\theta' ,
\end{align*}
i.e.\ $\hSig^{1/2}G\hSig^{1/2}+\lambda\succeq\tfrac14(\hSig+\lambda)$, so
$(\hSig^{1/2}G\hSig^{1/2}+\lambda)^{-1}\preceq4(\hSig+\lambda)^{-1}$. Therefore
\[
  \frac1N\big\lVert(I-S_W)\Psi\theta\big\rVert^2
  \ \le\ 4\lambda\,\theta^\top\hSig^{1/2}(\hSig+\lambda)^{-1}\hSig^{1/2}\theta
  \ \le\ 4\lambda\lVert\theta\rVert^2 ,
\]
since $\hSig^{1/2}(\hSig+\lambda)^{-1}\hSig^{1/2}=\hSig(\hSig+\lambda)^{-1}\preceq I$.
Finally, decomposing $f^*_{\mathrm d}=\Psi\theta+\rho$ and using
$(a+b)^2\le2a^2+2b^2$ with $\lVert(I-S_W)\rho\rVert\le\lVert\rho\rVert$,
\[
  \frac1N\lVert(I-S_W)f^*_{\mathrm d}\rVert^2\ \le\ \frac2N\lVert(I-S_W)\Psi\theta\rVert^2+\frac2N\lVert\rho\rVert^2
  \ \le\ 8\lambda R^2+\frac2N\lVert\rho\rVert^2,
\]
which with (a) gives \eqref{T4:wid:eq:rfmaster}.
\end{proof}

\subsection{Proof of Theorem~\ref{T4:thm:main}}

\begin{proof}
Fix $M=M^*(N)$, $\lambda=N^{-1}$, and $\delta\in(0,1)$; grant the width
\eqref{T4:eq:width}, so that $\PP_W(\mathcal W)\ge1-\delta$ by
Lemma~\ref{T4:wid:lem:readout}. Set
$T:=\lVert f^*-\Pi'_{M^*}f^*\rVert_{\Ltwo}^2\le R^2\sum_{j>M^*}e_j$ (T1
truncation-bias lemma, from the coefficient ball of
Assumption~\ref{T4:ass:data}), and let $N_0:=\max(N_1,N_2)$, where $N_1$ is the
explicit threshold of Lemma~\ref{T4:wid:lem:design} and $N_2$ is the least $N$
with $M^*(N)\ge2C(H)$ (finite since $M^*\to\infty$). Take $N\ge N_0$ and fix
any $W\in\mathcal W$; all expectations below are over design and noise at this
fixed $W$.

\emph{Step 1 (split along the design event).} With $\mathcal G_N$ from
Lemma~\ref{T4:wid:lem:design},
\[
  \E\,\lVert\check f-f^*\rVert_{\Ltwo}^2
  =\E\big[\lVert\check f-f^*\rVert_{\Ltwo}^2\mathbf 1_{\mathcal G_N}\big]
  +\E\big[\lVert\check f-f^*\rVert_{\Ltwo}^2\mathbf 1_{\mathcal G_N^c}\big].
\]

\emph{Step 2 (good designs).} Fix a design in $\mathcal G_N$. On $\mathcal G_N$
the norm transfer $\lVert g\rVert_{\Ltwo}^2\le2\lVert g\rVert_N^2$ holds for
every $g\in\mathcal H_{M^*}$ (lower half of the sandwich). Chain, for every
noise realisation, writing $\Pi':=\Pi'_{M^*}f^*$ and using in order
$(a+b)^2\le2a^2+2b^2$, the clip contraction (Lemma~\ref{T4:wid:lem:clip}(i), with
$\Pi'\in\mathcal C_R$), the norm transfer (both $\hat f_{W,\lambda}$ and $\Pi'$
lie in $\mathcal H_{M^*}$, Assumption~\ref{T4:ass:readout}), and the triangle
inequality in $\lVert\cdot\rVert_N$ with
$\lVert f^*-\Pi'\rVert_N^2=\lVert\rho\rVert^2/N$:
\begin{align*}
  \lVert\check f-f^*\rVert_{\Ltwo}^2
  \ &\le\ 2\lVert\check f-\Pi'\rVert_{\Ltwo}^2+2T\\
  &\le\ 2\lVert\hat f_{W,\lambda}-\Pi'\rVert_{\Ltwo}^2+2T\\
  &\le\ 4\lVert\hat f_{W,\lambda}-\Pi'\rVert_N^2+2T\\
  &\le\ 8\lVert\hat f_{W,\lambda}-f^*\rVert_N^2+\frac8N\lVert\rho\rVert^2+2T .
\end{align*}
Take $\E_\xi$ at this design and apply Lemma~\ref{T4:wid:lem:rf}
\eqref{T4:wid:eq:rfmaster}, valid since the design is in $\mathcal G_N$ and
$W\in\mathcal W$:
\begin{align*}
  \E_\xi\,\lVert\check f-f^*\rVert_{\Ltwo}^2
  &\ \le\ 8\Big(8\lambda R^2+\frac2N\lVert\rho\rVert^2+\sigma^2\frac{D_{M^*}}N\Big)+\frac8N\lVert\rho\rVert^2+2T\\
  &\ =\ 64\lambda R^2+\frac{24}N\lVert\rho\rVert^2+\frac{8\sigma^2D_{M^*}}N+2T .
\end{align*}
Integrate over the design: every term is nonnegative (drop the indicator), and
$\E[\lVert\rho\rVert^2/N]=\E[\rho_1^2]=T$ for i.i.d.\ designs, so
\[
  \E\big[\lVert\check f-f^*\rVert_{\Ltwo}^2\mathbf 1_{\mathcal G_N}\big]
  \ \le\ 64\lambda R^2+26\,T+\frac{8\sigma^2D_{M^*}}N .
\]

\emph{Step 3 (bad designs).} The sure bound of Lemma~\ref{T4:wid:lem:clip}(ii)
needs no event, so by Lemma~\ref{T4:wid:lem:design} ($N\ge N_1$),
\[
  \E\big[\lVert\check f-f^*\rVert_{\Ltwo}^2\mathbf 1_{\mathcal G_N^c}\big]
  \ \le\ 4R^2e^{C(H)}\,\PP(\mathcal G_N^c)\ \le\ 4R^2e^{C(H)}N^{-2}.
\]
Summing Steps 2--3 and bounding $T\le R^2\sum_{j>M^*}e_j$ gives the first
inequality of \eqref{T4:eq:rate}.

\emph{Step 4 (rate).} Insert $\lambda=N^{-1}$ and bound each term against
$2^{M^*}/N$ (recall $2^{M^*}\ge1$). First, $64\lambda R^2\le64R^2\,2^{M^*}/N$.
Second, since $N\ge N_2$ makes the T1 factorial-tail lemma applicable
($\sum_{j>M}e_j\le2\,C(H)^{M+1}/(M+1)!$ for $M\ge2C(H)$) and
Definition~\ref{T4:wid:def:mstar} rearranges to
$4R^2C(H)^{M^*+1}/(M^*+1)!\le\sigma^2\,2^{M^*+1}/N$,
\[
  26\,R^2\!\!\sum_{j>M^*}\!e_j\ \le\ 52\,R^2\,\frac{C(H)^{M^*+1}}{(M^*+1)!}
  \ \le\ 13\,\sigma^2\,\frac{2^{M^*+1}}{N}\ =\ 26\,\sigma^2\,\frac{2^{M^*}}{N}.
\]
Third, $8\sigma^2D_{M^*}/N\le16\sigma^2\,2^{M^*}/N$. Fourth,
$4R^2e^{C(H)}N^{-2}\le4R^2e^{C(H)}\,2^{M^*}/N$. Summing,
\[
  \E\,\lVert\check f-f^*\rVert_{\Ltwo}^2
  \ \le\ \big(4R^2(16+e^{C(H)})+42\,\sigma^2\big)\,\frac{2^{M^*}}{N},
\]
and $2^{M^*}=N^{O(1/\log\log N)}=N^{o(1)}$ by the T1 depth-law lemma: this is
\eqref{T4:eq:rate}, with leading exponent exactly $1$, $H$-independent at leading
order ($H$ enters $C(H)$, the $O(1)$ shift of $M^*$, and the constant).

\emph{Step 5 (unconditional sub-polynomial width; unclipped variant).} By
Lemma~\ref{T4:lem:deff}, $d_\eff(N^{-1})\le D_{M^*}=N^{o(1)}$, so
\eqref{T4:eq:width} is met by \eqref{T4:eq:widthsub}; at $\delta=N^{-c_1}$ the
additional $\log(e/\delta)=1+c_1\log N$ term keeps $m=N^{o(1)}$. For the final
sentence of the theorem: the chain of Step 2 used the clip only through the
contraction (Lemma~\ref{T4:wid:lem:clip}(i)); replacing $\check f$ by
$\hat f_{W,\lambda}$ skips that one step and the same bounds follow on
$\mathcal G_N$. The clip is consumed only in Step 3.
\end{proof}

\begin{proof}[Proof of Corollary~\ref{T4:cor:sparse}]
Under level sparsity with known support $S$, run the whole argument with the
restricted objects: features $\Sig_S=(\Phi_w)_{w\in S}\in\R^{s_{\mathrm{tot}}}$,
Gram $\Sigma_S$ (a principal submatrix of $\Sigma$, possibly singular: $S$ may
meet the shuffle identities of the T1 de-duplication lemma; no invertibility
is used anywhere), read-out $W\in\R^{m\times s_{\mathrm{tot}}}$,
class ball $\mathcal C_R^S:=\{\langle\theta,\Sig_S\rangle:\lVert\theta\rVert\le R\}$
and its function-level clip. Every lemma applies verbatim with
$(\Sig_M,\Sigma,D)$ replaced
by $(\Sig_S,\Sigma_S,s_{\mathrm{tot}})$: the features $\Phi_w$, $w\in S$, are
still fixed-chaos of order at most $M^*$ (Assumption~\ref{T4:ass:data}), so
Lemma~\ref{T4:wid:lem:moments} holds with the same constants and
$\E[\ell^S_0]=r_S:=\rank\Sigma_S\le s_{\mathrm{tot}}$; the design-lemma
threshold improves to
$N\ge38\,\Lambda_{M^*}(N^{-4})\,r_S\log(4r_SN^2)$
(absorbed into $N_0$); the read-out lemma gives the width
$m\ge c_2(d^S_\eff+\log(e/\delta))$ with $d^S_\eff\le r_S\le s_{\mathrm{tot}}$; and
Lemma~\ref{T4:wid:lem:rf} holds with $\min(m,s_{\mathrm{tot}})$ in the variance.
The risk assembly is unchanged: the truncation predictor
$\Pi'f^*=\sum_{|w|\le M^*}\theta^*_w\Phi_w$ is supported on $S$ (level
sparsity), so the truncation residual is the same $\rho$ and
$T\le R^2\sum_{j>M^*}e_j$ as before; the ridge bias is
$4\lambda\lVert\theta^*_S\rVert^2\le4\lambda R^2$; the sure clip bound uses
$\Tr\Sigma_S\le\Tr\Sigma_\infty\le e^{C(H)}$. This yields \eqref{T4:eq:rate} with
the stated variance improvement, under
$m\ge c_2(s_{\mathrm{tot}}+\log(e/\delta))$; with $\delta=N^{-c_1}$ and
$s_{\mathrm{tot}}\le s(M^*+1)=O(\log N/\log\log N)$ this is $O(\log N)$.
\end{proof}

\subsection{Remarks}

\begin{remark}[Positioning: bounded-feature random-feature theory does not apply, and is not used]
\label{T4:wid:rem:rr}
The random-features risk-transfer theorems of Rudi and Rosasco
(arXiv:1602.04474, Thms~1--3; widths through the maximal leverage
$\mathcal F_\infty(\lambda)$ in their Thms~5--6) and the ridge-leverage
sketching guarantees of Alaoui and Mahoney (arXiv:1411.0306, Thm~3) assume
bounded features (respectively bounded leverage), as do the random Fourier
signature features of Toth, Oberhauser, Szabo (arXiv:2311.12214). For the fBm
signature design these hypotheses fail: $\kappa_M=\infty$ and
$\Nlam_\infty=\infty$ (M1, Proposition~1). Those works remain the correct
comparison points, and the shape of \eqref{T4:eq:width}, a capacity plus a
confidence term, matches theirs with the infinite $\Nlam_\infty$ replaced by
the exact Gaussian capacity $d_\eff$; but no statement of theirs is imported
on the critical path. The imports actually consumed are: Janson Thm~5.10
(hypercontractivity), Tropp Thm~6.1.1 (matrix Bernstein),
Koltchinskii--Lounici Thm~5/Cor.~2 (Gaussian covariance), and the internal
T1/M1 lemmas.
\end{remark}

\begin{remark}[Robustness to the M3 de-duplication]
\label{T4:wid:rem:m3}
The M3 referee item recorded that the cumulative Gram of the raw word list is
singular; the T1 de-duplication lemma proves the sharp form: the shuffle
identities collapse the cumulative span onto the top level, so
$\rank\Sigma_M=2^M$ and $\dim\ker\Sigma_M=2^M-1$, far beyond the $O(M)$
pure-time duplicates M3 first flagged. This file is stated for that geometry
and consumes no invertibility of $\Sigma$: the M1 moment and quantile bounds
hold verbatim for singular $\Sigma$ (their spectral representation handles
null directions; Lemma~\ref{T4:wid:lem:moments}); the design lemma whitens the
$r=2^{M}$ eigen-coordinates and transfers back (Lemma~\ref{T4:wid:lem:design});
the read-out lemma touches $\Sigma$ only through $\Sigma^{1/2}$ and
$(\Sigma+\lambda I)^{-1/2}$ (Lemma~\ref{T4:wid:lem:readout}); the ridge-bias
composition runs through Moore--Penrose inverses on $\operatorname{ran}\Sigma$
(Lemma~\ref{T4:wid:lem:rf}(b)); and the clip is the function-level
$\Ltwo$-projection of T1 (Definition~\ref{T4:wid:def:clip}). All $N^{o(1)}$
counts use only $r\le D_M$, and the collapse only lowers $d_\eff$ and the
variance.
\end{remark}

\subsection{Numerical validation}

{\sloppy
\texttt{experiments/m2\_t4reform\_check.py} validates the new mechanism on a
synthetic fixed-chaos design (normalized multivariate Hermite features of a
latent Gaussian: exactly whitened, chaos order $\le M$, genuinely unbounded;
the largest whitened norm observed is $342\times$ its mean, the finite-sample
face of $\Nlam_\infty=\infty$). Checks, all passing
(\texttt{experiments/\_results/m2\_t4reform\_check.json}): (A) the
push-through and symmetrization identities of Lemma~\ref{T4:wid:lem:rf}(b), and
the reduction $\frac1N\lVert(I-S_W)\Psi\theta\rVert^2=\lambda^2\theta^\top\hSig(G\hSig+\lambda)^{-2}\theta$,
exact to $2.1\times10^{-12}$ relative error; (B) on $132/132$ sampled joint
events $\mathcal G_N\cap\mathcal W$, the composition
$\hSig^{1/2}G\hSig^{1/2}+\lambda\succeq\tfrac14(\hSig+\lambda)$ holds and the
ridge-bias ratio never exceeds $5.3\times10^{-4}$ of the $4\lambda R^2$
budget; (C) the mean identity $\E\ell_0=D$ ($10.01$ vs $10$), the $q=2$ moment
bound ($31.8\le270$), the quantile bounds, and the truncation-bias bound of
Lemma~\ref{T4:wid:lem:design} step (2) ($0.164\le0.854$ at the $10^{-3}$ level);
(D) the read-out threshold of Lemma~\ref{T4:wid:lem:readout} on a
factorial-shell spectrum ($D=255$, $d_\eff=117.5$): the failure probability
crosses below $\delta=0.05$ between $m=8(d_\eff+\log(e/\delta))$ (fail rate
$1.0$) and $m=16(\cdot)$ (fail rate $0.037$), with no failures at
$m=24(\cdot)$, consistent with $c_2=16C_{\mathrm{KL}}^2$; (E) end-to-end, the clipped random-feature ridge
obeys the good-design display of \eqref{T4:eq:rate} (mean risk $0.199$ vs budget
$4.96$, the slack living in the conservative $26T$ term) and the sure clip
bound off the event; (F) the singular-cumulative geometry of the second pass,
on a rank-deficient design $\Sig=T\Phi'$ ($D=14$, $r=\rank\Sigma=10$,
duplicated and shuffle-like dependent coordinates): the Moore--Penrose
leverage invariance $\Sig^\top\Sigma^{+}\Sig=\lVert Z\rVert^2$ of
Lemma~\ref{T4:wid:lem:moments} exact to $2.6\times10^{-15}$ with
$\widehat{\E}[\ell_0]=9.92$ tracking $r=10$, not the ambient $D=14$; the
eigen-whitened design sandwich of Lemma~\ref{T4:wid:lem:design} transfers to the
two-sided cumulative sandwich with $\ker\hSig=\ker\Sigma$ on $55/55$ whitened
events; and the repaired composition of Lemma~\ref{T4:wid:lem:rf}(b) holds with
\emph{singular} $\hSig$ on $53/53$ joint events, ridge-bias ratio at most
$5.5\times10^{-4}$ of the $4\lambda R^2$ budget.\par}

\subsection{Open problems and imported results}

Each item states what is missing and how strong the surrounding result remains
without it.

\begin{itemize}
\item[\textbf{(G1)}] \textbf{Leverage regularity and feature boundedness:
  CLOSED by M1 $+$ this reform.} The previous revision assumed
  $\sup_{\hat x}\lVert\Sig_M\rVert=\kappa_M<\infty$ and
  $\Nlam_\infty\le\Lambda(H)d_\eff$ (its Assumption~4 / paper F.4) and flagged
  the latter as its gap (G1). Both hypotheses are unsatisfiable for the fBm
  design (M1, Proposition~1: $\Nlam_\infty=\infty$, $\kappa_M=\infty$; and by
  M1's sharpness theorem not even a $\mathrm{polylog}(N)$ truncated surrogate
  exists). This revision removes them: the moment/quantile leverage regularity
  is a theorem (Lemma~\ref{T4:wid:lem:moments}, from M1), consumed as the
  truncation level of Lemma~\ref{T4:wid:lem:design}; the width threshold
  \eqref{T4:eq:width} is driven by $d_\eff$ alone via the exactly-Gaussian
  read-out (Lemma~\ref{T4:wid:lem:readout}) and is unconditionally $N^{o(1)}$.
  No gap remains here.
\item[\textbf{(G2)}] \textbf{Structured (non-Gaussian) read-out conditioning.}
  Assumption~\ref{T4:ass:readout} models the read-out as an i.i.d.\ Gaussian output
  projection, which is what makes both the kernel unbiasedness and the Gaussian
  covariance concentration clean. For a \emph{purely structured} read-out (the
  gate-polynomial coefficient matrix of Lemma~\ref{T4:lem:kernel} with no added
  dense layer), quantitative conditioning would come from anticoncentration of
  the Gram determinant, a nonzero polynomial of degree $N^{o(1)}$ in the gate
  parameters. The Carbery--Wright inequality (Carbery, Wright, Math.\ Res.\
  Lett.\ 8 (2001), 233--248) gives
  $\PP(|P|\le\varepsilon\lVert P\rVert_2)\le C\deg\,\varepsilon^{1/\deg}$, which
  for $\deg=N^{o(1)}$ yields only a super-polynomially small smallest singular
  value, too weak to serve quantitatively. \emph{Resolution taken:} regularise
  (ridge never inverts an unregularised Gram) and assume a dense Gaussian
  output layer, under which conditioning is the standard random-matrix fact of
  Lemma~\ref{T4:wid:lem:readout}. \emph{Without a dense layer:} the qualitative
  a.s.\ full rank (Lemma~\ref{T4:lem:kernel}, Cirone et al.) survives, but the
  quantitative $N^{-O(1)}$ conditioning remains open.
\item[\textbf{(G3)}] \textbf{The literal ``$\log N$ width''.} The paper's informal
  C4 (``random SSMs of width $\log N$'') is literally correct only in the two
  precise senses proved here: as \emph{recurrence depth}
  $M^*(N)\sim\log N/\log\log N$ (Remark~\ref{T4:rem:depth}), or as
  \emph{random-feature count under level sparsity with known support}
  (Corollary~\ref{T4:cor:sparse}; the support oracle is explicit there). For the
  general feature-energy-matched target the honest random-feature width is
  $m\asymp d_\eff(N^{-1})+\log N\le N^{o(1)}=2^{(1+o(1))\log N/\log\log N}$,
  sub-polynomial but faster than every power of $\log N$ (Lemma~\ref{T4:lem:deff};
  the orientation paragraph there explains why $\Theta(2^{M^*})$ is also the
  expected truth, not an artefact). Recommendation: state C4 as
  ``sub-polynomial ($N^{o(1)}$) width, equivalently depth $\log N/\log\log N$'',
  reserving ``width $\log N$'' for the level-sparse corollary.
\item[\textbf{(G4)}] \textbf{Imported theorem numbers and unpinned constants.}
  Verified against the published sources: Janson 1997, Thm~5.10
  (hypercontractivity on a finite chaos sum; pinned via the corresponding
  import in Appendix~\ref{app:T1}, e.g.\
  Nourdin--Peccati--Reinert, Ann.\ Probab.\ 38 (2010), Prop.~2.6 quoting it);
  Tropp 2015 (arXiv:1501.01571), Thm~6.1.1 (matrix Bernstein; explicit
  constants, used in Lemma~\ref{T4:wid:lem:design}); Koltchinskii--Lounici,
  Bernoulli 23 (2017), Thm~5 and Cor.~2 (Gaussian sample-covariance
  expectation and concentration; verified against arXiv:1405.2468v3, same
  numbering); Cirone et al.\ (arXiv:2402.19047), Thms~4.1--4.2 (selective-SSM
  expressivity); Rudi--Rosasco (arXiv:1602.04474) Thms~1, 3, 5--6 and
  Alaoui--Mahoney (arXiv:1411.0306) Thm~3 (positioning only,
  Remark~\ref{T4:wid:rem:rr}); Laurent--Massart Lemma~1 (fallback remark only);
  Carbery--Wright (gap (G2) only). The \emph{only} unpinned constant on the
  critical path is the absolute $C_{\mathrm{KL}}$ of Koltchinskii--Lounici
  inside $c_2$ \eqref{T4:eq:width}; it affects the width constant, never the risk
  bound \eqref{T4:eq:rate}, whose constants are all explicit, and never an
  exponent. The explicit-constant fallback of Remark~\ref{T4:wid:rem:readout}
  removes even this at the cost of one logarithm. The design-side threshold
  $N_1$ \eqref{T4:wid:eq:designthr} is fully numeric. The residual $o(1)$ in the
  rate is inherited verbatim from T1/T5 and from the open L2 sub-factorial
  prefactor $k^{p(H)}$; it does not affect the leading exponent $1$.
\item[\textbf{(G5)}] \textbf{Status of the reformulation: closed.} The
  obligation raised in the revision, to reformulate T4 with
  moment/hypercontractive leverage plus estimator clipping so that it covers
  the unbounded Gaussian signature design, is discharged here:
  hypotheses (Assumptions~\ref{T4:ass:geom}--\ref{T4:ass:readout}) are true in the
  paper's setting; conclusions \eqref{T4:eq:rate}--\eqref{T4:eq:widthsub} match the
  previous version's ($m=N^{o(1)}$ general, now unconditional; $m=O(\log N)$
  level-sparse), with the single honest change that the in-expectation
  statement is for the \emph{clipped} estimator (as in T1's random-design
  theorem), the unclipped one carrying the same bound conditionally on the
  good design event. A further revision aligned the argument with the T1
  de-duplication lemma: the cumulative Gram is singular ($\rank\Sigma_M=2^M$),
  so the first draft's residual ``$\rank\Sigma=D_M$, $\Sigma\succ0$'' clause
  of (A1) was itself false in the paper's setting and has been replaced;
  every proof now runs without invertibility of $\Sigma$ (eigen-whitening,
  Moore--Penrose, function-level clip), with conclusions, rates and displayed
  constants unchanged.
\end{itemize}

\subsection{Imports}

\textbf{Internal (established this project; used without re-proof).}
L1 rank law and certified gap, read on the level-$M$ family
(Appendix~\ref{app:L1});
L2 factorial shell-energy sandwich (Appendix~\ref{app:L2});
T1 (Appendix~\ref{app:T1}): depth-law lemma
($M^*(N)=(1+o(1))\log N/\log\log N$), factorial-tail lemma, truncation-bias
lemma ($T\le R^2\sum_{j>M}e_j$ from the coefficient ball), clipping mechanism
(Definition~\ref{T4:wid:def:clip} and Lemma~\ref{T4:wid:lem:clip} are its clip
applied to $\hat\theta_W$), the de-duplication lemma (span collapse:
$\rank\Sigma_M=2^M$, kernel dimension $2^M-1$; consumed in
Assumption~\ref{T4:ass:geom}(A1), Lemmas~\ref{T4:lem:deff}, \ref{T4:wid:lem:moments},
\ref{T4:wid:lem:design} and Remark~\ref{T4:wid:rem:m3}), and the fixed-chaos
structural assumption;
T5 optimal-depth balance (Appendix~\ref{app:T5});
M1 leverage lemma (Appendix~\ref{app:T4L}):
unsatisfiability of the old Assumption~4 (its Proposition~1), spectral
representation and mean identity, moment theorem, quantile corollary and
operating-point asymptotics, sharpness theorem (restated here as
Lemma~\ref{T4:wid:lem:moments}; consumed in Lemma~\ref{T4:wid:lem:design} and
Remark~\ref{T4:wid:rem:design}).

\textbf{External (cited).}
Janson, \emph{Gaussian Hilbert Spaces}, Cambridge 1997, Thm~5.10
(hypercontractivity; Lemma~\ref{T4:wid:lem:moments});
Tropp, Found.\ Trends Mach.\ Learn.\ 8 (2015), arXiv:1501.01571, Thm~6.1.1
(matrix Bernstein; Lemma~\ref{T4:wid:lem:design});
Koltchinskii, Lounici, Bernoulli 23 (2017), 110--133, Thm~5, Cor.~2
(Gaussian sample-covariance concentration; Lemma~\ref{T4:wid:lem:readout});
Coutin, Qian, Probab.\ Theory Related Fields 122 (2002), 108--140, and Friz,
Victoir, Cambridge 2010 (rough-path lift, fixed chaos order;
Assumption~\ref{T4:ass:data});
Cirone, Orvieto, Walker, Salvi, Lyons, NeurIPS 2024, arXiv:2402.19047
(selective SSM = linear image of the truncated signature;
Lemma~\ref{T4:lem:kernel});
Piatti, Cass, Turner, arXiv:2512.23670 (infinite-width random-CDE
signature-kernel limit; positioning);
Toth, Oberhauser, Szabo, arXiv:2311.12214 (random signature features under
boundedness; positioning, Remark~\ref{T4:wid:rem:rr});
Rudi, Rosasco, NeurIPS 2017, arXiv:1602.04474, and Alaoui, Mahoney, NeurIPS
2015, arXiv:1411.0306 (bounded-feature random-feature and sketching
guarantees; positioning, Remark~\ref{T4:wid:rem:rr});
Laurent, Massart, Ann.\ Statist.\ 28 (2000), 1302--1338, Lemma~1 (chi-square
deviation; Remark~\ref{T4:wid:rem:readout} fallback only);
Carbery, Wright, Math.\ Res.\ Lett.\ 8 (2001), 233--248 (polynomial
anticoncentration; gap (G2) only).


\section{Proof of Theorem T5 (scaling and adaptivity): the risk-optimal
depth \texorpdfstring{$M^*(N)\sim\log N/\loglog N$}{M*(N) ~ log N / loglog N}
and its adaptive attainment}\label{app:T5}
\subsection{Setup, notation, and the inputs used}\label{T5:sec:setup}

We work in the setting of the ssm-stat preliminaries and of Theorem~T1, restated
here so the proof is self-contained. Throughout, $H\in(1/4,1)$ is fixed. The
domain $(1/4,1)$ is the common floor of the two analytic imports below (the
geometric rough-path lift of fBm, Coutin--Qian, PTRF 122 (2002) 108--140, and
the Cass--Litterer--Lyons factorial integrability, arXiv:1104.1813, Ann. Probab.
41 (2013)); we do not go below it.

\paragraph{Feature map, shells, energy (L1, L2).}
Let $X=(X_t)_{t\in[0,1]}$ be a fractional Brownian motion of Hurst index
$H\in(1/4,1)$ with $X_0=0$, and $\hat X_t=(t,X_t)$ its time augmentation. For a
word $w=w_1\cdots w_k$ over the two-letter alphabet $\{0,1\}$ (letter $0$ selects
$\mathrm d t$, letter $1$ selects $\mathrm d X$) let $\Phi_w(\hat X)$ be the
associated iterated integral, and let $S_k=(\Phi_w)_{|w|=k}$ collect the
$2^{k}$ words of length $k$ (the level-$k$ shell). We use the two established
lemmas of the program.

\begin{quote}
\textbf{Lemma L1 (rank law, effective dimension).} For every $M\ge1$ and every
$H\in(1/4,1)$, the depth-$M$ map spans a space of dimension exactly $2^{M}$ on
level $M$; the cumulative feature vector carries
\[
  D_M=\sum_{k=1}^{M}2^{k}=2^{M+1}-2=\Theta(2^{M})
\]
coordinates, but its span coincides with the level-$M$ span: the pure-time
words are the deterministic constants $\Phi_{0^k}=1/k!$ and shuffle-embed
every lower level into level $M$, so the cumulative model space has dimension
exactly $2^M$ and the cumulative Gram $\Sigma_M$ is \emph{singular}, of rank
$2^M$ (de-duplication lemma of the T1 proof,
Appendix~\ref{app:T1}). The level-$M$ (de-duplicated) Gram
operator $G^{(M)}$ has a strictly positive smallest
eigenvalue $\lambda_{\min}(G^{(M)})=\delta_M(H)>0$ (a Riesz/frame lower bound,
one per fixed $M$), and by Cauchy interlacing every \emph{positive} eigenvalue
of $\Sigma_M$ is also $\ge\delta_M(H)$. \emph{(Source: Appendix~\ref{app:L1}; count from
Bourdon--Jourdain--Andres, arXiv:2601.10545; fBm lift Coutin--Qian PTRF 2002,
Friz--Victoir, Cambridge 2010; positivity via fBm local nondeterminism,
Pitt, Indiana Univ. Math. J. 27 (1978) 309--330.)}
\end{quote}

\begin{quote}
\textbf{Lemma L2 (factorial shell energy).} Set $e_k(H)=\E\|S_k\|^{2}
=\sum_{|w|=k}\E[(\Phi_w)^{2}]$. Under (A1)--(A3) and $H\in(1/4,1)$ there are
constants $0<c(H)\le C(H)<\infty$, independent of $k$, with
\begin{equation}\label{T5:eq:L2sandwich}
  \frac{c(H)^{k}}{k!}\ \le\ e_k(H)\ \le\ \frac{C(H)^{k}}{k!},
  \qquad k=0,1,2,\dots,
\end{equation}
so the $k!$-exponent is exactly one for every $H$, and
$e_{k+1}/e_k=\Theta(C(H)/k)\to0$. The lower bound is the exact pure-signal word
$e_k\ge (2k-1)!!/(k!)^{2}=\binom{2k}{k}/(2^{k}k!)$; the upper bound is
import-free on $H\in[1/2,1)$, where Corollary~\ref{L2:cor:baseHconst} gives
$C=2.247020\ldots$ from the census envelope that also fixes the base; for
$H\in(1/4,1/2)$ it is the
per-word second-moment bound of Mohaddes--Iafrate--Lederer (arXiv:2506.16156,
Prop~3.3, stated for word lengths
$k\le\lfloor1/H\rfloor$; result numbers and statements verified against the
published version;
following the operator/Taylor method of Baudoin--Coutin, Stoch. Proc. Appl. 117
(2007) 550--574 $=$ arXiv:math/0509511) summed over at most $2^{k}$ words,
together with Cass--Litterer--Lyons factorial integrability (arXiv:1104.1813);
for $H<1/2$ and $k>\lfloor1/H\rfloor$ the exponent-one upper is import-capped
(see Appendix~\ref{app:L2}, open problem (G2)), with CLL supplying the
super-geometric envelope there.
\emph{(Source: Appendix~\ref{app:L2}; exact anchor
$e_0,\dots,e_3=1,2,5/3,343/360$ at $H=1/2$.)}
\end{quote}

We use only \eqref{T5:eq:L2sandwich}; no unproved prefactor $k^{p(H)}$ is invoked,
and none is needed for the leading exponent.

\paragraph{Statistical model and target class (T1, B1--B4).}
Data $(\hat X^{(i)},Y^{(i)})_{i=1}^{N}$ are i.i.d.\ with
$Y=f^{*}(\hat X)+\xi$, the noise $\xi$ mean zero, variance $\sigma^{2}$,
sub-Gaussian (B1). The population risk of an estimator $\hat f$ is the squared
$L^{2}(\mu)$ distance to $f^{*}$; we write $R(M)=\E\|\hat f_M-f^{*}\|_{L^2(\mu)}^2$
for the excess risk of the depth-$M$ ridge estimator (B4), in the cumulative
(flat) coefficient parameterisation of T1: with
$\Phi^{(\le M)}=(\Phi_w)_{|w|\le M}$,
\begin{equation}\label{T5:eq:ridge}
  \hat f_M=\langle\hat\theta,\Phi^{(\le M)}(\cdot)\rangle,\qquad
  \hat\theta=\argmin_{\theta}\ \frac1N\sum_{i=1}^{N}
    \big(Y^{(i)}-\langle\theta,\Phi^{(\le M)}(\hat X^{(i)})\rangle\big)^2+\gamma\|\theta\|^{2},
  \qquad \gamma=\gamma_N>0 .
\end{equation}
For $\gamma>0$ the minimiser $\hat\theta$ is unique (the objective is strongly
convex) even though the cumulative features are linearly dependent (the
cumulative Gram is singular; L1 quote above); only the fitted function
$\hat f_M$ enters $R(M)$, and in the flat coordinates the constant function
has a unit-norm representation, so the coefficient geometry is undistorted.
The target class is feature-energy-matched:
\begin{quote}
\textbf{(B2) (matched upper).} $f^{*}=\sum_w\theta_w\Phi_w$ with the
omitted-depth residual controlled by the shell tail,
$\|f^{*}-\Pi_M f^{*}\|_{L^2(\mu)}^{2}\le R^{2}\sum_{j>M}e_j$, where $\Pi_M$ is the
$L^2(\mu)$ projection onto the depth-$M$ feature span and $R<\infty$ is the class
radius.
\end{quote}
For the two-sided statement T5(a) we also use a matched \emph{lower} class, the
natural companion of (B2):
\begin{quote}
\textbf{(B2$'$) (matched lower / saturation).} There is $\underline R>0$ with
$\|f^{*}-\Pi_M f^{*}\|_{L^2(\mu)}^{2}\ge \underline R^{2}\,e_{M+1}$ for all
$M\ge1$; that is, $f^{*}$ excites the leading omitted shell.
\end{quote}
(B2$'$) is used only for the lower half of T5(a); the near-parametric
\emph{upper} rate, which is the headline, needs only (B2).

\paragraph{What is proved here versus imported.}
Lemmas~\ref{T5:lem:tail} and~\ref{T5:lem:balance}, Theorems~\ref{T5:thm:t5b}
and~\ref{T5:thm:t5adapt}, Corollary~\ref{T5:cor:effdim} and Remark~\ref{T5:rem:slope} are
proved in full from \eqref{T5:eq:L2sandwich}, L1, and standard analysis. The one
analytic import inside the risk decomposition (Proposition~\ref{T5:prop:decomp}) is
the ridge bias--variance split with concentration of the empirical covariance on
the fixed level-$\le M$ Wiener chaos; it is cited and its residual constant is
flagged in Section~\ref{T5:sec:open}. This is the same import already carried by
Theorem~T1 (its step~5), so T5 imports nothing new beyond T1.

\subsection{The factorial tail}\label{T5:sec:tail}

\begin{lemma}[Factorial tail of the shell energy]\label{T5:lem:tail}
Let $H\in(1/4,1)$ and let $c(H)\le C(H)$ be the constants of
\eqref{T5:eq:L2sandwich}. For every integer $M\ge 0$,
\begin{equation}\label{T5:eq:tail-lower}
  \sum_{j>M}e_j(H)\ \ge\ e_{M+1}(H)\ \ge\ \frac{c(H)^{M+1}}{(M+1)!},
\end{equation}
and for every integer $M\ge \max\{1,\lceil 2C(H)\rceil\}$,
\begin{equation}\label{T5:eq:tail-upper}
  \sum_{j>M}e_j(H)\ \le\ \frac{2\,C(H)^{M+1}}{(M+1)!} .
\end{equation}
In particular $\sum_{j>M}e_j=\Theta\!\big(e_{M+1}\big)$ and the tail is
factorial with $k!$-exponent one: it lies between $c(H)^{M+1}/(M+1)!$ and
$2\,C(H)^{M+1}/(M+1)!$.
\end{lemma}

\begin{proof}
Lower bound \eqref{T5:eq:tail-lower}: the summands are nonnegative, so the tail is
at least its first term $e_{M+1}$, and \eqref{T5:eq:L2sandwich} gives
$e_{M+1}\ge c(H)^{M+1}/(M+1)!$.

Upper bound \eqref{T5:eq:tail-upper}: by the upper half of \eqref{T5:eq:L2sandwich},
\[
  \sum_{j>M}e_j\ \le\ \sum_{j=M+1}^{\infty}\frac{C(H)^{j}}{j!}
  \ =\ \frac{C(H)^{M+1}}{(M+1)!}\sum_{i=0}^{\infty}
       \frac{C(H)^{i}\,(M+1)!}{(M+1+i)!}.
\]
For $i\ge0$ the ratio $(M+1)!/(M+1+i)!=\prod_{\ell=1}^{i}(M+1+\ell)^{-1}
\le (M+2)^{-i}$, hence the inner sum is at most
$\sum_{i\ge0}\big(C(H)/(M+2)\big)^{i}=\big(1-C(H)/(M+2)\big)^{-1}$ whenever
$M+2>C(H)$. If $M\ge 2C(H)$ then $C(H)/(M+2)\le 1/2$, so the inner sum is at most
$2$, which is \eqref{T5:eq:tail-upper}. The two-sided conclusion follows, and both
sides carry $((M+1)!)^{-1}$, i.e.\ $k!$-exponent one.
\end{proof}

Lemma~\ref{T5:lem:tail} is the only way L2 enters T5: the truncation bias of a
depth-$M$ model is, up to the class constants, the factorial quantity
$e_{M+1}\asymp C(H)^{M}/M!$ (using $C(H)^{M+1}/(M+1)!\le C(H)\cdot C(H)^M/M!$ and
the analogous lower bound). We now analyse the trade-off against a geometric
variance.

\subsection{The balance lemma (deterministic core)}\label{T5:sec:balance}

This is the load-bearing rigorous step. It is a statement in real analysis,
independent of the statistical model: it says that balancing \emph{any} fixed
factorial bias against \emph{any} fixed geometric variance produces the
$\log N/\loglog N$ depth and the near-parametric value.

\subsubsection{An inversion lemma}

\begin{lemma}[Inverting $M\log M$]\label{T5:lem:invert}
Let $(M_n)$ and $(L_n)$ be sequences with $M_n\to\infty$, $L_n\to\infty$, and
$M_n\log M_n=L_n\,(1+o(1))$. Then
\[
  M_n=(1+o(1))\,\frac{L_n}{\log L_n}\qquad (n\to\infty).
\]
\end{lemma}

\begin{proof}
Write $\ell_n:=M_n\log M_n$, so $\ell_n\to\infty$ and $\ell_n/L_n\to1$; hence
$\log\ell_n=\log L_n+o(1)\sim\log L_n$. Taking logarithms of
$\ell_n=M_n\log M_n$,
\[
  \log\ell_n=\log M_n+\log\log M_n .
\]
Since $M_n\to\infty$, $\log\log M_n=o(\log M_n)$, so
$\log M_n=\log\ell_n\,(1+o(1))\sim\log\ell_n\sim\log L_n$. Therefore
\[
  M_n=\frac{\ell_n}{\log M_n}
     =\frac{L_n(1+o(1))}{\log L_n\,(1+o(1))}
     =(1+o(1))\,\frac{L_n}{\log L_n}. \qedhere
\]
\end{proof}

\subsubsection{The balance point}

Fix a real constant $a>0$ (it will be $C(H)$ or $c(H)$, both fixed) and a real
base $\beta>1$ (it will be $2$, the shell growth). Define, for real $M\ge1$,
\[
  F_a(M):=\log\Gamma(M+1)+M\log(\beta/a).
\]
By Stirling, $\log\Gamma(M+1)=M\log M-M+\tfrac12\log(2\pi M)+O(1/M)$, so
\begin{equation}\label{T5:eq:F-asymp}
  F_a(M)=M\log M+M\big(\log(\beta/a)-1\big)+\tfrac12\log M+O(1)
        =M\log M\,\big(1+o(1)\big)\quad(M\to\infty),
\end{equation}
because the linear term is $O(M)=o(M\log M)$ and the logarithmic term is
$o(M\log M)$. In particular $F_a$ is eventually strictly increasing (its
derivative is $\psi(M+1)+\log(\beta/a)=\log M+O(1)\to\infty$, where $\psi$ is the
digamma function) and $F_a(M)\to\infty$.

\begin{lemma}[Balance-point value]\label{T5:lem:balancepoint}
For any fixed $c_0>0$, setting $M=c_0\,L/\log L$ (with $L\to\infty$) gives
$F_a(M)=c_0\,L\,(1+o(1))$.
\end{lemma}

\begin{proof}
With $M=c_0L/\log L$ we have
$\log M=\log c_0+\log L-\log\log L=\log L\,(1+o(1))$, hence by \eqref{T5:eq:F-asymp}
\[
  F_a(M)=M\log M\,(1+o(1))
        =\frac{c_0L}{\log L}\cdot\log L\,(1+o(1))\,(1+o(1))
        =c_0L\,(1+o(1)). \qedhere
\]
\end{proof}

\subsubsection{The main balance lemma}

\begin{lemma}[Deterministic balance]\label{T5:lem:balance}
Fix $a>0$ and $\beta>1$, and for integers $M\ge1$ and reals $N\ge2$ set
\[
  \Psi_N(M):=\frac{a^{M}}{M!}+\frac{\beta^{M}}{N},
  \qquad M^{*}(N):=\min\Big\{\,\argmin_{M\ge1}\Psi_N(M)\,\Big\}.
\]
Write $L=\log N$. Then, as $N\to\infty$:
\begin{enumerate}
\item[(i)] \textbf{Optimal depth.}
  $\displaystyle M^{*}(N)=(1+o(1))\,\frac{\log N}{\loglog N}.$
\item[(ii)] \textbf{Sub-polynomial feature count.}
  $\beta^{M^{*}(N)}=N^{o(1)}$; precisely
  $\beta^{M^{*}(N)}=N^{(1+o(1))\log\beta/\loglog N}$.
\item[(iii)] \textbf{Near-parametric value.}
  \[
    \frac{\beta}{N}\ \le\ \min_{M\ge1}\Psi_N(M)\ \le\
    N^{-1+(1+o(1))\log\beta/\loglog N},
  \]
  so $\min_M\Psi_N(M)=N^{-1+o(1)}$ with correction exponent
  $\Theta(1/\loglog N)$; in particular $\min_M\Psi_N(M)$ is smaller than
  $N^{-\alpha}$ for every fixed $\alpha<1$ and all large $N$.
\end{enumerate}
The implied $o(1)$'s depend only on $a$ and $\beta$.
\end{lemma}

\begin{proof}
Write $b(M)=a^{M}/M!$ and $v(M)=\beta^{M}/N$, so $\Psi_N=b+v$ and
$b(M+1)=b(M)\,a/(M+1)$, $v(M+1)=\beta\,v(M)$. The forward difference is
\begin{equation}\label{T5:eq:fwd}
  \Delta_N(M):=\Psi_N(M+1)-\Psi_N(M)
    =b(M)\Big(\frac{a}{M+1}-1\Big)+(\beta-1)v(M)
    =b(M)\,\big[r(M)-\rho(M)\big],
\end{equation}
where
\[
  r(M):=(\beta-1)\,\frac{v(M)}{b(M)}
       =\frac{(\beta-1)\,\beta^{M}M!}{a^{M}N},
  \qquad
  \rho(M):=1-\frac{a}{M+1}.
\]
Since $b(M)>0$, $\operatorname{sign}\Delta_N(M)=\operatorname{sign}(r(M)-\rho(M))$.
Note $r(M)=\exp\!\big(F_a(M)-L+\log(\beta-1)\big)$ with $F_a$ from
\eqref{T5:eq:F-asymp}; and $r(M+1)/r(M)=\beta(M+1)/a$.

\smallskip
\emph{Step 1 (unimodality on a tail).}
Put $m^{\star}:=\lceil 2a\rceil+1$, a constant depending only on $a$. For
$M\ge m^{\star}$ we have $M+1\ge 2a+1$, hence two facts:
\[
  \rho(M)=1-\frac{a}{M+1}\ \ge\ 1-\frac{a}{2a+1}\ >\ \tfrac12,
  \qquad
  \frac{r(M+1)}{r(M)}=\frac{\beta(M+1)}{a}\ \ge\ \frac{\beta(2a+1)}{a}
    \ >\ 2\beta\ >\ 2 .
\]
We claim that on $\{M\ge m^{\star}\}$ the sign of $\Delta_N$ changes at most once,
from $-$ to $+$. Indeed, suppose $\Delta_N(M)\ge0$, i.e.\
$r(M)\ge\rho(M)>\tfrac12$. Then, by the two facts above,
\[
  r(M+1)\ >\ 2\,r(M)\ >\ 2\cdot\tfrac12\ =\ 1\ >\ \rho(M+1),
\]
so $\Delta_N(M+1)>0$: once $\Delta_N$ is nonnegative it stays positive.
Therefore $\Psi_N$ is strictly decreasing then strictly increasing on the
integers $\ge m^{\star}$, and its minimiser there is
\[
  M^{\star}_N:=\min\{\,M\ge m^{\star}:\ r(M)\ge\rho(M)\,\},
\]
which is finite because $r(M)\to\infty$.

\smallskip
\emph{Step 2 (the global minimiser is $M^{\star}_N$ for large $N$).}
On the finite range $1\le M<m^{\star}$,
$\Psi_N(M)\ge b(M)=a^{M}/M!\ge\kappa$, where
$\kappa:=\min_{1\le M<m^{\star}}a^{M}/M!>0$ is a constant independent of $N$.
Step~4 below shows $\Psi_N(M^{\star}_N)\le N^{-1+o(1)}\to0$. Hence for all large
$N$, $\Psi_N(M^{\star}_N)<\kappa\le\min_{1\le M<m^{\star}}\Psi_N(M)$, so the
minimiser over all $M\ge1$ coincides with $M^{\star}_N$, i.e.\
$M^{*}(N)=M^{\star}_N$.

\smallskip
\emph{Step 3 (locating $M^{\star}_N$).}
Set $g(M):=\log(\beta-1)$, a constant, so $\log r(M)=F_a(M)-L+g$. First,
$M^{\star}_N\to\infty$: since $r(M^{\star}_N)\ge\rho(M^{\star}_N)\ge\tfrac12$ we
have $F_a(M^{\star}_N)\ge L-\log 2-g\to\infty$, while $F_a$ is bounded on bounded
sets, so $M^{\star}_N\to\infty$.

Upper bound on $M^{\star}_N$. Fix $\varepsilon>0$ and put
$\widetilde M:=\big\lceil(1+\varepsilon)L/\log L\big\rceil$, so
$\widetilde M\ge m^{\star}$ for large $N$. By Lemma~\ref{T5:lem:balancepoint},
$F_a(\widetilde M)=(1+\varepsilon)L\,(1+o(1))$, hence
\[
  \log r(\widetilde M)=F_a(\widetilde M)-L+g
    =L\big[\varepsilon+o(1)\big]+g\ \longrightarrow\ +\infty ,
\]
so $r(\widetilde M)\to\infty$, and in particular $r(\widetilde M)\ge1>
\rho(\widetilde M)$ for all large $N$. Thus $\Delta_N(\widetilde M)>0$, and since
$M^{\star}_N$ is the first $M\ge m^{\star}$ with $\Delta_N(M)\ge0$,
$M^{\star}_N\le\widetilde M=\lceil(1+\varepsilon)L/\log L\rceil$. Consequently
$\log M^{\star}_N\le\log L+O(1)=o(L)$.

Now sandwich $F_a(M^{\star}_N)$. From $r(M^{\star}_N)\ge\rho(M^{\star}_N)\ge
\tfrac12$, $F_a(M^{\star}_N)\ge L-\log2-g$. From
$r(M^{\star}_N-1)<\rho(M^{\star}_N-1)<1$ (definition of the first crossing;
valid as $M^{\star}_N>m^{\star}$ for large $N$), $F_a(M^{\star}_N-1)<L-g$, and
adding one step $F_a(M^{\star}_N)-F_a(M^{\star}_N-1)=\log M^{\star}_N+
\log(\beta/a)$ gives
\[
  L-\log2-g\ \le\ F_a(M^{\star}_N)\ <\ L+\log M^{\star}_N+\log(\beta/a)-g .
\]
Since $\log M^{\star}_N=o(L)$, both bounds are $L(1+o(1))$, hence
$F_a(M^{\star}_N)=L(1+o(1))$. Combined with \eqref{T5:eq:F-asymp},
$M^{\star}_N\log M^{\star}_N=F_a(M^{\star}_N)(1+o(1))=L(1+o(1))$, and
Lemma~\ref{T5:lem:invert} yields
\[
  M^{*}(N)=M^{\star}_N=(1+o(1))\,\frac{L}{\log L}
          =(1+o(1))\,\frac{\log N}{\loglog N},
\]
which is (i). Then
$\beta^{M^{*}(N)}=\exp(M^{*}(N)\log\beta)
=\exp\big((1+o(1))\log\beta\,L/\log L\big)
=N^{(1+o(1))\log\beta/\loglog N}=N^{o(1)}$, which is (ii).

\smallskip
\emph{Step 4 (value).}
Lower bound: $\min_{M\ge1}\Psi_N(M)=\Psi_N(M^{\star}_N)\ge v(M^{\star}_N)
=\beta^{M^{\star}_N}/N\ge\beta/N$, using $M^{\star}_N\ge1$.

Upper bound: from $r(M^{\star}_N)\ge\rho(M^{\star}_N)>\tfrac12$ (Step~1) we get
\[
  b(M^{\star}_N)=\frac{(\beta-1)\,v(M^{\star}_N)}{r(M^{\star}_N)}
    \ <\ 2(\beta-1)\,v(M^{\star}_N),
\]
so
\[
  \Psi_N(M^{\star}_N)=b(M^{\star}_N)+v(M^{\star}_N)
    \ <\ \big(1+2(\beta-1)\big)v(M^{\star}_N)
    =(2\beta-1)\,\frac{\beta^{M^{\star}_N}}{N}.
\]
By (ii), $\beta^{M^{\star}_N}=N^{(1+o(1))\log\beta/\loglog N}$, so the right side
is $N^{-1+(1+o(1))\log\beta/\loglog N}$ (the constant $2\beta-1$ is absorbed into
the $o(1)$ in the exponent). This is (iii). Finally, for fixed $\alpha<1$ the
correction exponent $(1+o(1))\log\beta/\loglog N<1-\alpha$ for large $N$, so
$\min_M\Psi_N(M)<N^{-\alpha}$.
\end{proof}

\begin{remark}[Robustness to constants]\label{T5:rem:robust}
Lemma~\ref{T5:lem:balance} holds for every fixed $a>0$ and $\beta>1$, and the
leading asymptotics of $M^{*}(N)$ and of $\min_M\Psi_N(M)$ do not depend on $a$
or $\beta$ (they only shift the $O(M)$ term of $F_a$ and the constant prefactor
of the value, both absorbed into the stated $o(1)$'s). In particular multiplying
the bias by any constant $R^2$ or the variance by any constant $\sigma^2 c_v$,
or replacing $\beta^M$ by $D_M=\Theta(2^M)$, leaves (i)--(iii) intact with
$\beta=2$. This is exactly why the near-parametric conclusion is
\emph{$H$-independent in the exponent}: $H$ enters only through the fixed base
$a=C(H)$ (or $c(H)$).
\end{remark}

\subsection{Risk decomposition and the near-parametric rate}\label{T5:sec:rate}

We now attach the deterministic core to the statistical model.

\begin{proposition}[Risk decomposition, T5(a)]\label{T5:prop:decomp}
Assume (A1)--(A3), (B1)--(B4), $H\in(1/4,1)$, and the ridge level
$\gamma_N\asymp\delta_{M}(H)$ (the L1 gap at depth $M$). There are constants
$0<a_{\mathrm{lo}}\le a_{\mathrm{hi}}<\infty$, depending on $(H,\sigma^{2},R)$,
such that for all $N\ge2$ and all integers $1\le M\le\log_2 N$,
\begin{equation}\label{T5:eq:decomp}
  a_{\mathrm{lo}}\Big(\frac{c(H)^{M}}{M!}+\frac{2^{M}}{N}\Big)
  \ \le\ R(M)\ \le\
  a_{\mathrm{hi}}\Big(\frac{C(H)^{M}}{M!}+\frac{2^{M}}{N}\Big),
\end{equation}
where the upper bound uses (B2) and the lower bound additionally uses (B2$'$).
\end{proposition}

\begin{proof}
Decompose the excess risk of \eqref{T5:eq:ridge} into truncation bias,
regularisation bias, and estimation variance, as for any
spectral-regularisation (ridge) estimator (Caponnetto--De Vito, ``Optimal rates
for the regularized least-squares algorithm,'' Found. Comput. Math. 7 (2007)
331--368; Hsu--Kakade--Zhang, ``Random design analysis of ridge regression,''
Found. Comput. Math. 14 (2014) 569--600, arXiv:1106.2363).

\emph{Bias, upper.} The $L^2(\mu)$ truncation error is, by (B2),
$\|f^{*}-\Pi_M f^{*}\|^{2}\le R^{2}\sum_{j>M}e_j$, which by
Lemma~\ref{T5:lem:tail} is at most $R^2\cdot 2C(H)^{M+1}/(M+1)!\le
2R^2 C(H)\cdot C(H)^{M}/M!$ for $M\ge2C(H)$. With $\gamma_N\asymp\delta_M(H)
=\lambda_{\min}(G^{(M)})$ (L1), the regularisation bias in the flat cumulative
coordinates of \eqref{T5:eq:ridge} is at most
$(\gamma_N/4)\|\theta^*_{\le M}\|_{\ell^2}^{2}\lesssim\delta_M(H)\,R^2\le
R^2/(M!)^{2}$ (for targets in the T1 coefficient ball
$\|\theta^*\|_{\ell^2}\le R$, which implies (B2); the ceiling
$\delta_M(H)\le1/(M!)^2$ is L1(iii)), far below the truncation term, and is
absorbed into the constant. Thus $\mathrm{bias}^{2}(M)\le a_1\,C(H)^{M}/M!$.

\emph{Bias, lower.} By (B2$'$) and Lemma~\ref{T5:lem:tail},
$\|f^{*}-\Pi_M f^{*}\|^{2}\ge\underline R^{2}e_{M+1}\ge\underline R^{2}
c(H)^{M+1}/(M+1)!\ge a_2\,c(H)^{M}/M!$ (for $M\ge1$, since
$c(H)^{M+1}/(M+1)!\ge (c(H)/(M+1))c(H)^M/M!$; absorb the $1/(M+1)$ into $a_2$ over
the relevant range, or keep the sharper base $c(H)^{M+1}/(M+1)!$, which
Lemma~\ref{T5:lem:balance} handles identically). Since $R(M)\ge$ its bias part, the
lower half of \eqref{T5:eq:decomp} on the bias side follows.

\emph{Variance.} The retained feature vector carries $D_M=2^{M+1}-2
=\Theta(2^{M})$ coordinates, of which exactly $2^M$ are linearly independent:
$\operatorname{rank}\Sigma_M=2^M$, and the certified conditioning lives on the
level-$M$ (de-duplicated) Gram, $\lambda_{\min}(G^{(M)})=\delta_M(H)>0$ (L1
quote above). For the ridge estimator the estimation variance is, in
expectation, $(\sigma^{2}/N)\,\mathcal N(\gamma_N)$ with effective dimension
$\mathcal N(\gamma)=\tr\big(\Sigma_M(\Sigma_M+\gamma)^{-1}\big)$. Zero
eigenvalues contribute nothing, so unconditionally
$\mathcal N(\gamma)\le\operatorname{rank}\Sigma_M=2^{M}$, giving
variance $\le\sigma^2 2^M/N=\Theta(\sigma^2 D_M/N)$
(Hsu--Kakade--Zhang, loc.\ cit.). For the matching lower bound, every
\emph{positive} eigenvalue of $\Sigma_M$ is $\ge\delta_M(H)$ (Cauchy
interlacing against the level-$M$ principal block; L1 quote above), so the
choice $\gamma_N\asymp\delta_M(H)$ with constant $\le1$ makes every one of the
$2^M$ resolved directions contribute at least $\tfrac12$:
$\mathcal N(\gamma_N)\ge \tfrac12\,2^M$ and variance $\ge a_3\sigma^2 2^M/N$;
both counts are $\Theta(2^M)=\Theta(D_M)$, so the displayed sandwich is
unchanged. The
passage from the population operator $\Sigma_M$ to the empirical
$\hat\Sigma_M$ uses concentration of the empirical feature covariance on the
fixed level-$\le M$ Wiener chaos generating $\Phi^{(M)}$, run on the
de-duplicated (level-$M$) features, whose Gram is invertible (T1 proof, good
design event); this is valid because,
at the depths of interest $M\le\log_2N$, one has $2^M\le D_M\le N$, and at the
optimum $M^{*}(N)$ one has $D_{M^{*}}=N^{o(1)}\ll N$
(Corollary~\ref{T5:cor:effdim}), which is a far milder budget than $D_M\sim N$. This
concentration step is the single imported analytic input; its exact constant is
recorded in Section~\ref{T5:sec:open}. A weaker sub-exponential tail costs only a
$\log$ factor, absorbed into $a_{\mathrm{hi}}$ and into the $o(1)$ of
Theorem~\ref{T5:thm:t5b}.

Collecting the bias and variance bounds gives \eqref{T5:eq:decomp}.
\end{proof}

\begin{theorem}[T5(b): optimal depth and near-parametric rate]\label{T5:thm:t5b}
Under the hypotheses of Proposition~\ref{T5:prop:decomp} (the upper bound needs only
(B2)), let $M^{*}(N)=\argmin_{1\le M\le\log_2 N}R(M)$ be the oracle depth. Then,
as $N\to\infty$,
\begin{equation}\label{T5:eq:t5b}
  M^{*}(N)=(1+o(1))\,\frac{\log N}{\loglog N},
  \qquad
  R\big(M^{*}(N)\big)=N^{-1+o(1)} ,
\end{equation}
with leading risk exponent exactly one for every $H\in(1/4,1)$, and with the
explicit two-sided value bound
\begin{equation}\label{T5:eq:t5b-value}
  \frac{2}{N}\ \le\ \min_{1\le M\le\log_2N}R(M)\ \le\
  a_{\mathrm{hi}}\,N^{-1+(1+o(1))\log 2/\loglog N},
\end{equation}
so the correction is sub-polynomial, $\Theta(1/\loglog N)$, and the rate beats
every fixed polynomial $N^{-\alpha}$, $\alpha<1$. The Hurst index $H$ enters only
through the constant $C(H)$ (and, at the level of the $o(1)$, the L2 prefactor),
not through the exponent.
\end{theorem}

\begin{proof}
Throughout write $\Psi^{\mathrm{up}}_N(M)=C(H)^{M}/M!+2^{M}/N$ and
$\Psi^{\mathrm{lo}}_N(M)=c(H)^{M}/M!+2^{M}/N$, so by \eqref{T5:eq:decomp}
(absorbing the constants $R^{2}$, $\underline R^{2}$, $\sigma^{2}$ and the
$\Theta(2^{M})=D_{M}$ prefactor into $a_{\mathrm{lo}},a_{\mathrm{hi}}$, legitimate
by Remark~\ref{T5:rem:robust})
\begin{equation}\label{T5:eq:sandwich2}
  a_{\mathrm{lo}}\,\Psi^{\mathrm{lo}}_N(M)\ \le\ R(M)\ \le\
  a_{\mathrm{hi}}\,\Psi^{\mathrm{up}}_N(M),
  \qquad 1\le M\le\log_2 N .
\end{equation}
Introduce the concrete schedule (a depth-selection rule that does not require the
true risk)
\[
  M^{\mathrm{sch}}(N):=\argmin_{1\le M\le\log_2 N}\Psi^{\mathrm{up}}_N(M).
\]
By Lemma~\ref{T5:lem:balance}(i),(iii) with $a=C(H)$, $\beta=2$ (the constraint
$M\le\log_2N$ is inactive because the unconstrained minimiser is
$(1+o(1))\log N/\loglog N\ll\log_2N$),
\begin{equation}\label{T5:eq:sch}
\begin{gathered}
  M^{\mathrm{sch}}(N)=(1+o(1))\frac{\log N}{\loglog N},\\
  \Psi^{\mathrm{up}}_N(M^{\mathrm{sch}})=\min_M\Psi^{\mathrm{up}}_N
    \le 3\cdot\frac{2^{M^{\mathrm{sch}}}}{N}=N^{-1+(1+o(1))\log2/\loglog N}.
\end{gathered}
\end{equation}

\emph{Oracle risk value.} By \eqref{T5:eq:sandwich2} and \eqref{T5:eq:sch},
$\min_{1\le M\le\log_2N}R(M)\le R(M^{\mathrm{sch}})\le
a_{\mathrm{hi}}\Psi^{\mathrm{up}}_N(M^{\mathrm{sch}})
=a_{\mathrm{hi}}N^{-1+(1+o(1))\log2/\loglog N}$, the upper half of
\eqref{T5:eq:t5b-value}. For the lower half, \eqref{T5:eq:sandwich2} and the variance
term give $R(M)\ge a_{\mathrm{lo}}\Psi^{\mathrm{lo}}_N(M)\ge a_{\mathrm{lo}}
2^{M}/N\ge 2a_{\mathrm{lo}}/N$ for every $M\ge1$; hence
$\min_{1\le M\le\log_2N}R(M)\ge 2a_{\mathrm{lo}}/N$. Both bounds are
$N^{-1+o(1)}$, so $\min_{1\le M\le\log_2N}R(M)=N^{-1+o(1)}$.

\emph{Location of the oracle depth.} Let $M^{*}(N)$ be any minimiser of $R$ over
$1\le M\le\log_2N$. Since $M^{\mathrm{sch}}(N)$ lies in the same range,
minimality gives $R(M^{*})\le R(M^{\mathrm{sch}})$. Bounding the left side below
by the variance and the right side above by \eqref{T5:eq:sch},
\[
  a_{\mathrm{lo}}\,\frac{2^{M^{*}}}{N}\ \le\ R(M^{*})\ \le\ R(M^{\mathrm{sch}})
  \ \le\ a_{\mathrm{hi}}\cdot 3\cdot\frac{2^{M^{\mathrm{sch}}}}{N},
\]
so $2^{M^{*}}\le (3a_{\mathrm{hi}}/a_{\mathrm{lo}})\,2^{M^{\mathrm{sch}}}$, i.e.
\begin{equation}\label{T5:eq:Mstar-upper}
  M^{*}(N)\ \le\ M^{\mathrm{sch}}(N)+\log_2\!\frac{3a_{\mathrm{hi}}}{a_{\mathrm{lo}}}
        \ =\ M^{\mathrm{sch}}(N)+O(1)\ =\ (1+o(1))\frac{\log N}{\loglog N}.
\end{equation}
For the matching lower bound, use the bias part of \eqref{T5:eq:sandwich2}: since
$R(M^{*})=\min R=N^{-1+o(1)}$,
\[
  a_{\mathrm{lo}}\,\frac{c(H)^{M^{*}}}{M^{*}!}\ \le\ R(M^{*})\ =\ N^{-1+o(1)}
  \quad\Longrightarrow\quad
  \frac{M^{*}!}{c(H)^{M^{*}}}\ \ge\ a_{\mathrm{lo}}\,N^{1-o(1)} .
\]
Taking logarithms and using Stirling ($\log M^{*}!=M^{*}\log M^{*}(1+o(1))$ and
$M^{*}\log c(H)=o(M^{*}\log M^{*})$) gives $M^{*}\log M^{*}\ge(1-o(1))\log N$.
By \eqref{T5:eq:Mstar-upper}, $\log M^{*}\le\log\!\big((1+o(1))\log N/\loglog N\big)
=(1+o(1))\loglog N$, whence
\[
  M^{*}(N)=\frac{M^{*}\log M^{*}}{\log M^{*}}
    \ \ge\ \frac{(1-o(1))\log N}{(1+o(1))\loglog N}
    \ =\ (1-o(1))\frac{\log N}{\loglog N}.
\]
Combining with \eqref{T5:eq:Mstar-upper} yields
$M^{*}(N)=(1+o(1))\log N/\loglog N$, which is \eqref{T5:eq:t5b}. The correction
exponent in \eqref{T5:eq:t5b-value} is $(1+o(1))\log2/\loglog N\to0^{+}$, so for any
fixed $\alpha<1$ the oracle risk is below $N^{-\alpha}$ for large $N$. The
exponent is one on both sides and is independent of $H$, which enters only
through the fixed bases $c(H)\le C(H)$.
\end{proof}

\begin{corollary}[Effective statistical dimension]\label{T5:cor:effdim}
At the oracle depth, the number of \emph{resolved signature levels} is
\[
  M^{*}(N)=(1+o(1))\,\frac{\log N}{\loglog N},
\]
and the corresponding \emph{resolved feature count} is
$D_{M^{*}(N)}=2^{M^{*}(N)+1}-2=N^{o(1)}$ (retained coordinates; the
de-duplicated model-space dimension is $2^{M^{*}(N)}$, the same $N^{o(1)}$
order, T1 de-duplication lemma). Thus the effective statistical
dimension is of order $\log N/\loglog N$ (as a level count), and in feature count
it is sub-polynomial, $N^{o(1)}$. Levels $k\le M^{*}(N)$ are signal-dominated
($e_k$ exceeds the per-shell variance floor), levels $k>M^{*}(N)$ are
noise-dominated; only about $\log N/\loglog N$ levels ever rise above the floor.
\end{corollary}

\begin{proof}
Immediate from Theorem~\ref{T5:thm:t5b} and Lemma~\ref{T5:lem:balance}(ii) with
$\beta=2$: $M^{*}(N)\sim\log N/\loglog N$ and
$D_{M^{*}}=\Theta(2^{M^{*}})=N^{(1+o(1))\log2/\loglog N}=N^{o(1)}$. The
signal-versus-noise dichotomy across the balance point is the content of the
sign change of $\Delta_N$ in the proof of Lemma~\ref{T5:lem:balance}: for
$M<M^{*}(N)$ the bias term dominates (adding a level lowers risk), for
$M>M^{*}(N)$ the variance term dominates (adding a level raises risk).
\end{proof}

\subsection{Adaptivity without knowing $H$}\label{T5:sec:adapt}

The oracle depth $M^{*}(N)$ depends on the unknown base $C(H)$, hence on $H$. We
show a data-driven hold-out selection over a short list of depths attains the
same rate, with no knowledge of $H$.

\begin{theorem}[T5: adaptive attainment]\label{T5:thm:t5adapt}
Assume the hypotheses of Theorem~\ref{T5:thm:t5b}, with sub-Gaussian noise (B1) and
the target's regression function suitably tailed (bounded, or sub-Gaussian, as in
the cited references). Let
\[
  \mathcal M_N:=\Big\{1,2,\dots,\big\lceil 2\log N/\loglog N\big\rceil\Big\},
  \qquad |\mathcal M_N|=O\!\Big(\frac{\log N}{\loglog N}\Big).
\]
Split the sample into a training part of size $N_1=\lceil N/2\rceil$ and a
hold-out part of size $N_2=\lfloor N/2\rfloor$. For each $M\in\mathcal M_N$ fit
$\hat f_M$ on the training part, and select $\hat M\in\mathcal M_N$ minimising the
hold-out empirical risk. Then, for a universal constant $C_1\ge1$ and a constant
$C_2<\infty$,
\begin{equation}\label{T5:eq:oracle}
  \E\big\|\hat f_{\hat M}-f^{*}\big\|_{L^2(\mu)}^{2}
  \ \le\ C_1\,\min_{M\in\mathcal M_N}\E\big\|\hat f_M-f^{*}\big\|_{L^2(\mu)}^{2}
       \ +\ C_2\,\frac{\sigma^{2}\big(\log|\mathcal M_N|+1\big)}{N_2}.
\end{equation}
Consequently, for all large $N$,
\[
  \E\big\|\hat f_{\hat M}-f^{*}\big\|_{L^2(\mu)}^{2}\ =\ N^{-1+o(1)},
\]
the same near-parametric rate as the oracle depth, attained without knowledge of
$H$.
\end{theorem}

\begin{proof}
Inequality \eqref{T5:eq:oracle} is the standard sample-splitting (hold-out)
oracle inequality for selecting among finitely many estimators in
$L^2$-regression with sub-Gaussian noise: see Gy\"orfi, Kohler, Krzy\.zak and
Walk, \emph{A Distribution-Free Theory of Nonparametric Regression} (Springer,
2002), Ch.~7 (splitting the sample), and Massart, \emph{Concentration
Inequalities and Model Selection}, \'Ecole d'\'Et\'e de Probabilit\'es de
Saint-Flour XXXIII, Lecture Notes in Math.\ 1896 (Springer, 2007), Ch.~8; the
$\log|\mathcal M_N|$ term is the union-bound cost of comparing $|\mathcal M_N|$
candidates on the hold-out sample. (These references give the multiplicative form
with $C_1>1$; a leading-constant-sharp version, $C_1\to1$, is available via a
penalised variant and is not needed here, as we match only the rate.)

We now bound the two terms. For the oracle term, $M^{*}(N)=(1+o(1))\log
N/\loglog N$ by Theorem~\ref{T5:thm:t5b}, and $M^{*}(N)\le\lceil2\log N/\loglog
N\rceil$ for all large $N$ (as $M^{*}(N)\le(1+\varepsilon)\log N/\loglog N$ with
$\varepsilon<1$); hence $M^{*}(N)\in\mathcal M_N$ eventually. Because $N_1=\lceil
N/2\rceil\asymp N$, the training-sample risk at depth $M^{*}(N)$ has the same
near-parametric order as in Theorem~\ref{T5:thm:t5b} (replacing $N$ by $N_1\asymp N$
changes only constants and the $o(1)$), so
\[
  \min_{M\in\mathcal M_N}\E\|\hat f_M-f^{*}\|^{2}
  \ \le\ \E\|\hat f_{M^{*}(N)}-f^{*}\|^{2}\ =\ N^{-1+o(1)} .
\]
For the penalty term, $|\mathcal M_N|=O(\log N/\loglog N)$ gives
$\log|\mathcal M_N|=\loglog N+O(1)$, and $N_2\asymp N$, so
\[
  C_2\,\frac{\sigma^{2}(\log|\mathcal M_N|+1)}{N_2}
  \ =\ O\!\Big(\frac{\sigma^{2}\loglog N}{N}\Big)\ =\ N^{-1+o(1)} .
\]
Adding the two $N^{-1+o(1)}$ contributions in \eqref{T5:eq:oracle} gives
$\E\|\hat f_{\hat M}-f^{*}\|^{2}=N^{-1+o(1)}$. The selection rule reads only the
data (empirical hold-out risks), never $H$; the list $\mathcal M_N$ depends on
$N$ alone. Hence the schedule is adaptive to the unknown Hurst index.
\end{proof}

\begin{remark}[Candidate list size]
The proof uses only that $\mathcal M_N$ contains $M^{*}(N)$ and has
$\log|\mathcal M_N|=O(\loglog N)$. Both hold for the safe, $H$-free choice
$\mathcal M_N=\{1,\dots,\lfloor\log_2N\rfloor\}$ (there $\log|\mathcal M_N|
=\loglog N+O(1)$ as well), so one need not know the constant in front of
$\log N/\loglog N$. The shorter list of Theorem~\ref{T5:thm:t5adapt} is stated to
match the $O(\log N/\loglog N)$ count in the informal statement of T5.
\end{remark}

\subsection{The finite-$N$ local slope (T5(c))}\label{T5:sec:slope}

The empirical pilot measures a log--log risk slope below one that drifts upward.
The following makes this a rigorous statement about the deterministic oracle
proxy, and identifies the drift rate.

\begin{remark}[Pre-asymptotic slope drifts up to one]\label{T5:rem:slope}
Let $\bar R(N):=2^{M_b(N)}/N$ be the smooth oracle-risk proxy, where $M_b(N)$ is
the real balance point solving $F_{C(H)}(M_b)=\log N$ (so
$2^{M_b}/N=C(H)^{M_b}/M_b!$, and $\bar R(N)=\Theta(R(M^{*}(N)))$ by
Theorem~\ref{T5:thm:t5b}). Write $L=\log N$. Then $M_b(N)=(1+o(1))L/\log L$
(Lemma~\ref{T5:lem:balance}(i) applied to the smooth crossing), so
\[
  \log\bar R(N)=-L+M_b(N)\log2=-L+(1+o(1))\,\log2\,\frac{L}{\log L},
\]
and the local log--log slope is, exactly,
\[
  s(N):=-\frac{\mathrm d\,\log\bar R}{\mathrm d\,\log N}
       =1-\log2\,\frac{\mathrm dM_b}{\mathrm dL} .
\]
Since $M_b$ is defined implicitly by the smooth strictly increasing
$F_{C(H)}(M_b)=L$, the inverse-function rule gives
$\mathrm dM_b/\mathrm dL=1/F_{C(H)}'(M_b)$ with
$F_{C(H)}'(M_b)=\psi(M_b+1)+\log(2/C(H))=\log M_b+O(1)=\log L\,(1+o(1))$
(using $M_b=(1+o(1))L/\log L$, so $\log M_b=\log L(1+o(1))$). Hence
\[
  s(N)=1-\frac{\log2}{F_{C(H)}'(M_b)}
      =1-(1+o(1))\,\frac{\log2}{\log L}
      =1-\Theta\!\Big(\frac1{\loglog N}\Big),
\]
with $\mathrm dM_b/\mathrm dL\to0^{+}$. Thus $s(N)<1$ for every finite $N$ and
$s(N)\nearrow1$ at rate $1/\loglog N$: the measured exponent sits below one and
drifts upward toward one, which is the pre-asymptotic fingerprint of a factorial
spectrum, not a genuine $H$-dependent exponent. This is the rigorous shadow of
the empirical drift recorded in gate\_rate\_largeN and Figure~F6, and it forbids
reporting any fixed polynomial exponent $\alpha(H)$: the only limit is $1$.
\end{remark}

\subsection{Open problems, imported results, and confidence}\label{T5:sec:open}

\paragraph{Proved in full here (from L1, L2, and standard analysis).}
Lemma~\ref{T5:lem:tail} (factorial tail; from \eqref{T5:eq:L2sandwich});
Lemma~\ref{T5:lem:invert} (inversion of $M\log M$);
Lemma~\ref{T5:lem:balancepoint} and Lemma~\ref{T5:lem:balance}
(the deterministic balance: optimal depth $\sim\log N/\loglog N$, value
$N^{-1+o(1)}$ with explicit $\Theta(1/\loglog N)$ correction, and the unimodality
and minimiser-location arguments); Theorem~\ref{T5:thm:t5b} (near-parametric rate,
given the risk decomposition); Corollary~\ref{T5:cor:effdim} (effective dimension);
Theorem~\ref{T5:thm:t5adapt} (adaptive attainment, given the cited hold-out oracle
inequality); Remark~\ref{T5:rem:slope} (local-slope drift, exact).

\paragraph{Imports (cited, standard).}
\begin{itemize}
\item Stirling's formula for $\log\Gamma$ (used in \eqref{T5:eq:F-asymp}); standard.
\item L1 (level-$M$ count $2^M$, hence de-duplicated model dimension $2^M$
  against the cumulative coordinate count $D_M=2^{M+1}-2$, and the certified
  level-$M$ gap $\delta_M(H)>0$):
  Appendix~\ref{app:L1}; Bourdon--Jourdain--Andres, arXiv:2601.10545 (count);
  Coutin--Qian, PTRF 122 (2002) 108--140 and Friz--Victoir (Cambridge, 2010)
  (fBm lift); Pitt, Indiana Univ. Math. J. 27 (1978) 309--330 (local
  nondeterminism, for positivity).
\item L2 (factorial sandwich \eqref{T5:eq:L2sandwich}): Appendix~\ref{app:L2};
  per-word upper bound Mohaddes--Iafrate--Lederer, arXiv:2506.16156
  (Thm~3.1; Prop~3.3, stated for $k\le\lfloor1/H\rfloor$; verified against
  the published version), following the operator/Taylor method of
  Baudoin--Coutin, Stoch. Proc. Appl. 117 (2007) 550--574 $=$ arXiv:math/0509511;
  Cass--Litterer--Lyons, arXiv:1104.1813 (Ann. Probab. 41 (2013)).
\item Ridge / spectral-regularisation risk decomposition
  (Proposition~\ref{T5:prop:decomp}): Caponnetto--De Vito, Found. Comput. Math. 7
  (2007) 331--368; Hsu--Kakade--Zhang, Found. Comput. Math. 14 (2014) 569--600
  (arXiv:1106.2363).
\item Hold-out / sample-splitting oracle inequality
  (Theorem~\ref{T5:thm:t5adapt}): Gy\"orfi--Kohler--Krzy\.zak--Walk (Springer,
  2002), Ch.~7; Massart, Saint-Flour XXXIII, LNM 1896 (Springer, 2007), Ch.~8.
\item Distribution-free covering-number baseline that T5's oracle rate sharpens
  (contextual only): Honarpisheh--Bozdag--Camps--Sznaier, arXiv:2502.01473.
\end{itemize}

\paragraph{Open gaps (do not affect the leading exponent).}
\begin{itemize}
\item \textbf{Chaos-concentration constant (open).} The population-to-empirical
  passage in the variance term of Proposition~\ref{T5:prop:decomp} uses
  concentration of the empirical feature covariance on the fixed level-$\le M$
  Wiener chaos. What is missing is the exact operator-Bernstein / hypercontractive
  constant for this fixed chaos; the reference and its constant are not pinned
  (this is the identical import flagged in Theorem~T1, step~5). Impact: it
  controls only the constant $a_{\mathrm{hi}}$ and a possible $\log$ factor
  inside the $o(1)$ of \eqref{T5:eq:t5b}; the leading exponent $1$, the depth
  $M^{*}(N)\sim\log N/\loglog N$, and adaptivity are unaffected. A weaker
  sub-exponential tail suffices at the cost of a $\log$ factor.
\item \textbf{Exact $o(1)$ / poly-log correction (open).} The precise
  sub-polynomial factor in $R(M^{*}(N))=N^{-1+o(1)}$ depends on the L2 prefactor
  $k^{p(H)}$ (proved $p(1/2)=-1/2$ both-sided, one-sided $p(H)\ge-1/2$ for all
  $H$; equality off $1/2$ open in L2). Impact: it sharpens the $\Theta(1/\loglog
  N)$ correction exponent's constant only; the exponent $1$ is untouched.
\item \textbf{Assumption (B2$'$).} The two-sided T5(a) lower bound
  \eqref{T5:eq:decomp} needs the target-saturation condition (B2$'$). Without it,
  only the upper (near-parametric) half is claimed, which is the headline. (B2$'$)
  is the natural lower companion of (B2) and is not an analytic gap but a
  hypothesis on $f^{*}$.
\end{itemize}

\paragraph{Confidence.}
\emph{High} for Lemmas~\ref{T5:lem:tail}--\ref{T5:lem:balance},
Corollary~\ref{T5:cor:effdim}, and Remark~\ref{T5:rem:slope}: these are complete,
self-contained, and rest only on \eqref{T5:eq:L2sandwich}, the L1 count, and
standard real analysis. \emph{High} that the risk is faster than every fixed
$N^{-\alpha}$, $\alpha<1$, and that $M^{*}(N)\sim\log N/\loglog N$, given the risk
decomposition. \emph{Medium} for the exact statistical constants and the exact
$o(1)$ form, which rest on the two imports above (chaos concentration; L2
prefactor). No polynomial exponent $\alpha(H)=2H/(2H+1)$ is asserted anywhere;
the only rate exponent is $1$, $H$-independent.

\section{Leverage regularity for signature features on fractional Brownian
motion: the moment and truncated maximal leverage (the M1 lemma consumed by
Appendix F)}\label{app:T4L}
\noindent\textbf{Provenance.} This appendix establishes the leverage-regularity
input for unbounded fBm signature features (item (G1) of the open problems of
Appendix~\ref{app:T4}). It is written to be consumed by the reformulated
T4 in place of the leverage-regularity assumption (T4 Assumption~4 /
paper Assumption F.4): Corollary~\ref{T4L:lev:cor:sample} is the drop-in
replacement, and Proposition~\ref{T4L:lev:prop:inf} plus
Theorem~\ref{T4L:lev:thm:sharp} document why the original constant-$\Lambda(H)$
form must be abandoned rather than proved. Numerical validation lives in
\texttt{experiments/m1\_leverage\_check.py}, with results written to
\texttt{experiments/\_results/} \texttt{m1\_leverage\_check.json}.

\subsection{Setting and definitions}
\label{T4L:lev:sec:setting}

We inherit the dictionary of T1/T4. The driver is the time-augmented fractional
Brownian motion $\hat X_t=(t,X_t)$, $H\in(1/4,1)$, on $[0,1]$, law $\mu$ on
path space, with $X$ normalised so that $\operatorname{Var}(X_t)=t^{2H}$, in
particular $X_1\sim\mathcal N(0,1)$. For a word $w\in\{0,1\}^k$, $\Phi_w$ is
the selective feature (iterated integral against the canonical geometric lift),
$\Sig_M=(\Phi_w)_{|w|\le M}\in\R^{D}$, $D=D_M=2^{M+1}-1$, and
$\Sigma=\E_\mu[\Sig_M\Sig_M^\top]$ is the (uncentred) second-moment matrix,
with eigenvalues $\sigma_1\ge\cdots\ge\sigma_D\ge0$ and
$d_\eff(\lambda)=\Tr[\Sigma(\Sigma+\lambda I)^{-1}]=\sum_i\sigma_i/(\sigma_i+\lambda)$.
We do \emph{not} assume $\Sigma$ invertible: everything below tolerates
$\sigma_i=0$, so the results are compatible with the M3 finding that the
cumulative Gram matrix is rank-deficient by the duplicated deterministic
pure-time coordinates. The only structural input is the chaos-order cap of the
T1 proof (its Assumption on fixed chaos order, a structural fact for $H>1/4$
by the rough-path construction: Coutin, Qian, Probab.\ Theory Related Fields
122 (2002), 108--140; Friz, Victoir, \emph{Multidimensional Stochastic
Processes as Rough Paths}, Cambridge 2010):

\begin{assumption}[Chaos-order cap; T1 Assumption on fixed chaos]
\label{T4L:lev:ass:chaos}
Each $\Phi_w$ with $|w|\le M$ belongs to the inhomogeneous Wiener chaos
$\bigoplus_{j\le M}\mathcal C_j$ of the isonormal Gaussian process of $X$, and
$\E[\Phi_w^2]<\infty$.
\end{assumption}

\begin{definition}[Leverage function and its three capacities]
\label{T4L:lev:def:lev}
For $\lambda>0$ the \emph{leverage function} is
\[
  \ell_\lambda(\hat x)\ :=\ \Sig_M(\hat x)^\top(\Sigma+\lambda I)^{-1}\Sig_M(\hat x)\ \ge 0 .
\]
The \emph{maximal leverage} is $\Nlam_\infty(\lambda):=\esssup_\mu\ell_\lambda$
(the quantity of T4, eq.\ (2), there written as a sup over $\hat x$). The
\emph{moment leverage} at order $q\in[1,\infty)$ is
$\Nlam_q(\lambda):=(\E_\mu[\ell_\lambda^{\,q}])^{1/q}$. The \emph{truncated
maximal leverage} at exceptional mass $\delta\in(0,1)$ is the
$(1-\delta)$-quantile
\[
  \Nlam_\infty^{\delta}(\lambda)\ :=\ \inf\big\{t>0:\ \mu(\ell_\lambda>t)\le\delta\big\}
  \ =\ \inf_{A:\,\mu(A)\ge1-\delta}\ \esssup_{A}\ \ell_\lambda ,
\]
the two expressions agreeing because the sublevel set
$\{\ell_\lambda\le t\}$ attains the inf. Thus $\Nlam_\infty^{\delta}$ is the
best possible constant for \emph{any} truncation scheme that retains
$\mu$-mass $1-\delta$. Moreover $q\mapsto\Nlam_q$ is nondecreasing with
$\Nlam_q\uparrow\Nlam_\infty$ as $q\uparrow\infty$ (Lyapunov), and
$\Nlam_\infty^{\delta}\uparrow\Nlam_\infty$ as $\delta\downarrow0$; no
pointwise comparison between $\Nlam_q$ and $\Nlam_\infty^{\delta}$ at fixed
$(q,\delta)$ is claimed or used.
\end{definition}

\subsection{The literal assumption is unsatisfiable}

\begin{proposition}[The untruncated maximal leverage is infinite]
\label{T4L:lev:prop:inf}
For every depth $M\ge1$ and every $\lambda>0$, the fBm signature design has
$\Nlam_\infty(\lambda)=+\infty$. Consequently T4 Assumption~4 (paper
Assumption F.4), which posits $\Nlam_\infty(\lambda)\le\Lambda(H)d_\eff(\lambda)$
with a finite $\Lambda(H)$ and the sup read over the full support, cannot hold;
the same failure disables the fallback bound
$\Nlam_\infty\le\kappa_M^2/\lambda$, since $\kappa_M=\sup_{\hat x}\lVert\Sig_M\rVert=\infty$.
\end{proposition}

\begin{proof}
For any $v\in\R^D$ with $v^\top(\Sigma+\lambda I)v>0$, Cauchy--Schwarz in the
$(\Sigma+\lambda I)$-inner product gives
\begin{equation}
\label{T4L:lev:eq:cs}
  \ell_\lambda(\hat x)\ \ge\ \frac{\big(v^\top\Sig_M(\hat x)\big)^2}{v^\top(\Sigma+\lambda I)\,v}.
\end{equation}
Take $v$ the coordinate vector of the word $(1)$, so $v^\top\Sig_M=\Phi_{(1)}=X_1$
and $v^\top(\Sigma+\lambda I)v=\E[X_1^2]+\lambda=1+\lambda$. Then
$\ell_\lambda(\hat X)\ge X_1^2/(1+\lambda)$, and $X_1\sim\mathcal N(0,1)$ has
full support, so $\mu(\ell_\lambda>t)\ge\mu(X_1^2>(1+\lambda)t)>0$ for every
$t$; hence $\esssup\ell_\lambda=\infty$.
\end{proof}

This is the quantitative core of the referee's M2 observation (T4 scope
remark on unbounded fBm features) and the reason M1 must be closed in
truncated/moment form. The remainder of the file does exactly that.

\subsection{Leverage regularity as a theorem: mean, moments, truncation}

\begin{lemma}[Spectral representation of the leverage; exact mean identity]
\label{T4L:lev:lem:spectral}
Grant Assumption~\ref{T4L:lev:ass:chaos} and let
$\Sigma=\sum_{i}\sigma_iu_iu_i^\top$ be an eigendecomposition. Set
$a_i:=\sigma_i/(\sigma_i+\lambda)\in[0,1]$ and, for $\sigma_i>0$,
$Z_i:=\sigma_i^{-1/2}\,u_i^\top\Sig_M$, so $\E[Z_i^2]=1$ and each $Z_i$ is a
linear combination of depth-$M$ features, hence
$Z_i\in\bigoplus_{j\le M}\mathcal C_j$. Then, $\mu$-almost surely,
\begin{equation}
\label{T4L:lev:eq:spectral}
  \ell_\lambda(\hat X)\ =\ \sum_{i:\ \sigma_i>0} a_i\,Z_i^2 ,
  \qquad\text{and}\qquad
  \Nlam_1(\lambda)=\E\big[\ell_\lambda(\hat X)\big]\ =\ d_\eff(\lambda)\quad\text{exactly.}
\end{equation}
No invertibility of $\Sigma$ is used: null eigendirections contribute zero
almost surely.
\end{lemma}

\begin{proof}
Expanding in the eigenbasis,
$\ell_\lambda=\sum_i(u_i^\top\Sig_M)^2/(\sigma_i+\lambda)$. If $\sigma_i>0$
the $i$-th term is $a_iZ_i^2$ by definition of $Z_i$. If $\sigma_i=0$ then
$\E[(u_i^\top\Sig_M)^2]=u_i^\top\Sigma u_i=0$, so $u_i^\top\Sig_M=0$ a.s., and
the finitely many null directions vanish simultaneously a.s.; their $a_i=0$
matches. This is \eqref{T4L:lev:eq:spectral}. For the mean, either sum
$\E[a_iZ_i^2]=a_i$, or directly
$\E[\ell_\lambda]=\E\Tr[(\Sigma+\lambda I)^{-1}\Sig_M\Sig_M^\top]
=\Tr[(\Sigma+\lambda I)^{-1}\Sigma]=d_\eff(\lambda)$.
\end{proof}

\begin{theorem}[Moment leverage regularity; $H$-free constant]
\label{T4L:lev:thm:moment}
Grant Assumption~\ref{T4L:lev:ass:chaos}. For every $q\in[1,\infty)$, every
$M\ge1$ and every $\lambda>0$,
\begin{equation}
\label{T4L:lev:eq:moment}
  \Nlam_q(\lambda)\ =\ \big\lVert\ell_\lambda\big\rVert_{L^q(\mu)}\ \le\ (2q-1)^{M}\,d_\eff(\lambda),
\end{equation}
with equality at $q=1$. The constant $(2q-1)^M$ is universal: it does not
depend on $H$, on the spectrum of $\Sigma$, or on the ridge level.
\end{theorem}

\begin{proof}
By \eqref{T4L:lev:eq:spectral} and the triangle inequality in $L^q$ ($q\ge1$,
nonnegative terms),
$\lVert\ell_\lambda\rVert_q\le\sum_{i:\sigma_i>0}a_i\lVert Z_i^2\rVert_q
=\sum_i a_i\lVert Z_i\rVert_{2q}^2$. Each $Z_i$ lies in
$\bigoplus_{j\le M}\mathcal C_j$ with $\lVert Z_i\rVert_2=1$, so Nelson's
hypercontractivity for a finite chaos sum (Janson, \emph{Gaussian Hilbert
Spaces}, Cambridge 1997, Thm~5.10, with lower exponent $2$ and upper exponent
$2q\ge2$; the same import, with the same numbering, is used by the T1 proof)
gives $\lVert Z_i\rVert_{2q}\le(2q-1)^{M/2}\lVert Z_i\rVert_2=(2q-1)^{M/2}$.
Hence $\lVert Z_i\rVert_{2q}^2\le(2q-1)^M$ and
$\lVert\ell_\lambda\rVert_q\le(2q-1)^M\sum_ia_i=(2q-1)^Md_\eff(\lambda)$,
using $\sum_{i:\sigma_i>0}a_i=\sum_ia_i=d_\eff(\lambda)$. Equality at $q=1$
is Lemma~\ref{T4L:lev:lem:spectral}.
\end{proof}

\begin{corollary}[Truncated maximal leverage]
\label{T4L:lev:cor:quantile}
Grant Assumption~\ref{T4L:lev:ass:chaos} and define, for $\delta\in(0,1)$,
\begin{equation}
\label{T4L:lev:eq:Lambda}
  \Lambda_M(\delta)\ :=\ \Big(2e\,\max\Big(1,\ \frac{\log(1/\delta)}{M}\Big)\Big)^{\!M}.
\end{equation}
Then for every $M\ge1$, $\lambda>0$, $\delta\in(0,1)$,
\begin{equation}
\label{T4L:lev:eq:quantile}
  \Nlam_\infty^{\delta}(\lambda)\ \le\ \Lambda_M(\delta)\,d_\eff(\lambda);
\end{equation}
equivalently, the sublevel set
$G_\delta:=\{\hat x:\ \ell_\lambda(\hat x)\le\Lambda_M(\delta)d_\eff(\lambda)\}$
has $\mu(G_\delta)\ge1-\delta$ and realises the truncation:
$\sup_{G_\delta}\ell_\lambda\le\Lambda_M(\delta)d_\eff(\lambda)$.
\end{corollary}

\begin{proof}
Let $q:=\max(1,\log(1/\delta)/M)\ge1$. By Markov's inequality and
\eqref{T4L:lev:eq:moment}, for $t=(2eq)^Md_\eff(\lambda)$,
\[
  \mu\big(\ell_\lambda>t\big)\ \le\ \frac{\E[\ell_\lambda^{\,q}]}{t^q}
  \ \le\ \Big(\frac{(2q-1)^M}{(2eq)^M}\Big)^{\!q}
  \ \le\ e^{-Mq},
\]
since $(2q-1)/(2eq)\le1/e$. If $\log(1/\delta)\ge M$ then $q=\log(1/\delta)/M$
and $e^{-Mq}=\delta$; otherwise $q=1$ and $e^{-M}<\delta$. In both cases
$\mu(\ell_\lambda>\Lambda_M(\delta)d_\eff(\lambda))\le\delta$, which is
\eqref{T4L:lev:eq:quantile} by Definition~\ref{T4L:lev:def:lev}.
\end{proof}

\begin{corollary}[Sample form and the T4 operating point: the drop-in replacement for Assumption F.4]
\label{T4L:lev:cor:sample}
Grant Assumption~\ref{T4L:lev:ass:chaos}. Let $\hat X^{(1)},\dots,\hat X^{(N)}$ be
i.i.d.\ from $\mu$ and $K>0$. Then, with probability at least $1-N^{-K}$,
\begin{equation}
\label{T4L:lev:eq:sample}
  \max_{1\le i\le N}\ \ell_\lambda\big(\hat X^{(i)}\big)
  \ \le\ \Lambda_M\big(N^{-(K+1)}\big)\,d_\eff(\lambda),
\end{equation}
i.e.\ every ridge-whitened Gram summand
$(\Sigma+\lambda I)^{-1/2}\Sig_M(\hat X^{(i)})\Sig_M(\hat X^{(i)})^\top(\Sigma+\lambda I)^{-1/2}$
has operator norm at most $\Lambda_M(N^{-(K+1)})d_\eff(\lambda)$ on this event.
At the T4 operating point, $M=M^*(N)$ the T5 schedule
($M^*(N)=(1+o(1))\log N/\log\log N$, T1 depth-law lemma) and
$\lambda=N^{-1}$,
\begin{equation}
\label{T4L:lev:eq:operating}
\begin{aligned}
  \Lambda_{M^*}\big(N^{-(K+1)}\big)
  &\ =\ \Big(2e(K+1)(1+o(1))\log\log N\Big)^{M^*}\\
  &\ =\ N^{\,(1+o(1))\frac{\log\log\log N+\log(2e(K+1))}{\log\log N}}\ =\ N^{o(1)} ,
\end{aligned}
\end{equation}
so the truncated maximal leverage is $N^{o(1)}d_\eff(N^{-1})$, and, for any
target confidence $\delta$ with $\log(1/\delta)=O(\log N)$ (every downstream
use takes $\delta$ polynomial in $1/N$), the T4 width threshold read with
$\Nlam_\infty$ replaced by $\Lambda_{M^*}(N^{-(K+1)})\,d_\eff(N^{-1})$ is
\[
  m\ \ge\ c_0\,\Lambda_{M^*}\big(N^{-(K+1)}\big)\,d_\eff(N^{-1})\,\log\frac{D_{M^*}}{\delta}
  \ =\ N^{o(1)},
\]
a product of $N^{o(1)}$ factors. This is the statement the reformed T4 (referee
item M2) consumes in place of Assumption F.4; the exceptional event, of
probability at most $N^{-K}$, is integrated by the estimator clip exactly as in
the T1 random-design theorem (its clipping lemma, sure bound), whose mechanism
is already in place.
\end{corollary}

\begin{proof}
Apply Corollary~\ref{T4L:lev:cor:quantile} at $\delta'=N^{-(K+1)}$ and union-bound
over the $N$ i.i.d.\ draws: the failure probability is at most
$N\cdot N^{-(K+1)}=N^{-K}$. The operator-norm restatement holds because the
summand is the rank-one matrix $yy^\top$ with
$y=(\Sigma+\lambda I)^{-1/2}\Sig_M(\hat X^{(i)})$ and
$\lVert yy^\top\rVert=\lVert y\rVert^2=\ell_\lambda(\hat X^{(i)})$. For
\eqref{T4L:lev:eq:operating}: $\log(1/\delta')/M^*=(K+1)\log N/M^*$, and by the T1
depth-law lemma $\log N/M^*=(1+o(1))\log\log N\to\infty$, so the max in
\eqref{T4L:lev:eq:Lambda} is eventually the second argument and
\begin{align*}
  \log\Lambda_{M^*}(\delta')
  &= M^*\log\big(2e(K+1)(1+o(1))\log\log N\big)\\
  &= (1+o(1))\,\frac{\log N}{\log\log N}\,\big(\log\log\log N+\log(2e(K+1))\big),
\end{align*}
whose ratio to $\log N$ tends to $0$. The width display multiplies three
$N^{o(1)}$ factors ($\Lambda_{M^*}$, $d_\eff(N^{-1})\le D_{M^*}=N^{o(1)}$ by
the T1/T4 effective-dimension lemma, and
$\log(D_{M^*}/\delta)=o(\log N)+\log(1/\delta)=O(\log N)$ by the stated
range of $\delta$).
\end{proof}

\subsection{Sharpness: no constant, and no polylog, can replace $\Lambda_{M^*}$}

The factor $\Lambda_M(\delta)$ has the shape $(c\log(1/\delta)/M)^M$ for small
$\delta$. The next theorem shows this shape is forced, with matching exponent
$M$ and the same $\log(1/\delta)/M$ base up to the absolute constant, by a
single explicit coordinate. Recall from the shuffle identity for geometric
rough paths (Friz--Victoir, loc.\ cit.; iterating
$\Phi_{(1)}\cdot\Phi_{1^{k-1}}=k\,\Phi_{1^{k}}$, since the shuffle
$1\shuffle1^{k-1}$ produces $1^k$ with multiplicity $k$) that the pure
$dX$-word coordinate is
\begin{equation}
\label{T4L:lev:eq:pureword}
  \Phi_{1^k}(\hat X)\ =\ \frac{X_1^{\,k}}{k!}\ \text{ for every } H\in(1/4,1),
  \qquad
  v_k\ :=\ \E\big[\Phi_{1^k}^2\big]\ =\ \frac{(2k-1)!!}{(k!)^2}\,,
\end{equation}
using $X_1\sim\mathcal N(0,1)$ and $\E[X_1^{2k}]=(2k-1)!!$; note
\eqref{T4L:lev:eq:pureword} is $H$-free.

\begin{theorem}[Truncation lower bound]
\label{T4L:lev:thm:sharp}
Let $M\ge1$, $\lambda>0$, and let $k\le M$ be any level with $v_k\ge\lambda$.
Then for every $\delta\in(0,\tfrac12]$ with $\log\frac{1}{2\delta}\ge12k$,
\begin{equation}
\label{T4L:lev:eq:sharp}
  \Nlam_\infty^{\delta}(\lambda)\ \ge\ \Big(\frac{\log(1/(2\delta))}{3k}\Big)^{\!k} .
\end{equation}
Consequently, at the operating point $M=M^*(N)$, $\lambda=N^{-1}$,
$\delta=N^{-K}$ ($K\ge1$ fixed): choosing the witness level
$k^*(N):=\max\{k\le M^*:v_k\ge N^{-1}\}$, which satisfies
$k^*(N)=(1-o(1))\,M^*(N)$, gives
\begin{equation}
\label{T4L:lev:eq:sharpinst}
  \Nlam_\infty^{N^{-K}}(N^{-1})
  \ \ge\ \Big(\frac{(1-o(1))\,K\log N}{3\,k^*}\Big)^{k^*}
  \ =\ \Big(\tfrac{K}{3}(1-o(1))\log\log N\Big)^{(1-o(1))M^*} ,
\end{equation}
whose logarithm is $(1-o(1))M^*\log\log\log N\to\infty$ faster than
$\kappa\log\log N$ for every fixed $\kappa$. Hence: (i) there is no finite
$\Lambda(H)$ with $\Nlam_\infty^{N^{-K}}(N^{-1})\le\Lambda(H)\,d_\eff(N^{-1})$
along $N\to\infty$, because
$d_\eff(N^{-1})\le D_{M^*}<2^{M^*+1}$ while the left side exceeds
$(c\log\log N)^{(1-o(1))M^*}\gg 2^{M^*+1}$; and (ii) no bound of the form
$\Lambda(H)\,d_\eff(N^{-1})\,\mathrm{polylog}(N)$ holds either, since
$(c\log\log N)^{(1-o(1))M^*}$ exceeds
$2^{M^*+1}(\log N)^{\kappa}$ for every fixed $\kappa$. The factor
$(\Theta(\log\log N))^{\Theta(M^*)}$ in Corollary~\ref{T4L:lev:cor:sample} is
therefore intrinsic, not an artefact of the proof.
\end{theorem}

\begin{proof}
\emph{Step 1 (single-coordinate reduction).} By \eqref{T4L:lev:eq:cs} with $v$ the
coordinate vector of the word $1^k$, and $v_k\ge\lambda$,
\[
  \ell_\lambda(\hat X)\ \ge\ \frac{\Phi_{1^k}(\hat X)^2}{v_k+\lambda}
  \ \ge\ \frac{\Phi_{1^k}(\hat X)^2}{2v_k}
  \ =\ \frac{X_1^{2k}}{2\,(2k-1)!!}\,,
\]
the last equality by \eqref{T4L:lev:eq:pureword} and $k!^2v_k=(2k-1)!!$.

\emph{Step 2 (Gaussian lower tail).} For $t\ge2^k$ set
$u:=\big(2\,(2k-1)!!\big)^{1/(2k)}\,t^{1/k}$, so that
$\{X_1^{2k}\ge 2(2k-1)!!\,t^2\}=\{|X_1|\ge u\}$. Two elementary bounds:
\emph{(a)} $2(2k-1)!!\le(3k)^k$ for all $k\ge1$, by induction (base $2\le3$;
step: $2(2k+1)!!=2(2k-1)!!\,(2k+1)\le(3k)^k(2k+1)$ and
$(3(k+1))^{k+1}/(3k)^k=3(k+1)(1+1/k)^k\ge6(k+1)\ge2k+1$), hence
$u\le\sqrt{3k}\;t^{1/k}$; \emph{(b)} $u\ge t^{1/k}\ge2$ because
$2(2k-1)!!\ge1$ and $t\ge2^k$. For $u\ge2$ the Gaussian tail obeys
$\PP(|X_1|\ge u)\ge e^{-u^2}$: by the Mills-ratio lower bound
(Feller, \emph{An Introduction to Probability Theory and Its Applications},
Vol.~I, 3rd ed., Wiley 1968, Lemma~2 in Ch.~VII.1:
$\PP(X_1>u)\ge\varphi(u)(u^{-1}-u^{-3})$),
$\PP(|X_1|\ge u)\,e^{u^2}\ge\tfrac{2}{\sqrt{2\pi}}\,e^{u^2/2}\,\tfrac{u^2-1}{u^3}$,
and the function $h(u)=e^{u^2/2}(u^2-1)/u^3$ is increasing
($h'(u)=e^{u^2/2}u^{-4}[(u^2-1)^2+2]>0$) with
$h(2)=3e^2/8>\sqrt{2\pi}/2$. Combining (a), (b), and monotonicity of the tail
in $u$,
\[
  \mu\Big(\ell_\lambda\ge t^2\Big)
  \ \ge\ \PP\big(|X_1|\ge u\big)
  \ \ge\ \PP\big(|X_1|\ge\sqrt{3k}\,t^{1/k}\big)
  \ \ge\ e^{-3k\,t^{2/k}}\qquad (t\ge2^k).
\]

\emph{Step 3 (quantile).} Set $t^2:=\big(\log(1/(2\delta))/(3k)\big)^{k}$, so
that $e^{-3kt^{2/k}}=2\delta$; the hypothesis $\log(1/(2\delta))\ge12k$ gives
$t=(\log(1/(2\delta))/(3k))^{k/2}\ge4^{k/2}=2^k$, so Step 2 applies and
$\mu(\ell_\lambda\ge t^2)\ge2\delta>\delta$. By
Definition~\ref{T4L:lev:def:lev}, $\Nlam_\infty^{\delta}(\lambda)\ge t^2$, which is
\eqref{T4L:lev:eq:sharp}. (Equivalently: any retained set $G$ with
$\mu(G)\ge1-\delta$ meets $\{\ell_\lambda\ge t^2\}$ in positive mass.)

\emph{Step 4 (instantiation).} Bounds on the witness level: from
\eqref{T4L:lev:eq:pureword} and Stirling,
$\log(1/v_k)=2\log k!-\log(2k-1)!!=k\log k-(1+\log2)k+O(\log k)=(1+o(1))k\log k$,
so $v_k\ge N^{-1}$ iff $(1+o(1))k\log k\le\log N$, i.e.\ iff
$k\le(1+o(1))\log N/\log\log N$. Since $M^*(N)=(1+o(1))\log N/\log\log N$ (T1
depth-law lemma), the largest admissible $k^*\le M^*$ satisfies
$k^*=(1-o(1))M^*$, and $\log(1/(2\delta))=K\log N-\log2\ge12k^*$ eventually.
Then \eqref{T4L:lev:eq:sharp} gives \eqref{T4L:lev:eq:sharpinst} with
$\log N/k^*=(1+o(1))\log\log N$. Taking logarithms,
$\log\Nlam_\infty^{N^{-K}}\ge(1-o(1))\,M^*\big(\log\log\log N+\log(K/3)\big)$,
while $\log\big(2^{M^*+1}(\log N)^\kappa\big)=(M^*+1)\log2+\kappa\log\log N$.
The first expression grows like $\tfrac{\log N}{\log\log N}\log\log\log N$,
which dominates both $M^*\log2$ (since $\log\log\log N\to\infty$) and
$\kappa\log\log N$ (since $\log N\log\log\log N\gg(\log\log N)^2$); claims (i)
and (ii) follow.
\end{proof}

\subsection{Consumption notes for the reformed T4, and what this appendix does not need}

\begin{remark}[How the reformed T4 consumes this]
\label{T4L:lev:rem:wiring}
The reformed T4 (Appendix~\ref{app:T4}) deletes its
Assumption~4 (paper F.4) and consumes this appendix in two places. \emph{Data
side:} its finite-capacities lemma restates
Lemma~\ref{T4L:lev:lem:spectral}, Theorem~\ref{T4L:lev:thm:moment} and
Corollary~\ref{T4L:lev:cor:quantile}, and its good-design sandwich
$\tfrac12\Sigma\preceq\hat\Sigma\preceq\tfrac32\Sigma$ is proved by truncating
the whitened features at the quantile leverage
$\tau^2=\Lambda_{M^*}(N^{-4})\,D_{M^*}=N^{o(1)}$ (the honest replacement for
the old maximal-leverage truncation) followed by matrix Bernstein; the
exceptional designs, of probability $O(N^{-2})$, are integrated by the
estimator clip of the T1 appendix (sure bound $4R^2e^{C(H)}$), exactly the
mechanism that closed the T1 bad-design gap. \emph{Read-out side:} no
leverage input at all (Remark~\ref{T4L:lev:rem:readout}), so the reformed width
threshold reads $m\ge c_2(d_\eff(N^{-1})+\log(e/\delta))$, with no
$\Nlam_\infty$ and no $\Lambda_{M^*}$ factor, and the sub-polynomial width
$m=N^{o(1)}$ becomes unconditional for unbounded chaos features.
Corollary~\ref{T4L:lev:cor:sample} remains
the per-sample form of the same input (union bound over the $N$ draws) for
any consumer that conditions on the max sample leverage instead of
truncating. The level-sparse corollary and the depth reading of T4 are
unaffected (they bound leverage by a subspace dimension directly).
\end{remark}

\begin{remark}[The Gaussian read-out side needs no leverage assumption at all]
\label{T4L:lev:rem:readout}
For the width-side concentration over the random read-out $W$ (T4's transfer
lemma), the summand associated with a Gaussian row $w\sim\mathcal N(0,I_D)$
has ridge-weighted norm
$w^\top(\Sigma+\lambda I)^{-1/2}\Sigma(\Sigma+\lambda I)^{-1/2}w$, a Gaussian
quadratic form with matrix $B\preceq I$, $\Tr B=d_\eff(\lambda)$. By the
Laurent--Massart chi-square bound (Laurent, Massart, Ann.\ Statist.\ 28
(2000), 1302--1338, Lemma~1),
$\PP\big(w^\top Bw>d_\eff+2\sqrt{d_\eff\,t}+2t\big)\le e^{-t}$, so a union
bound over the $m$ rows keeps all read-out summands at
$O(d_\eff(\lambda)+\log(m/\delta))$ with probability $1-\delta$. Thus on the
read-out side the leverage-regularity question never arises; the genuinely
$H$-structural side is the data side, settled by
Corollaries~\ref{T4L:lev:cor:quantile}--\ref{T4L:lev:cor:sample}.
\end{remark}

\begin{remark}[Dependencies, and robustness to M3]
\label{T4L:lev:rem:deps}
Lemma~\ref{T4L:lev:lem:spectral}, Theorem~\ref{T4L:lev:thm:moment} and
Corollaries~\ref{T4L:lev:cor:quantile}--\ref{T4L:lev:cor:sample} use only
Assumption~\ref{T4L:lev:ass:chaos} (chaos-order cap, structural for $H>1/4$) and
finiteness of $\Sigma$; they use neither L1 (no invertibility: null
directions are handled in Lemma~\ref{T4L:lev:lem:spectral}, so the statements are
unchanged by the M3 de-duplication of the constant pure-time coordinates) nor
L2 (no spectral envelope). The factorial spectrum enters only through the T5
schedule $M^*(N)$ when instantiating at the operating point, via the T1
depth-law lemma. All constants are explicit and $H$-free; $H$ enters only
$d_\eff(\lambda)$ itself and the $O(1)$ shift of $M^*$ through $C(H)$.
Theorem~\ref{T4L:lev:thm:sharp} additionally uses only the pure-word identity
\eqref{T4L:lev:eq:pureword} (shuffle identity, $H$-free) and the classical Mills
ratio.
\end{remark}

\begin{remark}[Boundary against hypercontractive random-feature analyses]
\label{T4L:lev:rem:mei}
Trading feature boundedness for hypercontractivity is the route of
\citet{mei2021generalization}, whose Assumption~1(1) posits a hypercontractive
moment bound on the features and derives kernel-matrix concentration from it;
the mechanism invoked in Theorem~\ref{T4L:lev:thm:moment} (Nelson's bound on a
finite chaos sum) is the same mechanism, and no claim to the contrary is made
here. Their analysis is run in the proportional regime, where the number of
features grows polynomially in the sample size and the eigenspace being
resolved grows with it. That requirement does not bind here: the design is
truncated at depth $M^*(N)=(1+o(1))\log N/\log\log N$, so the effective
dimension satisfies $d_\eff(N^{-1})\le D_{M^*}=N^{o(1)}$ (sub-polynomial, and
genuinely logarithmic in the level-sparse regime), and no polynomially growing
eigenspace is ever entered. What is new here is accordingly not
hypercontractivity as a substitute for boundedness, but the leverage functional
itself: the exact mean identity \eqref{T4L:lev:eq:spectral}, the $H$-free
moment bound \eqref{T4L:lev:eq:moment} for $\ell_\lambda$, and the matching
truncation bounds \eqref{T4L:lev:eq:quantile} and \eqref{T4L:lev:eq:sharp},
which pin the truncated maximal leverage of the fBm signature design at
$(\Theta(\log\log N))^{\Theta(M^*)}\,d_\eff$.
\end{remark}

\subsection{Open problems and imported results}

\begin{itemize}
\item[\textbf{(G1)}] \textbf{Status of the original M1 statement: refuted, and
  replaced.} The original obligation, a finite $\Lambda(H)$ with
  $\Nlam_\infty(N^{-1})\le\Lambda(H)d_\eff(N^{-1})$, is \emph{false} for the
  fBm design: the sup is infinite (Proposition~\ref{T4L:lev:prop:inf}), and even
  after discarding any $N^{-K}$ of $\mu$-mass the surviving sup must exceed
  $(c\log\log N)^{(1-o(1))M^*}$, which no $\Lambda(H)d_\eff$, nor
  $\Lambda(H)d_\eff\,\mathrm{polylog}(N)$, can match
  (Theorem~\ref{T4L:lev:thm:sharp}). The reformed obligation, truncated/moment
  leverage regularity at $N^{o(1)}$ scale, is \emph{closed unconditionally}
  (Theorem~\ref{T4L:lev:thm:moment}, Corollaries~\ref{T4L:lev:cor:quantile}--\ref{T4L:lev:cor:sample}),
  with matching growth from below. Nothing here is conditional on open L1/L2
  items.
\item[\textbf{(G2)}] \textbf{Constant slack.} The upper factor has base $2e$
  per unit of $\log(1/\delta)/M$; the lower bound has base $1/3$. Tightening
  the absolute constants (e.g.\ via sharp chaos tail asymptotics instead of
  Markov) would change nothing downstream; recorded for completeness.
\item[\textbf{(G3)}] \textbf{What remains for T4 itself.} This appendix supplies
  the leverage input only. The T4 reformulation that consumes it (moment
  variant of the transfer lemma's sub-exponential step, clip integration of
  the $N^{-K}$ event) is handled in Appendix~\ref{app:T4} (item (G5) of its
  open problems), not here.
\end{itemize}

\subsection{Numerical validation}

\texttt{experiments/m1\_leverage\_check.py} validates the closed statements at
$H=1/2$, where $\Sigma$ is computable \emph{exactly} in rational arithmetic:
by the shuffle identity $\Phi_w\Phi_v=\sum_{u\in w\shuffle v}\Phi_u$ and
Fawcett's formula for the expected Stratonovich signature of Brownian motion
with time ($\E[\Phi_u]=(1/2)^{b}/j!$ if the word $u$ parses, necessarily
uniquely, into $j$ blocks from $\{0,11\}$ with $b$ blocks equal to $11$, and
$\E[\Phi_u]=0$ otherwise; Fawcett 2003; Lyons, Victoir 2004), one obtains every
entry $\Sigma_{wv}=\sum_{u\in w\shuffle v}\E[\Phi_u]$ as an exact rational.
The script (i) reproduces the exact shell anchors
$e_0,\dots,e_3=1,\,2,\,5/3,\,343/360$ of the L2 file, (ii) checks the mean
identity $\E[\ell_\lambda]=d_\eff(\lambda)$ of Lemma~\ref{T4L:lev:lem:spectral} on
Monte-Carlo paths against the exact $d_\eff$, (iii) checks the moment bound
\eqref{T4L:lev:eq:moment} at $q=2,3$ and the quantile bound \eqref{T4L:lev:eq:quantile}
at $\delta=10^{-2},10^{-3}$ for $M=3,4,5$ and
$\lambda\in\{10^{-2},10^{-3},10^{-4}\}$, and (iv) reports the growth of the
observed $0.999$-quantile-to-$d_\eff$ ratio with $M$, the finite-$M$ shadow of
Theorem~\ref{T4L:lev:thm:sharp}. Results:
\texttt{experiments/\_results/m1\_leverage\_check.json}.

\subsection{Imports}

\textbf{Internal (established this project; used without re-proof).}
{\sloppy
From Appendix~\ref{app:T1}: the chaos-order cap (its
fixed-chaos Assumption; here Assumption~\ref{T4L:lev:ass:chaos}); the depth-law
lemma $M^*(N)=(1+o(1))\log N/\log\log N$; the effective-dimension lemma
$d_\eff(N^{-1})\le D_{M^*}=N^{o(1)}$; and, for the consumption route only,
the clipping lemma. From Appendix~\ref{app:T4}: the
definitions of the capacities and the width threshold; its Assumption~4
(paper F.4) is the statement this appendix replaces.\par}

\textbf{External (cited).}
Janson, \emph{Gaussian Hilbert Spaces}, Cambridge 1997, Thm~5.10
(hypercontractivity on a finite chaos sum; same import as T1);
Coutin, Qian, Probab.\ Theory Related Fields 122 (2002), 108--140, and Friz,
Victoir, \emph{Multidimensional Stochastic Processes as Rough Paths},
Cambridge 2010 (canonical lift for $H>1/4$; shuffle identity for geometric
rough paths);
Feller, \emph{An Introduction to Probability Theory and Its Applications},
Vol.~I, 3rd ed., Wiley 1968, Ch.~VII.1, Lemma~2 (Mills-ratio lower bound);
Laurent, Massart, Ann.\ Statist.\ 28 (2000), 1302--1338, Lemma~1 (chi-square
deviation; Remark~\ref{T4L:lev:rem:readout} only);
Fawcett, DPhil thesis, Oxford 2003, and Lyons, Victoir, \emph{Cubature on
Wiener space}, Proc.\ R.\ Soc.\ Lond.\ A 460 (2004), 169--198 (expected
Stratonovich signature of Brownian motion with drift/time; numerical section
only).


%
%
\newcommand{\signatureblock}{%
  \par\vspace*{\fill}%
  \noindent\hfill
  \textsc{A.X}\hspace{0.7em}%
  \makebox[4.5cm][c]{%
    \raisebox{0pt}{\includegraphics[height=3\baselineskip]{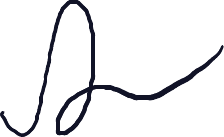}}}%
  \llap{\rule{4.5cm}{0.4pt}}%
  \par\vspace{0.4em}}
\IfFileExists{figures/signature.pdf}{\signatureblock}{%
  \IfFileExists{figures/signature.png}{\signatureblock}{}}

\end{document}